\documentclass{article}
\usepackage[utf8]{inputenc}
\usepackage[T1]{fontenc}
\PassOptionsToPackage{table,dvipsnames}{xcolor}
\usepackage{xcolor}
\usepackage{iclr2027_conference,times}
\usepackage{microtype,graphicx,booktabs,array,multirow,longtable}
\usepackage{amsmath,amssymb,amsthm,mathtools}
\usepackage{enumitem}
\usepackage{algorithm,algorithmic}
\usepackage{float}
\usepackage{hyperref,xurl}
\usepackage[capitalize,noabbrev]{cleveref}
\usepackage{tikz,pgfplots}
\pgfplotsset{compat=1.18}
\usetikzlibrary{arrows.meta,positioning,calc}
\definecolor{navy}{HTML}{244665}
\definecolor{teal}{HTML}{187F81}
\definecolor{hyperblue}{HTML}{005BFF}
\hypersetup{colorlinks=true,linkcolor=hyperblue,citecolor=hyperblue,urlcolor=hyperblue}
\theoremstyle{plain}
\newtheorem{theorem}{Theorem}[section]
\newtheorem{proposition}[theorem]{Proposition}
\newtheorem{lemma}[theorem]{Lemma}
\newtheorem{corollary}[theorem]{Corollary}
\theoremstyle{definition}
\newtheorem{definition}[theorem]{Definition}

\newtheorem{remark}[theorem]{Remark}

\crefname{counterexample}{Counterexample}{Counterexamples}
\DeclareMathOperator{\conv}{conv}

\providecommand{\E}{\mathbb E}

\providecommand{\Prb}{\mathbb P}

\DeclareMathOperator{\supp}{supp}
\DeclareMathOperator{\kl}{kl}

\DeclareMathOperator*{\argmax}{arg\,max}
\DeclareMathOperator*{\argmin}{arg\,min}
\newsavebox{\utabbox}
\newlength{\utabtargetw}
\newcommand{\uniformaligntable}[2]{%
  \begin{center}%
  \sbox{\utabbox}{\small\setlength{\tabcolsep}{4.5pt}\renewcommand{\arraystretch}{1.13}#2}%
  \setlength{\utabtargetw}{0.92\wd\utabbox}%
  \ifdim\utabtargetw>\linewidth\setlength{\utabtargetw}{\linewidth}\fi
  \resizebox{\utabtargetw}{!}{\usebox{\utabbox}}%
  \end{center}%
}

\title{Certify the Decision, Not the Outcome: Bayesian Experimental Design on Search Graphs}
\author{Aurelien Pelissier\\
\texttt{aurelien.pelissier.38@gmail.com}}
\iclrfinalcopy 
\begin{document}
\maketitle

\begin{abstract}
An initial action can be optimal without its best continuation
being known. Conventional Monte Carlo tree search duplicates
shared continuations when unfolding graphs into trees, while
naive transposition handling can compromise convergence guarantees.
Bayesian optimization typically targets optimal outcomes rather
than the commitments that preserve access to them. We introduce
\textbf{Joint Root Certification}, a framework for establishing
that an initial commitment retains access to an $\varepsilon$-optimal
outcome. An exact characterization of decision regret reveals how
shared reachability changes which information must be acquired.
Combined with correlated uncertainty modeling, this characterization
unifies Bayesian experimental design, adaptive graph expansion,
and statistical certification, determining \textbf{what to measure, where
to explore, and when to stop}. We establish finite-sample guarantees,
develop distribution-free validation robust to model misspecification,
and prove an exponential separation between decision certification
and outcome identification in discovery complexity.
Experiments spanning synthetic graphs, protein engineering,
agentic workflow optimization, and combinatorial game search
demonstrate the broad applicability and efficiency of
decision-directed search.
\end{abstract}

\vspace{-0.4cm}

\begin{center}
    \includegraphics[width=\linewidth]{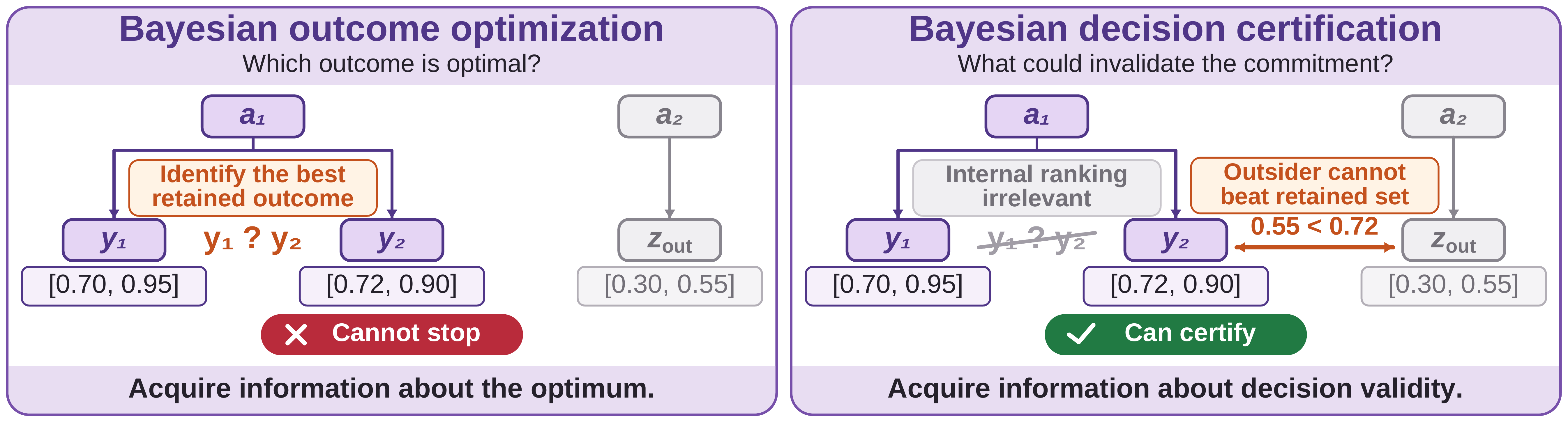}
\end{center}

\section{Introduction}
\label{sec:intro}

\vspace{-0.1cm}

Sequential decision-making often requires committing to an initial
action before its downstream consequences are fully understood.
Crucially, establishing the near-optimality of a decision does not
require identifying its optimal continuation.
A tool-using language-model agent may select a tool-interface
configuration while leaving planning and verification choices open
\citep{zhang2025aflow}; a protein engineer may commit to a mutation
before determining which additional substitutions maximize fitness
\citep{wu2016gb1,johnston2024trpb}.
In both cases, the objective is to establish, with high confidence,
that the initial commitment preserves access to an outcome within
a prescribed tolerance $\varepsilon$ of the global optimum.
This distinction fundamentally changes the information required
to make a decision.

Identifying and certifying good decisions are classical objectives
of Monte Carlo tree search (MCTS) and fixed-confidence pure
exploration
\citep{uctoriginal,kaufmann,garivier2016optimal,nameki2026thresholding}.
Probabilistic MCTS further incorporates uncertainty propagation
with asymptotic convergence guarantees
\citep{tesauro2010bayesian,dam2025wasserstein}.
Many search spaces, however, naturally form directed acyclic graphs
(DAGs), where distinct action sequences reach identical states.
Unfolding these graphs into trees duplicates shared continuations,
while naive aggregation of statistics across transpositions can
compromise convergence
\citep{childs2008transpositions,saffidine2012ucd}.
These challenges have motivated graph-specific search mechanisms
\citep{czech2021mcgs,kujanpaa2024cmcgs}, graph-dependent regret
and convergence guarantees, and fixed-confidence identification
in growing graphs \citep{leurent2020graph,huang,pelissier,tran2026graph}.
Related formulations arise in grouped bandits, although max-min
identification evaluates groups by their worst rather than their
best member \citep{wang2022grouped}.

Beyond enabling information reuse, shared reachability offers
a distinct opportunity: certain information need not be acquired
at all. An uncertain outcome accessible through multiple initial
actions cannot itself invalidate a commitment that retains access
to it.
Nevertheless, marginal action-value bounds may assign conflicting
values to the same shared outcome, effectively comparing actions
under different plausible environments. Evaluating commitments
under a common uncertain environment instead allows shared
outcomes to cancel from the set of potential challengers while
remaining available as retained witnesses
(Figure~\ref{fig:concept-overview}).
The distinction from existing fixed-confidence graph search
thus lies not in the existence of a certification guarantee,
but in the geometry of the certificate and the information
acquisition strategies it induces.

This observation motivates a different approach to Bayesian
experimental design. Conventional Bayesian optimization targets
high-value outcomes through value of information and variance
reduction \citep{frazier2009kg,xie2016correlated,hoffman2014bayesgap,
bogunovic2016truvar}, with probabilistic regret bounds providing
stopping criteria \citep{wilson2024stopping}.
Acquiring decision-relevant information is an established principle
in Bayesian active learning, decision region determination,
and decision-aware experimental design
\citep{javdani2014near,chen2015submodular,
filstroff2024targeted,huang2024amortized},
structured pure exploration and multiple-answer identification
\citep{huang,chen2014combinatorial,du2021partial,soare2014linear,
fiez2019,degenne2020gamification,degenne2019multiple,
jourdan2022answers}, and minimax-regret optimization
\citep{boutilier2006minimax,poursoltani2022regret}.
Search graphs, however, induce a particular decision geometry
through overlapping sets of reachable outcomes.
Experimental design can target uncertainty about whether excluded
outcomes can invalidate a commitment, rather than which outcome
is optimal. Even seemingly suboptimal outcomes may be informative
through their statistical dependencies with decision-relevant
contrasts.

In large combinatorial spaces, information acquisition involves
both measuring known outcomes and discovering new graph regions.
Rational metareasoning directs search effort toward its expected
impact on decision quality
\citep{russell1989optimal,hay2012selecting,sezener2020static},
while lazy graph search balances exploration against expensive
evaluations \citep{mandalika2019generalized}.
Shared reachability introduces a complementary mechanism:
when an unexplored region is known to remain accessible after a
commitment, its descendants cannot invalidate that commitment,
irrespective of their unknown values. Certification can therefore
guide graph expansion, potentially avoiding entire regions rather
than merely exploring them more efficiently.
A further challenge is that predictive models may capture useful
statistical dependencies without providing calibrated uncertainty
estimates. Separating information acquisition from certification
allows different exploration policies to exploit these dependencies
while independent statistical validation establishes reliability
without relying on the calibration of the working model.

\vspace{-0.2cm}

\paragraph{Our contribution.}
We introduce \textbf{Joint Root Certification}, a unified
framework for Bayesian experimental design and adaptive search
on finite all-MAX DAGs with path-independent terminal rewards.
An exact common-environment characterization of decision regret
reveals how shared reachability changes the evidence required
for certification, providing a foundation for three complementary
methodological questions.
\textbf{\textit{What to measure?}} We derive sparse mixture
certificates and contrast-directed acquisition policies with
finite-sample guarantees, and identify empirically when mixture-based
acquisition outperforms singleton-based alternatives.
\textbf{\textit{Where to explore?}} We develop joint
expansion--measurement policies that exploit shared reachability
and prove an exponential discovery-complexity separation between
decision certification and outcome identification on a constructed
family.
\textbf{\textit{When to stop?}} We develop localized Bayesian
certificates and model-independent statistical validation,
enabling reliable certification under working-model misspecification.
Experiments spanning synthetic graphs, protein fitness landscapes,
cached agentic workflows, and combinatorial game search characterize
the efficiency, scalability, and limitations of the framework
across distinct statistical settings and exploration policies.

\section{Decision-Aware Experimental Design on Search Graphs}
\label{sec:method}

\subsection{Problem Formulation and Decision Geometry}
\label{sec:model}\label{sec:model-dag}\label{sec:model-certification}
\label{sec:model-monitors}\label{sec:shared-regret}
\label{sec:selective-theory}\label{sec:theory-backup}
\label{sec:joint-certification}

Consider a finite rooted all-MAX DAG with root actions $\mathcal A$
and canonical terminal outcomes $Z$, of sizes $K$ and $M$.
All decisions maximize the same path-independent terminal mean $\mu_z$.
The nonempty support $S(a)$ contains the outcomes reachable after
committing to $a$, and $\bigcup_a S(a)=Z$. Initially these supports
are known; Section~\ref{sec:main-growing} treats implicit graphs.
The value of a commitment and its regret are
\begin{equation}
 V(a)=\max_{z\in S(a)}\mu_z,\qquad
 \mu_*=\max_{z\in Z}\mu_z,\qquad r_\mu(a)=\mu_*-V(a).
 \label{eq:true-value}
\end{equation}
For $\varepsilon\ge0$, we seek any action with $r_\mu(a)\le\varepsilon$, rather than a
maximizing terminal. Adaptive measurements are chosen from a query
dictionary $\mathcal X$ at costs $c_x>0$; informative queries need
not belong to the eventual retained support.

A commitment fails only if an excluded outcome exceeds every
retained continuation:
\begin{equation}
 \{r_\mu(a)>\varepsilon\}=
 \bigcup_{z\notin S(a)}\ \bigcap_{y\in S(a)}
 \{\mu_z-\mu_y>\varepsilon\}.
 \label{eq:main-decision-failure}
\end{equation}
Thus full support requires no observations. Given the observation
history $\mathcal D_t$, Bayesian certification controls
$q_t(a)=\Pr(r_\mu(a)>\varepsilon\mid\mathcal D_t)$, with
$\rho_t=\min_a q_t(a)$.
For fixed unknown means and $\delta\in(0,1)$, statistical safety requires
$\Pr_\mu(\tau<\infty,\ r_\mu(\hat a)>\varepsilon)\le\delta$;
eventual return is a separate requirement. Both formulations seek
the evidence needed to justify a commitment at low acquisition cost.

\begin{figure}[t]
\centering
\makebox[\linewidth][c]{%
  \begin{minipage}{1.3\linewidth}
    \centering
    \includegraphics[width=\linewidth]{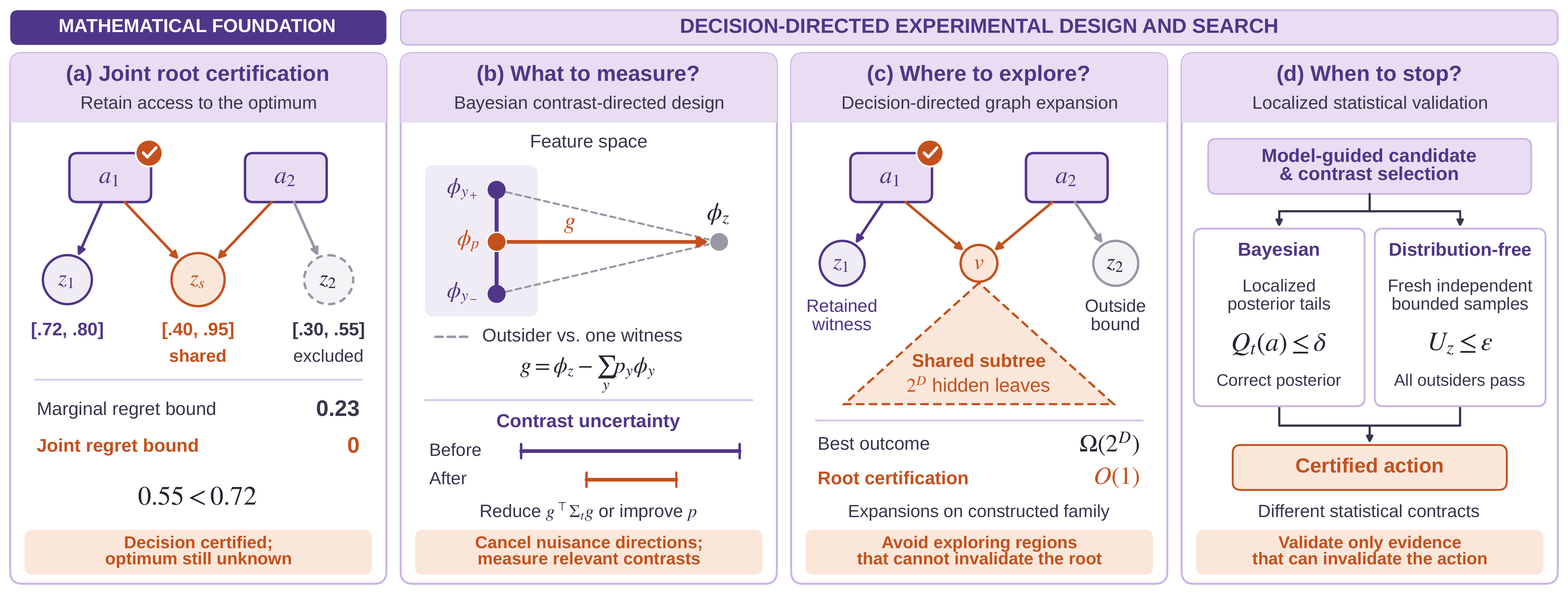}
    \caption{\textbf{Joint Root Certification: decision-directed experimental design and search.}
    \textbf{(a)} A common uncertain environment cancels shared outcomes
    from the regret comparison.
    \textbf{(b)} Sparse retained mixtures identify informative contrasts
    and motivate the search for stronger witnesses.
    \textbf{(c)} Shared-frontier cancellation guides graph expansion,
    leaving irrelevant regions unexplored. On a constructed depth-$D$
    family, root certification needs $O(1)$ expansions while outcome
    identification needs $\Omega(2^D)$ expected expansions.
    \textbf{(d)} Localized posterior certificates and fresh bounded-observation
    validation separate model-guided design from statistical validity.}
    \label{fig:concept-overview}
  \end{minipage}%
}
\end{figure}

\paragraph{A common uncertain environment.}
For a joint uncertainty set $\mathcal C$, the exact worst-case regret is
\begin{equation}
 \mathcal R^{\mathcal C}(a)=\sup_{f\in\mathcal C}r_f(a)
 =\Bigl[\max_{z\notin S(a)}\sup_{f\in\mathcal C}
             \min_{y\in S(a)}(f_z-f_y)\Bigr]_+,
 \label{eq:robust-definition}
\end{equation}
with $[u]_+=\max(0,u)$ and value zero for an empty exterior.
A Joint Root Certificate holds when this bound is at most
$\varepsilon$. For a simultaneous terminal confidence box, it reduces
to $[\max_{z\notin S(a)}u_t(z)-\max_{y\in S(a)}l_t(y)]_+$.
Marginal action bounds can instead compare incompatible realizations
of a shared outcome. Cancellation removes this unnecessary uncertainty
before acquisition or stopping is designed
(Figure~\ref{fig:concept-overview}a; Appendix~\ref{app:rect-proof}).

\paragraph{Correlated uncertainty and retained witnesses.}
\label{sec:bay-main}\label{sec:cd-main}
Write $\mu_z=m_{\rm off}+\phi_z^\top\theta$ with fixed features
$\phi_z\in\mathbb R^d$ and a common offset. A Gaussian working model
gives $\theta\mid\mathcal D_t\sim N(m_t,\Sigma_t)$.
Consider $\Theta_t=m_t+L_tB_2(\beta_t)$, where
$L_tL_t^\top=\Sigma_t$ and $B_2(\beta_t)$ is the Euclidean ball
of radius $\beta_t>0$. With $\Delta(S)$ the probability simplex over $S$, define
$g_{z,p}=\phi_z-\sum_{y\in S}p_y\phi_y$ for $p\in\Delta(S)$.
The following geometric result holds whether the ellipsoid represents
posterior credibility or fixed-parameter confidence.

\begin{theorem}[Exact minimax certification and sparse witnesses]
\label{thm:bay-main-dual}\label{thm:t1-dual}
For a proper support $S(a)$, worst-case regret over $\Theta_t$ is
\begin{equation}
 \begin{aligned}
 R_t(a)&=\Bigl[\max_{z\notin S(a)}D_t(z,S(a))\Bigr]_+,\\
 D_t(z,S)&=\min_{p\in\Delta(S)}
 \bigl[g_{z,p}^\top m_t+\beta_t\|L_t^\top g_{z,p}\|_2\bigr].
 \end{aligned}
 \label{eq:bay-main-dual}
\end{equation}
An optimal mixture has at most $\operatorname{rank}(L_t)+1$
nonzero entries. Every feasible mixture supplies a certifying
upper bound on $D_t$, including for singular covariance.
\end{theorem}

A mixture witnesses the value of retaining a set of continuations;
it does not prescribe a randomized continuation. Combining retained
features can cancel nuisance uncertainty in $L_t^\top g_{z,p}$,
revealing which contrasts need further evidence. Minimax duality
and sparsification are proved in Appendix~\ref{app:ellipsoid-proofs};
the convex-containment interpretation is developed in
Appendix~\ref{app:containment-geometry}. This geometry underlies
the measurement, discovery, and stopping rules that follow.

\subsection{What to Measure? Decision-Directed Acquisition}
\label{sec:acquisition}

A binding outside--inside contrast identifies uncertainty that can prevent
certification. For a Gaussian query with feature $\phi_x$, noise variance
$\sigma_x^2>0$ and cost $c_x$, its exact variance reduction per cost is
\begin{equation}
 \alpha_t^{\rm contrast}(x;g)=
 \frac{(g^\top\Sigma_t\phi_x)^2}
 {c_x(\sigma_x^2+\phi_x^\top\Sigma_t\phi_x)}.
 \label{eq:main-contrast-acquisition}
\end{equation}
Thus even a low-valued outcome can be informative through correlation.
This score is a tractable surrogate for reducing posterior decision risk
\citep{russo2018ids,kirschner2020ids,bogunovic2016truvar}; the full
risk objective is given in Appendix~\ref{app:bay-additional}.

CD-Joint chooses an action retaining the globally optimistic terminal,
finds its strongest outsider and minimizing mixture, and maximizes this
score. Variance reduction alone can repeatedly refine a weak retained
witness. If the estimated mixture contrast exceeds $\varepsilon/2$, a
safeguard instead compares the outsider with the optimistic retained
terminal. Adaptive LMA-CD additionally values measurements that could
reveal a stronger witness, while a credit gate preserves sufficient
contrast information. Algorithm~\ref{alg:cd-joint} and
Appendices~\ref{app:lma-theory} and~\ref{app:adaptive-smooth-cd} specify these
choices; all retain the same ellipsoidal stopping certificate.

\begin{theorem}[Finite-sample information progress]
\label{thm:t4-finite-sample}
Assume the fixed-feature unit-noise model, a finite query dictionary
containing all terminal features, $V_t=\lambda I+\sum_{s\le t}
\phi_{x_s}\phi_{x_s}^\top$ with $\lambda>0$, covariance
$\Sigma_t=V_t^{-1}$, ridge center $m_t$, and costs
$0<c_x\le c_{\max}$. Let $L_\phi=\max_x\|\phi_x\|_2$ and
$\varepsilon>0$. Suppose the positive nondecreasing anytime-valid
radius $\beta_t$ has coverage $1-\delta$ and satisfies
$\liminf_{t\to\infty}\beta_t^2\log t/t=0$.
On simultaneous coverage, exact CD-Joint returns an
$\varepsilon$-optimal action with cost
\begin{equation}
 C_\tau:=\sum_{s=1}^\tau c_{x_s}
 \le\frac{16c_{\max}(1+L_\phi^2/\lambda)\beta_{\tau-1}^2}
 {\varepsilon^2}\log\frac{\det V_\tau}{\lambda^d}.
 \label{eq:t4-bound}
\end{equation}
More generally, define $\pi_t(x)$ as the safeguarded contrast score
divided by its query maximum. For $0<\gamma\le1$ and $B_0\ge0$,
any policy satisfying
$\sum_{t<n}c_{x_{t+1}}\pi_t(x_{t+1})\ge
\gamma\sum_{t<n}c_{x_{t+1}}-B_0$
on every continuing prefix returns under the same conditions, with
the bound divided by $\gamma$ and increased by $B_0/\gamma$.
Immediate return has zero cost.
\end{theorem}

The safeguard ensures that every continuing step leaves a contrast
with nonnegligible uncertainty. Information-determinant growth then bounds
the total measurement cost (Appendix~\ref{app:bay-additional}); this does
not bound solver runtime. The zero-initial-credit adaptive gate satisfies
the prefix condition. Mixtures can also improve acquisition by cancelling nuisance
uncertainty that singleton witnesses cannot; a terminal-only experiment
compares these mechanisms under identical stopping
(Appendix~\ref{app:prod-terminal-only-separation}).

\subsection{Where to Explore? Decision-Directed Discovery}
\label{sec:main-growing}

Shared reachability can remove the need to discover outcomes at all:
if revealed edges retain access to an unexplored frontier region,
every descendant remains available after commitment.
Let $T_t,F_t$ be materialized terminals and unexpanded frontier nodes,
with $T_t(a),F_t(a)$ those known reachable from $a$, and define
$O_t(a)=(T_t\cup F_t)\setminus(T_t(a)\cup F_t(a))$.
For each node $v$, a sound envelope $\widehat\Phi(v)$ contains its
descendant features and $\bar\xi(v)$ bounds their absolute model residuals;
terminal envelopes are singletons.
Writing $U_v(\theta)=\sup_{\phi\in\widehat\Phi(v)}\phi^\top\theta+\bar\xi(v)$
and $L_y(\theta)=\phi_y^\top\theta-\bar\xi(y)$ gives
\begin{equation}
 R_t^{\rm grow}(a)=\Bigl[\sup_{\theta\in\Theta_t}
 \bigl\{\max_{v\in O_t(a)}U_v(\theta)-\max_{y\in T_t(a)}L_y(\theta)\bigr\}\Bigr]_+.
 \label{eq:main-growing}
\end{equation}
An empty outside boundary gives zero; otherwise an empty retained witness
set gives $+\infty$.
With complete local expansions, canonical reachability, nonempty root
supports covering all terminals, sound envelopes and parameter coverage,
this bounds true decision regret. Nested envelope refinements and preserved
retained witnesses cannot increase it at fixed statistical uncertainty
(Theorem~\ref{prop:main-frontier-soundness}).

To choose between discovery and measurement, Joint-Cost CD-Joint compares
predicted first-order reductions of a squared certificate-deficit potential
per unit cost,
using revealed information only. This is a local acquisition rule;
it does not imply global cost optimality. An observable information-floor
safeguard ensures completion under the finite residual-free model and
access conditions in Appendix~\ref{app:growing-completeness-theory}.
The acquisition scores are specified in
Appendix~\ref{app:joint-cost-theory}.

\begin{theorem}[Exponential decision--outcome discovery separation]
\label{thm:main-growing}
For $D\ge3$, $0<\varepsilon<.075$ and $0<\delta<1/4$, there is a family of
two-action implicit DAGs sharing $2^D$ hidden leaves, with identical coarse
envelopes and a possible planted superior leaf. Under local expansion and
Gaussian terminal measurement access, every uniformly
$(\varepsilon,\delta)$-correct best-outcome policy needs $\Omega(2^D)$
expected expansions on the base instance. A root-certification policy
needs $O(1)$ expansions and $O(1+\sigma^2\log(1/\delta))$ expected measurements
at fixed private-terminal reward gaps and noise variance $\sigma^2$.
\end{theorem}

Outcome identification must search for a potentially superior hidden leaf;
root certification compares the private terminals and cancels the shared
subtree. The upper bound constructs a certificate from revealed evidence;
an algorithm given the entire family promise could simply return its
common optimal root. Thus the result establishes a constructed separation,
not a general sublinear discovery guarantee
(Appendix~\ref{app:discovery-complexity}).

\subsection{When to Stop? Decision-Local Certification}
\label{sec:validity}\label{sec:active-rule}\label{sec:active-theory}
\label{sec:ast-main}\label{sec:bay-info}

The working model can guide acquisition without supplying the final
statistical guarantee. We distinguish posterior certification under a
correct model from validation for fixed unknown means
\citep{shang2020bayesian,jang2024bayesian,howard}.

\paragraph{Localized Bayesian evidence.}
For each outsider, choose a history-measurable retained mixture $p_z$ and
let $H_t(z,p_z)=(\varepsilon-g_{z,p_z}^\top m_t)/
\sqrt{g_{z,p_z}^\top\Sigma_t g_{z,p_z}}$. Under a correctly specified
Gaussian posterior, decision failure implies that some outsider exceeds
its mixture, giving
\begin{equation}
 q_t(a)\le Q_t(a):=\sum_{z\notin S(a)}\overline\Phi(H_t(z,p_z)),
 \label{eq:main-summed-tails}
\end{equation}
where $\overline\Phi=1-\Phi$; deterministic contrasts use their exact
exceedance indicator. Returning only when $Q_t(a)\le\delta$ controls
Bayesian error conditional on return under the joint prior and observation
law, including adaptive stopping.
Unlike a common ellipsoidal threshold, summed tails accommodate unequal
risk contributions. This conclusion relies on the posterior model
(Appendix~\ref{app:summed-tail-theory}).

\paragraph{Model-independent validation.}
A model instead may propose a candidate and mixtures before collecting
fresh independent $[0,1]$ observations. For the terminal-coordinate
contrast $b_z=e_z-\sum_{y\in S(a)}p_{z,y}e_y$, weighted Hoeffding gives the upper confidence bound
\begin{equation}
 U_z=\sum_i b_{z,i}\bar Y_i+
 \sqrt{\frac{\log(1/\alpha_j)}2
 \sum_{i:b_{z,i}\ne0}\frac{b_{z,i}^2}{n_i}},
 \label{eq:main-df-lcv}
\end{equation}
where $\bar Y_i$ averages $n_i$ observations at terminal $i$. Counts
are positive on nonzero coordinates; zero coefficients are omitted.
DF-LCV-SE rejects the contrast null $b_z^\top\mu>\varepsilon$
when $U_z\le\varepsilon$, removes that outsider, and
retains survivors while the candidate
is unchanged, and resets the full exterior when it changes. Return
requires eliminating every outsider.

\begin{theorem}[Model-independent sequential validation]
\label{thm:main-df-lcv}
For the survivor-elimination procedure above, condition at epoch $j$
on the entire planning history. Choose the
candidate, survivor set, mixtures, counts and test families before the
fresh conditionally independent bounded observations with fixed means.
If each selected test has conditional false-rejection probability at most
$\alpha_j$ under its null and $\sum_j\alpha_j\le\delta$, then
\[
 \Pr_\mu(\tau<\infty,\ r_\mu(\hat a)>\varepsilon)\le\delta.
\]
No additional error-budget split over outsiders is required.
\end{theorem}

Every incorrect candidate has an offending outsider for every retained
mixture; returning requires falsely eliminating that outsider.
Past validation data may guide later designs, but each test uses fresh
data (Appendix~\ref{app:df-localized-validation}). The guarantee concerns
ever returning a wrong action, not completion or error conditional on
return.

\section{Experiments}
\label{sec:results}\label{sec:exp-setup}

\begin{figure}[!t]
\centering
\makebox[\linewidth][c]{%
  \begin{minipage}{1.3\linewidth}
    \centering
    \includegraphics[width=\linewidth]{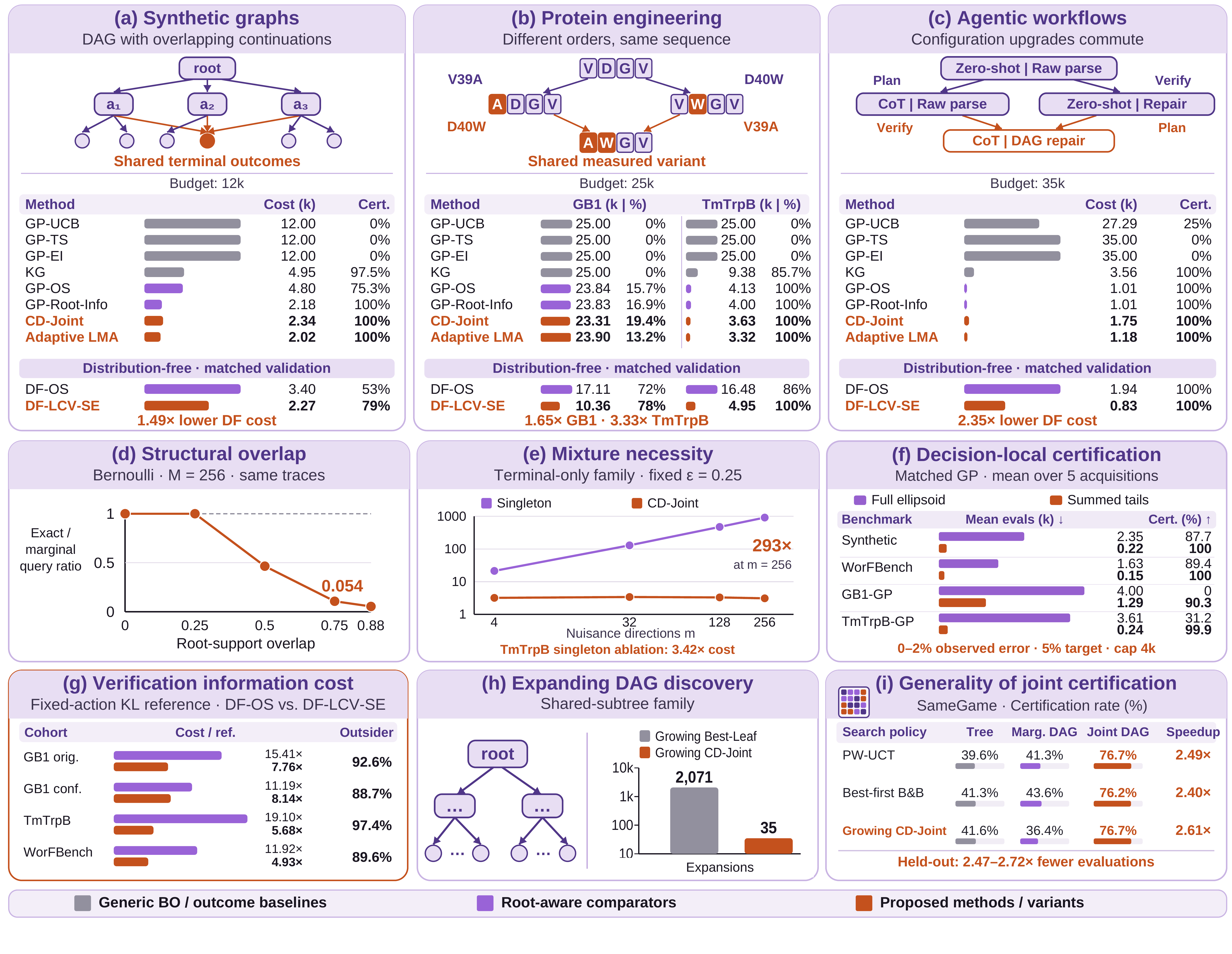}
    \caption{\textbf{Decision-directed certification across statistical
    and structural regimes.}
    \textbf{(a--c)} Acquisition and validation on synthetic graphs,
    measured protein landscapes, and cached workflows. Costs are
    restricted mean evaluations (thousands); certification rates
    measure completion within each cohort's budget.
    \textbf{(d)} Shared-support cancellation on identical trajectories.
    \textbf{(e)} Mixture versus singleton acquisition under common
    stopping in a constructed family.
    \textbf{(f)} Full ellipsoidal versus summed-tail stopping under
    matched Gaussian models, averaged over five acquisition policies;
    observed conditional errors are $0$--$2\%$ at $\delta=5\%$.
    \textbf{(g)} Distribution-free costs relative to a numerical
    fixed-action KL verification reference, and its outsider fraction.
    \textbf{(h)} Expansions for decision versus outcome discovery
    at identical mean measurement costs.
    \textbf{(i)} Root-action certification across three search policies
    on $450$ SameGame boards, including $300$ held-out boards;
    speedups compare joint and marginal DAG stopping.
    Panels retain their respective matched cohorts and budgets.}
    \label{fig:main-unified-results}
  \end{minipage}%
}
\end{figure}

We evaluate three complementary effects: acquiring more useful
measurements, requiring less evidence for a valid commitment, and
avoiding unnecessary graph discoveries. Controlled graphs isolate
these mechanisms; protein engineering, agentic workflows, and
combinatorial search examine their implications across applications
(Figure~\ref{fig:main-unified-results}).

Our comparisons separate acquisition from stopping. Outcome-directed
comparators include Gaussian-process upper confidence bounds,
Thompson sampling, expected improvement, and correlated knowledge
gradient (KG). Root-aware interval policies, including optimistic
separation and GP-Root-Info, target the initial decision.
CD-Joint uses joint contrast geometry, while Adaptive LMA-CD also
seeks stronger retained witnesses. Acquisition comparisons match
models and stopping rules and pair intrinsic observation tapes;
certificate comparisons instead monitor identical trajectories.
We report restricted mean evaluations $\E[\min(\tau,B)]$, charging
unfinished runs the full budget $B$, together with completion and
observed decision errors. Protocols and cohort-specific budgets
are given in Appendix~\ref{app:group-protocols}. Pairing gives each
policy the same observation on its $n$-th request to a terminal; it
does not force different acquisition policies to follow the same
trajectory. The separate matched-monitor studies isolate stopping
by holding that entire trajectory fixed.

\subsection{Decision Geometry and Acquisition on Controlled Graphs}
\label{sec:exp-bed-vs-bo}\label{sec:exp-overlap}\label{sec:exp-natural}
\label{sec:inside-witness-results}\label{sec:exp-computational}

We first vary shared reachability without changing exploration.
On identical transposition-aware UCT trajectories, joint and marginal
stopping coincide for disjoint root supports. As overlap increases,
joint certification removes shared outcomes from the challengers,
whereas marginal bounds continue to require evidence about them
(Figure~\ref{fig:main-unified-results}d). The gain therefore reflects
information that need not be acquired, beyond observation reuse.
The overlap sweep and paired stopping ratios are reported in
Table~\ref{tab:exact-regret-overlap}.

To study acquisition separately, we vary overlap and statistical
correlation independently while holding the Gaussian model and
ellipsoidal certificate fixed. Outcome-directed policies often find
good terminals before gathering enough evidence to certify a root.
Across $1{,}000$ paired instances, CD-Joint approximately halves
KG's restricted mean cost (Figure~\ref{fig:main-unified-results}a).
Adaptive margin-aware acquisition further helps by balancing contrast
uncertainty reduction against stronger retained witnesses; safeguards
prevent witness search from indefinitely neglecting unresolved
contrasts. Ablations and anytime-valid controls appear in
Appendix~\ref{app:group-results}.

Mixture and singleton acquisitions are also compared under identical
stopping. Singleton acquisition remains competitive in full-rank
settings, but can waste measurements on uncertainty directions
that cancel only when retained features are combined. In a constructed
terminal-only family, mixture acquisition stays nearly constant
over the tested dimensions while singleton cost increases
(Figure~\ref{fig:main-unified-results}e). This fixed-tolerance experiment
illustrates the mechanism; it does not establish an asymptotic
separation for the implemented policies
(Appendix~\ref{app:prod-terminal-only-separation}).

\subsection{Sequential Protein Engineering under Epistasis}
\label{sec:exp-proteins}\label{sec:exp-real-world}

Protein sequence spaces grow combinatorially, and epistasis makes
a substitution's effect depend on its sequence context. A modest
individual mutation may therefore enable beneficial combinations.
Resolving these interactions requires constructing, expressing,
and characterizing variants, making the evidence needed for each
engineering commitment consequential. The initial mutation can be
chosen before its best combination is resolved, provided the evidence
shows that it retains a near-optimal continuation. This is relevant
when an engineering round must proceed before a combinatorial library
can be fully characterized.

We consider choosing an initial substitution while leaving later
substitutions open. Different orders of modifying distinct residues
yield the same final sequence, inducing a DAG of partially specified
variants. Each root action retains all admissible variants containing
its substitution. Certification asks whether this set still contains
a near-optimal sequence within the prescribed engineering space.
The formulation concerns final-sequence fitness; it does not assert
that every biological trajectory or intermediate is equivalent.

Using published GB1 and TmTrpB landscapes
\citep{wu2016gb1,johnston2024trpb,dallago2021flip}, we simulate
three-round campaigns from multiple templates. Measured fitness
values define terminal means, and bounded observations represent
assay variability. These are retrospective simulations, with
sequence neighborhoods and noise models specified in
Appendix~\ref{app:group-proteins}.

Under common ellipsoidal stopping, CD-Joint completes every TmTrpB
campaign in the evaluated cohort at approximately $2.6\times$ lower
restricted mean assay cost than KG
(Figure~\ref{fig:main-unified-results}b). GB1 is harder: completion
remains low under the full ellipsoidal certificate. Restricting
acquisition to singleton witnesses increases TmTrpB cost by $3.42\times$
and reduces completion despite unchanged stopping. Mixtures combine
complementary statistical information; they are mathematical witnesses,
not physical protein mixtures. Their benefit depends on the tested
feature and covariance geometry, rather than following from epistasis
alone. The low GB1 completion also motivates examining whether
localized stopping requires less evidence.

\subsection{Decision Certification in Agentic Workflow Optimization}
\label{sec:exp-workflows}

Tool-using agents depend on interacting choices of tool representation,
planning, decoding, and verification. Evaluating complete workflows
across tasks can require substantial inference effort. We instead
seek to certify one configuration choice while leaving the remaining
components open. Different orders of fixing those components reach
the same workflow, creating overlapping supports on a design DAG;
this ordering concerns configuration decisions, not runtime execution.
The unresolved components provide flexibility: a tool-interface choice
can be certified even while several downstream planning and verification
configurations remain plausible. The benchmark therefore tests a
commitment within a configurable agent, rather than requiring one
fully specified workflow to be identified first.

Our WorFBench study~\citep{qiao2025worfbench} uses Qwen3-0.6B~\citep{yang2025qwen3} and
$81$ workflows, scored by graph $F_1$. Task-level cached scores are
sampled uniformly with replacement from a designated certification
pool. The estimand is the mean stored score over that pool, rather
than the expectation over regenerated stochastic responses; token
costs are replay-accounted. Held-out tasks and separate uncached
executions provide complementary evaluations
(Appendix~\ref{app:group-workflows}).

This benchmark reveals a different acquisition regime
(Figure~\ref{fig:main-unified-results}c). Root-aware interval policies
outperform pure contrast-directed acquisition under ellipsoidal
stopping. Their trajectories suggest that they discover strong
retained workflows more readily, increasing separation from excluded
alternatives. Pure variance reduction can instead concentrate on an
adequate but weaker witness. Adaptive margin-aware acquisition partly
addresses this limitation. Efficient certification therefore requires
both useful contrasts and strong retained witnesses, with their
relative importance depending on the application.

\subsection{Localized Stopping and Reliable Validation}

Holding acquisition trajectories fixed under correctly specified
Gaussian models, we compare full ellipsoidal, summed-tail, and direct
posterior-risk stopping. A full ellipsoid controls simultaneous
parameter uncertainty; a localized certificate only needs to rule
out events in which an excluded outcome defeats every retained
continuation. The comparison asks whether this distinction changes
the required evidence even when acquisition itself is unchanged. Localized certificates reduce costs and
improve completion, especially in the protein-shaped Gaussian models
(Figure~\ref{fig:main-unified-results}f;
Table~\ref{tab:app-gaussian-stopping-factorial}). Changing the stopping rule also
changes acquisition rankings: KG becomes particularly competitive,
and coupling margin-aware acquisition to the localized tails improves
on the original contrast rule in several settings. No policy
dominates across stopping rules
(Appendix~\ref{app:acquisition-stopping-evaluation}).

These gains depend on the validity of the uncertainty model.
On measured protein landscapes, localized posterior errors can exceed
the nominal target. Leave-one-out variance inflation helps in some
settings but cannot reliably detect unseen fitness peaks or prevent
all failures from local posterior shrinkage
(Appendix~\ref{app:loo-calibration-experiments}). This motivates using
the working model to design experiments while validating decisions
with independent statistical evidence.

We compare fresh bounded-observation contrast validation
(DF-LCV-Adaptive-SE) against distribution-free optimistic separation
(DF-OS) and root-information sampling (DF-Root-Info), which use
simultaneous terminal intervals. Localized validation reduces
restricted mean costs across the protein and workflow cohorts,
with no observed false certificates, although completion decreases
in some protein cohorts (Table~\ref{tab:app-dflcv}). Its formal
validity follows from the fresh-data contract, not from these
empirical error counts. Survivor elimination avoids revalidating
resolved challengers, while completed validation data can improve
subsequent planning without replacing fresh confirmation data.
Development and confirmation templates can share terminal
neighborhoods, so protein transfer is within the same landscape
(Appendix~\ref{app:df-lcv-experiments}).

Numerical information references indicate that excluded outcomes
account for most fixed-action verification cost
(Figure~\ref{fig:main-unified-results}g).
The comparison uses capped empirical costs and an uncapped numerical
reference, and therefore supplies no certified optimality ratio
(Appendix~\ref{app:df-information-reference}).

\subsection{Decision-Directed Discovery in Expanding Graphs}
\label{sec:exp-growing}

Large search spaces require discovering outcomes as well as measuring
them. Shared-frontier cancellation can avoid expanding regions whose
descendants remain accessible after the commitment. On the constructed
depth-$12$ shared-subtree family, Growing CD-Joint uses $35$ mean
expansions versus $2{,}071$ for best-outcome identification, at identical
mean measurement cost (Figure~\ref{fig:main-unified-results}h).
This isolates structural savings from statistical efficiency. The
best-outcome comparator must resolve descendants within the shared
region to identify its best terminal, whereas root certification can
leave that region unresolved once its accessibility is established.
A constructed ten-site landscape calibrated to TmTrpB further tests
partial discovery among billions of potential variants; it is not
a measured ten-site protein benchmark
(Table~\ref{tab:app-growing-protein-scaling}).

Expansion and measurement can have different prices. The joint-cost
extension compares their predicted certification benefit per unit
cost and improves on a fixed expansion preference when discovery
is inexpensive. It does not consistently outperform independently
tuned balances. Cost sweeps and completion trade-offs are reported
in Appendix~\ref{app:joint-cost-results}.

To test cancellation across search policies, we use SameGame~\citep{schadd2012samegame}, a
single-player puzzle in which removing adjacent groups of colored
tiles can lead different move sequences to the same board.
Progressive-widening UCT, best-first branch-and-bound, and Growing
CD-Joint each generate a trajectory monitored by both marginal and
joint DAG certificates. A separate tree control disables state
merging. This separates information reuse from the benefit of the
certificate itself.

Across $450$ boards, including $300$ disjoint confirmation boards,
joint stopping increases certification from approximately
$36$--$44\%$ to $76$--$77\%$ across the three policies
(Figure~\ref{fig:main-unified-results}i).
These are root-action certification rates, not game win rates.
The gain persists on the confirmation cohort, and independent
reachability and dynamic-programming checks support implementation
correctness (Appendix~\ref{app:samegame-ablation}).

Sound frontier information remains essential. Lazy access to measured
protein landscapes produces false certificates under additive
extrapolation when unmodeled epistasis violates the assumed envelopes;
conservative residual envelopes instead cause substantial abstention
(Table~\ref{tab:app-lazy-protein-search}). Thus the discovery advantage depends on
the stated structural and observation contracts, rather than ensuring
efficient search under arbitrary hidden misspecification.

\section{Outlook}
\label{sec:discussion}

Joint Root Certification shifts the objective of information
acquisition from resolving optimal outcomes to establishing
the validity of commitments. By exploiting shared reachability
and statistical dependencies, this perspective changes both
which experiments are informative and which regions of a
search space require exploration. Separating model-guided
acquisition from statistical validation further enables
the use of expressive predictive models without relying
on their calibration for certification.

Beyond the present all-MAX formulation, extending decision
certification to successive commitments, stochastic transitions,
and adversarial environments raises fundamental questions
about the representation of retained flexibility and the
acquisition of decision-relevant evidence. Reliable structural
certification under model misspecification remains a particular
challenge. More broadly, our framework advocates acquiring
the information necessary to justify decisions while preserving
the freedom to optimize their outcomes later.
\label{main:lastpage}

\section*{Reproducibility Statement}
Source code, experimental configurations, and evaluation scripts
are available at \url{https://github.com/AI-MathPhys/dag-cert}.
The supplementary material provides mathematical proofs,
experimental protocols, and extended results.
Lean~4~\citep{demoura2021lean4} formalizations of core theoretical
statements are provided in the \texttt{lean/} directory, indexed by their
original statement labels.

\section*{AI Use Statement}
Generative AI tools assisted with literature synthesis,
theoretical development, proof generation, experimental
implementation, and manuscript preparation. Accompanying
Lean formalizations are provided in the \texttt{lean/}
directory of the source repository. The author retains
full responsibility for the correctness and integrity
of all theoretical and empirical results.

\clearpage
\appendix
\setlength{\emergencystretch}{1.5em}
\section*{Supplementary Material}
The supplementary material provides complete proofs of the four main theorems, the algorithms and statistical contracts used in the experiments, and detailed evidence for the main results. Part I follows the three methodological questions of the paper; Part II gives the matched experimental protocols and results; Part III specifies the computational and numerical checks. We distinguish posterior-model validity from uniform fixed-parameter safety, safety from eventual completion, and observation counts from end-to-end computational cost.

\paragraph{Proof and evidence map.}
\begin{center}
\small
\begin{tabular}{@{}p{.47\linewidth}p{.43\linewidth}@{}}
\toprule
Main claim & Proof or supporting analysis \\
\midrule
Theorem~\ref{thm:bay-main-dual}: minimax certification and sparse witnesses & Sections~\ref{app:common-environment}--\ref{app:ellipsoid-proofs} \\
Theorem~\ref{thm:t4-finite-sample}: finite-sample information progress & Sections~\ref{app:bay-additional}, \ref{app:adaptive-smooth-cd}, \ref{app:fixed-feature-coverage} \\
Theorem~\ref{thm:main-growing}: discovery separation & Sections~\ref{app:growing-model}, \ref{app:growing-duality}, \ref{app:discovery-complexity} \\
Theorem~\ref{thm:main-df-lcv}: sequential validation & Section~\ref{app:df-localized-validation} \\
Localized Bayesian stopping & Sections~\ref{app:posterior-calibration} and~\ref{app:summed-tail-theory} \\
Figure~\ref{fig:main-unified-results}(a--e) & Sections~\ref{app:group-results}, \ref{app:group-proteins}, \ref{app:group-workflows} \\
Figure~\ref{fig:main-unified-results}(f--g) & Sections~\ref{app:acquisition-stopping-evaluation} and~\ref{app:reliability-evaluation} \\
Figure~\ref{fig:main-unified-results}(h--i) & Section~\ref{app:discovery-evaluation} \\
\bottomrule
\end{tabular}
\end{center}

\makeatletter
\let\supp@original@addcontentsline\addcontentsline
\renewcommand{\addcontentsline}[3]{%
  \def\supp@file{#1}\def\supp@toc{toc}%
  \ifx\supp@file\supp@toc
    \supp@original@addcontentsline{stoc}{#2}{#3}%
  \else
    \supp@original@addcontentsline{#1}{#2}{#3}%
  \fi}
\newcommand{\supplementarycontents}{%
  \begingroup\setcounter{tocdepth}{1}\small\@starttoc{stoc}\endgroup}
\makeatother

\supplementarycontents
\clearpage
\phantomsection
\addcontentsline{stoc}{part}{Part I --- Mathematical Foundations and Methodology}
\noindent{\Large\bfseries Part I --- Mathematical Foundations and Methodology}\par\medskip
\section{Mathematical Foundations of Joint Root Certification}
\label{app:group-cert}

The regret of an initial commitment depends on whether an excluded outcome can outperform every retained continuation under the same environment. This reduction eliminates shared outcomes from the challenger set independently of the statistical uncertainty model.

The common-environment identity yields computable certificates for rectangular and ellipsoidal uncertainty sets. Convex containment further characterizes commitments that can be certified from structural information alone. The subsequent acquisition and stopping rules require additional observation and validity assumptions.

\subsection{Common-environment regret and shared-support cancellation}
\label{app:common-environment}\label{sec:bay-supp}

Consider a finite action family with nonempty supports $S(a)$ whose
union is $Z$.  For $f_\theta(z)=\phi_z^\top\theta$, define
\[
 r_\theta(a)=\max_{z\in Z}\phi_z^\top\theta
              -\max_{y\in S(a)}\phi_y^\top\theta.
\]
The notation $R_C(a)=\sup_{\theta\in C}r_\theta(a)$ refers to robust
regret for a joint parameter set.  It is distinct from a marginal
confidence interval for an action value.

\begin{lemma}[Joint-set reduction]
\label{lem:bay-reduction}
For every nonempty compact $C$,
\[
 R_C(a)=\max\{0,\max_{z\notin S(a)}D_C(z,S(a))\},\qquad
 D_C(z,S)=\max_{\theta\in C}
       \min_{y\in S}(\phi_z-\phi_y)^\top\theta.
\]
The value is zero when the exterior is empty.
\end{lemma}
\begin{proof}
For any fixed parameter, the largest inside contribution to
$\max_z\phi_z^\top\theta-\max_{y\in S(a)}\phi_y^\top\theta$ is zero.
The remaining contributions come exactly from exterior terminals.
A supremum commutes with a finite maximum, proving the identity.
\end{proof}

\subsection{Exact rectangular certificates and anytime stopping}
\label{app:rect-proof}

For a rectangular uncertainty set, each terminal coordinate can vary independently. The most adverse comparison therefore raises an excluded outcome and lowers all retained outcomes simultaneously. Simultaneous coverage of this box yields an anytime-valid stopping rule.

Let the nonempty simultaneous confidence box be
\begin{equation}
 \mathcal B_t=\prod_{z\in Z}[l_t(z),u_t(z)],\qquad
 \Pr_\mu(\forall t:\mu\in\mathcal B_t)\ge1-\delta.
 \label{eq:terminal-box}
\end{equation}
For a proper support write $U_t^-(a)=\max_{z\notin S(a)}u_t(z)$ and
$L_t(a)=\max_{y\in S(a)}l_t(y)$. Joint and marginal regret then satisfy
\begin{equation}
 \mathcal R_t(a)=[U_t^-(a)-L_t(a)]_+
 \le\Bigl[\max_{b\ne a}\max_{z\in S(b)}u_t(z)-L_t(a)\Bigr]_+.
 \label{eq:exact-robust-regret}
\end{equation}
Joint regret restricts the challenger set to excluded outcomes; the expression in~\eqref{eq:exact-robust-regret} is exact.

\begin{theorem}[Exact rectangular shared-support certificate]
\label{thm:shared-regret}\label{thm:regret}
For every nonempty confidence box and proper root support, the robust regret equals the outside-support expression in~\eqref{eq:exact-robust-regret}. For full support it is zero.
\end{theorem}
\begin{corollary}[Anytime-valid root commitment]\label{cor:shared-regret-pac}
Under the simultaneous coverage condition~\eqref{eq:terminal-box}, returning any action with robust regret at most $\varepsilon$ incurs error probability at most $\delta$ for any predictable adaptive terminal-sampling policy.
\end{corollary}

The same outside-versus-inside reduction applies before specifying any uncertainty-set geometry. For a nonempty box, inside coordinates can be set to their lower endpoints and outside coordinates to their upper endpoints simultaneously.

\begin{proof}[Proof of \cref{thm:shared-regret} and \cref{cor:shared-regret-pac}]
Set $A(x)=\max_{z\in S(a)}x_z$ and $C(x)=\max_{z\notin S(a)}x_z$ when $Z\setminus S(a)\ne\emptyset$. Since every reachable terminal belongs to at least one root action's support, $\max_{b\in\mathcal A}\max_{z\in S(b)}x_z=\max\{A(x),C(x)\}$ and the point regret equals $[C(x)-A(x)]_+$, bounded above by $[\max_{z\notin S(a)}u_t(z)-L_t(a)]_+$. Setting $x_z=l_t(z)$ for $z\in S(a)$ and $x_z=u_t(z)$ for $z\notin S(a)$ attains this upper bound inside $\mathcal B_t$. If $S(a)=Z$, action $a$ is optimal for every $x\in\mathcal B_t$, giving $\mathcal R_t(a)=0$. Replacing $Z\setminus S(a)$ by $S(b)\setminus S(a)$ yields the pairwise identity. Equivalence with $\{z:u_t(z)>L_t(a)+\epsilon\}\subseteq S(a)$ and PAC soundness on $\mu\in\mathcal B_t$ follow immediately, and since every $z\notin S(a)$ lies in $S(b)$ for some $b\ne a$, $\max_{z\notin S(a)}u_t(z)\le \max_{b\ne a}U_t(b)$, proving~\eqref{eq:exact-robust-regret}.
\end{proof}

\subsection{Ellipsoidal minimax representation and sparse witnesses}
\label{app:ellipsoid-proofs}

An ellipsoid couples the plausible terminal values. Its certificate must therefore compare an outsider with retained outcomes under one common perturbation. Minimax duality expresses this comparison through a convex mixture of retained features. This mixture is a mathematical witness for the value of retaining the whole set; it does not prescribe a randomized continuation. The proof also explains why a sparse witness suffices and which numerical bound can safely trigger stopping.

\paragraph{Proof of \cref{thm:bay-main-dual}.}
Write $\theta=m+Lu$, $\|u\|_2\le\beta$, and set
$b_y=(\phi_z-\phi_y)^\top m$ and
$c_y=L^\top(\phi_z-\phi_y)$.  The bilinear function
$\sum_y p_y(b_y+c_y^\top u)$ is continuous on two compact convex sets.
The finite-dimensional convex minimax theorem \citep{sion1958} gives
\[
 \max_{\|u\|\le\beta}\min_y(b_y+c_y^\top u)
 =\min_{p\in\Delta(S)}\max_{\|u\|\le\beta}
       \sum_y p_y(b_y+c_y^\top u)
 =\min_{p\in\Delta(S)}
       \left[\sum_y p_yb_y+\beta\left\|\sum_y p_yc_y\right\|_2\right].
\]
All optima exist.  This proves the formula together with
\cref{lem:bay-reduction}, and requires no rank condition.

For sparsity, take a primal--dual optimal pair $(u_*,p_*)$.
Equality in weak duality implies that positive entries of $p_*$ occur
only where $b_y+c_y^\top u_*=D_C(z,S)$.  On this active set, preserving
$\sum_y p_yc_y$ also preserves $\sum_y p_yb_y$ and hence the objective.
The affine dimension of the active $c_y$ is at most $\operatorname{rank}(L)$.
Caratheodory's theorem therefore gives an equally good mixture supported
on at most $\operatorname{rank}(L)+1$ terms.  This bound is sharp: take
$L=I_r$, $m=0$, exterior feature zero, and inside features the vertices
of an $r$-simplex with zero in its interior.  A zero contrast requires
all $r+1$ vertices.  Finally, substituting any simplex vector into the
minimization gives an upper bound, establishing the numerical
certificate claim.\hfill$\square$

In particular, a feasible primal adversary gives a \emph{lower} regret
bound and cannot certify stopping.  In terminal coordinates,
$\phi_z=e_z$ and $K=LL^\top$ give
\[
 D_C(z,S)=\min_{p\in\Delta(S)}
 \left[m_z-p^\top m_S+
 \beta\sqrt{K_{zz}-2K_{zS}p+p^\top K_{SS}p}\right].
\]
The square-root representation enforces the affine support when $K$ is
singular; using a pseudoinverse inequality alone would incorrectly
leave null directions unrestricted.  For a fixed radius, adding
$\kappa\mathbf 1\mathbf 1^\top$ to $K$ leaves the formula unchanged,
because every contrast has zero coordinate sum.  If calibration changes
the radius when the rank changes, that statistical change must be treated
separately.  A diagonal covariance still defines an ellipsoid rather
than a Cartesian box, so comparisons must distinguish covariance from
confidence-set shape.

\subsection{Feature-hull dominance and structural screening}
\label{app:feature-hull}

The preceding certificate still depends on a current uncertainty set. A stronger structural condition can remove that dependence: if every excluded feature lies in the convex hull of retained features, no linear environment makes it better than every retained continuation. Approximate containment gives a corresponding tolerance-dependent bound.

\begin{theorem}[Feature-hull dominance]\label{thm:t2-hull}
Let $P_a=\conv\{\phi_y:y\in S(a)\}$ and $P_Z=\conv\{\phi_z:z\in Z\}$. Then $V(a;\theta)=V^*(\theta)$ for all $\theta\in\mathbb R^d$ if and only if $P_Z\subseteq P_a$. For a feature norm $\|\cdot\|$ and parameter dual norm $\|\cdot\|_*$, $\|\theta\|_*\le B$ implies regret at most $B\max_{z\notin S(a)}\inf_{p\in P_a}\|\phi_z-p\|$ (zero for an empty complement).
\end{theorem}

\begin{proof}[Proof of \cref{thm:t2-hull}]
If $P_Z\subseteq P_a$, every outside feature $\phi_z$ is a convex
combination of inside features and hence $\phi_z^\top\theta\le
\max_{y\in S(a)}\phi_y^\top\theta$ for every $\theta$. Conversely,
if some $\phi_z\notin P_a$, strict hyperplane separation supplies
$\theta$ for which $\phi_z^\top\theta>\max_{y\in S(a)}\phi_y^\top\theta$.
For the approximate statement choose $w_z\in P_a$ at distance at most
$\eta(a)$ from $\phi_z$ and apply H\"older's inequality to
$(\phi_z-w_z)^\top\theta$. Taking maxima completes the proof.
\end{proof}

\paragraph{Approximate feature-hull bound.}
For any outside $z$ and any $p\in P_a$, the maximum inside value is
at least $p^\top\theta$ because $p$ is a convex combination of inside
features. Therefore
\[
 \phi_z^\top\theta-\max_{y\in S(a)}\phi_y^\top\theta
 \le (\phi_z-p)^\top\theta
 \le\|\phi_z-p\|\,\|\theta\|_*,
\]
by dual-norm H\"older inequality. Infimizing over $p\in P_a$ and
maximizing over outside $z$ proves the bound of
Theorem~\ref{thm:t2-hull}; the empty-exterior case has zero regret.

\subsection{Convex containment and decision-directed screening}
\label{app:containment-geometry}

Convex containment provides a common language for exact finite supports and the inner and outer feature envelopes used later in growing graphs. The key distinction is directional: the retained set needs a sound inner approximation, while competing outcomes need a sound outer approximation. This permits conservative screening without enumerating every outcome.
Let $P_a\subseteq P$ be nonempty compact convex attainable feature sets and $C$ a nonempty compact convex uncertainty set. Write $h_A(u)=\sup_{v\in A}v^\top u$, $C_0=\conv(C\cup\{0\})$, and $K_\varepsilon(C)=\{u:h_{C_0}(u)\le\varepsilon\}$.
\begin{proposition}[Directed containment]
\label{prop:directed-containment}
For $\varepsilon\ge0$,
\begin{equation}
 R_C(a)=\max_{q\in P}\min_{p\in P_a}h_{C_0}(q-p),\qquad
 R_C(a)\le\varepsilon\ \Longleftrightarrow\ P\subseteq P_a+K_\varepsilon(C).
 \label{eq:general-directed-containment}
\end{equation}
The sublevel set is closed and convex (a cone when $\varepsilon=0$); the Minkowski sum is closed. For polytopes only extreme global features need be checked.
\end{proposition}
\begin{proof}
Since $P_a\subseteq P$, regret is nonnegative. Positive homogeneity ensures that adjoining zero to the convex set $C$ does not increase maximum regret. Sion's theorem for fixed $q$ exchanges $\min_{p\in P_a}$ and $\max_{\theta\in C_0}$, giving $\max_{\theta\in C_0}[q^\top\theta-h_{P_a}(\theta)]$. Maximizing over $q\in P$ yields the identity. Attainment of the inner minimum gives containment. Closedness follows from continuity of $h_{C_0}$ and compactness of $P_a$ (take a convergent subsequence of the retained components in any convergent sum sequence). The function of $q$ on the right is convex by combining minimizing retained points and applying convexity of the support function. A convex function on a polytope is bounded above by its maximum over vertices.
\end{proof}
In particular, sound outer $P^+\supseteq P$ and inner $P_a^-\subseteq P_a$ imply a sufficient certificate $P^+\subseteq P_a^-+K_\varepsilon(C)$. This formulation extends the hull screen without requiring a full polytope representation; the cost of validating any containment oracle remains explicit. Convexifying a nonconvex uncertainty set can increase regret and is not an exact operation in general.
\subsection{Approximate witness sparsification}
\label{app:mixture-sparsity-theory}

To quantify the loss from restricting the witness, fix a maximum support size $k\ge1$ and define the $k$-sparse dual bound. The theorem concerns certificate geometry, independently of the acquisition policy.
\begin{equation}
  D_t^{(k)}(z, S)
  := \min_{\substack{p \in \Delta(S) \\ |\supp(p)| \le k}}
     \bigl[g_{z,p}^\top m_t + \beta_t \|L_t^\top g_{z,p}\|_2\bigr].
  \label{eq:k-sparse-dual}
\end{equation}

\begin{theorem}[Minimax-optimal $O(k^{-1/2}) / O(k^{-1})$ witness-sparsification bound]
\label{thm:mixture-sparsity}
Let $p^* \in \Delta(S)$ attain the unrestricted dual $D_t(z, S)$ with optimal contrast standard deviation $s_* := \|L_t^\top g_{z, p^*}\|_2 \ge 0$ and uncertainty-space witness variance $\sigma_{\mathrm{wit}}^2(p^*) := \mathbb{E}_{Y \sim p^*}[\|L_t^\top(\phi_Y - \phi_{p^*})\|_2^2] = \sum_{y \in S} p_y^* K_{t,yy} - p^{*\top}K_{t,SS}p^* \ge 0$, where $K_{t,yy\prime}=\phi_y^\top\Sigma_t\phi_{y\prime}$ denotes terminal covariance.
\begin{enumerate}[label=(\alph*),leftmargin=1.8em]
  \item \textbf{Approximate Carath\'eodory / Maurey upper bound.} For every integer $k \ge 1$,
  \begin{equation}
    0 \le D_t^{(k)}(z, S) - D_t(z, S)
    \le \beta_t \min\!\left(
          \frac{\sigma_{\mathrm{wit}}(p^*)}{\sqrt{k}},\,
          \frac{\sigma_{\mathrm{wit}}(p^*)^2}{2 k s_*}
        \right),
    \label{eq:maurey-bound}
  \end{equation}
  with the second argument taken as $+\infty$ if $s_* = 0$.
  \item \textbf{Tightness and single-witness failure lower bound.} For every $d \ge 2$ and $\sigma > 0$, there exists an instance with $d$ orthogonal retained witnesses $\phi_{y_i}=(e_i,0)\in\mathbb R^{d+1}$ and challenger $\phi_z=(d^{-1}\sum_{i=1}^d e_i,1)$, with $\Sigma_t=\sigma^2 I_d\oplus 0$ and $m_t=(\mu\mathbf 1_d,-\Delta)$ for any $\Delta\ge0$ (so $m_{y_i}=\mu$ and $m_z=\mu-\Delta$) for which $D_t(z, S) = -\Delta$ while for every $1 \le k \le d$,
  \begin{equation}
    D_t^{(k)}(z, S) - D_t(z, S)
    = \beta_t \sigma \sqrt{\frac{1}{k} - \frac{1}{d}}.
    \label{eq:maurey-lower}
  \end{equation}
  Hence the $k^{-1/2}$ branch of~\eqref{eq:maurey-bound} is worst-case rate-optimal when $d$ grows relative to $k$, and restricting to $k = 1$ incurs an irreducible $\beta_t \sigma \sqrt{1 - 1/d}$ certificate penalty in this family. For a fixed positive uncertainty floor $s_*>0$, append another coordinate with variance one, mean zero, and feature value $s_*$ for the challenger only. The corresponding excess is exactly
  \[
    \beta_t\left(\sqrt{s_*^2+\sigma^2(1/k-1/d)}-s_*\right),
  \]
  which has order $k^{-1}$ for fixed $s_*,\sigma>0$ and $d\ge2k$ as $k\to\infty$.
\end{enumerate}
\end{theorem}

\begin{proof}
For (a), draw $Y_1, \dots, Y_k \stackrel{\mathrm{i.i.d.}}{\sim} p^*$ and form the random $k$-sparse empirical mixture $\hat p_k := \frac{1}{k}\sum_{j=1}^k \delta_{Y_j} \in \Delta(S)$ with $|\supp(\hat p_k)| \le k$. By linearity, $\mathbb{E}[g_{z, \hat p_k}^\top m_t] = g_{z, p^*}^\top m_t$, and since $\phi_{\hat p_k} - \phi_{p^*} = \frac{1}{k}\sum_{j=1}^k (\phi_{Y_j} - \phi_{p^*})$ is an average of i.i.d.\ zero-mean vectors,
\[
  \mathbb{E}\bigl[\|L_t^\top g_{z, \hat p_k}\|_2^2\bigr]
  = \|L_t^\top g_{z, p^*}\|_2^2 + \frac{1}{k}\mathbb{E}_{Y \sim p^*}\bigl[\|L_t^\top(\phi_Y - \phi_{p^*})\|_2^2\bigr]
  = s_*^2 + \frac{\sigma_{\mathrm{wit}}^2(p^*)}{k}.
\]
By Jensen's inequality on $\sqrt{\cdot}$, $\mathbb{E}[g_{z,\hat p_k}^\top m_t + \beta_t \|L_t^\top g_{z,\hat p_k}\|_2] \le g_{z,p^*}^\top m_t + \beta_t \sqrt{s_*^2 + \sigma_{\mathrm{wit}}^2(p^*)/k}$. Therefore at least one deterministic $k$-sparse realization achieves $D_t^{(k)}(z, S) - D_t(z, S) \le \beta_t(\sqrt{s_*^2 + \sigma_{\mathrm{wit}}^2/k} - s_*)$. Applying the elementary inequality $\sqrt{s_*^2 + b^2} - s_* = \frac{b^2}{\sqrt{s_*^2 + b^2} + s_*} \le \min(b, \frac{b^2}{2 s_*})$ for $b = \sigma_{\mathrm{wit}}(p^*)/\sqrt{k}$ yields~\eqref{eq:maurey-bound}.

For (b), every $p \in \Delta(S)$ gives identical linear term $g_{z,p}^\top m_t = -\Delta$ and contrast norm $\|L_t^\top g_{z,p}\|_2 = \sigma \|p - \frac{1}{d}\mathbf{1}\|_2 = \sigma\sqrt{\|p\|_2^2 - \frac{1}{d}}$. At $p^* = \frac{1}{d}\mathbf{1}$, $\|p^*\|_2^2 = \frac{1}{d}$ so $D_t(z, S) = -\Delta$. On any $p \in \Delta(S)$ with $|\supp(p)| \le k$, Cauchy--Schwarz gives $\|p\|_2^2 \ge \frac{1}{k}(\sum_{i \in \supp(p)} p_i)^2 = \frac{1}{k}$ with equality at the uniform $k$-sparse mixture, yielding~\eqref{eq:maurey-lower}. The added coordinate contributes the constant $s_*^2$ to the squared contrast norm, without changing either the linear term or the minimizing mixture; the second rate follows by rationalizing the difference of square roots.
\end{proof}

\section{Decision-Directed Acquisition and Finite-Sample Guarantees}
\label{app:group-acquisition}\label{app:margin-aware}

\subsection{Contrast-directed acquisition and the safeguard}
\label{app:bay-additional}

Algorithm~\ref{alg:cd-joint} uses the sparse outside--inside witness to select an informative measurement. Its score measures the reduction in variance of that contrast. This is a tractable surrogate for progress toward certification; it does not evaluate the full posterior value of information. The analysis below uses the stated fixed-feature observation model and confidence construction. A fitted Gaussian-process covariance may guide the same acquisition rule, but its use does not by itself establish the stopping guarantee.

The posterior-risk objective averages the effect of a prospective observation
on the best available commitment. With $\rho_t=\min_a q_t(a)$, its gain
per unit cost is
\begin{equation}
 \alpha_t^{\rm risk}(x)=
 \frac{\rho_t-\mathbb E_{Y_x\mid\mathcal D_t}[\rho_{t+1}]}{c_x}.
 \label{eq:main-risk-acquisition}
\end{equation}
Evaluating this quantity requires posterior integration and reoptimization.
Contrast-directed variance reduction provides a simpler local surrogate.

For a fixed contrast $g$, Gaussian conditioning subtracts the rank-one matrix $\Sigma_t\phi_x\phi_x^\top\Sigma_t/(\sigma_x^2+\phi_x^\top\Sigma_t\phi_x)$ from $\Sigma_t$. Applying the quadratic form associated with $g$ and dividing by $c_x$ gives~\eqref{eq:main-contrast-acquisition}. The posterior-risk objective~\eqref{eq:main-risk-acquisition} instead averages the effect of an observation on the best available decision. The variance-reduction score is a tractable contrast-specific surrogate, not an identity for posterior-risk value of information.

\subsubsection{Why contrast variance reduction needs a safeguard}

A witness describes the current obstacle to certification, but need not remain the best retained comparison after further measurements. The following example shows how an acquisition rule can keep refining one contrast while overlooking the continuation that would improve the decision.

\begin{remark}[Unsafeguarded contrast can stall]
Take $S(a_0)=\{e_1,0\}$ and $S(a_1)=\{e_2\}$ in feature
coordinates, with true $\theta=(.9,.7)$ and a history yielding
$\widehat\theta=(0,.7)$, $V^{-1}=\operatorname{diag}(1,10^{-4})$,
and $\beta=2$. The minimizing inside dual witness for $a_0$
can be $0$, so its contrast is $e_2$ and the direct covariance
acquisition repeatedly queries the already known outside feature.
It never learns the unknown $e_1$ direction.
The safeguard in~\eqref{eq:safeguard} switches to $e_2-e_1$ and
restores exploration of the omitted inside candidate.
\end{remark}

\subsubsection{Safeguarded acquisition and finite-sample cost}

At a continuing checkpoint, select the globally optimistic terminal
$y_t^{\rm opt}\in\argmax_{y\in Z}
(\phi_y^\top m_t+\beta_t\|L_t^\top\phi_y\|)$ and choose, by fixed tie
breaking, an action $b_t$ retaining it. Let $z_t$ maximize its outside
conic gap and $p_t^*$ minimize the corresponding mixture objective.
In the unit-noise fixed-feature representation,
$V_t=\lambda I+\sum_{s\le t}\phi_{x_s}\phi_{x_s}^\top$,
$\Sigma_t=V_t^{-1}$ and $m_t=\widehat\theta_t$ is the ridge estimate.
Writing $g_t^{\rm dual}=g_{z_t,p_t^*}$, define
\begin{equation}
 \begin{gathered}
 g_t=\begin{cases}
 g_t^{\rm dual},& (g_t^{\rm dual})^\top m_t\le\varepsilon/2,\\
 \phi_{z_t}-\phi_{y_t^{\rm opt}},&\text{otherwise},
 \end{cases}\\
 x_{t+1}\in\argmax_{x\in\mathcal X}\alpha_t^{\rm CD}(x),\qquad
 \alpha_t^{\rm CD}(x)=\alpha_t^{\rm contrast}(x;g_t).
 \end{gathered}
 \label{eq:safeguard}
\end{equation}
The adaptive extension replaces the maximizer only when its auxiliary
query satisfies the accumulated-credit gate in
Section~\ref{app:adaptive-smooth-cd}; it uses the CD maximizer on
mean-margin safeguard triggers or undefined auxiliary scores. This
preserves the stopping rule and the required information progress.

\begin{algorithm}[!htbp]
\caption{CD-Joint and its adaptive acquisition extension}
\label{alg:cd-joint}
\begin{algorithmic}[1]
\STATE Initialize model, radius, supports and credit $B_0=0$.
\LOOP
\STATE Return a minimizing action if $\min_a R_t(a)\le\varepsilon$.
\STATE Find $y_t^{\rm opt}\in\argmax_{y\in Z}(\phi_y^\top m_t+\beta_t\|L_t^\top\phi_y\|)$; choose $b_t$ retaining it by fixed tie breaking.
\STATE Find the worst outsider $z_t$ and minimizing mixture $p_t^*$ via~\eqref{eq:bay-main-dual}.
\STATE Form the safeguarded contrast; select the CD maximizer or, when eligible, the best credit-admissible LMA query.
\STATE Observe query and update model, radius and adaptive credit.
\ENDLOOP
\end{algorithmic}
\end{algorithm}

The safeguard restores progress by switching to an optimistic retained continuation when the current dual contrast has insufficient estimated separation. The proof follows a single accounting argument: every continuing step leaves a contrast with nonnegligible uncertainty, and the selected measurement increases the information determinant by a controlled amount. Summing these increases gives Theorem~\ref{thm:t4-finite-sample}. The result uses the fixed-feature, unit-noise representation and nondecreasing self-normalized radius of Section~\ref{app:fixed-feature-coverage}.

\begin{proof}[Proof of \cref{thm:t4-finite-sample}: exact CD information bound]
At an uncertified step the selected candidate $b_t$ has
$R_t(b_t)>\varepsilon$ because \emph{no} action has yet been certified.
Let $z_t$ maximize its outside conic gap. If
$g_t=g_t^{\rm dual}$, the safeguard gives
$g_t^\top\widehat\theta_t\le\varepsilon/2$ and therefore
$\beta_t\|g_t\|_{V_t^{-1}}>\varepsilon/2$.
Otherwise $g_t=\phi_{z_t}-\phi_{y_t^{\rm opt}}$.
Because $y_t^{\rm opt}$ is a global optimistic maximizer,
$g_t^\top\widehat\theta_t\le
\beta_t(\|\phi_{y_t^{\rm opt}}\|_{V_t^{-1}}
-\|\phi_{z_t}\|_{V_t^{-1}})
\le\beta_t\|g_t\|_{V_t^{-1}}$.
The one-vertex inside mixture is feasible, hence
$R_t(b_t)>\varepsilon$ implies
$2\beta_t\|g_t\|_{V_t^{-1}}>\varepsilon$.
Thus on each continuing step
\begin{equation}
\|g_t\|_{V_t^{-1}}^2>\varepsilon^2/(4\beta_t^2).
\label{eq:cd-width-lemma}
\end{equation}
In both cases $g_t=\sum_{x\in Z}c_x\phi_x$ with
$\sum_x|c_x|\le2$. Consequently,
$\|g_t\|_{V_t^{-1}}^2\le
2\max_x|g_t^\top V_t^{-1}\phi_x|$, so some query
$\widetilde x$ has
$|g_t^\top V_t^{-1}\phi_{\widetilde x}|\ge
\|g_t\|_{V_t^{-1}}^2/2$.
The choice~\eqref{eq:safeguard}, Cauchy--Schwarz, and
$\|\phi_x\|_{V_t^{-1}}^2\le L_\phi^2/\lambda$
therefore show
\[
\frac{\|\phi_{x_{t+1}}\|_{V_t^{-1}}^2}
{1+\|\phi_{x_{t+1}}\|_{V_t^{-1}}^2}
\ge\frac{c_{x_{t+1}}\|g_t\|_{V_t^{-1}}^2}
{4c_{\max}(1+L_\phi^2/\lambda)}.
\]
By the matrix determinant lemma and
$\log(1+u)\ge u/(1+u)$,
\[
\log\frac{\det V_{t+1}}{\det V_t}\ge
\frac{c_{x_{t+1}}\varepsilon^2}
{16c_{\max}(1+L_\phi^2/\lambda)\beta_t^2}.
\]
Sum and use $\beta_t\le\beta_{\tau-1}$ and the determinant
upper bound to obtain~\eqref{eq:t4-bound}. Coverage and the exact
stopping certificate give correctness. No claim about the runtime of
the exact conic solver is needed for this observation bound.
\end{proof}

\subsection{Independent-observation baseline policies}
\label{app:independent-acquisition}\label{app:active-proofs}
For a confidence box let $U_t(a)=\max_{y\in S(a)}u_t(y)$, $L_t(a)=\max_{y\in S(a)}l_t(y)$, and $L_t^-(a)=\max_{z\notin S(a)}l_t(z)$. The inside optimistic witness is $p_t\in\argmax_{y\in S(a)}u_t(y)$ and the outside optimistic witness is $q_t\in\argmax_{z\notin S(a)}u_t(z)$. Exact-Regret-DAG-LUCB chooses an action minimizing joint robust regret and samples the wider of $p_t,q_t$; Optimistic-Separation (OS) chooses the sampling action maximizing $U_t(a)-L_t^-(a)$ and likewise queries the wider witness. Both use the exact joint stopping rule in Section~\ref{app:rect-proof}; empty interval intersections cause abstention. The confidence-box construction is specified in Section~\ref{app:bounded-boxes}. The root-information and Gaussian baselines used in the matched comparisons are specified in Section~\ref{app:matched-model-acquisition}.
\subsection{Standardized margins and the certification boundary}
\label{app:ma-equivalence}

For correlated measurements, acquisition can improve both the quality of a retained witness and the precision of its contrast. The standardized separation margin provides a common objective for these two mechanisms.

Fix a step $t$, posterior/ellipsoid center $m_t \in \mathbb{R}^d$, covariance factor $\Sigma_t = L_t L_t^\top \succeq 0$, confidence radius $\beta_t > 0$, and tolerance $\varepsilon \ge 0$. For any proper root support $S(a) \subsetneq Z$, excluded challenger $z \notin S(a)$, and inside mixture $p \in \Delta(S(a))$ with contrast $g_{z,p} = \phi_z - \sum_{y \in S(a)} p_y \phi_y$, define the \emph{standardized certification margin}
\begin{equation}
  H_t(z, p)
  := \begin{cases}
    \dfrac{\varepsilon - g_{z,p}^\top m_t}{\sqrt{g_{z,p}^\top \Sigma_t g_{z,p}}}, & \text{if } g_{z,p}^\top \Sigma_t g_{z,p} > 0,\\[8pt]
    +\infty, & \text{if } g_{z,p}^\top \Sigma_t g_{z,p} = 0 \text{ and } g_{z,p}^\top m_t \le \varepsilon,\\
    -\infty, & \text{if } g_{z,p}^\top \Sigma_t g_{z,p} = 0 \text{ and } g_{z,p}^\top m_t > \varepsilon,
  \end{cases}
  \label{eq:ma-std-margin}
\end{equation}
and the action-level standardized certification margin
\begin{equation}
  H_t(a) := \min_{z \notin S(a)} \max_{p \in \Delta(S(a))} H_t(z, p).
  \label{eq:ma-action-margin}
\end{equation}
Increasing $H_t(z, p)$ captures both mechanisms that accelerate certification: shrinking the contrast standard deviation $\sqrt{g_{z,p}^\top \Sigma_t g_{z,p}}$ in the denominator and discovering a stronger retained witness $p \in \Delta(S(a))$ that enlarges the numerator $\varepsilon - g_{z,p}^\top m_t$.

\begin{lemma}[Exact equivalence of ellipsoidal and standardized-margin certification]
\label{lem:ma-equivalence}
For every proper root support $S(a) \subsetneq Z$, covariance $\Sigma_t = L_t L_t^\top \succeq 0$, radius $\beta_t > 0$, and tolerance $\varepsilon \ge 0$, the exact ellipsoidal regret bound~\eqref{eq:bay-main-dual} satisfies
\begin{equation}
  R_t(a) \le \varepsilon \quad\Longleftrightarrow\quad H_t(a) \ge \beta_t.
  \label{eq:ma-equiv}
  \csname ltx@label\endcsname{{eq:main-standardized-margin}}
\end{equation}
\end{lemma}

\begin{proof}
Fix any $z \notin S(a)$ and $p \in \Delta(S(a))$, and set $s := \|L_t^\top g_{z,p}\|_2 = \sqrt{g_{z,p}^\top \Sigma_t g_{z,p}} \ge 0$. If $s > 0$, then because $\beta_t > 0$,
\[
  g_{z,p}^\top m_t + \beta_t s \le \varepsilon
  \;\Longleftrightarrow\;
  \frac{\varepsilon - g_{z,p}^\top m_t}{s} \ge \beta_t
  \;\Longleftrightarrow\;
  H_t(z, p) \ge \beta_t.
\]
If $s = 0$, then $g_{z,p}^\top m_t + \beta_t s = g_{z,p}^\top m_t$, so $g_{z,p}^\top m_t + \beta_t s \le \varepsilon$ holds if and only if $H_t(z, p) = +\infty \ge \beta_t$ (since $\beta_t < +\infty$). Because $p \mapsto g_{z,p}^\top m_t + \beta_t \|L_t^\top g_{z,p}\|_2$ is continuous on the compact simplex $\Delta(S(a))$, its minimum $D_t(z, S(a))$ is attained; therefore $D_t(z, S(a)) \le \varepsilon$ holds if and only if there exists $p \in \Delta(S(a))$ with $H_t(z, p) \ge \beta_t$, equivalently $\sup_{p \in \Delta(S(a))} H_t(z, p) \ge \beta_t$ (with the supremum attained whenever $D_t(z, S(a)) \le \varepsilon$). Taking the conjunction over the finite set $z \notin S(a)$ and invoking Theorem~\ref{thm:t1-dual} ($R_t(a) = [\max_{z \notin S(a)} D_t(z, S(a))]_+$) gives $R_t(a) \le \varepsilon \iff \forall z \notin S(a),\, D_t(z, S(a)) \le \varepsilon \iff H_t(a) \ge \beta_t$.
\end{proof}

\subsection{One-step lookahead and safeguarded witness discovery}
\label{app:ma-algorithm}

Under the Gaussian working model with query $x$ having feature vector $\phi_x$, observation noise variance $\sigma_x^2 > 0$, and cost $c_x > 0$, define the normalized covariance column
\begin{equation}
  v_x := \frac{\Sigma_t \phi_x}{\sqrt{\sigma_x^2 + \phi_x^\top \Sigma_t \phi_x}}.
  \label{eq:ma-vx}
\end{equation}
For a hypothetical standardized observation innovation $\xi \sim \mathcal{N}(0, 1)$, the exact rank-$1$ posterior update is $m_{t+1}^{(x,\xi)} = m_t + \xi v_x$ and $\Sigma_{t+1}^{(x)} = \Sigma_t - v_x v_x^\top$. For any contrast $g = g_{z, w}$ with current numerator $d_g := \varepsilon - g^\top m_t$, variance $s_g^2 := g^\top \Sigma_t g$, and projection $q_{g,x} := g^\top v_x$, the post-observation standardized margin takes the closed form
\begin{equation}
  H_{t+1}^{(x,\xi)}(z, w)
  = \frac{d_g - \xi q_{g,x}}{\sqrt{(s_g^2 - q_{g,x}^2)_+}},
  \label{eq:ma-rank1}
\end{equation}
applying the deterministic $\pm\infty$ convention of~\eqref{eq:ma-std-margin} whenever $s_g^2 - q_{g,x}^2 = 0$.

The finite witness pool $\mathcal W_t\subset\Delta(S(b_t))$ consists of the current conic mixture and deduplicated unit-mass vertices of the top four posterior-mean and top four UCB inside terminals ($|\mathcal W_t|\le9$). For $M\le100$, all terminals are scored. Otherwise the candidate shortlist $\mathcal C_t$ contains the deduplicated union of the top eight contrast-directed queries, top eight inside-support one-step knowledge-gradient queries, the GP-OS query and the GP-Root-Info query (at most 18). The CD maximizer is always included. Expectations use nine-point standard-normal Gauss--Hermite quadrature, evaluated using a native C++17 implementation. The mean-margin safeguard takes precedence.
\subsection{Linearizing the certification deficit}
\label{app:lma-theory}

Direct lookahead on a minimum of challenger margins may penalize informative fluctuations near ties. Instead, linearize a smooth deficit potential, producing a weighted sum of challenger-specific improvements that also values stronger retained witnesses.

Define the $C^2$-smooth \emph{cubic certification-deficit potential} over the witness pool $\mathcal{W}_t$,
\begin{equation}
  \Phi_t^{(3)}(b_t)
  := \frac{1}{3}\sum_{z \notin S(b_t)} \bigl(\beta_t - H_t(z)\bigr)_+^3,
  \qquad
  H_t(z) := \max_{w \in \mathcal{W}_t} H_t(z, w),
  \label{eq:lma-potential}
\end{equation}
which satisfies $\Phi_t^{(3)}(b_t) = 0 \iff \min_{z \notin S(b_t)} H_t(z) \ge \beta_t$ (certifying $b_t$ by Lemma~\ref{lem:ma-equivalence} whenever $\mathcal{W}_t$ contains the active dual witnesses). Differentiating $-\Phi_t^{(3)}(b_t)$ with respect to the challenger-margin vector $(H_t(z))_{z \notin S(b_t)}$ gives nonnegative squared-deficit weights
\begin{equation}
  \lambda_t(z)
  := \frac{\bigl(\beta_t - H_t(z)\bigr)_+^2}{\sum_{z' \notin S(b_t)} \bigl(\beta_t - H_t(z')\bigr)_+^2}
  \in \Delta\bigl(\{z \notin S(b_t) : H_t(z) < \beta_t\}\bigr).
  \label{eq:lma-weights}
\end{equation}
\emph{Linearized Margin-Aware CD-Joint} (\textsc{LMA-CD-Joint}) freezes $\lambda_t$ at the current posterior, removes the concave cap $\Psi$, and maximizes the exact first-order expected reduction in $\Phi_t^{(3)}(b_t)$ per unit cost:
\begin{equation}
  \alpha_t^{\mathrm{LMA}}(x)
  := \frac{1}{c_x}\sum_{z \notin S(b_t)} \lambda_t(z)\Bigl(
       \mathbb{E}_{\xi \sim \mathcal{N}(0, 1)}\Bigl[\max_{w \in \mathcal{W}_t} H_{t+1}^{(x,\xi)}(z, w)\Bigr]
       - H_t(z)
     \Bigr),
  \label{eq:lma-acq}
  \csname ltx@label\endcsname{{eq:main-lma-score}}
\end{equation}
The adaptive method retains the safeguard, witness pool and shortlist defined above. Setting $\lambda_t=\delta_{z_t}$ yields the single-challenger ablation.

\paragraph{Variance reduction and witness discovery.}
Let $w_z^*$ maximize the current margin over the pool, $h_z=H_t(z,w_z^*)$, and $r_{z,x}=|g_{z,w_z^*}^\top v_x|/\sqrt{g_{z,w_z^*}^\top\Sigma_t g_{z,w_z^*}}$ for nondegenerate contrasts. Equation~\eqref{eq:ma-rank1} gives the identity
\begin{align}
\alpha_t^{\rm LMA}(x)
&=c_x^{-1}\sum_z\lambda_t(z)h_z((1-r_{z,x}^2)^{-1/2}-1)\nonumber\\
&\quad+c_x^{-1}\sum_z\lambda_t(z)\E_\xi[\max_{w\in\mathcal W_t}H_{t+1}^{(x,\xi)}(z,w)-H_{t+1}^{(x,\xi)}(z,w_z^*)].
\label{eq:lma-decomp}
\end{align}
Indeed, add and subtract the expected margin of $w_z^*$, whose expectation equals $h_z/\sqrt{1-r_{z,x}^2}$. The second term is nonnegative pointwise. The first is nonnegative when active margins are nonnegative. With a single nondegenerate witness, one active challenger, positive margin, no override and equal query costs, the first term is strictly increasing in the contrast variance reduction and the second vanishes. Thus the LMA score recovers the CD query ranking in that case. These local identities do not imply finite termination without a progress condition.

\subsection{Accumulated-credit safeguard and finite termination}
\label{app:adaptive-smooth-cd}
For any progress parameter $\gamma \in (0, 1]$, define the relative contrast-information ratio $\rho_t(x) := \alpha_t^{\mathrm{CD}}(x) / \max_{x' \in \mathcal{X}} \alpha_t^{\mathrm{CD}}(x') \in [0, 1]$, the \emph{hard $\gamma$-progress gate} $\mathcal{X}_t^\gamma := \{x \in \mathcal{X} : \rho_t(x) \ge \gamma\}$, and the \emph{accumulated-progress credit gate} maintaining $B_0 \ge 0$ (default $B_0 = 0$) and upper cap $B_{\max} \ge 0$ via
\begin{equation}
  x_{t+1} \in \argmax_{\substack{x \in \mathcal{C}_t \\ B_t + c_x(\rho_t(x) - \gamma) \ge 0}} \alpha_t^{\mathrm{aux}}(x),
  \qquad
  B_{t+1} := \min\!\bigl(B_{\max},\; B_t + c_{x_{t+1}}(\rho_t(x_{t+1}) - \gamma)\bigr),
  \label{eq:credit-gate}
\end{equation}
where $\alpha_t^{\mathrm{aux}}$ is any auxiliary margin-aware acquisition score ($\alpha_t^{\mathrm{LMA}}$) and $x_t^{\mathrm{CD}} \in \mathcal{C}_t$ guarantees feasibility since $\rho_t(x_t^{\mathrm{CD}}) = 1 \ge \gamma$.

The hard gate is useful as an ablation; Adaptive LMA-CD uses the accumulated-credit gate with the LMA score, with the mean-margin override and a fallback to the CD maximizer for undefined auxiliary scores. The default progress level is $\gamma=0.75$ with zero initial credit; the parameter-selection protocol and matched results are specified in Section~\ref{app:adaptive-results}.

\begin{theorem}[Progress-gate bound]
\label{thm:adaptive-smooth-cd}
Under the assumptions of Theorem~\ref{thm:t4-finite-sample}, any policy obeying its prefix progress condition, in particular the hard gate or the accumulated-credit gate, terminates and has total cost
\begin{equation}
 C_\tau\le \frac{B_0}{\gamma}+
 \frac{16c_{\max}(1+L_\phi^2/\lambda)\beta_{\tau-1}^2}{\gamma\varepsilon^2}
 \log\frac{\det V_\tau}{\lambda^d}
 \label{eq:credit-gate-bound}
\end{equation}
when $\tau>0$. The returned action is correct on simultaneous coverage.
\end{theorem}
\begin{proof}[Completion of the proof of Theorem~\ref{thm:t4-finite-sample}]
Fix any step $t < \tau$ and let $g_t$ be the safeguarded active contrast of Theorem~\ref{thm:t4-finite-sample}. By $\log(1 + u) \ge \frac{u}{1 + u}$ and Cauchy--Schwarz in $V_t^{-1}$,
\[
 \begin{aligned}
  \log\frac{\det V_{t+1}}{\det V_t}
  &= \log\bigl(1 + \|\phi_{x_{t+1}}\|_{V_t^{-1}}^2\bigr)\\
  &\ge \frac{\|\phi_{x_{t+1}}\|_{V_t^{-1}}^2}{1 + \|\phi_{x_{t+1}}\|_{V_t^{-1}}^2}\\
  &\ge \frac{(g_t^\top V_t^{-1}\phi_{x_{t+1}})^2}{\|g_t\|_{V_t^{-1}}^2(1 + \|\phi_{x_{t+1}}\|_{V_t^{-1}}^2)}\\
  &= \frac{c_{x_{t+1}}\alpha_t^{\mathrm{CD}}(x_{t+1})}{\|g_t\|_{V_t^{-1}}^2}\\
  &= c_{x_{t+1}}\rho_t(x_{t+1})\frac{\alpha_{\max}^{\mathrm{CD}}}{\|g_t\|_{V_t^{-1}}^2}.
 \end{aligned}
\]
By the width lemma~\eqref{eq:cd-width-lemma} in the proof of Theorem~\ref{thm:t4-finite-sample}, $\frac{\alpha_{\max}^{\mathrm{CD}}}{\|g_t\|_{V_t^{-1}}^2} \ge \frac{\varepsilon^2}{16 c_{\max}(1 + L_\phi^2/\lambda)\beta_t^2} \ge \frac{\varepsilon^2}{16 c_{\max}(1 + L_\phi^2/\lambda)\beta_{\tau - 1}^2}$. Summing from $t = 0$ to $\tau - 1$ telescopes to
\[
  \sum_{t=0}^{\tau - 1} c_{x_{t+1}}\rho_t(x_{t+1})
  \le \frac{16 c_{\max}(1 + L_\phi^2/\lambda)\beta_{\tau - 1}^2}{\varepsilon^2}\log\frac{\det V_\tau}{\lambda^d}.
\]
Under the hard gate $\mathcal{X}_t^\gamma$, $\rho_t(x_{t+1}) \ge \gamma$ at every step directly yields~\eqref{eq:credit-gate-bound} with $B_0 = 0$. Under the credit gate~\eqref{eq:credit-gate}, $0 \le B_{t+1} \le B_t + c_{x_{t+1}}(\rho_t(x_{t+1}) - \gamma)$ holds at every step (the upper cap $B_{\max}$ only tightens the upper inequality); summing yields $0 \le B_\tau \le B_0 + \sum_{t=0}^{\tau - 1} c_{x_{t+1}}\rho_t(x_{t+1}) - \gamma\sum_{t=0}^{\tau - 1} c_{x_{t+1}}$, and dividing by $\gamma$ yields~\eqref{eq:credit-gate-bound}. More generally, the assumed prefix progress condition in Theorem~\ref{thm:t4-finite-sample} gives exactly the same inequality directly, without requiring either gate. Correctness follows from the ellipsoidal stopping rule on simultaneous coverage. The same accounting holds on each prefix of continuing measurements, replacing $\tau$ by its length. Since the finite query dictionary has positive minimum cost, an infinite run would have cumulative cost at least $n c_{\min}$. Bounded feature norms imply $\log(\det V_n/\lambda^d)=O(\log(n+1))$ at fixed dimension. The assumed $\liminf_{n\to\infty}\beta_n^2\log n/n=0$ therefore contradicts the prefix bound on a subsequence, proving finite termination. The identical argument with full progress applies to the exact CD rule.

\end{proof}

\paragraph{Ablation definitions.}
For the direct margin-aware control, use the same pool and Gaussian fantasy update, with $\Psi(h)=\min(1,h/\beta_t)$ and score
\[
 c_x^{-1}\left\{\E_\xi\left[\Psi\left(\min_z\max_{w\in\mathcal W_t}H_{t+1}^{(x,\xi)}(z,w)\right)\right]-\Psi\left(\min_z H_t(z)\right)\right\}.
\]
The periodic safe control additionally takes a full safeguarded CD step every $q$ steps ($q\in\{2,4\}$ in the ablation experiments). For the smooth-margin control, replace the minimum by the normalized soft minimum $-\kappa\log(|Z\setminus S|^{-1}\sum_{z\notin S}\exp(-H_t(z)/\kappa))$; use it only for acquisition, never for stopping. The hard and credit gates constrain the auxiliary score as above. For the fixed-alternation and linearized controls, the mean-margin safeguard is retained. These variants are evaluated as ablations; no additional complexity guarantees are claimed.

\section{Decision-Directed Discovery in Growing Search Graphs}
\label{app:growing-dags}

A certificate can also guide which parts of a search graph should be discovered. If an unresolved frontier region remains reachable after the proposed commitment, its descendants need not be identified merely to establish that commitment's quality. Excluded regions require sound bounds because they may still contain a counterexample.
\subsection{Implicit graphs and sound frontier envelopes}
\label{app:growing-model}

Let $G^* = (V^*, E^*)$ be a finite rooted all-MAX implicit search DAG with root $r$, root actions $\mathcal{A}$ ($|\mathcal{A}| = K$), terminal set $Z^* \subseteq V^*$, and a canonical transposition map $\kappa : V^* \to \mathcal{K}$ identifying equivalent states. Assume each terminal has no outgoing edges, is reachable from some root action, and every root support is nonempty. Every terminal $z \in Z^*$ carries a fixed-dimension feature vector $\phi(z) \in \mathbb{R}^d$ and true mean outcome
\begin{equation}
  \mu^*(z) = \phi(z)^\top \theta^* + \delta^*(z), \qquad |\delta^*(z)| \le \bar\xi(z),
  \label{eq:growing-truth}
\end{equation}
where $\theta^* \in \mathbb{R}^d$ is an unknown shared parameter and $\bar\xi(z) \ge 0$ bounds non-linear / higher-order structural residuals. For any node $v \in V^*$, write $Z^*(v) \subseteq Z^*$ for the set of terminals reachable from $v$ in $G^*$, and $S^*(a) := Z^*(a)$ for the full implicit support of root action $a \in \mathcal{A}$.

\begin{definition}[Canonical prefix-DAG and sound nested subtree envelopes]
\label{def:growing-prefix}
At step $t$, an explicit \emph{prefix-DAG} $G_t = (V_t, E_t)$ is a rooted subgraph of $G^*$ closed under canonical transposition merging whose expanded nonterminal vertices expose all their immediate children (including all initial root actions), and whose sinks partition into materialized \emph{terminals} $T_t \subseteq V_t \cap Z^*$ and unexpanded \emph{frontier nodes} $F_t \subseteq V_t \setminus Z^*$. For each root action $a \in \mathcal{A}$, let $T_t(a) \subseteq T_t$ and $F_t(a) \subseteq F_t$ denote the terminals and frontier nodes reachable from $a$ in $G_t$. Every node $v \in V_t$ is equipped with a compact convex \emph{subtree feature envelope} $\widehat\Phi(v) \subseteq \mathbb{R}^d$ and residual ceiling $\bar\xi(v) \ge 0$ satisfying:
\begin{enumerate}[label=(\roman*),leftmargin=1.8em]
  \item \textbf{Soundness:} $\phi(z) \in \widehat\Phi(v)$ and $|\delta^*(z)| \le \bar\xi(v)$ for every $z \in Z^*(v)$, with $\widehat\Phi(z) = \{\phi(z)\}$ on terminals $z \in T_t$;
  \item \textbf{Nesting under expansion:} when $v \in F_t$ is expanded into its canonical children $\mathrm{ch}(v)$ (merging any child whose key $\kappa(u)$ already exists in $V_t$), $\bigcup_{u \in \mathrm{ch}(v)} \widehat\Phi(u) \subseteq \widehat\Phi(v)$ and $\max_{u \in \mathrm{ch}(v)} \bar\xi(u) \le \bar\xi(v)$.
\end{enumerate}
\end{definition}

We use two envelope families. Coordinate boxes use $\widehat\Phi(v)=[c_v-h_v,c_v+h_v]$. Group-sparse capped-simplex envelopes describe mutation, feature-selection, and staged-workflow spaces: the partial state fixes committed coordinates, while the remaining envelope permits at most, or exactly, $r_v$ open site groups with one option per group. These representations allow the bound to be updated without enumerating descendant terminals.

Write $O_t(a)=(T_t\cup F_t)\setminus(T_t(a)\cup F_t(a))$ for the outside boundary. Given a parameter confidence set $\Theta_t \subseteq \mathbb{R}^d$, only \emph{materialized} inside terminals $T_t(a)$ provide certifiable lower bounds on $\max_{y \in S^*(a)} \mu^*(y)$, while all reachable frontier and terminal nodes provide sound upper bounds. The outside-restricted prefix-DAG worst-case regret of action $a$ is
\begin{equation}
  R_t^{\mathrm{grow}}(a)
  := \Bigl[
    \sup_{\theta \in \Theta_t}
    \Bigl(
      \max_{v \in (T_t \setminus T_t(a)) \cup (F_t \setminus F_t(a))}
      \sup_{\phi \in \widehat\Phi(v)} \bigl(\phi^\top \theta + \bar\xi(v)\bigr)
      - \max_{y \in T_t(a)} \bigl(\phi(y)^\top \theta - \bar\xi(y)\bigr)
    \Bigr)
  \Bigr]_+,
  \label{eq:growing-regret}
\end{equation}
with $R_t^{\mathrm{grow}}(a):=0$ when the outside boundary is empty, and $R_t^{\mathrm{grow}}(a):=+\infty$ when the outside boundary is nonempty but $T_t(a)=\emptyset$.

\subsection{Shared-frontier cancellation and sparse conic certificates}
\label{app:growing-duality}

Sharing matters before a terminal has been discovered. If a frontier node is reachable from the retained action through revealed edges, every continuation below it remains available after commitment. Its unknown value therefore cannot by itself establish regret. The following theorem supplies the soundness and refinement guarantees for the main-text certificate~\eqref{eq:main-growing}, using the explicit prefix and envelope contracts above.
\begin{theorem}[Exact shared-subtree cancellation and monotone tightening]
\label{thm:growing-cancellation}\label{prop:main-frontier-soundness}
Let $G_t$ be a canonical prefix-DAG with sound nested envelopes (Definition~\ref{def:growing-prefix}), and suppose $\theta^* \in \Theta_t$. Assume every terminal of $G^*$ is reachable from some root action and each root action has a nonempty full support.
\begin{enumerate}[label=(\alph*),leftmargin=1.8em]
  \item \textbf{Soundness with shared-subtree cancellation.} Every node $v \in T_t(a) \cup F_t(a)$ reachable from $a$ in $G_t$ satisfies $Z^*(v) \subseteq S^*(a)$, regardless of any undiscovered deeper transpositions below $v$. Consequently, no terminal in $Z^*(v)$ can contribute positive regret against $a$, and the outside-restricted prefix bound is globally sound on the full implicit DAG $G^*$:
  \begin{equation}
    r^*(a) := \max_{z \in Z^*} \mu^*(z) - \max_{y \in S^*(a)} \mu^*(y) \le R_t^{\mathrm{grow}}(a).
    \label{eq:growing-sound}
  \end{equation}
  \item \textbf{Monotone tightening under canonical expansion.} If $G_{t^+}$ is obtained from $G_t$ by expanding any frontier node $v \in F_t$ into $\mathrm{ch}(v)$ with nested envelopes and canonical transposition merging (keeping $\Theta_t$ fixed), then $R_{t^+}^{\mathrm{grow}}(a) \le R_t^{\mathrm{grow}}(a)$ for every $a \in \mathcal{A}$.
\end{enumerate}
\end{theorem}

\begin{proof}
(a) If the outside boundary is empty, every terminal is retained by the sink-cover argument below, and regret is zero. If it is nonempty but no retained terminal is materialized, the bound is infinite. In the remaining case, since $G_t$ is a prefix-DAG of $G^*$, every terminal $z \in Z^*$ is reachable from at least one sink $v \in T_t \cup F_t$. If $z \in S^*(a)$, then $\mu^*(z) - \max_{y \in S^*(a)} \mu^*(y) \le 0$. If $z \notin S^*(a)$, then no sink $v \in T_t(a) \cup F_t(a)$ can reach $z$ (otherwise concatenating the $G_t$-path $a \rightsquigarrow v$ with the $G^*$-path $v \rightsquigarrow z$ would imply $z \in S^*(a)$). Hence $z \in Z^*(v)$ for some outside sink $v \in (T_t \setminus T_t(a)) \cup (F_t \setminus F_t(a))$. By envelope soundness and $\theta^* \in \Theta_t$, $\mu^*(z) \le \sup_{\phi \in \widehat\Phi(v)} (\phi^\top \theta^* + \bar\xi(v))$ while $\max_{y \in S^*(a)} \mu^*(y) \ge \max_{y \in T_t(a)} (\phi(y)^\top \theta^* - \bar\xi(y))$ because $T_t(a) \subseteq S^*(a)$. Taking $\max_{z \notin S^*(a)}$ and $[\cdot]_+$ yields~\eqref{eq:growing-sound}.

(b) An empty outside boundary stays empty under canonical expansion. The infinite-bound case is immediate. Otherwise, expanding $v \in F_t$ can only enlarge the materialized inside witness set ($T_{t^+}(a) \supseteq T_t(a)$) and reachable frontier sets. On the outside challenger set, if $v \in F_t(a)$, every child $u \in \mathrm{ch}(v)$ also lies in $T_{t^+}(a) \cup F_{t^+}(a)$, so the outside set cannot grow. If $v \notin F_t(a)$, $v$ is replaced by those children $u \in \mathrm{ch}(v)$ not merged into $T_{t^+}(a) \cup F_{t^+}(a)$; by nesting, $\max_{u \in \mathrm{ch}(v)} \sup_{\phi \in \widehat\Phi(u)} (\phi^\top \theta + \bar\xi(u)) \le \sup_{\phi \in \widehat\Phi(v)} (\phi^\top \theta + \bar\xi(v))$ for every $\theta \in \Theta_t$. Hence the outer supremum in~\eqref{eq:growing-regret} is nonincreasing while the inner witness maximum is nondecreasing, giving $R_{t^+}^{\mathrm{grow}}(a) \le R_t^{\mathrm{grow}}(a)$.
\end{proof}
The remaining uncertainty concerns excluded frontier regions. The next representation separates a retained mixture witness from the slack in an unresolved feature envelope. This is the growing-graph analogue of the finite-DAG conic certificate; its witness size depends on feature dimension rather than the number of hidden terminals.
\begin{theorem}[Conic split-envelope duality and dimension-only witness sparsity]
\label{thm:growing-conic-duality}
Let $\Theta_t = \{m_t + L_t u : \|u\|_2 \le \beta_t\}$ with $\Sigma_t = L_t L_t^\top \succeq 0$, fix an action $a$ with $T_t(a) \neq \emptyset$, and let $v \in (T_t \setminus T_t(a)) \cup (F_t \setminus F_t(a))$ be any outside sink with compact convex envelope $\widehat\Phi(v)$.
\begin{enumerate}[label=(\alph*),leftmargin=1.8em]
  \item \textbf{Minimax dual upper bound (exact on terminals).} The exact worst-case advantage of $v$ over $T_t(a)$ satisfies
  \begin{align}
    &D_t^{\mathrm{grow}}(v, T_t(a)) \nonumber\\
    &\quad:= \sup_{\theta \in \Theta_t} \sup_{\phi \in \widehat\Phi(v)}
      \min_{y \in T_t(a)}
      \bigl[(\phi - \phi(y))^\top\theta + \bar\xi(v) + \bar\xi(y)\bigr]
      \nonumber\\
    &\quad\le \min_{p \in \Delta(T_t(a))} \sup_{\phi \in \widehat\Phi(v)}
      \Bigl[(\phi - \phi_p)^\top m_t
      + \beta_t\|L_t^\top(\phi - \phi_p)\|_2 \nonumber\\
    &\hspace{6em}{}+\bar\xi(v)
      +\sum_{y \in T_t(a)}p_y\bar\xi(y)\Bigr].
    \label{eq:growing-exact-dual}
  \end{align}
  where $\phi_p := \sum_{y \in T_t(a)} p_y \phi(y)$, with exact equality whenever $v \in T_t$ is a materialized terminal ($\widehat\Phi(v) = \{\phi(v)\}$).
  \item \textbf{Self-collapsing split-envelope SOCP upper bound.} Let $\phi_v^{\mathrm{opt}} \in \argmax_{\phi \in \widehat\Phi(v)} \phi^\top m_t$ be a mean-optimal anchor in $\widehat\Phi(v)$, and let $s_{\mathrm{opt}}(v) \ge \sup_{\phi \in \widehat\Phi(v)} \bigl[(\phi - \phi_v^{\mathrm{opt}})^\top m_t + \beta_t \|L_t^\top(\phi - \phi_v^{\mathrm{opt}})\|_2\bigr]$ be any sound \emph{structural envelope slack} (for box envelopes $[c_v - h_v, c_v + h_v]$, $s_{\mathrm{opt}}(v) = \sum_{j=1}^d 2 h_{v,j} [\beta_t \|L_t^\top e_j\|_2 - |m_{t,j}|]_+$ is a sound upper bound that self-collapses to $0$ as soon as all coordinate signs are statistically resolved---note it can be strictly looser than the coupled box supremum prior to sign resolution, e.g.\ on $[-1, 1]^2$ with $m_t = (\tfrac{1}{2}, \tfrac{1}{2})$, $L_t = I_2$, $\beta_t = 1$, where the exact box slack is $1$ while the coordinate sum equals $2$). Then
  \begin{align}
    &D_t^{\mathrm{grow}}(v,T_t(a))
      \le \widehat D_t^{\mathrm{grow}}(v,T_t(a)) \nonumber\\
    &\quad:=\min_{p\in\Delta(T_t(a))}
      \Bigl[(\phi_v^{\mathrm{opt}}-\phi_p)^\top m_t \nonumber\\
    &\qquad\quad{}+\beta_t\bigl\|L_t^\top(\phi_v^{\mathrm{opt}}-\phi_p)\bigr\|_2
      +\bar\xi(v)+\sum_{y\in T_t(a)}p_y\bar\xi(y)\Bigr]
      +s_{\mathrm{opt}}(v).
    \label{eq:growing-split-socp}
  \end{align}
  Whenever $v \in T_t$ is a materialized terminal ($\widehat\Phi(v) = \{\phi(v)\}$), $s_{\mathrm{opt}}(v) = 0$ identically and $\widehat D_t^{\mathrm{grow}}(v, T_t(a)) = D_t^{\mathrm{grow}}(v, T_t(a))$.
  \item \textbf{Tight dimension-only Carath\'eodory fiber sparsity.} The convex minimization~\eqref{eq:growing-split-socp} admits an optimal inside witness $p^* \in \Delta(T_t(a))$ with $|\supp(p^*)| \le \operatorname{rank}(L_t) + 1 \le d + 1$, even when residual bounds $\bar\xi(y)$ vary arbitrarily across $y \in T_t(a)$---independent of both $|Z^*|$ and $|T_t(a)|$.
\end{enumerate}
\end{theorem}

\begin{proof}
For (a), replacing $\min_{y \in T_t(a)}$ by $\min_{p \in \Delta(T_t(a))}$ and applying max--min weak duality yields
\[
  D_t^{\mathrm{grow}}(v, T_t(a))
  \le \min_{p \in \Delta(T_t(a))} \sup_{\phi \in \widehat\Phi(v)} \sup_{\theta \in \Theta_t}
      \Bigl[(\phi - \phi_p)^\top \theta + \bar\xi(v) + \sum_{y \in T_t(a)} p_y \bar\xi(y)\Bigr].
\]
Evaluating the inner ellipsoidal supremum $\sup_{\theta \in \Theta_t} (\phi - \phi_p)^\top \theta = (\phi - \phi_p)^\top m_t + \beta_t \|L_t^\top(\phi - \phi_p)\|_2$ gives~\eqref{eq:growing-exact-dual}. When $v \in T_t$ is a materialized terminal ($\widehat\Phi(v) = \{\phi(v)\}$), the remaining objective is bilinear in $(\theta, p)$ on compact convex sets, so Sion's minimax theorem yields exact equality (recovering Theorem~\ref{thm:t1-dual}). For (b), for any $\phi \in \widehat\Phi(v)$ and $p \in \Delta(T_t(a))$, writing $\phi - \phi_p = (\phi_v^{\mathrm{opt}} - \phi_p) + (\phi - \phi_v^{\mathrm{opt}})$ and applying the triangle inequality $\|L_t^\top(a + b)\|_2 \le \|L_t^\top a\|_2 + \|L_t^\top b\|_2$ yields
\begin{align*}
  (\phi - \phi_p)^\top m_t + \beta_t \|L_t^\top(\phi - \phi_p)\|_2
  &\le \bigl[(\phi_v^{\mathrm{opt}} - \phi_p)^\top m_t + \beta_t \|L_t^\top(\phi_v^{\mathrm{opt}} - \phi_p)\|_2\bigr] \\
  &\quad + \bigl[(\phi - \phi_v^{\mathrm{opt}})^\top m_t + \beta_t \|L_t^\top(\phi - \phi_v^{\mathrm{opt}})\|_2\bigr].
\end{align*}
Taking $\sup_{\phi \in \widehat\Phi(v)}$ and then $\min_{p \in \Delta(T_t(a))}$ yields~\eqref{eq:growing-split-socp}. For a coordinate box $[c_v - h_v, c_v + h_v]$, write $d_j=\phi_j-\phi_{v,j}^{\mathrm{opt}}$. Mean optimality on the box gives $m_{t,j}d_j=-|m_{t,j}|\,|d_j|$ (also at zero mean), and $|d_j|\le2h_{v,j}$. By the triangle inequality the slack is therefore at most
\[
 \sum_j |d_j|\bigl(\beta_t\|L_t^\top e_j\|_2-|m_{t,j}|\bigr)
 \le \sum_j2h_{v,j}[\beta_t\|L_t^\top e_j\|_2-|m_{t,j}|]_+.
\] For (c), let $\tilde p \in \Delta(T_t(a))$ attain the minimum of~\eqref{eq:growing-split-socp} and fix its uncertainty-space fiber $u^* := L_t^\top \phi_{\tilde p} \in \operatorname{range}(L_t^\top)$ ($\dim = r := \operatorname{rank}(L_t)$). On the nonempty compact polytope $\mathcal{F}(u^*) := \{p \in \Delta(T_t(a)) : L_t^\top \phi_p = u^*\}$ (defined by $r$ linear equalities in an orthonormal basis of $\operatorname{range}(L_t^\top)$ together with $\mathbf{1}^\top p = 1$), the norm term $\beta_t\|L_t^\top(\phi_v^{\mathrm{opt}} - \phi_p)\|_2$ is constant, so~\eqref{eq:growing-split-socp} reduces to minimizing the linear functional $p \mapsto -\phi_p^\top m_t + \sum_{y \in T_t(a)} p_y \bar\xi(y)$ over $\mathcal{F}(u^*)$. Every extreme point $p^*$ of $\mathcal{F}(u^*)$ is a basic feasible solution with at most $r + 1$ positive coordinates, attaining the global minimum with $|\supp(p^*)| \le \operatorname{rank}(L_t) + 1$ even under arbitrary varying $\bar\xi(y)$.
\end{proof}

\subsection{A joint expansion--measurement policy and its guarantees}
\label{app:growing-alg}

An unresolved certificate can require either another measurement or another discovery. Equation~\eqref{eq:growing-split-socp} distinguishes the statistical contrast width $w_{\mathrm{stat}}(v_t):=\beta_t\|L_t^\top(\phi_{v_t}^{\mathrm{opt}}-\phi_{p_t^*})\|_2$ from the structural envelope slack $s_{\mathrm{opt}}(v_t)$ of the active outside challenger. Growing CD-Joint (Algorithm~\ref{alg:growing-cd-joint}) compares these quantities using $\eta\in[0,\infty]$, with default $\eta=1$. The parameter controls the preference for measuring an available terminal or expanding an unresolved region.

\begin{algorithm}[!htbp]
\caption{\emph{Growing CD-Joint}: joint root certification on growing implicit search DAGs}
\label{alg:growing-cd-joint}
\begin{algorithmic}[1]
\STATE Initialize prefix-DAG $G_0$ with root $r$, root actions $\mathcal{A}$, fixed-dimension estimator $(m_0, \Sigma_0, \beta_0)$, and balance $\eta\ge0$. Use complete local expansions, with no expansion budget or cooldown in the theoretical policy.
\LOOP
  \STATE Compute outside-sink regret bounds $\widehat R_t^{\mathrm{grow}}(a) := \bigl[\max_{v \in O_t(a)} \widehat D_t^{\mathrm{grow}}(v, T_t(a))\bigr]_+$ via~\eqref{eq:growing-split-socp}; use zero for empty $O_t(a)$ and $+\infty$ for nonempty $O_t(a)$ with empty $T_t(a)$.
  \IF{$\min_a \widehat R_t^{\mathrm{grow}}(a) \le \varepsilon$}
    \STATE \textbf{return} certified root action $\argmin_a \widehat R_t^{\mathrm{grow}}(a)$.
  \ENDIF
  \STATE Define $U_t(v)=\phi_v^{\mathrm{opt}\,\top}m_t+\beta_t\|L_t^\top\phi_v^{\mathrm{opt}}\|_2+s_{\mathrm{opt}}(v)+\bar\xi(v)$ for every sink. Choose $y_t^{\mathrm{opt}}\in\argmax_{v\in T_t\cup F_t}U_t(v)$ and a root $b_t$ reaching it, with fixed tie breaking.
  \STATE \textbf{Rule 1 (Eager inside discovery):} If $y_t^{\mathrm{opt}}\in F_t$, expand it with canonical merging and nested envelopes; \textbf{continue}. Thus on a measurement step $y_t^{\mathrm{opt}}\in T_t(b_t)$ is also an optimistic-best retained terminal.
  \STATE Obtain $v_t\in\argmax_{v\in O_t(b_t)}\widehat D_t^{\mathrm{grow}}(v,T_t(b_t))$, minimizing mixture $p_t^*$, $g_t^{\mathrm{dual}}=\phi_{v_t}^{\mathrm{opt}}-\phi_{p_t^*}$, width $w_{\mathrm{stat}}(v_t)=\beta_t\|L_t^\top g_t^{\mathrm{dual}}\|_2$, and slack $s_{\mathrm{opt}}(v_t)$.
  \STATE \textbf{Rule 2 (Structural refinement):} If $v_t\in F_t$ and $s_{\mathrm{opt}}(v_t)>\eta w_{\mathrm{stat}}(v_t)$, expand $v_t$ into canonical children with nested envelopes; \textbf{continue}.
  \STATE \textbf{Rule 3 (Contrast-directed measurement):} Set $g_t=g_t^{\mathrm{dual}}$ if $(g_t^{\mathrm{dual}})^\top m_t\le\varepsilon/2$; otherwise set $g_t=\phi_{v_t}^{\mathrm{opt}}-\phi(y_t^{\mathrm{opt}})$. Query $x_{t+1}\in\argmax_{x\in T_t}\alpha_t^{\mathrm{CD}}(x;g_t)$ and update $(m_{t+1},\Sigma_{t+1},\beta_{t+1})$.
\ENDLOOP
\end{algorithmic}
\end{algorithm}

The eager inside-discovery rule above is a sufficient safeguard for the observation-cost proof: on a measurement step the global optimistic sink is a materialized retained terminal. The guarantee concerns this specified policy. A capped implementation may abstain when its budget is exhausted; continuing to measure after a required expansion is disabled does not inherit the cost bound.

\begin{theorem}[Anytime soundness and current-step frontier screening]
\label{thm:growing-separation}
Let $\varepsilon\ge0$ and $0<\delta<1$. Assume the fixed-dimension ($d$) model~\eqref{eq:growing-truth} with $\sigma$-sub-Gaussian noise, $\|\theta^*\|_2 \le B_\theta$, bounded residual $|\delta^*(z)| \le \bar\xi(z) \le \bar\xi_{\max}$, and sound nested envelopes (Definition~\ref{def:growing-prefix}).
\begin{enumerate}[label=(\alph*),leftmargin=1.8em]
  \item \textbf{Anytime soundness independent of $|Z^*|$.} With the residual-inflated Abbasi--Yadkori radius \citep{abbasi2011}
  \[
    \beta_t^{\mathrm{rob}}
    := \sqrt{\lambda}\, B_\theta
       + \sigma\sqrt{2\log(1/\delta) + \log\frac{\det V_t}{\lambda^d}}
       + \bar\xi_{\max}\sqrt{t},
  \]
  the ellipsoid $\Theta_t = \{\theta : \|\theta - \widehat\theta_t\|_{V_t} \le \beta_t^{\mathrm{rob}}\}$ satisfies $\mathbb{P}(\forall t \ge 1,\, \theta^* \in \Theta_t) \ge 1 - \delta$ with \emph{no dependence on $|Z^*|$}. Whenever Algorithm~\ref{alg:growing-cd-joint} terminates with $\widehat R_\tau^{\mathrm{grow}}(\hat a) \le \varepsilon$, $r^*(\hat a) \le \varepsilon$ on the full implicit DAG $G^*$ with probability at least $1 - \delta$.
  \item \textbf{Pruning guarantee.} Any outside frontier node $v \notin F_t(a)$ with $\widehat D_t^{\mathrm{grow}}(v, T_t(a)) \le \varepsilon$ is not selected by Rule~2 as the active challenger at this checkpoint when $a$ is the candidate and the stopping test fails. Permanent screening for the same candidate is sound if this valid bound is retained under simultaneous coverage; this does not preclude expansion for other candidates.
\end{enumerate}
\end{theorem}

\begin{proof}
(a) For the ridge estimator $\widehat\theta_t = V_t^{-1}\sum_{s=1}^t \phi_{x_s} y_s$ with $y_s = \phi_{x_s}^\top \theta^* + \delta^*(x_s) + \eta_s$, decompose
\[
  \widehat\theta_t - \theta^*
  = -\lambda V_t^{-1}\theta^*
    + V_t^{-1}\sum_{s=1}^t \phi_{x_s}\eta_s
    + V_t^{-1}\sum_{s=1}^t \phi_{x_s}\delta^*(x_s).
\]
Applying the triangle inequality in $\|\cdot\|_{V_t}$: the first term has norm $\le \sqrt{\lambda} B_\theta$; the martingale noise term has norm $\le \sigma\sqrt{2\log(1/\delta) + \log(\det V_t/\lambda^d)}$ simultaneously for all $t \ge 1$ with probability $\ge 1 - \delta$ \citep{abbasi2011}; and letting $\Phi_t \in \mathbb{R}^{t \times d}$ stack $\phi_{x_1}^\top, \dots, \phi_{x_t}^\top$, because $\Phi_t^\top \Phi_t = V_t - \lambda I \preceq V_t$, the operator norm satisfies $\|V_t^{-1/2}\Phi_t^\top\|_{\mathrm{op}} = \sqrt{\lambda_{\max}(V_t^{-1/2}(V_t - \lambda I)V_t^{-1/2})} \le 1$, giving
\[
  \Bigl\|\sum_{s=1}^t \phi_{x_s}\delta^*(x_s)\Bigr\|_{V_t^{-1}}
  = \bigl\|V_t^{-1/2}\Phi_t^\top \delta_{1:t}\bigr\|_2
  \le \|V_t^{-1/2}\Phi_t^\top\|_{\mathrm{op}}\, \|\delta_{1:t}\|_2
  \le \bar\xi_{\max}\sqrt{t}.
\]
Combining with Theorem~\ref{thm:growing-cancellation}(a) and Theorem~\ref{thm:growing-conic-duality}(b) establishes anytime soundness. (b) follows immediately from Rule~2 selecting the active maximizer $v_t$ only while $\widehat R_t^{\mathrm{grow}}(b_t) > \varepsilon$. The randomized discovery lower bound, under a specified local oracle model, is proved in Theorem~\ref{thm:discovery-lower-bound}.
\end{proof}
Soundness determines whether a returned certificate is valid. It does not by itself bound the work needed to return one. The following result gives observation and discovery guarantees under its additional feature, gap, and structural assumptions. Its constructed-family separation concerns the stated access model, rather than every implicit search space.
\begin{theorem}[Non-asymptotic $|Z^*|$-independent observation cost and gap-dependent expansion pruning]
\label{thm:growing-finite-sample}
Let $\varepsilon\ge0$. Assume the fixed-dimension ($d$) realizable ($\bar\xi \equiv 0$) unit-noise ($\sigma = 1$) model with $\|\phi(z)\|_2 \le L_\phi$, query costs $0 < c_{\min} \le c_x \le c_{\max}$, and positive nondecreasing anytime-valid radius $\beta_t$ satisfying $\theta^* \in \Theta_t$ for all $t \ge 1$. Run \emph{Growing CD-Joint} (Algorithm~\ref{alg:growing-cd-joint}) with finite balance $\eta \in [0, \infty)$ and eager inside safeguard (Rule~1 ensures $y_t^{\mathrm{opt}} \in T_t(b_t)$ on every measurement step $t \in \mathcal{T}_{\mathrm{meas}}$).
\begin{enumerate}[label=(\alph*),leftmargin=1.8em]
  \item \textbf{$|Z^*|$-independent observation-cost bound.} For this cost bound take $\varepsilon>0$ and use the uncapped Rule~2 (or require that its expansion budget is never exhausted at a measurement checkpoint). Suppose that on every measurement step $t \in \mathcal{T}_{\mathrm{meas}}$ prior to termination $\tau$, the active outside anchor lies in the $\kappa_T$-scaled symmetric hull of materialized terminals: $\phi_{v_t}^{\mathrm{opt}} = \sum_{x \in T_t} \alpha_x \phi(x)$ with $\|\alpha\|_1 \le \kappa_T$ ($\kappa_T = 1$ whenever $v_t \in T_t$ or $\phi_{v_t}^{\mathrm{opt}} \in \operatorname{conv}(\phi(T_t))$). Then the cumulative observation cost satisfies
  \begin{equation}
    \sum_{t \in \mathcal{T}_{\mathrm{meas}}} c_{x_{t+1}}
    \le \frac{4(\kappa_T + 1)^2 (1 + \eta)^2\, c_{\max}(1 + L_\phi^2/\lambda)\beta_{\tau - 1}^2}{\varepsilon^2}
        \log\frac{\det V_\tau}{\lambda^d},
    \label{eq:growing-sample-bound}
  \end{equation}
  with \emph{no dependence on $|Z^*|$}. Setting $\kappa_T = 1$ and $\eta = 0$ recovers the exact finite-DAG constant $16$ of Theorem~\ref{thm:t4-finite-sample}~\eqref{eq:t4-bound}, while the $(1 + \eta)^2$ factor quantifies the observation-cost side of the Measure-vs-Expand Pareto frontier.
  \item \textbf{Permanent gap-dependent expansion pruning.} Let $a^* \in \mathcal{A}$ be an optimal root action with value $V^*(a^*) := \max_{y \in S^*(a^*)} \mu^*(y)$, and let $y^* \in T_t(a^*)$ be any materialized inside witness with suboptimality $\delta_{\mathrm{in}} := V^*(a^*) - \mu^*(y^*) \ge 0$. For any outside frontier node $v \notin F_t(a^*)$ with envelope gap $\Delta_{\mathrm{env}}(v) := V^*(a^*) - \sup_{\phi \in \widehat\Phi(v)} \phi^\top \theta^*$, whenever
  \begin{equation}
    2\beta_t\bigl\|\phi_v^{\mathrm{opt}} - \phi(y^*)\bigr\|_{V_t^{-1}} + s_{\mathrm{opt}}(v)
    \le \Delta_{\mathrm{env}}(v) - \delta_{\mathrm{in}} - \varepsilon,
    \label{eq:growing-prune-gap}
  \end{equation}
  we have $\widehat D_t^{\mathrm{grow}}(v, T_t(a^*)) \le \varepsilon$, so $v$ is not an active challenger for $a^*$ at an uncertified checkpoint satisfying this inequality (permanent pruning across subsequent confidence-set updates holds whenever the valid pruning record $\widehat D_{t_0}^{\mathrm{grow}}(v, T_{t_0}(a^*)) \le \varepsilon$ is retained under anytime coverage $\theta^* \in \bigcap_{s} \Theta_s$). In particular, if $s_{\mathrm{opt}}(v)\to0$ and $\beta_t\|\phi_v^{\mathrm{opt}}-\phi(y^*)\|_{V_t^{-1}}\to0$ along measurements, an outside subtree with $\Delta_{\mathrm{env}}(v)>\delta_{\mathrm{in}}+\varepsilon$ can be screened without expanding it, provided it is still unexpanded when the bound is attained.
\end{enumerate}
\end{theorem}

\begin{proof}
For (a), fix any measurement step $t \in \mathcal{T}_{\mathrm{meas}}$ prior to stopping. Because the algorithm did not certify $b_t$, $\widehat D_t^{\mathrm{grow}}(v_t, T_t(b_t)) = (g_t^{\mathrm{dual}})^\top m_t + w_{\mathrm{stat}}(v_t) + s_{\mathrm{opt}}(v_t) > \varepsilon$, where $g_t^{\mathrm{dual}} := \phi_{v_t}^{\mathrm{opt}} - \phi_{p_t^*}$ and $w_{\mathrm{stat}}(v_t) = \beta_t \|g_t^{\mathrm{dual}}\|_{V_t^{-1}}$. Since Rule~2 did not trigger on step $t$, $s_{\mathrm{opt}}(v_t) \le \eta\, w_{\mathrm{stat}}(v_t)$ (with $s_{\mathrm{opt}}(v_t) = 0$ if $v_t \in T_t$).
\begin{itemize}[leftmargin=1.6em]
  \item \emph{Case 1 (Unsafeguarded: $(g_t^{\mathrm{dual}})^\top m_t \le \varepsilon/2$, $g_t = g_t^{\mathrm{dual}}$):} Then $(1 + \eta) w_{\mathrm{stat}}(v_t) \ge w_{\mathrm{stat}}(v_t) + s_{\mathrm{opt}}(v_t) > \varepsilon - \varepsilon/2 = \varepsilon/2$, so $\|g_t\|_{V_t^{-1}} > \frac{\varepsilon}{2(1 + \eta)\beta_t}$.
  \item \emph{Case 2 (Safeguarded: $g_t = \phi_{v_t}^{\mathrm{opt}} - \phi(y_t^{\mathrm{opt}})$ with $y_t^{\mathrm{opt}} \in T_t(b_t)$):} By the optimistic node selection of $y_t^{\mathrm{opt}}$ (which is a terminal, so $s_{\mathrm{opt}}(y_t^{\mathrm{opt}}) = 0$), $\phi(y_t^{\mathrm{opt}})^\top m_t + \beta_t \|\phi(y_t^{\mathrm{opt}})\|_{V_t^{-1}} \ge \phi_{v_t}^{\mathrm{opt}\,\top} m_t + \beta_t \|\phi_{v_t}^{\mathrm{opt}}\|_{V_t^{-1}} + s_{\mathrm{opt}}(v_t)$. Rearranging and applying the reverse triangle inequality gives $g_t^\top m_t + s_{\mathrm{opt}}(v_t) \le \beta_t(\|\phi(y_t^{\mathrm{opt}})\|_{V_t^{-1}} - \|\phi_{v_t}^{\mathrm{opt}}\|_{V_t^{-1}}) \le \beta_t \|g_t\|_{V_t^{-1}}$. Since $\delta_{y_t^{\mathrm{opt}}} \in \Delta(T_t(b_t))$ is feasible in~\eqref{eq:growing-split-socp}, $\varepsilon < \widehat D_t^{\mathrm{grow}}(v_t, T_t(b_t)) \le g_t^\top m_t + \beta_t \|g_t\|_{V_t^{-1}} + s_{\mathrm{opt}}(v_t) \le 2\beta_t \|g_t\|_{V_t^{-1}}$, hence $\|g_t\|_{V_t^{-1}} > \frac{\varepsilon}{2\beta_t} \ge \frac{\varepsilon}{2(1 + \eta)\beta_t}$.
\end{itemize}
In both cases, $g_t = \phi_{v_t}^{\mathrm{opt}} - \phi_{q_t}$ for some $q_t \in \Delta(T_t)$ ($\|q_t\|_1 = 1$), so writing $\phi_{v_t}^{\mathrm{opt}} = \sum_{x \in T_t} \alpha_x \phi(x)$ with $\|\alpha\|_1 \le \kappa_T$ yields
\[
  \|g_t\|_{V_t^{-1}}^2
  = g_t^\top V_t^{-1}\!\sum_{x \in T_t} (\alpha_x - q_{t,x})\phi(x)
  \le (\kappa_T + 1)\max_{x \in T_t} \bigl|g_t^\top V_t^{-1}\phi(x)\bigr|.
\]
Choosing $x^* \in \argmax_{x \in T_t} |g_t^\top V_t^{-1}\phi(x)|$ and comparing with Rule~3's maximizer $x_{t+1} \in T_t$ gives
\[
\begin{aligned}
  \frac{\|g_t\|_{V_t^{-1}}^2\|\phi(x_{t+1})\|_{V_t^{-1}}^2}
       {c_{x_{t+1}}(1+\|\phi(x_{t+1})\|_{V_t^{-1}}^2)}
  &\ge \frac{(g_t^\top V_t^{-1}\phi(x_{t+1}))^2}
       {c_{x_{t+1}}(1+\|\phi(x_{t+1})\|_{V_t^{-1}}^2)}\\
  &\ge \frac{(g_t^\top V_t^{-1}\phi(x^*))^2}
       {c_{x^*}(1+\|\phi(x^*)\|_{V_t^{-1}}^2)}\\
  &\ge \frac{\|g_t\|_{V_t^{-1}}^4}
       {(\kappa_T+1)^2c_{\max}(1+L_\phi^2/\lambda)},
\end{aligned}
\]
where the first inequality is Cauchy--Schwarz in $V_t^{-1}$. Dividing by $\|g_t\|_{V_t^{-1}}^2 > 0$, substituting $\|g_t\|_{V_t^{-1}} > \frac{\varepsilon}{2(1 + \eta)\beta_t}$, and applying $\log(\det V_{t+1}/\det V_t) = \log(1 + \|\phi(x_{t+1})\|_{V_t^{-1}}^2) \ge \frac{\|\phi(x_{t+1})\|_{V_t^{-1}}^2}{1 + \|\phi(x_{t+1})\|_{V_t^{-1}}^2}$ gives
\[
  \log\frac{\det V_{t+1}}{\det V_t}
  > \frac{c_{x_{t+1}}\varepsilon^2}{4(\kappa_T + 1)^2 (1 + \eta)^2\, c_{\max}(1 + L_\phi^2/\lambda)\beta_{\tau - 1}^2}.
\]
Summing over $t \in \mathcal{T}_{\mathrm{meas}}$ and telescoping $\sum_{t \in \mathcal{T}_{\mathrm{meas}}} \log(\det V_{t+1}/\det V_t) = \log(\det V_\tau / \lambda^d)$ yields~\eqref{eq:growing-sample-bound}.

For (b), because $\phi_v^{\mathrm{opt}} \in \widehat\Phi(v)$ we have $\phi_v^{\mathrm{opt}\,\top}\theta^* \le V^*(a^*) - \Delta_{\mathrm{env}}(v)$ while $\phi(y^*)^\top\theta^* = V^*(a^*) - \delta_{\mathrm{in}}$. On the event $\theta^* \in \Theta_t$, Cauchy--Schwarz gives $(\phi_v^{\mathrm{opt}} - \phi(y^*))^\top (m_t - \theta^*) \le \beta_t \|\phi_v^{\mathrm{opt}} - \phi(y^*)\|_{V_t^{-1}}$, so evaluating~\eqref{eq:growing-split-socp} at the feasible singleton $\delta_{y^*} \in \Delta(T_t(a^*))$ yields
\begin{align*}
  &\widehat D_t^{\mathrm{grow}}(v,T_t(a^*))\\
  &\quad\le(\phi_v^{\mathrm{opt}}-\phi(y^*))^\top\theta^*
       +(\phi_v^{\mathrm{opt}}-\phi(y^*))^\top(m_t-\theta^*)\\
  &\qquad\quad{}+\beta_t\|\phi_v^{\mathrm{opt}}-\phi(y^*)\|_{V_t^{-1}}
       +s_{\mathrm{opt}}(v)\\
  &\quad\le2\beta_t\|\phi_v^{\mathrm{opt}}-\phi(y^*)\|_{V_t^{-1}}
       +s_{\mathrm{opt}}(v)
       -\bigl(\Delta_{\mathrm{env}}(v)-\delta_{\mathrm{in}}\bigr)\\
  &\quad\le\varepsilon
\end{align*}
whenever~\eqref{eq:growing-prune-gap} holds. Theorem~\ref{thm:growing-separation}(b) then excludes $v$ from the active outside challenges to $a^*$ at that checkpoint. Retaining a valid screening record preserves this conclusion for that candidate.
\end{proof}

\subsection{Balancing expansion and measurement costs}
\label{app:joint-cost-theory}

A fixed $\eta$ compares structural and statistical uncertainty without accounting for their different acquisition costs. Let $c_{\mathrm{exp}}$ and $c_{\mathrm{meas}}$ denote the costs of expansion and terminal measurement. To compare these actions, define a smooth remaining-difficulty potential over unresolved outside sinks $U_t:=\{v\in(T_t\setminus T_t(b_t))\cup(F_t\setminus F_t(b_t)):\widehat D_t^{\mathrm{grow}}(v,T_t(b_t))>\varepsilon\}$,
\begin{equation}
  \mathcal{L}_t(b_t)
  := \frac{1}{2}\sum_{v \in U_t} \bigl(\widehat D_t^{\mathrm{grow}}(v, T_t(b_t)) - \varepsilon\bigr)_+^2.
  \label{eq:joint-potential}
\end{equation}
Joint-Cost CD-Joint scores each action by its predicted first-order potential reduction per unit cost. Both scores use only revealed information; expansion does not receive free access to the children it may discover:
\begin{itemize}[leftmargin=1.6em]
  \item \textbf{Measurement action ($x \in T_t$, cost $c_{\mathrm{meas}}(x)$):} Using the exact closed-form one-step width reduction $\Delta w_{\mathrm{stat}}(v \mid x) := \beta_t\bigl(\|g_v\|_{V_t^{-1}} - \sqrt{(\|g_v\|_{V_t^{-1}}^2 - (g_v^\top V_t^{-1}\phi_x)^2/(\sigma^2 + \|\phi_x\|_{V_t^{-1}}^2))_+}\bigr)$, set
  \[
    \alpha_t^{\mathrm{meas}}(x)
    := \frac{1}{c_{\mathrm{meas}}(x)}\sum_{v \in U_t^{\mathrm{top}}} \bigl(\widehat D_t^{\mathrm{grow}}(v, T_t(b_t)) - \varepsilon\bigr)_+ \cdot \Delta w_{\mathrm{stat}}(v \mid x).
  \]
  \item \textbf{Expansion action ($v \in F_t \cap U_t$, cost $c_{\mathrm{exp}}(v)$):} Using \emph{only} $v$'s already-known remaining depth $r_v \ge 1$ and an online EMA $\hat\rho_t \in [0, 1]$ of fractional slack reductions observed on \emph{previously completed} expansions (with $\rho_{\mathrm{pred}}(v) = 1$ when $r_v = 1$, since depth-$1$ children are terminals with $s_{\mathrm{opt}} = 0$), set
  \[
    \alpha_t^{\mathrm{exp}}(v)
    := \frac{\bigl(\widehat D_t^{\mathrm{grow}}(v, T_t(b_t)) - \varepsilon\bigr)_+ \cdot \rho_{\mathrm{pred}}(v)\bigl(s_{\mathrm{opt}}(v) + \bar\xi(v)\bigr)}{c_{\mathrm{exp}}(v)}.
  \]
\end{itemize}
Whenever $\alpha_t^{\mathrm{exp}}(v_t) > \alpha_t^{\mathrm{meas}}(x^*)$ (with $x^* \in \argmax_{x \in T_t} \alpha_t^{\mathrm{meas}}(x)$), \emph{Joint-Cost CD-Joint} expands $v_t$; otherwise it measures $x^*$.

\begin{proposition}[Cost-normalized progress and its limitation]
\label{thm:joint-cost-complexity}
For the unit-noise stored precision update $V^+=V+\phi_x\phi_x^\top$, define $r_x=\|\phi_x\|_{V^{-1}}^2/(1+\|\phi_x\|_{V^{-1}}^2)$. At a fixed checkpoint, each contrast width decrease satisfies $\Delta w_{\rm stat}(v\mid x)\le w_{\rm stat}(v)r_x$. Thus
\[
 \alpha_t^{\rm meas}(x)\le \frac{r_x}{c_x}\sum_{v\in U_t^{\rm top}}d_v w_{\rm stat}(v),\qquad d_v=(\widehat D_t^{\rm grow}(v,T_t(b_t))-\varepsilon)_+.
\]
For a single active challenger with positive deficit, if measurement beats expansion and $\rho_{\rm pred}\ge\underline\rho>0$, then $s_{\rm opt}(v_t)\le c_{\rm e,max} w_{\rm stat}(v_t)/(\underline\rho c_{\rm m,min})$. This implication need not hold with multiple challengers.
\end{proposition}
\begin{proof}
The rank-one variance decrement of a contrast of norm $A$ is $\Delta\le A^2r_x$ by Cauchy--Schwarz. Since $A-\sqrt{A^2-\Delta}=\Delta/(A+\sqrt{A^2-\Delta})\le\Delta/A$, multiplying by the current radius proves the width bound; the zero-width case is immediate. Summation gives the aggregate inequality. In the singleton case, cancel the positive deficit in the measure--expand comparison and use $\Delta w\le w$. For multiple challengers, other contrasts can contribute the entire measurement score, so this cancellation cannot be applied to the active width.
\end{proof}
These scores provide a local acquisition surrogate. They need not decrease one global potential when the candidate root or frontier changes, and a predicted reduction in structural slack need not be realized. In particular, cosine alignment does not establish bounded symmetric-hull representability. The unguarded policy therefore has no claimed general instance-dependent total-cost bound.

Finite termination instead requires the explicit safeguard in Theorem~\ref{thm:observable-completeness}. The progress test uses the actual precision-matrix update. An acquisition score computed with a different variance scaling does not by itself certify information progress.

\subsection{Observable progress and completeness}
\label{app:growing-completeness-theory}
A useful acquisition score does not by itself guarantee completion. An override can replace an informative aggregate proposal with a zero-score tie winner when the active frontier contrast is orthogonal to available terminals; retaining a fraction of the aggregate score can also leave discovery permanently deferred. The unguarded joint-cost policy exhibits these two failure modes in the following constructions:
\begin{itemize}[leftmargin=1.6em]
  \item \textbf{Absorbing-loop construction:} On a $3$-leaf tree ($A$: terminal $z_0 = 0$; $B$: terminal $x = e_1$ and point-envelope frontier $v = 2 e_2$; $\lambda = \sigma = c_{\mathrm{meas}} = 1$, $c_{\mathrm{exp}} = 3$, $\delta = \tfrac{1}{4}$, $\varepsilon = (1 + \sqrt{\log 32})/8$, $\theta^* = 0$), the unguarded override repeatedly queries $z_0 = 0$ on a positive-probability event, leaving $V_t$ and $\widehat\theta_t$ invariant forever.
  \item \textbf{Gaussian retention-stall construction:} Retaining a fraction $\gamma \in (0, 1]$ of the aggregate score alone does \emph{not} guarantee termination: on a $4$-leaf tree ($A$: terminal $y = e_1$; $B$: terminal $z_0 = 0$ and point-envelope frontiers $u = \frac{3}{2}e_1$, $v = e_1 + 2e_2$; $\lambda = 16$, $\sigma = c_{\mathrm{meas}} = 1$, $c_{\mathrm{exp}} = 3$, $\theta^* = \theta_0 = e_1$, $B_\theta = 1$, $\delta = \tfrac{1}{4}$, $\varepsilon = \tfrac{1}{4}$), on an event of probability at least $\frac{3}{4} - 2e^{-2} > 0$, even $\gamma = 1$ score retention measures $y = e_1$ forever with vanishing determinant gain $\log(1 + \frac{1}{16 + n}) \to 0$ and never expands $u$ or $v$.
\end{itemize}

\begin{theorem}[Observable information-floor completeness and certified finite-precision reserve (exact and finite-precision forms)]
\label{thm:observable-completeness}
Consider a finite implicit search DAG $G^*$ with nonempty covered root supports and terminals having no outgoing edges and singleton envelopes $\widehat\Phi(z)=\{\phi(z)\}$. Assume $\varepsilon>0$, $\lambda>0$, bounded features $\|\phi_z\|_2\le L_\phi$, $0<c_{\min}\le c_{\max}<\infty$, and positive radii satisfying $\beta_t^2\le C\log(t+2)$ for a fixed finite $C$. Use zero-residual linear terminals ($\bar\xi=0$), complete local expansions, leaf costs $c_x\in[c_{\min},c_{\max}]$, the stored precision matrix $V_t = \lambda I_d + \sum_{s < t} \phi_{x_s}\phi_{x_s}^\top$, and stored-update information rate
\[
  J_t(x) := \frac{1}{c_x}\log\bigl(1 + \phi_x^\top V_t^{-1}\phi_x\bigr).
\]
At a checkpoint with no materialized terminal, expand a frontier until a terminal is available, unless a full-support certificate already permits stopping. At each remaining uncertified checkpoint, let $y_t \in \argmax_{y \in T_t} \phi_y^\top m_t$ be the empirical-best materialized terminal, choose a candidate root action $a_t$ with $y_t \in T_t(a_t)$, and cap every outside materialized terminal's upper bound by the empirical-leader singleton bound $\widetilde U_t(z) := \min\bigl(U_t(z),\, (\phi_z - \phi_{y_t})^\top m_t + \beta_t \|\phi_z - \phi_{y_t}\|_{V_t^{-1}}\bigr)$ (preserving exact soundness).
\begin{enumerate}[label=(\alph*),leftmargin=1.8em]
  \item \textbf{Exact observable information-floor completeness.} Fix any $\vartheta \in (0, 1]$ and define $\tau_t := \frac{\vartheta}{c_{\max}}\log\bigl(1 + \frac{\varepsilon^2}{4\beta_t^2}\bigr)$. Test the \emph{actual} post-override measurement proposal $x_{\mathrm{prop}}$ against $J_t(x_{\mathrm{prop}}) \ge \tau_t$; if it fails, fall back to $x_{\max} \in \argmax_{x \in T_t} J_t(x)$ if $J_t(x_{\max}) \ge \tau_t$; if every $x \in T_t$ satisfies $J_t(x) < \tau_t$, expand the active frontier challenger $v_t \in F_t$. Then: (i) whenever the active challenger $v_t$ is a materialized terminal ($v_t \in T_t$), $\max_{x \in T_t} J_t(x) > \tau_t$ holds \emph{deterministically}, so the forced-expansion fallback (when no query passes) can only trigger on a frontier node $v_t \in F_t$; (ii) every executed measurement increases $\log\det V_t$ by at least $c_{\min}\tau_t$, with zero $\chi = \min(1, \sigma^2)$ mismatch; and (iii) since $G^*$ is finite, feature norms and costs are bounded as stated, and $\beta_t^2\le C\log(t+2)$, every trajectory terminates in finite time with an $\varepsilon$-certificate, sound on simultaneous coverage (and $\delta$-safe when that event has probability at least $1-\delta$).
  \item \textbf{Certified finite-precision reserve without equality-refinement loops.} Define $a_* := \frac{3}{4}\varepsilon$, $b_t := \max(1, \beta_t)$, and the rational reserve floor $T_t := \frac{a_*^2}{c_{\max}(4 b_t^2 + a_*^2)}$. Compute validated rational enclosures of width $\le \varepsilon/8$ for all terminal means and singleton upper bounds and validated rational log enclosures of width $\le T_t/8$ for $J_t(x)$ (via range reduction $1 + \nu = 2^k y$ and monotone alternating-free series $\log u = 2\sum_{r \ge 0} t^{2r+1}/(2r+1)$). Accepting a terminal iff its validated lower rate satisfies $\underline J_t(x) \ge T_t / 2$ (else expanding the active frontier) preserves guaranteed active-terminal feasibility and finite termination using purely finite-precision rational arithmetic with zero unresolved-equality loops.
\end{enumerate}
\end{theorem}

\begin{proof}
For (a), suppose $a_t$ is uncertified and the active maximizer is a materialized outside terminal $z \in T_t \setminus T_t(a_t)$ with $\widetilde U_t(z) > \varepsilon$. By maximality of $y_t$, $(\phi_z - \phi_{y_t})^\top m_t \le 0$, so $\beta_t \|\phi_z - \phi_{y_t}\|_{V_t^{-1}} \ge \widetilde U_t(z) > \varepsilon$. By the triangle inequality, $\max\bigl(\|\phi_z\|_{V_t^{-1}},\, \|\phi_{y_t}\|_{V_t^{-1}}\bigr) > \frac{\varepsilon}{2\beta_t}$, whence $\max_{x \in T_t} J_t(x) > \frac{1}{c_{\max}}\log\bigl(1 + \frac{\varepsilon^2}{4\beta_t^2}\bigr) \ge \tau_t$. Thus if $\max_{x \in T_t} J_t(x) < \tau_t$, the active challenger $v_t$ cannot be a terminal and must belong to $F_t$. Because each expansion shrinks the finite set $V^* \setminus I_t$, only finitely many expansions can occur. Between expansions, if $N$ measurements occur with radius bounded by $\beta_t = O(\sqrt{\log t})$, telescoping $\sum \log(\det V_{s+1}/\det V_s) \le d\log(1 + N L_\phi^2 / (\lambda d))$ contradicts $\sum c_x J_s(x) = \Omega\bigl(N / \log(e N)\bigr)$, forcing finite termination.

For (b), an approximate leader $y$ selected from width-$\le \varepsilon/8$ mean intervals satisfies $m_z - m_y \le \varepsilon/8$. With singleton upper-bound excess $\le \varepsilon/8$, $\widetilde U_t^{\mathrm{hi}}(z) > \varepsilon$ implies $b_t \|\phi_z - \phi_y\|_{V_t^{-1}} > \varepsilon - \frac{\varepsilon}{8} - \frac{\varepsilon}{8} = \frac{3}{4}\varepsilon = a_*$, so $\max_{x \in \{z, y\}} \phi_x^\top V_t^{-1}\phi_x > \frac{a_*^2}{4 b_t^2}$. Using $\log(1 + u) \ge \frac{u}{1 + u}$ gives $\max_{x \in T_t} J_t(x) > T_t$; subtracting the rate-enclosure width $\le T_t/8$ ensures $\max_{x \in T_t} \underline J_t(x) > \frac{7}{8} T_t > \frac{1}{2} T_t$, guaranteeing an accepted query with exact determinant gain $\ge \frac{1}{2} c_{\min} T_t$ and eliminating all boundary-equality ties.
\end{proof}

\paragraph{Numerical implementation.} The experimental information-floor policy uses the wrapper of Theorem~\ref{thm:observable-completeness}(a) in double precision with $\vartheta=0.95$. The finite-precision reserve variant uses the $T_t/2$ acceptance threshold. A separate exact rational-arithmetic verifier evaluates the checkpoint conditions of part~(b).

\subsection{Discovery complexity and the limits of local access}
\label{app:discovery-complexity}

With local expansion and noisy terminal-measurement oracles, a policy pays to discover relevant outcomes, exclude unresolved alternatives, and reduce statistical uncertainty. These costs need not be comparable for decision certification and outcome identification. The theorem constructs a family with $O(1)$ decision-certification expansions but $\Omega(2^D)$ expected expansions for outcome identification.

\begin{theorem}[Randomized oracle-access $\Omega(2^D)$ vs.\ $O(1)$ discovery lower bound]
\label{thm:discovery-lower-bound}
Consider policies with measurable oracle queries, stopping and output events. Fix any depth $D \ge 3$, $N := 2^D$, tolerance $\varepsilon \in (0, 0.075)$, and error level $\delta \in (0, 1/4)$. Consider the family of $N + 1$ implicit search DAG instances $\{\mathcal{I}_0, \mathcal{I}_1, \dots, \mathcal{I}_N\}$ under local expansion + $\sigma$-Gaussian measurement oracle access:
\begin{itemize}[leftmargin=1.6em]
  \item Root actions $a_1, a_2$ share a canonical depth-$D$ full binary subtree $P_D$ of $N = 2^D$ hidden leaves whose internal nodes all present identical sound coarse envelope $[0, 1]$ until expanded.
  \item Action $a_1$ also reaches a known private terminal $z_{\mathrm{in}}$ with $\mu^*(z_{\mathrm{in}}) = 0.80$; action $a_2$ reaches a private terminal $z_{\mathrm{out}}$ with $\mu^*(z_{\mathrm{out}}) = 0.10$.
  \item In the base instance $\mathcal{I}_0$, every leaf $j \in P_D$ has $\mu^*(j) = 0.70$. In alternative $\mathcal{I}_j$ ($j \in \{1, \dots, N\}$), leaf $j$ has planted value $\mu^*(j) = 0.95$ while all other leaves in $P_D$ remain at $0.70$.
\end{itemize}
Then:
\begin{enumerate}[label=(\alph*),leftmargin=1.8em]
  \item \textbf{Exponential discovery lower bound for outcome identification.} Every $(\varepsilon, \delta)$-PAC randomized best-terminal algorithm $\pi$ (guaranteeing $\mathbb{P}_{\mathcal{I}}(\mu^*(\hat z) \ge \max_z \mu^*(z) - \varepsilon) \ge 1 - \delta$ on all $\mathcal{I} \in \{\mathcal{I}_0, \dots, \mathcal{I}_N\}$) must discover $\mathbb{E}_{\mathcal{I}_0}[N_{\mathrm{disc}}] \ge (1 - \delta)2^D - \delta$ leaves of $P_D$ and execute $\mathbb{E}_{\mathcal{I}_0}[N_{\mathrm{exp}}] \ge \frac{1}{2}\bigl((1 - \delta)2^D - \delta\bigr) = \Omega(2^D)$ node expansions on $\mathcal{I}_0$.
  \item \textbf{Constant-discovery root certification.} Root action $a_1$ has true regret $r^*(a_1) = 0$ on \emph{every} instance $\mathcal{I}_0, \dots, \mathcal{I}_N$. Because $P_D \subseteq S^*(a_1) \cap S^*(a_2)$ merges canonically at depth~$1$, a root-certification policy can cancel $P_D$ completely without expanding a node inside $P_D$, certifying $a_1$ in $O(1)$ expansions and $O(1+\sigma^2\log(1/\delta))$ expected observations at fixed reward gap using direct valid comparisons of the private terminals.
\end{enumerate}
\end{theorem}

\begin{proof}
For (a), fix any randomized $(\varepsilon, \delta)$-PAC outcome-identification policy $\pi$ and let $E_j$ be the event that $\pi$ expands the parent of leaf $j \in P_D$ (making leaf $j$ observable) prior to termination. Under $\mathcal{I}_0$, the unique $\varepsilon$-optimal terminal is $z_{\mathrm{in}}$ (since $0.80 - 0.70 = 0.10 > \varepsilon$), so $\sum_{j=1}^N \mathbb{P}_{\mathcal{I}_0}(\hat z = j) \le \mathbb{P}_{\mathcal{I}_0}(\hat z \neq z_{\mathrm{in}}) \le \delta$. Under $\mathcal{I}_j$, the unique $\varepsilon$-optimal terminal is leaf $j$ (since $0.95 - 0.80 = 0.15 > \varepsilon$), so $\mathbb{P}_{\mathcal{I}_j}(\hat z = j) \ge 1 - \delta$. Because $\mathcal{I}_0$ and $\mathcal{I}_j$ agree identically on all coarse node envelopes and all reward distributions outside leaf $j$, coupling $\pi$'s internal randomness and oracle noise streams yields identical transcripts on $E_j^c$, so $\mathbb{P}_{\mathcal{I}_j}(\hat z = j,\, E_j^c) = \mathbb{P}_{\mathcal{I}_0}(\hat z = j,\, E_j^c)$. Therefore
\[
  \mathbb{P}_{\mathcal{I}_j}(\hat z = j) - \mathbb{P}_{\mathcal{I}_0}(\hat z = j)
  = \mathbb{P}_{\mathcal{I}_j}(\hat z = j,\, E_j) - \mathbb{P}_{\mathcal{I}_0}(\hat z = j,\, E_j)
  \le \mathbb{P}_{\mathcal{I}_j}(E_j) = \mathbb{P}_{\mathcal{I}_0}(E_j),
\]
where $\mathbb{P}_{\mathcal{I}_j}(E_j) = \mathbb{P}_{\mathcal{I}_0}(E_j)$ holds because reaching $E_j$ depends only on oracle queries strictly before leaf $j$ is first exposed. Summing over $j = 1, \dots, N$ yields
\[
  \mathbb{E}_{\mathcal{I}_0}[N_{\mathrm{disc}}]
  \ge \sum_{j=1}^N \mathbb{P}_{\mathcal{I}_0}(E_j)
  \ge \sum_{j=1}^N \mathbb{P}_{\mathcal{I}_j}(\hat z = j) - \sum_{j=1}^N \mathbb{P}_{\mathcal{I}_0}(\hat z = j)
  \ge N(1 - \delta) - \delta.
\]
Since each internal expansion in the binary tree $P_D$ exposes at most $2$ leaves, $N_{\mathrm{exp}} \ge \frac{1}{2} N_{\mathrm{disc}}$, giving $\mathbb{E}_{\mathcal{I}_0}[N_{\mathrm{exp}}] \ge \frac{1}{2}((1 - \delta)2^D - \delta)$. For (b), in every $\mathcal{I}_j$ ($0 \le j \le N$), $S^*(a_1) = \{z_{\mathrm{in}}\} \cup P_D$ attains $\max_{z \in Z^*} \mu^*(z)$, so $r^*(a_1) = 0$; once $a_1$ and $a_2$ are expanded at depth~$1$, $P_D$'s root merges into $F_t(a_1) \cap F_t(a_2)$ and cancels by Theorem~\ref{thm:growing-cancellation}(a), leaving only the single outside terminal $z_{\mathrm{out}}$ ($\Delta = 0.70$) to separate from $z_{\mathrm{in}}$. For an explicit certificate, in attempt $j\ge1$ draw $n_j$ fresh independent observations from each private terminal, with $\alpha_j=\delta/2^j$ and $n_j=\max\{1,\lceil 4\sigma^2\log(2/\alpha_j)/0.3^2\rceil\}$. The observed difference $\widehat d_j$ (outside minus inside) has mean $-0.70$ and variance $2\sigma^2/n_j$. The two-sided Gaussian tail bound gives $|\widehat d_j+0.70|\le r_j=\sigma\sqrt{4\log(2/\alpha_j)/n_j}\le0.3$ except with probability $\alpha_j$. Return when $\widehat d_j+r_j\le\varepsilon$; on the coverage event this test succeeds, since $-0.70+2r_j<0$. The sum of error budgets is $\delta$, and the probability of reaching attempt $j+1$ is at most $\prod_{i\le j}\alpha_i$ by independence of fresh blocks. Summing the resulting geometric tail with $n_j=O(1+\sigma^2(\log(1/\delta)+j))$ yields the stated expected cost and almost-sure return. The comparison itself is valid for arbitrary fixed private means under the sound reachability contract.
\end{proof}

\paragraph{Decision correctness versus evidence.}
On this particular planted family, $a_1$ is optimal in every instance, so an algorithm told the entire promise could return it without querying the oracle. The stated positive cost is the cost of constructing a sound structural and statistical certificate from revealed evidence, not a lower bound on the cost of returning a correct action on the promised family. The best-terminal lower bound remains a uniform oracle-access lower bound.

\section{Decision-Local Statistical Certification}
\label{app:group-robust}

Decision geometry determines what must be bounded, but it does not by itself assign a probability of error. That probability depends on how the evidence is constructed. This section distinguishes posterior risk under a correctly specified model, simultaneous frequentist coverage under a stated observation law, and fresh bounded-observation validation of model-designed contrasts.

\subsection{Statistical validity regimes and practical scope}
\label{app:validity-regimes}
A posterior credible ellipsoid and the summed-tail certificate are valid under the correctly specified joint prior and observation law. A fixed-feature anytime confidence ellipsoid instead requires its stated noise and parameter assumptions. Simultaneous bounded-observation intervals require a bounded fixed-mean observation contract. DF-LCV-SE uses fresh validation blocks with predictable designs and does not require the working GP to be calibrated. Model-based empirical calibration on measured landscapes is not a frequentist guarantee. For implicit graphs, validity additionally requires sound reachability and frontier envelopes. Sections~\ref{app:acquisition-stopping-evaluation} and~\ref{app:reliability-evaluation} compare the regimes empirically.
\subsection{Bayesian posterior-risk validity and Gaussian contrast rank}
\label{app:posterior-calibration}

\paragraph{Bayesian guarantee.}
For observation history $\mathcal D_t$, including the query history,
define the exact conditional posterior risk and its best attainable value:
\begin{equation}
 q_t(a)=\Pr(r_\mu(a)>\varepsilon\mid\mathcal D_t),\qquad
 \rho_t=\min_{a\in\mathcal A}q_t(a).
 \label{eq:main-posterior-risk}
\end{equation}
Suppose the prior and observation model are correctly specified and let
$\mathcal F_t$ be the associated history filtration.
If a stopping rule returns $A_t$ only when
$q_t(A_t)\le\delta$, then
\begin{equation}
 \mathbb P(\tau<\infty,\ r_\theta(A_\tau)>\varepsilon)
 \le\delta\mathbb P(\tau<\infty).
 \label{eq:bay-posterior-risk}
\end{equation}
Indeed, for each $t$ the stopping event is $\mathcal F_t$-measurable,
so its contribution to the error probability equals
$\mathbb E[\mathbf1_{\{\tau=t\}}q_t(A_t)]$; summing proves the claim.
An exact posterior credible set of conditional mass at least $1-\delta$
together with $R_{C_t}(A_t)\le\varepsilon$ implies the same risk bound.
No union over times or actions is required for this prior-predictive
statement.  It is not a uniform fixed-parameter guarantee.

For a Gaussian posterior, one may project onto
$\operatorname{span}\{\phi_z-\phi_y:z,y\in Z\}$, since regret depends
only on these contrasts.  The square root of the
$\chi^2_{r,1-\delta}$ quantile is the radius for an exact credible
ellipsoid of posterior contrast rank $r$; singular directions are
handled by a square-root factorization.  Data-fitted plug-in kernels
are not automatically exact conditional posteriors.  The contrast-rank
argument also does not authorize replacing a frequentist confidence
radius by a lower-dimensional one without handling nuisance parameters.

\subsubsection{Monte Carlo evaluation of posterior decision risk}

Approximating posterior risk introduces a second source of uncertainty: Monte Carlo error. At check $t\ge1$ and action $a$, draw fresh conditionally independent posterior samples and form an upper Clopper--Pearson bound with auxiliary budget $\eta_{t,a}=\eta/[K\,t(t+1)]$. Stop only when this upper bound is at most $\delta_{\rm post}$, where $\delta_{\rm post}+\eta\le\delta$. A union bound controls all Monte Carlo underestimates by $\eta$; exact posterior validity supplies the remaining $\delta_{\rm post}$ contribution. The resulting guarantee is prior-predictive and assumes a correct model.

This schedule is implemented in the $410$ protein campaigns reported as Condition~E in Appendix~\ref{app:protein-credible}, with $\delta_{\rm post}=.04$, $\eta=.01$, and $4{,}096$ fresh posterior draws per check.
\subsection{Localized Bayesian risk and optimized mixture witnesses}
\label{app:summed-tail-theory}

A full credible ellipsoid controls all modeled contrast directions simultaneously. Decision-local posterior certification instead asks whether any excluded outcome can invalidate the candidate commitment. Under a correctly specified Gaussian posterior $\mu\mid\mathcal F_t\sim\mathcal N(m_t,\Sigma_t)$, the relevant event is $\max_{z\in O_a}\mu_z-\max_{y\in S(a)}\mu_y>\varepsilon$, where $O_a=Z\setminus S(a)$. Bounding its posterior probability directly can avoid paying for uncertainty unrelated to this decision. The summed-tail construction below upper-bounds that probability using one retained mixture for each outsider.

For each outsider $z \in O_a$ and any measurable retained mixture witness $p_z \in \Delta(S(a))$ with contrast $g_z := e_z - p_z$, posterior contrast mean $c_z := g_z^\top m_t$, and variance $v_z := g_z^\top \Sigma_t g_z \ge 0$, define the exact Gaussian exceedance tail (including the deterministic zero-variance branch)
\begin{equation}
  q_\varepsilon(c_z, v_z)
  := \begin{cases}
       \mathbf{1}\{c_z > \varepsilon\}, & v_z = 0, \\
       \Phi\!\left(-\dfrac{\varepsilon - c_z}{\sqrt{v_z}}\right), & v_z > 0,
     \end{cases}
  \qquad
  Q_t(a) := \sum_{z \in O_a} q_\varepsilon(c_z, v_z).
  \label{eq:summed-tail-def}
\end{equation}

\begin{theorem}[Summed-tail Bayesian validity, weak dominance, and homogeneous-QP witness classification]
\label{thm:summed-tail-qp}\label{prop:main-summed-tails}
Assume a correctly specified Gaussian prior and likelihood so that $\mu \mid \mathcal{F}_t \sim \mathcal{N}(m_t, \Sigma_t)$ along any adaptive stopping time $\tau$.
\begin{enumerate}[label=(\alph*),leftmargin=1.8em]
  \item \textbf{Exact Bayesian stopping validity without time-union charge.} For any $\mathcal{F}_t$-measurable action $a$ and witnesses $\{p_z\}_{z \in O_a}$, $\mathbb{P}(r(a) > \varepsilon \mid \mathcal{F}_t) \le \min(1, Q_t(a))$. Consequently, if a policy stops at the first finite $\mathcal{F}_t$-stopping time $\tau$ where $\min_a Q_\tau(a) \le \delta$ (returning $\hat a \in \argmin_a Q_\tau(a)$), then on the event $R := \{\tau < \infty\}$ of returning a certificate, the joint error event $E := \{R \text{ and } r(\hat a) > \varepsilon\}$ satisfies the censoring-aware Bayesian bound
  \begin{equation}
    \mathbb{P}(E) \;\le\; \delta\,\mathbb{P}(R)
    \qquad\bigl(\text{and }\mathbb{P}(r(\hat a) > \varepsilon \mid \tau < \infty) \le \delta\bigr),
    \label{eq:summed-tail-valid}
  \end{equation}
  without requiring a Bonferroni union bound over check times $t$. (On \emph{non-prior-drawn} measured landscapes,~\eqref{eq:summed-tail-valid} is a model-based stopping rule whose error rate must be assessed empirically.)
  \item \textbf{Weak dominance over equal-budget normal-quantile stopping.} If equal-budget witnesses satisfy $c_z + \Phi^{-1}(1 - \delta/|O_a|)\sqrt{v_z} \le \varepsilon$ for every $z \in O_a$, then $Q_t(a) \le \delta$. Strict improvement occurs whenever a few risky outsiders dominate while the remaining outsiders have negligible tails.
  \item \textbf{Complete witness classification via a homogeneous convex QP.} Fix an outsider $z \in O_a$ and retained pool $S = \{y_1, \dots, y_k\} \subseteq S(a)$ with margins $a_i := \varepsilon - m_{t,z} + m_{t,y_i}$ and contrast covariance $K_{ij} := \Sigma_{t,zz} - \Sigma_{t,z y_j} - \Sigma_{t,y_i z} + \Sigma_{t,y_i y_j} \succeq 0$:
  \begin{enumerate}[label=(\roman*),leftmargin=1.6em]
    \item A zero-tail witness exists if and only if the linear system $p \ge 0$, $\mathbf{1}^\top p = 1$, $K p = 0$, $a^\top p \ge 0$ is feasible (essential for singular zero-margin contrasts, e.g.\ $K = \bigl(\begin{smallmatrix}1&-1\\-1&1\end{smallmatrix}\bigr)$, $a = (1, -1)$).
    \item If (i) is infeasible and $\max_i a_i \le 0$, every mixture in $\Delta(S)$ has tail $\ge 1/2$, ruling out certification at $\delta < 1/2$.
    \item If $\max_i a_i > 0$, the homogeneous convex QP
    \begin{equation}
      v_* := \min\bigl\{y^\top K y : y \ge 0,\; a^\top y = 1\bigr\}
      \label{eq:homogeneous-qp}
    \end{equation}
    is feasible and attains its minimum (even for singular $K$). Any minimizer $y_*$ satisfies $\mathbf{1}^\top y_* > 0$ and defines $p_* := y_* / (\mathbf{1}^\top y_*) \in \Delta(S)$; if (i) is infeasible, then $v_* > 0$ and $p_*$ globally minimizes the Gaussian tail over $\Delta(S)$ with value $q_* = \Phi(-1/\sqrt{v_*})$.
  \end{enumerate}
\end{enumerate}
\end{theorem}

\begin{proof}
For (a), conditioning on $\mathcal{F}_t$ fixes $a$ and $\{p_z\}$, and $r(a) > \varepsilon \implies \exists z \in O_a : g_z^\top \mu > \varepsilon$, so a union bound over $z \in O_a$ yields $\mathbb{P}(r(a) > \varepsilon \mid \mathcal{F}_t) \le \sum_{z \in O_a} q_\varepsilon(c_z, v_z) = Q_t(a)$ (with no independence required across contrasts). Multiplying $\mathbb{P}(r(\hat a) > \varepsilon \mid \mathcal{F}_t) \le \delta$ by the $\mathcal{F}_t$-measurable indicator $\mathbf{1}\{\tau = t\}$, taking expectations, and summing over $t \ge 0$ yields $\mathbb{P}(E) = \sum_{t=0}^\infty \mathbb{E}[\mathbf{1}\{\tau = t\}\mathbb{P}(r(\hat a) > \varepsilon \mid \mathcal{F}_t)] \le \delta \sum_{t=0}^\infty \mathbb{P}(\tau = t) = \delta \mathbb{P}(R)$. Part (b) follows termwise since $c_z + \Phi^{-1}(1 - \delta/|O_a|)\sqrt{v_z} \le \varepsilon \implies q_\varepsilon(c_z, v_z) \le \delta/|O_a|$. For (c), $p^\top K p = 0 \iff K p = 0$ for $K \succeq 0$, proving (i) and (ii). For (iii), $a_i > 0$ yields feasible $e_i / a_i$; attainment follows because the polyhedral image $K^{1/2}\{y \ge 0 : a^\top y = 1\}$ is closed, so minimizing Euclidean norm attains its minimum. The bijection $y = p / (a^\top p) \leftrightarrow p = y / (\mathbf{1}^\top y)$ between positive-margin simplex weights and QP-feasible points satisfies $y^\top K y = (p^\top K p) / (a^\top p)^2$, so minimizing $y^\top K y$ maximizes the standardized margin $a^\top p / \sqrt{p^\top K p} = 1/\sqrt{v_*}$ and hence minimizes $\Phi(-a^\top p / \sqrt{p^\top K p})$.
\end{proof}

\paragraph{Acquisition matched to localized posterior risk.}
The tail-coupled acquisition variant uses the localized certificate to identify the candidate action and its riskiest outsider. It computes that outsider's QP-optimal mixture contrast, weights linearized cubic-deficit lookahead by outsider tail risk, and uses the effective active-challenger quantile $\beta_{\mathrm{loc}}=\Phi^{-1}(1-\delta/n_{\mathrm{eff}})$. The same $\gamma^*=0.75$ information-credit gate controls progress relative to the contrast acquisition score. This construction aligns acquisition with the stopping geometry; its performance is assessed against the other policies under the same certificate.
\subsection{Fixed-feature and Gaussian confidence sequences}
\label{app:fixed-feature-coverage}

\begin{equation}
 \beta_t=\sqrt\lambda B_\theta+\sigma\sqrt{2\log(1/\delta)+\log(\det V_t/\lambda^d)},\quad
 R_t^{(\xi)}(a)=[\max_{z\notin S(a)}D_t(z,S(a))+2\xi]_+.
 \label{eq:ay-radius}
\end{equation}

Here $V_t=\lambda I+\sum_{s\le t}\phi_{x_s}\phi_{x_s}^\top$, $\|\theta^*\|_2\le B_\theta$, and the predictable observations have conditionally $\sigma$-sub-Gaussian centered innovations. The self-normalized inequality of \citet{abbasi2011} gives simultaneous coverage of $\theta^*$ by the ridge ellipsoid with radius in~\eqref{eq:ay-radius}. In particular the radius is positive and nondecreasing, and for bounded features and fixed $d$ satisfies $\beta_t^2=O(\log(t+2))$; thus the radius meets the asymptotic condition in Theorem~\ref{thm:t4-finite-sample}. The $2\xi$ correction applies to a proper support and a uniform bound on terminal residuals. Accumulated estimation bias requires the additional correction in Section~\ref{app:bounded-residuals}.
\subsection{Bounded observations and nested confidence boxes}
\label{app:bounded-boxes}

When observations are bounded, simultaneous terminal intervals provide a model-independent route to certification. Intersecting successive intervals preserves earlier information and makes the induced regret bounds monotone. The first construction uses Hoeffding concentration; the subsequent empirical-Bernstein construction adapts to observed variability.

\begin{lemma}[Anytime validity and nesting of terminal boxes]
\label{lem:nested-interval-valid}
Under either the stated Hoeffding schedule or the predictable Empirical Bernstein confidence sequence, the simultaneous coverage event $\mathcal E=\{\forall t\ge 0,\ \mu\in\mathcal B_t\}$ holds with probability at least $1-\delta$. Moreover, on every nonfailed history (where $\mathcal B_t\ne\emptyset$), the endpoints satisfy $l_{t+1}(z)\ge l_t(z)$ and $u_{t+1}(z)\le u_t(z)$ for all $z\in Z$.
\end{lemma}

\begin{proof}[Proof of \cref{lem:nested-interval-valid} (Hoeffding Schedule)]
By Hoeffding's inequality and $\beta(n)=\sqrt{\ln(4Mn^2/\delta)/(2n)}$, for each fixed terminal $z$ and intrinsic count $n\ge 1$, $\Pr(\mu_z\notin I_{z,n})\le \delta/(2Mn^2)$. Union bounding across all $M$ terminals and all $n\ge 1$ gives total failure probability at most $\delta\pi^2/12<\delta$ simultaneously before any adaptive sampling or stopping decision; see \cref{app:variance-cs} for the companion Ville maximal-inequality proof under predictable Empirical Bernstein supermartingales. Running intersections are nested by construction.
\end{proof}

\subsubsection{Predictable empirical-Bernstein confidence sequences}
\label{app:variance-cs}
Following \citet[Proposition~2]{bettingmeans} (building on~\citealp{maurer2009empirical,howard}), for each terminal $z\in Z$ with $[0,1]$-bounded i.i.d.\ observations $(X_{z,i})_{i\ge 1}$ of mean $\mu_z$, define the predictable plug-in mean and variance estimators prior to observation $i\ge 1$:
\begin{equation}
\widehat\mu_{z,0}=\frac{1}{2},\qquad
\widehat\mu_{z,i-1}=\frac{1/2+\sum_{s=1}^{i-1}X_{z,s}}{i},\qquad
\widehat\sigma_{z,i-1}^2=\frac{1/4+\sum_{s=1}^{i-1}(X_{z,s}-\widehat\mu_{z,s-1})^2}{i},
\end{equation}
and predictable betting parameter
\begin{equation}
\lambda_{z,i}=\min\!\left\{\frac{3}{4},\,\sqrt{\frac{2\ln(2M/\delta)}{\widehat\sigma_{z,i-1}^2\,i\ln(i+1)}}\right\}\in(0,3/4],
\qquad
\psi_E(\lambda)=-\ln(1-\lambda)-\lambda.
\end{equation}
Here $0<\delta<2M$ (automatic for $\delta<1$), so that $\ln(2M/\delta)>0$ and $\lambda_{z,i}>0$.
By the exponential inequality for bounded martingale differences~\citep{howard,bettingmeans}, both
\begin{equation}
M_{z,n}^\pm(\mu_z)=\exp\!\left(\pm\sum_{i=1}^n\lambda_{z,i}(X_{z,i}-\mu_z)-\sum_{i=1}^n(X_{z,i}-\widehat\mu_{z,i-1})^2\psi_E(\lambda_{z,i})\right)
\end{equation}
are nonnegative test supermartingales with $M_{z,0}^\pm(\mu_z)=1$. Applying Ville's maximal inequality to $M_{z,n}^+(\mu_z)$ and $M_{z,n}^-(\mu_z)$ at threshold $2M/\delta$ and union bounding over the $2M$ processes yields simultaneous time-uniform coverage $\Pr(\forall z\in Z,\forall n\ge 1:\mu_z\in I_{z,n}^{\mathrm{EB}})\ge 1-\delta$, where
\begin{equation}
I_{z,n}^{\mathrm{EB}}=\left[\max\!\left(0,\,\frac{\sum_{i=1}^n\lambda_{z,i}X_{z,i}-W_{z,n}}{\Lambda_{z,n}}\right),\;
\min\!\left(1,\,\frac{\sum_{i=1}^n\lambda_{z,i}X_{z,i}+W_{z,n}}{\Lambda_{z,n}}\right)\right],
\end{equation}
with $\Lambda_{z,n}=\sum_{i=1}^n\lambda_{z,i}$ and $W_{z,n}=\ln(2M/\delta)+\sum_{i=1}^n(X_{z,i}-\widehat\mu_{z,i-1})^2\psi_E(\lambda_{z,i})$. Intersecting $I_{z,n}^{\mathrm{EB}}$ via~\eqref{eq:terminal-box} preserves all nesting invariants of \cref{lem:nested-interval-valid,thm:shared-regret} in $O(1)$ scalar updates per rollout while shrinking interval width at rate $\Theta_{M,\delta}(\sqrt{\ln n}/n)$ when empirical variance approaches zero.

\subsection{Bounded-residual robustness and safe intersections}
\label{app:bounded-residuals}

A structured model can remain useful even when it is only approximately correct. If its residual error is bounded by a justified envelope, the certificate can explicitly include that error. The following result separates the direct error in terminal values from its accumulated effect on parameter estimation; correcting only the final regret comparison would omit the latter.

\begin{proposition}[Valid misspecification-aware ellipsoid and safe intersection]
\label{thm:t3-misspec}
Suppose $Y_s=m_0+\phi_{x_s}^\top\theta^*+b_{x_s}+\eta_s$,
$\|\theta^*\|\le B_\theta$, $\|b\|_\infty\le\xi$,
and $\eta_s$ is conditionally $\sigma$-sub-Gaussian. Use predictable
inclusion indicators $\alpha_s\in\{0,1\}$, with at most
$N_{\max}(\xi)=\lceil\sigma^2/\xi^2\rceil$ included queries per
terminal if $\xi>0$. Set $T_{\rm eff}=\sum_s\alpha_s$ and
$V_t=\lambda I+\sum_s\alpha_s\phi_{x_s}\phi_{x_s}^\top$.
The RLS estimator based on included queries admits the time-uniform
radius
\begin{equation}
\beta_t^{(\xi)}=\sqrt\lambda B_\theta+
\sigma\sqrt{2\log(1/\delta)+\log(\det V_t/\lambda^d)}
+\xi\sqrt{T_{\rm eff}}.
\label{eq:t3-misspec-radius}
\end{equation}
Intersecting this model-based plausible value set with a
separately valid bounded terminal confidence box, using a
$\delta/2$ error split, preserves overall $\delta$ validity.
\end{proposition}
\begin{proof}
The RLS estimation error consists of ridge regularization, the
predictable sub-Gaussian innovation sum, and
$\sum_s\alpha_sb_{x_s}\phi_{x_s}$.
The first two terms obey the self-normalized bound. Writing
$A=[\phi_{x_s}]_{s:\alpha_s=1}$ and
$v=(b_{x_s})_{s:\alpha_s=1}$ yields
$AA^\top\preceq V_t$ and $\|v\|_2\le\xi\sqrt{T_{\rm eff}}$,
so $\|Av\|_{V_t^{-1}}\le\|v\|_2$.
This proves the radius; the budget cap prevents unlimited bias
inflation on repeated identical terminals. For the regret identity,
fix a proper support, an outside terminal $z$ and $\theta$.
Maximizing over $\|b\|_\infty\le\xi$ sets $b_z=+\xi$
and all inside $b_y=-\xi$, adding $2\xi$ to the inside--outside
contrast. Maximize over $z$ and $\theta$ and take the positive part
to obtain~\eqref{eq:ay-radius}. A union bound for the two
simultaneous coverage events establishes the safe intersection.
\end{proof}
\subsection{Model-independent validation of adaptive contrast proposals}
\label{app:df-localized-validation}

Localized posterior stopping can substantially reduce assay cost, but its model-based validity need not transfer to a measured landscape. The protein comparisons in Table~\ref{tab:app-measured-protein-stopping} contain settings where empirical error exceeds the nominal target. Independent-arm confidence sequences avoid reliance on the working model, but may require substantially more observations because they protect many terminal estimates simultaneously.

Localized contrast validation separates these roles. A correlated model proposes a candidate action, retained mixtures, validation allocations, and test families. Fresh bounded observations then evaluate the proposed decision. The single-attempt method, DF-LCV, and its multi-epoch survivor-elimination extension, DF-LCV-SE, use the model for design while deriving validity from the validation observations.

The results assume independent fresh observations $Y_{x,r}\in[0,1]$ with fixed unknown means and variances. These contracts should not be inferred from boundedness alone.

\paragraph{Allocating the validation measurements.}
For a proposed candidate, write
$g_z=e_z-\sum_{y\in S(a)}p_{z,y}e_y$ for its terminal-coordinate
contrasts. Pilot means $\tilde\mu$ predict which comparisons require the
most precision. When all predicted margins are positive, one planning
criterion chooses sampling fractions $w\in\Delta(Z)$, positive on the
active coordinates, to minimize
\[
 \max_{z\notin S(a)}
 \frac{\sum_{i:g_{z,i}\ne0}g_{z,i}^2/w_i}
 { (\varepsilon-g_z^\top\tilde\mu)^2}.
\]
The numerator approximates the contrast uncertainty at a fixed total
budget, while the denominator rewards predicted separation. This
criterion motivates localized allocation, but safety requires only
predictable design and valid fresh-data tests, not its exact solution.
The empirical design and its validation budgets are specified in Section~\ref{app:df-lcv-experiments}.

\begin{theorem}[Exact finite-sample distribution-free weighted-contrast bounds on {$[0, 1]$}]
\label{thm:df-lcv-bounds}
Fix an epoch $j$, a $\widetilde{\mathcal{F}}_j$-measurable contrast $g_z = e_z - \sum_{y \in S_j} p_{z,y} e_y$ ($p_z \in \Delta(S_j)$), positive integer counts $\{n_x\}$ on $\operatorname{supp}(g_z)$ (omit zero coefficients throughout), and fresh conditionally independent observations $\{Y_{x,r} \in [0, 1] : r = 1, \dots, n_x\}$ with $\mathbb{E}[Y_{x,r} \mid \widetilde{\mathcal{F}}_j] = \mu_x$. Write $\widehat d_z := \sum_x g_{z,x}\bar Y_x$, $v_z := \sum_x g_{z,x}^2 / n_x$, and per-observation weights $w_{x,r} := g_{z,x}/n_x$. For every $\alpha \in (0, 1)$, each of the following satisfies $\mathbb{P}(\text{reject } H_{0,z} \mid \widetilde{\mathcal{F}}_j) \le \alpha$ whenever $g_z^\top\mu \ge \varepsilon$:
\begin{enumerate}[label=(\alph*),leftmargin=1.8em]
  \item \textbf{Weighted Hoeffding:} Reject when $U_z^{\mathrm{Hoef}}(\alpha) := \widehat d_z + \sqrt{\frac{v_z}{2}\log\frac{1}{\alpha}} \le \varepsilon$.
  \item \textbf{Asymmetric predictable empirical Bernstein:} Order the $N = \sum_x n_x$ fresh draws deterministically as $t = 1, \dots, N$ with arm $x(t)$ and weight $w_t$. Let $\hat\mu_{t-1} \in [0, 1]$ be any predictable estimator of $\mu_{x(t)}$ (e.g.\ GP pilot mean blended with running within-block empirical mean of arm $x(t)$ strictly prior to step $t$), clipped to a predictable envelope so $b_t := 1 - \hat\mu_{t-1}$ (if $w_t > 0$) or $b_t := \hat\mu_{t-1}$ (if $w_t < 0$) satisfies $0\le b_t \le \bar b_{x(t)}$ deterministically. For any $\widetilde{\mathcal{F}}_j$-measurable mixture $\{(\pi_k, \eta_k)\}_{k=1}^G$ ($\pi_k>0$, $\sum_k \pi_k = 1$, $0<\eta_k<1/\max_x(|w_x|\bar b_x)$, with $1/0=+\infty$) and $\psi_E(u) := -\log(1 - u) - u$, reject when
  \begin{equation}
    U_z^{\mathrm{EB}}(\alpha)
    := \widehat d_z + \min_{k \in [G]} \frac{\log\frac{1}{\pi_k \alpha} + \sum_{t=1}^N \frac{\psi_E(\eta_k |w_t| b_t)}{b_t^2}\,(Y_t - \hat\mu_{t-1})^2}{\eta_k}
    \le \varepsilon.
    \label{eq:df-lcv-eb}
  \end{equation}
  At $b_t=0$ use the continuous coefficient limit $(\eta_k|w_t|)^2/2$ in~\eqref{eq:df-lcv-eb}; omit zero-weight observations.
  \item \textbf{Linear-tilt Bernoulli-MGF / dual-KL e-value:} For any $\widetilde{\mathcal{F}}_j$-measurable tilting mixture $\{(\pi_k, \eta_k)\}_{k=1}^G$ ($\eta_k > 0$, $\pi_k>0$, $\sum_k\pi_k=1$), define the concave null supremum $\Psi_z(\eta) := \sup_{\nu \in [0, 1]^M:\, g_z^\top\nu \ge \varepsilon} \sum_x n_x \log(1 - \nu_x + \nu_x e^{-\eta w_x})$ (whose exact $1$-D KKT dual $\nu_x^*(\tau) = \operatorname{clip}_{[0,1]}(-\frac{n_x}{\tau g_{z,x}} - \frac{1}{e^{-\eta w_x} - 1})$ yields a strictly outward-safe upper enclosure $\overline\Psi_z(\eta) \ge \Psi_z(\eta)$ at any $\tau>0$ by evaluating
  \[
  \sum_{x:g_{z,x}\ne0} n_x\log(1-\nu_x^*(\tau)+\nu_x^*(\tau)e^{-\eta w_x})+\tau\bigl(g_z^\top\nu^*(\tau)-\varepsilon\bigr).
  \]
  In finite precision, take an outward upper enclosure of this value; the dual evaluation at $\tau=0$ may instead be obtained directly by maximizing each coordinate, without the displayed division. An empty null has supremum $-\infty$ and is vacuous.) Then $E_z^{\mathrm{KL}} := \sum_{k=1}^G \pi_k \exp(-\eta_k \widehat d_z - \overline\Psi_z(\eta_k))$ satisfies $\mathbb{E}[E_z^{\mathrm{KL}} \mid \widetilde{\mathcal{F}}_j] \le 1$ under $H_{0,z}$, so rejecting when $E_z^{\mathrm{KL}} \ge 1/\alpha$ has error at most $\alpha$.
\end{enumerate}
\end{theorem}

\begin{proof}
For (a), each term $w_{x,r}(Y_{x,r} - \mu_x)$ lies in an interval of length $|w_{x,r}|$ and is thus $\frac{1}{4}w_{x,r}^2$-sub-Gaussian; summing variances over $r \in [n_x]$ yields $\frac{1}{4}v_z$, giving $\mathbb{P}(g_z^\top\mu \ge U_z^{\mathrm{Hoef}}(\alpha) \mid \widetilde{\mathcal{F}}_j) \le \alpha$ by Chernoff.
For (b), the function $h(u) = (\log(1+u) - u)/u^2 = -\int_0^1 \frac{s}{1+su}\,ds$ is strictly increasing on $(-1, \infty)$, so $\log(1 + \lambda\tilde v) \ge \lambda\tilde v - \psi_E(\lambda)\tilde v^2$ for all $\tilde v \ge -1$ and $\lambda \in [0, 1)$. Setting $v_t := \hat\mu_{t-1} - Y_t \ge -b_t$ when $w_t > 0$ and $v_t := Y_t - \hat\mu_{t-1} \ge -b_t$ when $w_t < 0$, for $b_t>0$, rescaling $\tilde v_t = v_t / b_t \ge -1$ with $\lambda_t = \eta_k |w_t| b_t \in [0, 1)$ gives $\exp(\eta_k |w_t| v_t - \frac{\psi_E(\lambda_t)}{b_t^2} v_t^2) \le 1 + \eta_k |w_t| v_t$. At $b_t=0$, the same inequality follows by continuity of the coefficient as $b_t\downarrow0$ (with $v_t\ge0$). Taking conditional expectation given $\mathcal{F}_{t-1}$ and applying $1 + x \le e^x$ to $\mathbb{E}[v_t \mid \mathcal{F}_{t-1}] = \operatorname{sgn}(w_t)(\hat\mu_{t-1} - \mu_{x(t)})$ yields $\mathbb{E}[\exp(\eta_k w_t(\mu_{x(t)} - Y_t) - \frac{\psi_E(\lambda_t)}{b_t^2}(Y_t - \hat\mu_{t-1})^2) \mid \mathcal{F}_{t-1}] \le 1$. By the tower property, $M_N(\eta_k)$ is a nonnegative supermartingale with $\mathbb{E}[M_N(\eta_k) \mid \widetilde{\mathcal{F}}_j] \le 1$; hence $\mathbb{E}[\sum_k \pi_k M_N(\eta_k) \mid \widetilde{\mathcal{F}}_j] \le 1$, and Markov's inequality yields $\mathbb{P}(g_z^\top\mu \ge U_z^{\mathrm{EB}}(\alpha) \mid \widetilde{\mathcal{F}}_j) \le \alpha$.
For (c), maximizing the Lagrangian obtained by adding $\tau(g_z^\top\nu-\varepsilon)$ to the null objective gives an upper bound by weak duality. Its coordinatewise concave maximizers are the clipped stationary points for $\tau>0$. Convexity of $y \mapsto e^{-\eta w_x y}$ on $[0, 1]$ gives $\mathbb{E}[e^{-\eta w_x Y_{x,r}} \mid \widetilde{\mathcal{F}}_j] \le 1 - \mu_x + \mu_x e^{-\eta w_x}$, so $\mathbb{E}[\exp(-\eta \widehat d_z - \sum_x n_x \log(1-\mu_x+\mu_x e^{-\eta w_x})) \mid \widetilde{\mathcal{F}}_j] \le 1$. Under $H_{0,z}$ ($g_z^\top\mu \ge \varepsilon$), the sum is at most $\Psi_z(\eta) \le \overline\Psi_z(\eta)$, yielding $\mathbb{E}[E_z^{\mathrm{KL}} \mid \widetilde{\mathcal{F}}_j] \le 1$ and $\mathbb{P}(E_z^{\mathrm{KL}} \ge 1/\alpha \mid \widetilde{\mathcal{F}}_j) \le \alpha$ by Markov.
\end{proof}

\begin{theorem}[Multi-Epoch Survivor-Elimination \textsc{DF-LCV-SE} safety with zero outsider multiplicity]
\label{thm:df-lcv-se-safety}
Let $\{\alpha_j\}_{j \ge 1}$ satisfy $\sum_{j=1}^\infty \alpha_j \le \delta$. At epoch $j \ge 1$, conditional on $\widetilde{\mathcal{F}}_j$ (pilot plus all prior validation blocks $1, \dots, j{-}1$, freely reused to update GP posteriors and empirical arm variances):
\begin{enumerate}[label=(\roman*),leftmargin=1.8em]
  \item Either retain $a_j = a_{j-1}$ with surviving uncertified outsiders $F_{j-1} \subseteq S(a_j)^c$, or switch to a new candidate action $a_j \neq a_{j-1}$ and \emph{reset} $F_{j-1} := S(a_j)^c$ (initializing $F_0 := S(a_1)^c$);
  \item Choose mixtures $p_{j,z} \in \Delta(S(a_j))$, counts $\{n_{j,x}\}$, and a predictable per-outsider test $T_{j,z} \in \{\mathrm{Hoeffding},\mathrm{EB},\mathrm{KL}\}$ for every $z \in F_{j-1}$, draw fresh independent validation observations, and eliminate every outsider passing at level $\alpha_j$: $F_j := \{z \in F_{j-1} : T_{j,z} \text{ does not reject } H_{0,z}\}$;
  \item Stop and certify $a_j$ iff $F_j = \emptyset$.
\end{enumerate}
Then for every fixed $\mu \in [0, 1]^M$ and arbitrary GP misspecification, $\mathbb{P}(\text{ever certify an }\varepsilon\text{-incorrect action}) \le \sum_{j \ge 1}\alpha_j \le \delta$, with \emph{no} Bonferroni division by $|S(a)^c|$ and \emph{no} mixture penalty for predictable per-outsider test selection.
\end{theorem}

\begin{proof}
Suppose the algorithm certifies an $\varepsilon$-incorrect action $a$ at epoch $J$, and let $j_0 \le J$ be the most recent epoch at which $a$ was initialized (so $a_j = a$ for $j \in \{j_0, \dots, J\}$ and $F_{j_0-1} = S(a)^c$). Because $a$ is $\varepsilon$-incorrect, its deterministic least-index offending outsider $z_*(a) \in S(a)^c$ satisfies $g_{j, z_*(a)}^\top\mu \ge \mu_{z_*(a)} - \max_{y \in S(a)}\mu_y > \varepsilon$ for every $j \in \{j_0, \dots, J\}$. Since $z_*(a) \in F_{j_0-1}$ and $F_J = \emptyset$, there exists a first index $j_* \in \{j_0, \dots, J\}$ such that the event $R_{j_*} := \{a_{j_*} \text{ is wrong},\; z_*(a_{j_*}) \in F_{j_*-1},\; T_{j_*, z_*(a_{j_*})} \text{ rejects}\}$ occurs. Conditioning on $\widetilde{\mathcal{F}}_j$, both $\mathbf{1}_{\{a_j \text{ wrong},\, z_*(a_j) \in F_{j-1}\}}$ and the single test $(p_{j, z_*}, n_j, T_{j, z_*})$ are deterministic; hence by Theorem~\ref{thm:df-lcv-bounds}, $\mathbb{P}(R_j \mid \widetilde{\mathcal{F}}_j) \le \alpha_j$. Taking expectations and summing over $j \ge 1$ gives $\mathbb{P}(\text{wrong certification}) \le \mathbb{P}(\bigcup_{j \ge 1} R_j) \le \sum_{j \ge 1} \alpha_j \le \delta$.
\end{proof}

Theorem~\ref{thm:main-df-lcv} follows from the same offending-outsider argument, since it assumes conditional level-$\alpha_j$ validity of each selected test. The argument does not assert simultaneous coverage of all individual contrast endpoints.

\clearpage
\phantomsection
\addcontentsline{stoc}{part}{Part II --- Experimental Evaluation}
\noindent{\Large\bfseries Part II --- Experimental Evaluation}\par\medskip
\section{Experimental Protocols and Evaluation Methodology}
\label{app:group-protocols}

The experimental design separates the effects of acquisition, stopping, and structural discovery. Comparisons specify the acquisition policy, stopping rule, observation model, experimental unit, and budget. When acquisition and stopping vary jointly, their individual effects are assessed using matched-policy or matched-trajectory controls.

\paragraph{Matched comparisons.}
For acquisition comparisons, policies use the same uncertainty model and stopping rule. Paired intrinsic observation tapes return the same observation on the $n$-th request to a given terminal, but different adaptive policies can query different terminals and therefore follow different trajectories. When isolating stopping on identical evidence, we explicitly freeze the acquisition trajectory and apply several certificate monitors to the same observations. Acquisition--stopping factorials instead compare complete policy pairs and may follow different adaptive trajectories; their protocols state which components are held fixed. The model assumptions in Section~\ref{app:group-robust}, rather than the pairing mechanism, determine the validity of each certificate.

\paragraph{Method families.}
Outcome-directed acquisition, including Gaussian-process upper-confidence bounds~\citep{srinivas2012gpucb}, Thompson sampling~\citep{chowdhury2017kernelized}, expected improvement~\citep{jones1998ego}, and correlated knowledge gradient~\citep{frazier2009kg}, seeks informative or promising terminal outcomes. Root-aware interval policies use the retained and excluded terminal sets to guide sampling. Contrast-directed policies additionally use joint uncertainty and retained mixture witnesses. These acquisition families can be paired with different stopping rules: a working-posterior ellipsoid or localized posterior risk, an anytime-valid confidence set under its stated observation model, or fresh bounded-observation contrast validation. The method name alone therefore does not identify its statistical guarantee; every comparison states the acquisition--stopping pair.

\subsection{Evaluation metrics, censoring, and application protocols}
\label{sec:real-world-appendix}\label{app:realworld-expanded}

\paragraph{Cost and completion.}
The primary matched-model comparisons report restricted mean evaluations, $\mathbb E[\min\{\tau,B\}]$, with every unfinished run charged the evaluation cap $B$. Other cohorts report capped medians or explicitly conditional medians among completed trials, as indicated in their tables. A capped median summarizes $\min\{\tau,B\}$ over the full cohort; it is not a conditional-on-completion median. A star marks cohorts containing unfinished runs. Completion rates are reported separately so that a low cost cannot be mistaken for successful certification when many trials remain censored.

\paragraph{Reliability and uncertainty.}
Decision errors concern the regret of the returned commitment, while posterior or confidence-set coverage concerns the uncertainty set itself. These quantities need not coincide. Bootstrap intervals and Clopper--Pearson bounds use the cohorts and denominators stated in the corresponding captions. Zero observed errors supports an empirical reliability assessment but does not establish a coverage theorem. In particular, a nominal GP-box calculation on measured landscapes is a model-based diagnostic, not a verified frequentist certificate.

\paragraph{Application estimands.}
Protein evaluations are retrospective simulated assays of published measured landscapes. Cached workflow experiments certify mean stored scores over their designated task pools and account for stored per-evaluation inference costs. Separate uncached experiments measure actual fresh executions and token use. The eight uncached workflow runs report recommendations at their budget cap, rather than completed certificates. These distinctions are maintained in the application-specific protocols and result tables.

\paragraph{Cohorts and reproducibility.}
The application and Bayesian-optimization experiments comprise $5{,}064$ runs: $1{,}596$ primary GB1 and WorFBench runs; $2{,}880$ factorial, noise-model, TmTrpB, and overlap-sweep runs; eight uncached \texttt{Qwen3-0.6B} runs; and $580$ GB1 Bayesian-optimization runs. No incorrect certificate was observed in this suite, with $\delta=0.05$ where applicable. Some comparisons use overlapping cohorts; their run counts are reported separately and are not pooled as independent replications.

For the matched Gaussian study, acquisition definitions, pilot/test separation, and generator settings are given in Section~\ref{app:matched-model-acquisition}. Independent-observation baselines and the sampler--certificate factorial are specified in Section~\ref{sec:external-baselines-experiments}. Sections~\ref{app:group-proteins} and~\ref{app:group-workflows} describe the application datasets, and Section~\ref{app:group-compute} describes numerical validation and computational scaling.

\section{Controlled Experiments on Decision Geometry and Acquisition}
\label{app:group-results}\label{app:correlated-expanded}
\subsection{Structural benefits of overlapping reachability}
\label{app:overlap-expanded}

\subsubsection{Support overlap under a fixed sampling policy}
\label{sec:exact-regret-experiments}
\label{sec:future-ablation}

This comparison isolates the certificate: exact-regret and marginal stopping monitor the same passive TA-UCT trajectories. The design varies support size $M\in\{64,256,1024\}$, the number of actions $K=M/8$, overlap $\rho\in[0,1]$, and deterministic versus Bernoulli rewards. It includes $432$ common-trace runs capped at $50{,}000$ rollouts and $1{,}536$ cold wall-clock runs capped at one second (Table~\ref{tab:exact-regret-overlap}).

With disjoint supports, the two rules stop at exactly the same time. As overlap increases, marginal bounds continue to resolve uncertainty about high-valued shared terminals, whereas the joint certificate can rely on the remaining outside-support comparisons. The corresponding reductions in rollouts also decrease cold runtime in the high-overlap cases. Because acquisition is fixed here, these gains are attributable to the certificate rather than to a different exploration trajectory.

\begin{table}[!t]
\caption{\textbf{Passive TA-UCT exact regret versus marginal certification across support overlap $\rho$ ($432$ common traces and $1{,}536$ cold runs, $1.0\text{ s}$ cap, $g=0.42$; cold times in ms).}}
\label{tab:exact-regret-overlap}
\uniformaligntable{0.92}{%
\begin{tabular}{@{}lrrrrrr@{}}
\toprule
& & & \multicolumn{2}{c}{\textbf{Deterministic}} & \multicolumn{2}{c}{\textbf{Bernoulli}} \\
\cmidrule(lr){4-5} \cmidrule(lr){6-7}
\textbf{Regime / Size} & \textbf{$\rho$} & \textbf{Cert.\ $@\,20\text{k}$} & \textbf{$\tau_{\mathrm{ex}}/\tau_{\mathrm{cv}}$} & \textbf{Conv./Ex.\ ms} & \textbf{$\tau_{\mathrm{ex}}/\tau_{\mathrm{cv}}$} & \textbf{Conv./Ex.\ ms} \\
\midrule
Disjoint ($M{=}64$)   & $0.00$ & $1.00 / 1.00$ & $1.000$ & $76.5 / 70.8$   & $1.000$ & $120.1 / 103.2$ \\
Disjoint ($M{=}256$)  & $0.00$ & $0.96 / 0.96$ & $1.000$ & $167.5 / 183.9$ & $1.000$ & $387.3 / 355.5$ \\
Disjoint ($M{=}1024$) & $0.00$ & $0.50 / 0.50$ & $1.000$ & $561.6 / 550.2$ & $1.000$ & $1000 / 1000$   \\
\midrule
Partial ($M{=}64$)    & $0.50$ & $1.00 / 1.00$ & $0.433$ & $141.8 / \mathbf{56.2}$  & $0.369$ & $161.9 / \mathbf{66.1}$  \\
Partial ($M{=}64$)    & $0.88$ & $1.00 / 0.00$ & $0.026$ & $566.7 / \mathbf{13.1}$  & $0.014$ & $1000 / \mathbf{14.0}$   \\
Partial ($M{=}256$)   & $0.25$ & $0.50 / 0.50$ & $1.000$ & $589.9 / \mathbf{464.5}$ & $1.000$ & $1000 / 1000$            \\
Partial ($M{=}256$)   & $0.50$ & $1.00 / 0.50$ & $0.581$ & $402.9 / \mathbf{243.8}$ & $0.465$ & $574.7 / \mathbf{330.9}$ \\
Partial ($M{=}256$)   & $0.75$ & $1.00 / 0.00$ & $0.147$ & $834.7 / \mathbf{121.5}$ & $0.107$ & $1000 / \mathbf{182.5}$  \\
Partial ($M{=}256$)   & $0.88$ & $1.00 / 0.00$ & $0.049$ & $1000 / \mathbf{77.7}$   & $0.054$ & $1000 / \mathbf{114.9}$  \\
Partial ($M{=}1024$)  & $0.88$ & $0.75 / 0.00$ & $0.209$ & $1000 / \mathbf{559.7}$  & $0.247$ & $1000 / 1000$            \\
\midrule
Identical ($64\text{--}1024$) & $1.00$ & $1.00 / 0.00$ & $\mathbf{0.000}$ & $1000 / \mathbf{3.1}$ & $\mathbf{0.000}$ & $1000 / \mathbf{3.1}$ \\
\bottomrule
\end{tabular}%
}
\end{table}
\subsection{Containment controls on natural and routing DAGs}

Shared-support cancellation does not require one action's support to contain another's. To test this distinction, the natural-DAG control stratifies SameGame and routing instances by the presence of inclusions $S(b)\subseteq S(a)$. The study contains $58$ DAGs, $812$ counterbalanced timed runs, and $133$ isolated memory runs under empirical-Bernstein boxes, with a $1.8$-second and $60{,}000$-step cap. No false certificate was observed (Table~\ref{tab:app-zero-containment-inside}). The C++17 playout engine was checked against exact dynamic-programming expectations.

The four cohorts retain different structural regimes. The standard depth-four $15\times15$ endgames contain $13$ boards with support containment and seven without it ($\varepsilon=0.04$). The mid-game cohort contains $20$ boards with approximately $62$ remaining tiles, of which $19$ have no containment ($\varepsilon=0.025$; median $277$ and maximum $736$ vertices; $87.6\%$ leaf transpositions). All six dense $6\times6$ depth-four boards have no containment ($\varepsilon=0.05$; median $517$ and maximum $1{,}099$ vertices). Finally, twelve five-layer stochastic routing DAGs have widths $32$ or $96$, respectively $313$ or $889$ vertices, no containments, and $95.0\%$ transpositions ($\varepsilon=0.06$).

This stratification distinguishes a certificate obtained from a trivial support inclusion from one that uses partial overlap and measured evidence. It also tests whether the preferred witness-allocation rule transfers beyond the synthetic diagnostic families.

\begin{table}[!t]
\caption{\textbf{Containment-stratified SameGame and $5$-layer multi-hop routing DAGs ($812$ timed + $133$ memory runs, $1.8\text{ s}$ cap, Empirical Bernstein; times in ms, $^\dagger$mean ms shown on $>50\%$ capped mid-game).}}
\label{tab:app-zero-containment-inside}\label{tab:external-baselines-natural}
\uniformaligntable{0.92}{%
\begin{tabular}{@{}lrrrrr@{}}
\toprule
\textbf{Stratum (Boards, $|V|_{\max}$)} & \textbf{TA-UCT Ex.} & \textbf{LUCB-micro} & \textbf{UGapE-DAG} & \textbf{Exact LUCB} & \textbf{RAM (KiB)} \\
\midrule
SG $15{\times}15$ End ($13$, w/ cont., $33$)  & $0.29\ (100\%)$ & $19.6\ (100\%)$ & $18.0\ (100\%)$ & $\mathbf{0.26}\ (\mathbf{100\%})$ & $15.2$ \\
SG $15{\times}15$ End ($7$, $0$-cont., $68$)  & $168.5\ (100\%)$& $125.3\ (100\%)$& $96.8\ (100\%)$ & $\mathbf{64.1}\ (\mathbf{100\%})$ & $32.7$ \\
SG $15{\times}15$ Mid ($1$, w/ cont., $48$)   & $0.56\ (100\%)$ & $363.1\ (100\%)$& $213.9\ (100\%)$& $\mathbf{0.52}\ (\mathbf{100\%})$ & $39.5$ \\
SG $15{\times}15$ Mid ($19$, $0$-cont., $736$)& $1748^\dagger\ (5\%)$ & $1520^\dagger\ (21\%)$ & $1461^\dagger\ (34\%)$ & $\mathbf{1383}^\dagger\ (\mathbf{37\%})$ & $230.1$ \\
Random $6{\times}6\ d{=}4$ ($6$, $0$-c., $1099$)& $1446\ (0\%)$   & $431.8\ (100\%)$& $383.2\ (100\%)$& $\mathbf{202.9}\ (\mathbf{100\%})$& $333.4$ \\
Routing $W{=}32,d{=}5$ ($6$, $0$-c., $313$)   & $1279\ (0\%)$   & $177.2\ (100\%)$& $151.9\ (100\%)$& $\mathbf{87.6}\ (\mathbf{100\%})$ & $267.1$ \\
Routing $W{=}96,d{=}5$ ($6$, $0$-c., $889$)   & $1331\ (0\%)$   & $545.0\ (100\%)$& $517.9\ (100\%)$& $\mathbf{245.8}\ (\mathbf{100\%})$& $745.2$ \\
\bottomrule
\end{tabular}%
}
\end{table}

\subsubsection{Independent effects of overlap and correlation}

The factorial design varies overlap and covariance correlation independently, with an additional mismatch factor. This avoids attributing a correlation benefit to transposition sharing. At zero correlation, the covariance is diagonal and the correlated and diagonal interval policies coincide; as correlation increases, their difference measures the effect of shared statistical information. Comparisons against bounded-observation confidence methods change the inference model as well as the policy, whereas the final correlated comparison isolates acquisition under the same model (Table~\ref{tab:app-phase-controls}).

\begin{table}[!htbp]
\caption{\textbf{Deconfounded $4\times4\times3$ full-rank ($M=64, K=8$) overlap $\times$ correlation $\times$ mismatch factorial ($16$ paired seeds/cell, $\varepsilon=.025, \delta=.05$, cap $12{,}000$).} At $\rho=0$, $K(0)=\tau_0^2 I_{64}$ is strictly diagonal and \textsc{Corr-GP OS} equals \textsc{Diag-GP OS} identically. Top block reports marginal medians by mismatch $\xi$; bottom block reports selected $(\omega,\rho)$ slices at $\xi=0$.}
\label{tab:app-phase-controls}
\uniformaligntable{0.92}{%
\begin{tabular}{@{}lrrrrrr@{}}
\toprule
\textbf{Slice ($n$ runs/method)} & \textbf{Indep.\ OS} & \textbf{Diag-GP OS} & \textbf{Corr-GP UCB} & \textbf{Corr-GP OS} & \textbf{Corr-GP CD} & \textbf{Smart Hybrid} \\
\midrule
All $(\omega,\rho)$, $\xi=.000$ ($256$) & $6{,}232$ ($100\%$) & $1{,}650$ ($95.7\%$) & $2{,}610$ ($100\%$) & $1{,}485$ ($96.9\%$) & $\mathbf{1{,}380}$ ($100\%$) & $1{,}410$ ($100\%$) \\
All $(\omega,\rho)$, $\xi=.015$ ($256$) & $6{,}979$ ($100\%$) & $2{,}055$ ($91.8\%$) & $3{,}240$ ($100\%$) & $1{,}995$ ($87.9\%$) & $\mathbf{1{,}770}$ ($100\%$) & $7{,}561$ ($100\%$) \\
All $(\omega,\rho)$, $\xi=.045$ ($256$) & $6{,}516$ ($99.6\%$) & $2{,}370$ ($84.0\%$) & $2{,}820$ ($100\%$) & $2{,}370$ ($77.0\%$) & $\mathbf{1{,}755}$ ($100\%$) & $7{,}104$ ($99.2\%$) \\
\midrule
$\xi=0$, $\omega=.00, \rho=.0$ (diag.\ $K$) & $7{,}715$ & $2{,}505$ & $3{,}735$ & $2{,}505$ & $\mathbf{1{,}950}$ & $2{,}130$ \\
$\xi=0$, $\omega=.00, \rho=.9$ (corr.\ only) & $6{,}165$ & $2{,}970$ & $1{,}995$ & $2{,}100$ & $\mathbf{1{,}275}$ & $1{,}290$ \\
$\xi=0$, $\omega=.75, \rho=.0$ (overlap only) & $6{,}599$ & $1{,}448$ & $3{,}330$ & $1{,}448$ & $\mathbf{1{,}373}$ & $1{,}403$ \\
$\xi=0$, $\omega=.75, \rho=.9$ (both) & $5{,}817$ & $1{,}193$ & $2{,}280$ & $1{,}050$ & $\mathbf{1{,}005}$ & $1{,}035$ \\
\bottomrule
\end{tabular}%
}
\end{table}

\subsubsection{Structured pure-exploration baselines and $2\times 2$ controls}
\label{sec:external-baselines-experiments}

A sampler--certificate factorial isolates the effect of replacing marginal stopping with joint stopping for a fixed root-aware sampler, independently of the comparison with acquisition policies designed for exact regret.

To separate stopping-rule improvements from active sampling improvements, we evaluate \emph{Exact-Regret-DAG-LUCB} against three structured pure-exploration baselines under matched $(\varepsilon,\delta=0.05)$, identical terminal reward tapes, and identical nested confidence boxes ($936$ counterbalanced timed runs and $117$ isolated memory runs, $0$ false certificates):
\begin{enumerate}[leftmargin=18pt, itemsep=2pt]
\item \textbf{\emph{LUCB-micro}}~\citep{huang}: Identifies the empirical macro-action leader $B_t=\arg\max_{a\in\mathcal A}\max_{z\in S(a)}\hat\mu_t(z)$ and optimistic marginal challenger $C_t=\arg\max_{b\ne B_t}U_t(b)$, querying the wider optimistic micro-terminal between $\arg\max_{z\in S(B_t)}u_t(z)$ and $\arg\max_{z\in S(C_t)}u_t(z)$.
\item \textbf{\emph{UGapE-DAG}}~\citep{gabillon2012best,kaufmann}: Specializes root best-action UGapE to transposition-pooled DAGs (alongside a tree-unrolled control \emph{UGapE-Tree}), selecting $B_t=\arg\min_{a\in\mathcal A}(\max_{b\ne a}U_t(b)-L_t(a))$, challenger $C_t=\arg\max_{b\ne B_t}U_t(b)$, and descending optimistically from the wider of $\{B_t,C_t\}$.
\item \textbf{\emph{VarDE-Exact}} (variance-decrement witness allocation inspired by~\citealp{luong2026varde}): Replaces raw interval width when choosing between leader and challenger witnesses with the expected one-step confidence-width decrement score $\sqrt{\hat\sigma_{z,t}^2/(n_z(t)(n_z(t)+1))}$, evaluated under both marginal witnesses (\emph{VarDE-Marg}) and exact shared-support witnesses (\emph{VarDE-Exact}).
\end{enumerate}
In a $2\times 2$ (sampler $\times$ certificate) factorial, both \emph{LUCB-micro} and \emph{UGapE-DAG} are run under their native marginal stopping rule ($\Delta_t\le\varepsilon$) and under our exact shared-support stopping rule ($\min_a\mathcal R_t(a)\le\varepsilon$). \cref{tab:app-external-baselines} reports the full breakdown across $M\in\{64,256\}$, $\rho\in[0,0.88]$, Hoeffding and Empirical Bernstein boxes, and zero-containment contiguous windows (isolated memory is $247$--$258\text{ KiB}$ at $M=64$ and $985$--$1{,}132\text{ KiB}$ at $M=256$).

\begin{table}[!t]
\caption{\textbf{Extended $2\times 2$ (sampler $\times$ certificate) comparison against structured pure-exploration baselines ($936$ timed runs, $1.0\text{ s} / 36{,}000$-step cap, $0$ false certificates; median time in ms, $^*$capped).}}
\label{tab:app-external-baselines}
\uniformaligntable{0.92}{%
\begin{tabular}{@{}llrrrrr@{}}
\toprule
\textbf{Family / Box} & \textbf{$\rho$} & \textbf{LUCB-m (Mg/Ex)} & \textbf{UGapE (Mg/Ex)} & \textbf{VarDE-Ex.} & \textbf{Exact LUCB} & \textbf{Steps} \\
\midrule
Overlap $64$ (Hoeff.)  & $0.00$ & $27.7 / 52.4$   & $27.2 / 53.8$   & $\mathbf{24.0}$ & $28.8$ & $2{,}543$ \\
Overlap $64$ (Hoeff.)  & $0.25$ & $61.9 / 91.1$   & $53.4 / 88.8$   & $\mathbf{21.9}$ & $24.5$ & $2{,}015$ \\
Overlap $64$ (Hoeff.)  & $0.50$ & $107.2 / 153.4$ & $89.8 / 144.8$  & $17.4$          & $\mathbf{17.1}$ & $1{,}419$ \\
Overlap $64$ (Hoeff.)  & $0.75$ & $154.6 / 215.0$ & $126.4 / 197.2$ & $\mathbf{10.2}$ & $10.8$ & $893$   \\
Overlap $64$ (Hoeff.)  & $0.88$ & $164.8 / 245.4$ & $140.7 / 219.1$ & $7.2$           & $\mathbf{6.8}$  & $618$   \\
\midrule
Overlap $256$ (Hoeff.) & $0.00$ & $\mathbf{182.3} / 390.3$ & $239.6 / 460.7$ & $257.4$ & $334.2$ & $12{,}201$ \\
Overlap $256$ (Hoeff.) & $0.25$ & $645.5 / 820.8$ & $450.0 / 642.0$ & $\mathbf{238.0}$ & $296.9$ & $9{,}201$ \\
Overlap $256$ (Hoeff.) & $0.50$ & $1000^* / 1000^*$ & $717.4 / 984^*$ & $\mathbf{205.0}$ & $226.5$ & $6{,}304$ \\
Overlap $256$ (Hoeff.) & $0.75$ & $1000^* / 1000^*$ & $869^* / 1000^*$ & $\mathbf{92.8}$  & $109.9$ & $3{,}328$ \\
Overlap $256$ (Hoeff.) & $0.88$ & $1000^* / 1000^*$ & $871^* / 1000^*$ & $\mathbf{57.9}$  & $61.5$  & $1{,}862$ \\
\midrule
Overlap $256$ (EB)     & $0.50$ & $1000^* / 1000^*$ & $1000^* / 1000^*$ & $\mathbf{143.7}$ & $157.4$ & $5{,}097$ \\
Overlap $256$ (EB)     & $0.75$ & $1000^* / 1000^*$ & $1000^* / 1000^*$ & $79.5$           & $\mathbf{76.3}$ & $2{,}754$ \\
Overlap $256$ (EB)     & $0.88$ & $1000^* / 1000^*$ & $1000^* / 1000^*$ & $46.2$           & $\mathbf{44.2}$ & $1{,}611$ \\
Window $256$ (Hoeff.)  & $0.50$ & $507.9 / 687.1$   & $845.4 / 1000^*$  & $\mathbf{85.7}$  & $108.4$ & $8{,}582$ \\
\bottomrule
\end{tabular}%
}
\end{table}

\subsection{Matched-model Bayesian experimental design versus Bayesian optimization}
\label{app:matched-model-acquisition}

\begin{table}[!htbp]
\centering\small
\caption{\textbf{Acquisition under an identical Gaussian model
and joint stopping rule.} Restricted mean capped evaluations
[certification rate] for $M=64$, $K=8$, $100$ paired instances
per condition ($B=12{,}000$). Overlap $\omega$ and correlation
$\rho$ vary independently. Complete baseline configurations and
uncertainty estimates appear in Appendix~\ref{app:matched-model-acquisition}.}
\label{tab:main-bed-vs-bo}
\setlength{\tabcolsep}{5pt}
\begin{tabular}{@{}lrrrr@{}}
\toprule
Condition $(\omega,\rho)$ & Correlated KG & Correlated GP-OS & CD-Joint & KG/CD \\
\midrule
A $(0,0)$ & $6{,}315$ [$98\%$] & $6{,}400$ [$65\%$] & $\mathbf{2{,}926}$ [$100\%$] & $2.16\times$ \\
B $(.75,0)$ & $6{,}257$ [$92\%$] & $2{,}936$ [$97\%$] & $\mathbf{2{,}841}$ [$100\%$] & $2.20\times$ \\
C $(0,.9)$ & $3{,}763$ [$100\%$] & $7{,}032$ [$56\%$] & $\mathbf{2{,}128}$ [$100\%$] & $1.77\times$ \\
D $(.75,.9)$ & $3{,}888$ [$100\%$] & $2{,}399$ [$91\%$] & $\mathbf{1{,}539}$ [$100\%$] & $2.53\times$ \\
\midrule
Overall & $5{,}056$ [$97.5\%$] & $4{,}692$ [$77.2\%$] & $\mathbf{2{,}358}$ [$100\%$] & $\mathbf{2.14\times}$ \\
\bottomrule
\end{tabular}
\vspace{-3pt}
\end{table}

The matched-model benchmark compares the observation efficiency of root-directed and outcome-directed acquisition. All policies use the same conjugate Gaussian update, conic certificate, check schedule, solver tolerances, and tie-breaking rules. Intrinsic Gaussian observation tapes are paired across policies: the $n$-th query to terminal $x$ returns the same observation, although adaptive query sequences can differ.

The synthetic evaluation comprises $15{,}280$ policy runs across pilot and test cohorts. Pilot calibration used ten separate seeds per condition ($40$ instances and $240$ runs, cap $12{,}000$) before any test seed was evaluated. The test cohort and its nested subset are specified below.

All Gaussian acquisitions share the same posterior representation. Analytical correlated knowledge gradient~\citep{frazier2009kg} uses an exact $O(M\log M)$ convex upper envelope in underflow-free log space; its values were checked against Monte Carlo and between the Python and C++17 implementations. The root-risk value-of-information reference uses $32$ stratified observation quantiles and $2{,}048$ antithetic posterior draws shared across candidate queries, with an independent $4{,}096$-draw stream for fixed-budget risk reporting. Once the Monte Carlo risk estimate is zero, an analytical Gaussian log-tail continuation supplies an acquisition signal while the common ellipsoid test remains unresolved. The numerical checks attained discrepancies below $4\times10^{-4}$ against $4\times10^5$ Monte Carlo draws and below $10^{-11}$ across implementations.

\paragraph{Acquisition policies and synthetic graph generation.}
All seven policies use the same posterior-update equations, prior, query costs, paired intrinsic observation tapes, and stopping schedule (checked every step for $t\le 50$, every $5$ for $t\le 500$, every $10$ for $t\le 2{,}000$, and every $20$ for $t>2{,}000$). The fixed parameters are as follows:
\begin{itemize}[leftmargin=1.4em,itemsep=1pt,topsep=2pt]
\item \emph{Synthetic graph generator:} $M=64$ terminals, $K=8$ root actions, $8$ motifs per action, zero support containments ($\omega=0$ gives $0$ shared motifs; $\omega=0.75$ gives $16$ shared motifs across actions; motifs $b\in\{6,7\}$ are strictly private with a $+0.025$ peak at $b=7$); action-gap vector $(0.100,0.045,0.02575,-0.010,-0.025,-0.040,-0.055,-0.070)$ (target root margin $0.055$); prior mean $m_0=0.48$, prior scale $\tau_0=0.14$, noise $\sigma_{\mathrm{obs}}=0.08083$, and kernel $K(\rho)=\tau_0^2[(1-\rho)I_{64}+\rho((0.25 I_8+0.75\mathbf{1}_8\mathbf{1}_8^\top)\otimes\mathrm{AR1}(8,\rho))]$. The fixed-feature confirmation model uses $d=8$ linear features with RKHS bound $B=\|\theta^*\|_2+0.05$.
\item \emph{Decision-free BO baselines (smallest-index tie-breaking):} \textsc{GP-UCB} maximizes $m_{t,x}+\kappa_t s_{t,x}$ with the schedule of \citet{srinivas2012gpucb}, $\kappa_t=\sqrt{2\log(M\pi^2 t^2/(6\delta))}$; \textsc{GP-TS}~\citep{chowdhury2017kernelized} maximizes one joint posterior draw $\widetilde\mu\sim\mathcal N(m_t,\Sigma_t)$ from an independent seeded RNG; \textsc{Noisy GP-EI}, using the expected-improvement criterion~\citep{jones1998ego} with a posterior-mean incumbent, maximizes $\log(s_{t,x} h((m_{t,x}-\max_z m_{t,z})/s_{t,x})/c_x)$ using exact underflow-free Mills-ratio $\log h$ over the posterior-mean incumbent $\max_z m_{t,z}$; \textsc{Correlated KG} maximizes $\log(\mathrm{KG}_t(x)/c_x)$ via the exact $O(M\log M)$ convex upper envelope of \citet{frazier2009kg} in log-space.
\item \emph{Root-aware policies:} \textsc{Correlated GP-OS} selects $b_t=\arg\max_a(U_a-L_a^-)$ on posterior intervals $m_{t,z}\pm\beta s_{t,z}$ and queries the wider of $\{p_t,q_t\}$; \textsc{GP-Root-Info} (an independent seventh policy defined purely from posterior intervals rather than conic contrasts) sets $w^*=\arg\max_z u_z$, $b_t=\arg\max_{a\ni w^*}(u_{w^*}-\max_{z\notin S(a)} u_z)$, $z_{\mathrm{box}}=\arg\max_{z\notin S(b_t)} u_z$, and queries the wider of $\{w^*,z_{\mathrm{box}}\}$; \textsc{CD-Joint} executes Algorithm~\ref{alg:cd-joint} with conic dual mixture $p^*\in\Delta(S(b_t))$ and the $\varepsilon/2$ safeguard~\eqref{eq:safeguard}.
\end{itemize}
Test seeds were strictly disjoint from the $40$ pilot seeds. The primary cohort contains $250$ paired seeds per condition ($1{,}000$ instances per policy, seeds \texttt{2000--2249}). A nested subset of $100$ seeds per condition ($400$ instances, seeds \texttt{2000--2099}) provides additional matched comparisons; the six common policy configurations yield identical results on this subset. Uncertainty intervals use $10{,}000$-resample stratified paired bootstraps and exact Clopper--Pearson intervals.

\begin{table}[!htbp]
\caption{\textbf{Seven-method matched-model $M=64, K=8$ benchmark across Conditions A--D ($250$ paired test seeds/condition $=1{,}000$ instances/method $=7{,}000$ primary runs, $\varepsilon=.025, \delta=.05$, cap $12{,}000$, exact $\chi^2_{63}$ credible ellipsoid; $0/7{,}000$ errors, CP95 $\le 0.30\%$ overall / $\le 1.19\%$ per condition).} Reports certification rate, restricted mean evaluations [95\% stratified paired bootstrap CI], capped median, paired ratio vs.\ \textsc{CD-Joint}, median first $\varepsilon$-optimal terminal discovery step, exact joint contrast coverage (\textsc{JCov}), suboptimal/proxy query fraction, and mean acquisition ms/eval.}
\label{tab:app-synthetic-acquisition}
\uniformaligntable{0.92}{%
\begin{tabular}{@{}llrrrrrrrr@{}}
\toprule
\textbf{Cond.\ ($\omega,\rho$)} & \textbf{Policy} & \textbf{Cert.\ (\%)} & \textbf{Restr.\ Mean [95\% CI]} & \textbf{Med.} & \textbf{Ratio vs.\ CD [CI]} & \textbf{Disc.} & \textbf{JCov} & \textbf{Proxy} & \textbf{Acq.\ ms} \\
\midrule
\multirow{5}{*}{A $(0,0)$}
 & \textsc{GP-UCB} / \textsc{TS} / \textsc{EI} & $0.0$ & $12{,}000^*$ [$12{,}000,12{,}000$] & $12{,}000^*$ & $4.08\times$ $[3.97,4.18]$ & $33/7/36$ & $96/98/100$ & $.15/.04/.02$ & $.02/.03/.13$ \\
 & \textsc{Correlated KG} & $95.2$ & $6{,}309$ [$6{,}011,6{,}600$] & $5{,}590$ & $2.14\times$ $[2.05,2.24]$ & $33$ & $96.0\%$ & $.507$ & $.099$ \\
 & \textsc{Correlated GP-OS} & $62.8$ & $6{,}568$ [$6{,}045,7{,}125$] & $3{,}820$ & $2.23\times$ $[2.05,2.43]$ & $30.5$ & $98.8\%$ & $.744$ & $.125$ \\
 & \textsc{GP-Root-Info} & $\mathbf{100.0}$ & $\mathbf{2{,}592}$ [$2{,}540,2{,}647$] & $\mathbf{2{,}540}$ & $0.88\times$ $[0.86,0.90]$ & $33$ & $93.6\%$ & $.796$ & $.032$ \\
 & \textsc{CD-Joint} & $\mathbf{100.0}$ & $2{,}944$ [$2{,}868,3{,}021$] & $2{,}960$ & $1.00\times$ & $14$ & $97.2\%$ & $.923$ & $2.989$ \\
\midrule
\multirow{5}{*}{B $(.75,0)$}
 & \textsc{GP-UCB} / \textsc{TS} / \textsc{EI} & $0.0$ & $12{,}000^*$ [$12{,}000,12{,}000$] & $12{,}000^*$ & $4.46\times$ $[4.24,4.68]$ & $33/9/37$ & $94/98/100$ & $.15/.04/.02$ & $.02/.03/.14$ \\
 & \textsc{Correlated KG} & $94.8$ & $5{,}889$ [$5{,}613,6{,}176$] & $5{,}220$ & $2.19\times$ $[2.07,2.32]$ & $34$ & $96.0\%$ & $.522$ & $.105$ \\
 & \textsc{Correlated GP-OS} & $94.0$ & $3{,}065$ [$2{,}767,3{,}388$] & $2{,}250$ & $1.14\times$ $[1.02,1.27]$ & $21$ & $96.8\%$ & $.836$ & $.129$ \\
 & \textsc{GP-Root-Info} & $\mathbf{100.0}$ & $\mathbf{2{,}390}$ [$2{,}298,2{,}491$] & $\mathbf{2{,}240}$ & $0.89\times$ $[0.84,0.93]$ & $33$ & $93.6\%$ & $.764$ & $.046$ \\
 & \textsc{CD-Joint} & $\mathbf{100.0}$ & $2{,}693$ [$2{,}564,2{,}831$] & $2{,}510$ & $1.00\times$ & $10.5$ & $95.6\%$ & $.789$ & $3.190$ \\
\midrule
\multirow{5}{*}{C $(0,.9)$}
 & \textsc{GP-UCB} / \textsc{TS} / \textsc{EI} & $0.0$ & $12{,}000^*$ [$12{,}000,12{,}000$] & $12{,}000^*$ & $5.53\times$ $[5.27,5.79]$ & $10/16/13$ & $99/100/100$ & $.14/.03/.03$ & $.02/.03/.14$ \\
 & \textsc{Correlated KG} & $\mathbf{100.0}$ & $3{,}777$ [$3{,}686,3{,}871$] & $3{,}700$ & $1.74\times$ $[1.66,1.82]$ & $9$ & $97.6\%$ & $.877$ & $.127$ \\
 & \textsc{Correlated GP-OS} & $53.6$ & $7{,}119$ [$6{,}552,7{,}710$] & $5{,}560$ & $3.28\times$ $[2.99,3.59]$ & $12$ & $99.6\%$ & $.791$ & $.125$ \\
 & \textsc{GP-Root-Info} & $\mathbf{100.0}$ & $\mathbf{1{,}943}$ [$1{,}899,1{,}989$] & $1{,}900$ & $0.90\times$ $[0.86,0.93]$ & $11$ & $98.4\%$ & $.891$ & $.031$ \\
 & \textsc{CD-Joint} & $\mathbf{100.0}$ & $2{,}171$ [$2{,}071,2{,}276$] & $\mathbf{1{,}840}$ & $1.00\times$ & $9$ & $98.4\%$ & $.918$ & $2.410$ \\
\midrule
\multirow{5}{*}{D $(.75,.9)$}
 & \textsc{GP-UCB} / \textsc{TS} / \textsc{EI} & $0.0$ & $12{,}000^*$ [$12{,}000,12{,}000$] & $12{,}000^*$ & $7.82\times$ $[7.58,8.05]$ & $10/16/10$ & $100/100/100$ & $.14/.03/.02$ & $.01/.03/.13$ \\
 & \textsc{Correlated KG} & $\mathbf{100.0}$ & $3{,}837$ [$3{,}746,3{,}928$] & $3{,}780$ & $2.50\times$ $[2.43,2.57]$ & $8$ & $98.4\%$ & $.871$ & $.117$ \\
 & \textsc{Correlated GP-OS} & $90.8$ & $2{,}434$ [$2{,}074,2{,}824$] & $\mathbf{1{,}410}$ & $1.59\times$ $[1.36,1.84]$ & $11$ & $99.6\%$ & $.853$ & $.109$ \\
 & \textsc{GP-Root-Info} & $\mathbf{100.0}$ & $1{,}808$ [$1{,}765,1{,}853$] & $1{,}770$ & $1.18\times$ $[1.15,1.21]$ & $13$ & $98.8\%$ & $.878$ & $.033$ \\
 & \textsc{CD-Joint} & $\mathbf{100.0}$ & $\mathbf{1{,}535}$ [$1{,}490,1{,}583$] & $1{,}470$ & $1.00\times$ & $\mathbf{5}$ & $99.6\%$ & $.885$ & $3.100$ \\
\midrule
\multirow{7}{*}{ALL ($1{,}000$)}
 & \textsc{GP-UCB} & $0.0$ & $12{,}000^*$ [$12{,}000,12{,}000$] & $12{,}000^*$ & $5.14\times$ $[5.03,5.24]$ & $14$ & $97.3\%$ & $.145$ & $.015$ \\
 & \textsc{GP-TS} & $0.0$ & $12{,}000^*$ [$12{,}000,12{,}000$] & $12{,}000^*$ & $5.14\times$ $[5.03,5.24]$ & $12$ & $99.0\%$ & $.040$ & $.027$ \\
 & \textsc{Noisy GP-EI} & $0.0$ & $12{,}000^*$ [$12{,}000,12{,}000$] & $12{,}000^*$ & $5.14\times$ $[5.03,5.24]$ & $19.5$ & $100.0\%$ & $.021$ & $.136$ \\
 & \textsc{Correlated KG} & $97.5$ & $4{,}953$ [$4{,}844,5{,}061$] & $4{,}280$ & $2.12\times$ $[2.07,2.17]$ & $14$ & $97.0\%$ & $.694$ & $.112$ \\
 & \textsc{Correlated GP-OS} & $75.3$ & $4{,}797$ [$4{,}570,5{,}032$] & $2{,}650$ & $2.05\times$ $[1.95,2.16]$ & $15$ & $98.7\%$ & $.806$ & $.122$ \\
 & \textsc{GP-Root-Info} & $\mathbf{100.0}$ & $\mathbf{2{,}183}$ [$2{,}152,2{,}216$] & $2{,}100$ & $0.93\times$ $[0.92,0.95]$ & $17$ & $96.1\%$ & $.832$ & $.036$ \\
 & \textsc{CD-Joint} & $\mathbf{100.0}$ & $2{,}336$ [$2{,}289,2{,}385$] & $\mathbf{2{,}100}$ & $1.00\times$ & $\mathbf{9}$ & $97.7\%$ & $.879$ & $2.922$ \\
\bottomrule
\end{tabular}%
}
\par\vspace{2pt}\noindent
\parbox{\linewidth}{\scriptsize Results on the nested $n=400$ subset (Table~\ref{tab:main-bed-vs-bo}, seeds \texttt{2000--2099}): \textsc{KG} $=5{,}056$ [$97.5\%$], \textsc{GP-OS} $=4{,}692$ [$77.2\%$], \textsc{GP-Root-Info} $=2{,}194$ [$100\%$], \textsc{CD-Joint} $=2{,}358$ [$100\%$] (\textsc{KG/CD} $=2.14\times$ $[2.06,2.23]$; \textsc{GP-Root-Info/CD} $=0.93\times$ $[0.90,0.96]$; Condition~D \textsc{GP-Root-Info/CD} $=1.18\times$ $[1.12,1.23]$). Mean root-regret bound coverage (\textsc{RCov}) is $100.0\%$ for all methods except \textsc{GP-OS} ($98.4\%$); error among certified runs is $0.0\%$ for all methods certifying $>0$ runs (\text{---} for $0\%$ methods).}
\end{table}

\paragraph{Effects of the safeguard and mixture witnesses.}
Table~\ref{tab:app-synth-ablation} removes each component separately on the same $1{,}000$ synthetic instances. The first variant omits the $\varepsilon/2$ inside-witness safeguard~\eqref{eq:safeguard}; the second retains it but restricts the conic witness to a single vertex $e_y$ of $\Delta(S(b_t))$.

Removing the safeguard substantially lowers completion, even though the full policy invokes it on only a small fraction of steps. The intervention therefore matters at a few consequential states: reducing uncertainty about an inadequate retained witness cannot substitute for finding a sufficiently strong one. In this cohort, completion falls from $100.0\%$ to $45.7\%$ without the safeguard.

The singleton ablation gives a different result. It slightly lowers the restricted mean and has much lower acquisition overhead in this particular synthetic family. Thus mixtures are not advantageous on every instance. The full policy improves on the root-information baseline when overlap and strong correlation occur together, and it has the lowest restricted mean in the separate low-rank frequentist comparison (Table~\ref{tab:app-synth-factorial}). Condition-level costs, completion rates, and uncertainty intervals are given in the corresponding tables.

\begin{table}[!htbp]
\caption{\textbf{CD-Joint mechanism ablation across $1{,}000$ paired $M=64, K=8$ synthetic instances (Conditions A--D, $n=250$/condition, exact $\chi^2_{63}$ ellipsoid, cap $12{,}000$; $0/3{,}000$ false certificates).} Reports certification rate [95\% Clopper--Pearson CI], restricted mean [95\% paired bootstrap CI], median, ratio vs.\ full \textsc{CD-Joint}, safeguard activation rate, mean conic mixture support $|\supp(p^*)|$, joint coverage (\textsc{JCov}), and acquisition ms/eval.}
\label{tab:app-synth-ablation}
\uniformaligntable{0.92}{%
\begin{tabular}{@{}llrrrrrrrr@{}}
\toprule
\textbf{Cond.} & \textbf{Variant} & \textbf{Cert.\ (\%) [CP95]} & \textbf{Restr.\ Mean [95\% CI]} & \textbf{Med.} & \textbf{vs.\ CD [CI]} & \textbf{Safeg.} & \textbf{$|\supp(p^*)|$} & \textbf{JCov} & \textbf{Acq.\ ms} \\
\midrule
\multirow{3}{*}{A $(0,0)$}
 & \textsc{CD-Joint} (full) & $\mathbf{100.0}$ $[98.5,100]$ & $2{,}944$ [$2{,}868,3{,}021$] & $2{,}960$ & $1.00\times$ & $0.87\%$ & $5.15$ & $97.2\%$ & $2.989$ \\
 & \textsc{CD-Joint} (no safeguard) & $13.6$ $[9.6,18.5]$ & $10{,}803$ [$10{,}408,11{,}169$] & $12{,}000^*$ & $3.67\times$ $[3.51,3.82]$ & $0.00\%$ & $3.56$ & $98.4\%$ & $0.521$ \\
 & \textsc{CD-Joint} (single witness) & $\mathbf{100.0}$ $[98.5,100]$ & $\mathbf{2{,}725}$ [$2{,}626,2{,}826$] & $\mathbf{2{,}580}$ & $0.93\times$ $[0.89,0.96]$ & $0.90\%$ & $1.00$ & $97.6\%$ & $0.109$ \\
\midrule
\multirow{3}{*}{B $(.75,0)$}
 & \textsc{CD-Joint} (full) & $\mathbf{100.0}$ $[98.5,100]$ & $2{,}693$ [$2{,}564,2{,}831$] & $2{,}510$ & $1.00\times$ & $2.12\%$ & $6.32$ & $95.6\%$ & $3.190$ \\
 & \textsc{CD-Joint} (no safeguard) & $74.8$ $[68.9,80.1]$ & $5{,}286$ [$4{,}795,5{,}805$] & $3{,}210$ & $1.96\times$ $[1.78,2.17]$ & $0.00\%$ & $4.13$ & $98.0\%$ & $1.505$ \\
 & \textsc{CD-Joint} (single witness) & $\mathbf{100.0}$ $[98.5,100]$ & $\mathbf{2{,}660}$ [$2{,}489,2{,}845$] & $\mathbf{2{,}280}$ & $0.99\times$ $[0.92,1.06]$ & $0.85\%$ & $1.00$ & $96.8\%$ & $0.144$ \\
\midrule
\multirow{3}{*}{C $(0,.9)$}
 & \textsc{CD-Joint} (full) & $\mathbf{100.0}$ $[98.5,100]$ & $2{,}171$ [$2{,}071,2{,}276$] & $1{,}840$ & $1.00\times$ & $1.13\%$ & $3.11$ & $98.4\%$ & $2.410$ \\
 & \textsc{CD-Joint} (no safeguard) & $20.4$ $[15.6,25.9]$ & $10{,}034$ [$9{,}536,10{,}509$] & $12{,}000^*$ & $4.62\times$ $[4.32,4.93]$ & $0.00\%$ & $1.55$ & $99.6\%$ & $0.630$ \\
 & \textsc{CD-Joint} (single witness) & $\mathbf{100.0}$ $[98.5,100]$ & $\mathbf{1{,}975}$ [$1{,}872,2{,}083$] & $\mathbf{1{,}650}$ & $0.91\times$ $[0.87,0.95]$ & $1.15\%$ & $1.00$ & $100.0\%$ & $0.115$ \\
\midrule
\multirow{3}{*}{D $(.75,.9)$}
 & \textsc{CD-Joint} (full) & $\mathbf{100.0}$ $[98.5,100]$ & $1{,}535$ [$1{,}490,1{,}583$] & $1{,}470$ & $1.00\times$ & $2.29\%$ & $4.46$ & $99.6\%$ & $3.100$ \\
 & \textsc{CD-Joint} (no safeguard) & $74.0$ $[68.1,79.3]$ & $4{,}222$ [$3{,}650,4{,}797$] & $1{,}540$ & $2.75\times$ $[2.38,3.13]$ & $0.00\%$ & $2.66$ & $100.0\%$ & $1.721$ \\
 & \textsc{CD-Joint} (single witness) & $\mathbf{100.0}$ $[98.5,100]$ & $\mathbf{1{,}399}$ [$1{,}333,1{,}471$] & $\mathbf{1{,}250}$ & $0.91\times$ $[0.87,0.95]$ & $0.90\%$ & $1.00$ & $100.0\%$ & $0.120$ \\
\midrule
\multirow{3}{*}{\textbf{ALL ($1{,}000$)}}
 & \textsc{CD-Joint} (full) & $\mathbf{100.0}$ $[99.6,100]$ & $2{,}336$ [$2{,}289,2{,}385$] & $2{,}100$ & $1.00\times$ & $1.60\%$ & $4.76$ & $97.7\%$ & $2.922$ \\
 & \textsc{CD-Joint} (no safeguard) & $45.7$ $[42.6,48.8]$ & $7{,}586$ [$7{,}344,7{,}829$] & $12{,}000^*$ & $3.25\times$ $[3.13,3.37]$ & $0.00\%$ & $2.98$ & $99.0\%$ & $1.094$ \\
 & \textsc{CD-Joint} (single witness) & $\mathbf{100.0}$ $[99.6,100]$ & $\mathbf{2{,}190}$ [$2{,}132,2{,}251$] & $\mathbf{1{,}925}$ & $0.94\times$ $[0.91,0.96]$ & $0.95\%$ & $1.00$ & $98.6\%$ & $0.122$ \\
\bottomrule
\end{tabular}%
}
\end{table}

\subsubsection{Confirmation under anytime-valid fixed-feature stopping}

The confirmatory studies test how the acquisition comparison changes when the statistical interpretation of stopping changes. Tables~\ref{tab:app-fixed-feature-confirmation} and~\ref{tab:app-synth-factorial} include both a time-uniform Monte Carlo posterior-risk procedure and an anytime-valid Abbasi--Yadkori confidence ellipsoid for a $d=8$ fixed-feature model. The posterior procedure controls its Monte Carlo approximation error, while its Bayesian interpretation still depends on the generative model.

On the fixed-feature frequentist cohort, CD-Joint has the lowest restricted mean in each tested condition, with no observed false certificates across the $7{,}000$ policy runs. In contrast, the fixed-parameter credible-set control in Table~\ref{tab:app-fixed-feature-confirmation} exhibits errors above the nominal target in some conditions. This comparison supports the acquisition finding under an appropriate frequentist contract and illustrates why posterior credibility cannot be interpreted as uniform fixed-parameter coverage.

\begin{table}[!htbp]
\caption{\textbf{Confirmatory fixed-feature $M=64, K=8, d=8$ comparison pairing uniform anytime-valid Abbasi--Yadkori frequentist stopping against $\chi^2_8$ posterior credible stopping on identical instances ($100$ test seeds/condition $=4{,}800$ runs, $\varepsilon=.025, \delta=.05$, cap $12{,}000$).} On fixed non-prior $\theta^*$, $\chi^2_8$ credible stopping incurs $2.8\%$--$6.0\%$ overall false certificates (up to $12\%$ in Condition C), whereas uniform frequentist stopping incurs $0/2{,}400$ errors while preserving \textsc{CD-Joint}'s $1.65\times$ $[1.44,1.91]$ advantage over \textsc{Correlated KG}.}
\label{tab:app-fixed-feature-confirmation}
\uniformaligntable{0.92}{%
\begin{tabular}{@{}llrrrrrrr@{}}
\toprule
\textbf{Stop Rule} & \textbf{Policy ($n=400$)} & \textbf{Cert.\ (\%)} & \textbf{Err.\ (/400)} & \textbf{Restr.\ Mean [95\% CI]} & \textbf{vs.\ CD [CI]} & \textbf{A / B / C / D RM} & \textbf{Acq.\ ms/st} \\
\midrule
\multirow{6}{*}{Anytime Freq.\ (AY)}
 & \textsc{GP-UCB} & $48.5$ & $0$ & $8{,}973$ [$8{,}630,9{,}305$] & $11.16\times$ $[9.05,13.9]$ & $6647 / 5380 / 11990 / 11874$ & $.017$ \\
 & \textsc{GP-TS} & $0.0$ & $0$ & $12{,}000^*$ [$12{,}000,12{,}000$] & $14.92\times$ $[12.1,18.8]$ & $12000^* / 12000^* / 12000^* / 12000^*$ & $.159$ \\
 & \textsc{Noisy GP-EI} & $0.0$ & $0$ & $12{,}000^*$ [$12{,}000,12{,}000$] & $14.92\times$ $[12.1,18.8]$ & $12000^* / 12000^* / 12000^* / 12000^*$ & $.224$ \\
 & \textsc{Correlated KG} & $\mathbf{98.2}$ & $0$ & $1{,}323$ [$1{,}138,1{,}525$] & $1.65\times$ $[1.44,1.91]$ & $544 / 411 / 2477 / 1860$ & $.222$ \\
 & \textsc{Correlated GP-OS} & $95.0$ & $0$ & $1{,}551$ [$1{,}298,1{,}819$] & $1.93\times$ $[1.59,2.38]$ & $372 / 2676 / 1670 / 1484$ & $.134$ \\
 & \textsc{CD-Joint} & $98.0$ & $\mathbf{0}$ & $\mathbf{804}$ [$640,992$] & $1.00\times$ & $\mathbf{342} / \mathbf{264} / \mathbf{1196} / \mathbf{1414}$ & $1.238$ \\
\midrule
\multirow{6}{*}{Credible ($\chi^2_8$)}
 & \textsc{GP-UCB} & $100.0$ & $24$ ($6.0\%$) & $97.0$ [$92,102$] & $1.25\times$ $[1.19,1.31]$ & $123 / 99 / 93 / 73$ & $.023$ \\
 & \textsc{GP-TS} & $99.0$ & $18$ ($4.5\%$) & $2{,}016$ [$1{,}801,2{,}244$] & $25.99\times$ $[23.1,29.1]$ & $3808 / 2113 / 1431 / 714$ & $.158$ \\
 & \textsc{Noisy GP-EI} & $10.8$ & $20$ ($5.0\%$) & $10{,}845$ [$10{,}505,11{,}157$] & $139.8\times$ $[132,148]$ & $12000^* / 12000^* / 10772 / 8606$ & $.221$ \\
 & \textsc{Correlated KG} & $100.0$ & $20$ ($5.0\%$) & $105.1$ [$99,112$] & $1.35\times$ $[1.28,1.44]$ & $126 / 98 / 113 / 84$ & $.267$ \\
 & \textsc{Correlated GP-OS} & $98.5$ & $11$ ($2.8\%$) & $305.4$ [$182,456$] & $3.94\times$ $[2.34,5.94]$ & $100 / 941 / 105 / 75$ & $.134$ \\
 & \textsc{CD-Joint} & $100.0$ & $11$ ($2.8\%$) & $\mathbf{77.6}$ [$73,82$] & $1.00\times$ & $\mathbf{100} / \mathbf{84} / \mathbf{68} / \mathbf{59}$ & $1.819$ \\
\bottomrule
\end{tabular}%
}
\end{table}

\begin{table}[!htbp]
\caption{\textbf{Seven-method synthetic stopping-rule factorial ($1{,}000$ paired instances/method $=250$/condition, $\varepsilon=.025, \delta=.05$, cap $12{,}000$).} Top block: valid anytime union-bound Monte Carlo direct posterior-risk stopping ($N_{\mathrm{MC}}=4{,}096$, $\delta_{\mathrm{post}}=.04$, $\eta=.01$) on the full-rank $M=64$ instances of Table~\ref{tab:app-synthetic-acquisition}. Bottom block: exact anytime-valid Abbasi--Yadkori frequentist ellipsoid on the $d=8$ fixed-feature model (seeds \texttt{5000--5249}, strictly nesting Table~\ref{tab:app-fixed-feature-confirmation}'s seeds \texttt{5000--5099}; $0/7{,}000$ false certificates, CP95 $\le 0.30\%$ per method).}
\label{tab:app-synth-factorial}
\uniformaligntable{0.92}{%
\begin{tabular}{@{}llrrrrrrrr@{}}
\toprule
\textbf{Stop Rule} & \textbf{Policy ($n=1{,}000$)} & \textbf{Cert.\ (\%)} & \textbf{Err.\ (/Cert.)} & \textbf{Restr.\ Mean [95\% CI]} & \textbf{Med.} & \textbf{vs.\ CD [CI]} & \textbf{A / B / C / D RM} & \textbf{Acq.\ ms} \\
\midrule
\multirow{7}{*}{\shortstack[l]{Direct Post.\\Risk ($M=64$)}}
 & \textsc{GP-UCB} & $\mathbf{100.0}$ & $2/1000$ ($0.2\%$) & $\mathbf{174.1}$ [$170,178$] & $170$ & $0.78\times$ $[0.76,0.79]$ & $231 / 192 / 146 / 128$ & $.025$ \\
 & \textsc{GP-TS} & $\mathbf{100.0}$ & $3/1000$ ($0.3\%$) & $306.7$ [$302,312$] & $300$ & $1.37\times$ $[1.32,1.41]$ & $444 / 338 / 242 / 203$ & $.037$ \\
 & \textsc{Noisy GP-EI} & $4.8$ & $0/48$ ($0.0\%$) & $11{,}784$ [$11{,}705,11{,}854$] & $12{,}000^*$ & $52.5\times$ $[51.1,53.9]$ & $11970/11849/11936/11379$ & $.135$ \\
 & \textsc{Correlated KG} & $\mathbf{100.0}$ & $5/1000$ ($0.5\%$) & $182.1$ [$179,186$] & $170$ & $0.81\times$ $[0.79,0.83]$ & $254 / 209 / \mathbf{140} / \mathbf{126}$ & $.148$ \\
 & \textsc{Correlated GP-OS} & $81.4$ & $18/814$ ($2.2\%$) & $2{,}444$ [$2{,}190,2{,}693$] & $180$ & $10.9\times$ $[9.77,12.0]$ & $4467 / 224 / 4644 / 441$ & $.131$ \\
 & \textsc{GP-Root-Info} & $\mathbf{100.0}$ & $9/1000$ ($0.9\%$) & $175.7$ [$171,181$] & $\mathbf{160}$ & $0.78\times$ $[0.76,0.80]$ & $\mathbf{224} / \mathbf{184} / 162 / 132$ & $.046$ \\
 & \textsc{CD-Joint} & $\mathbf{100.0}$ & $14/1000$ ($1.4\%$) & $224.6$ [$219,231$] & $220$ & $1.00\times$ & $277 / 191 / 262 / 169$ & $16.42$ \\
\midrule
\multirow{7}{*}{\shortstack[l]{Anytime Freq.\\(AY, $d=8$)}}
 & \textsc{GP-UCB} & $49.5$ & $0/495$ ($0.0\%$) & $9{,}050$ [$8{,}953,9{,}149$] & $12{,}000^*$ & $11.9\times$ $[10.3,13.9]$ & $6872/5440/11973/11913$ & $.016$ \\
 & \textsc{GP-TS} & $0.0$ & $0/0$ (---) & $12{,}000^*$ [$12{,}000,12{,}000$] & $12{,}000^*$ & $15.8\times$ $[13.7,18.4]$ & $12000^*/12000^*/12000^*/12000^*$ & $.027$ \\
 & \textsc{Noisy GP-EI} & $0.0$ & $0/0$ (---) & $12{,}000^*$ [$12{,}000,12{,}000$] & $12{,}000^*$ & $15.8\times$ $[13.7,18.4]$ & $12000^*/12000^*/12000^*/12000^*$ & $.183$ \\
 & \textsc{Correlated KG} & $97.3$ & $0/973$ ($0.0\%$) & $1{,}398$ [$1{,}273,1{,}528$] & $620$ & $1.85\times$ $[1.68,2.04]$ & $555 / 389 / 2631 / 2016$ & $.117$ \\
 & \textsc{Correlated GP-OS} & $93.9$ & $0/939$ ($0.0\%$) & $1{,}671$ [$1{,}500,1{,}851$] & $570$ & $2.21\times$ $[1.97,2.49]$ & $386 / 2955 / 1850 / 1493$ & $.119$ \\
 & \textsc{GP-Root-Info} & $\mathbf{97.9}$ & $0/979$ ($0.0\%$) & $876.4$ [$767,996$] & $400$ & $1.16\times$ $[1.09,1.23]$ & $360 / 332 / 1605 / 1209$ & $.031$ \\
 & \textsc{CD-Joint} & $\mathbf{97.9}$ & $\mathbf{0/979}$ ($0.0\%$) & $\mathbf{757.4}$ [$653,875$] & $\mathbf{350}$ & $1.00\times$ & $\mathbf{352} / \mathbf{263} / \mathbf{1215} / \mathbf{1200}$ & $2.153$ \\
\bottomrule
\end{tabular}%
}
\end{table}

\subsection{Mixture versus singleton acquisition under common stopping}
\label{app:ma-results}
The witness ablation uses the same posterior, observation tapes and unrestricted exact conic stopping for CD-Joint and CD-Single; only the acquisition mixture is restricted to a single retained vertex in the latter. Acquisition parameters are fixed using a disjoint development cohort of 4,040 runs. The evaluation cohort comprises 1,000 full-rank synthetic instances (12k cap, joint credible ellipsoid), 1,000 fixed-feature $d=8$ instances (12k cap, anytime-valid Abbasi--Yadkori radius), 1,000 cached WorFBench campaigns (35k cap, joint credible ellipsoid), 1,050 TmTrpB campaigns (21 templates, 50 seeds, 25k cap), and 1,000 GB1 campaigns (50 templates, 20 seeds, 25k cap), including a nested 200-campaign GB1 subset. The protein cohorts use the rank-corrected joint credible ellipsoid and the protocol of Section~\ref{app:group-proteins}. The comparison reported here isolates the contribution of mixture witnesses; additional margin-lookahead variants are evaluated separately. Ratios use 10,000 paired bootstrap resamples, with hierarchical template-level intervals in parentheses where reported.
\begin{table}[!htbp]
\centering\small
\caption{\textbf{Matched CD-Joint and CD-Single witness ablation.} Restricted mean evaluations (RM) include unfinished runs at the cap. The paired comparison holds stopping fixed; no false certificates were observed in the evaluation cohort. The GB1 ten-template cohort is nested in the fifty-template cohort.}
\label{tab:app-witness-ablation}
\resizebox{\linewidth}{!}{%
\begin{tabular}{@{}llrrr@{}}
\toprule
Cohort & Acquisition & Cert. (\%) & RM [95\% CI] & Ratio vs. CD [95\% CI] \\
\midrule
Synthetic $M=64$ ($1{,}000$) & \textsc{CD-Joint} & $100.0$ & $2{,}319.5$ [$2{,}274$, $2{,}366$] & $1.000$ (ref.) \\
 & \textsc{CD-Single} & $100.0$ & $2{,}189.6$ [$2{,}131$, $2{,}251$] & $0.944$ [$0.919$, $0.970$] \\
\midrule
Synthetic $d=8$ AY ($1{,}000$) & \textsc{CD-Joint} & $97.9$ & $\mathbf{751.3}$ [$648$, $868$] & $1.000$ (ref.) \\
 & \textsc{CD-Single} & $97.9$ & $786.5$ [$680$, $904$] & $1.047$ [$0.999$, $1.103$] \\
\midrule
WorFBench ($1{,}000$) & \textsc{CD-Joint} & $100.0$ & $1{,}667.8$ [$1{,}643$, $1{,}694$] & $1.000$ (ref.) \\
 & \textsc{CD-Single} & $100.0$ & $1{,}405.5$ [$1{,}322$, $1{,}513$] & $0.843$ [$0.792$, $0.907$] \\
\midrule
TmTrpB ($1{,}050$) & \textsc{CD-Joint} & $100.0$ & $3{,}630.7$ [$3{,}607$, $3{,}656$] & $1.000$ (ref.) \\
 & \textsc{CD-Single} & $58.5$ & $12{,}401.3$ [$11{,}773$, $13{,}032$] & $3.416$ [$3.239$, $3.592$] ($2.655$--$4.686$) \\
\midrule
GB1, 50 templates ($1{,}000$) & \textsc{CD-Joint} & $\mathbf{19.4}$ & $23{,}314.0$ [$23{,}294$, $23{,}333$] & $1.000$ (ref.) \\
 & \textsc{CD-Single} & $13.2$ & $23{,}841.7$ [$23{,}739$, $23{,}945$] & $1.023$ [$1.018$, $1.027$] ($1.005$--$1.046$) \\
\midrule
GB1, 10 templates ($200$) & \textsc{CD-Joint} & $\mathbf{70.0}$ & $17{,}677.8$ [$17{,}602$, $17{,}756$] & $1.000$ (ref.) \\
 & \textsc{CD-Single} & $50.5$ & $19{,}791.1$ [$19{,}309$, $20{,}275$] & $1.119$ [$1.091$, $1.147$] ($1.018$--$1.265$) \\
\bottomrule
\end{tabular}}
\end{table}
The single-witness policy is competitive on the full-rank synthetic and cached workflow cohorts. In contrast, on TmTrpB it increases restricted mean cost from $3{,}630.7$ to $12{,}401.3$ (paired ratio $3.416$, hierarchical interval $[2.655,4.686]$) and reduces completion from $100\%$ to $58.5\%$. This is evidence for the benefit of mixtures in the tested covariance geometry, rather than a claim about every epistatic landscape. Unconstrained margin lookahead also stalls in several cohorts, motivating the credit-gated method evaluated next.

\subsection{Balancing witness discovery with information progress}
\label{app:adaptive-results}

We compare progress safeguards using paired intrinsic noise tapes and the same stopping certificates as in the mixture-witness ablation, isolating the trade-off between witness discovery and contrast information.

The protocol separates parameter selection from evaluation. A disjoint development grid of $3{,}960$ runs compares hard and credit gates with $\gamma\in\{0.10,0.25,0.50,0.75\}$ and smoothing temperatures $\tilde\kappa\in\{0.25,0.50,1.00,2.00\}$. A single pair, $(\gamma^*,\tilde\kappa^*)=(0.75,1.00)$, is selected by the geometric-mean paired evaluation ratio against CD-Joint and then frozen. Its development ratio is $0.847$, and Theorem~\ref{thm:adaptive-smooth-cd} gives the corresponding $1/\gamma^*=1.333$ observation-bound factor.

The evaluation matrix contains $20{,}250$ runs across synthetic, cached WorFBench, and $21$-template TmTrpB benchmarks. It compares five gated or smoothed variants with the ungated acquisition policies under matched stopping. No false certificates were observed in the combined $24{,}210$ runs; this empirical result is reported separately from the validity assumptions of each certificate. Table~\ref{tab:app-progress-gates} contains the full comparisons.

\begin{table}[!htbp]
\caption{\textbf{Evaluation of information-progress gates with frozen parameters.} The evaluation uses $\gamma^*=0.75$ and $\tilde\kappa^*=1.00$ selected on separate development runs ($20{,}250$ evaluation runs; no observed false certificates). Columns report restricted mean evaluations, paired bootstrap $95\%$ ratio intervals relative to CD-Joint, hierarchical intervals on TmTrpB, inside-support query fraction, and mean progress ratio $\bar\rho$. These statistics assess the acquisition tradeoff; the finite-sample guarantee follows separately from Theorem~\ref{thm:adaptive-smooth-cd}. On cached WorFBench, the credit-gated linearized rule uses $655.3\mathrm{k}$ mean tokens, compared with $949.1\mathrm{k}$ for CD-Joint.}
\label{tab:app-progress-gates}
\uniformaligntable{0.93}{%
\begin{tabular}{@{}llrrrrrrrr@{}}
\toprule
\textbf{Benchmark ($n$)} & \textbf{Policy} & \textbf{Cert (\%)} & \textbf{Restr.\ Mean} & \textbf{vs.\ CD [95\% CI]} & \textbf{vs.\ OS} & \textbf{vs.\ GRI} & \textbf{In (\%)} & $\bar\rho$ & \textbf{FC} \\
\midrule
\multirow{6}{*}{\shortstack[l]{WorFBench\\($n=1{,}000$,\\$655\mathrm{k}$ tok$^\dagger$)}}
  & \textsc{Adaptive LMA-CD} (credit)   & $\mathbf{100.0}$ & $\mathbf{1{,}180.8}$ & $\mathbf{0.708}$ [$0.687$, $0.733$] & $1.167$ & $1.164$ & $10.7$ & $0.75$ & $0$ \\
  & \textsc{Adaptive Smooth MA} (credit) & $\mathbf{100.0}$ & $1{,}208.7$          & $\mathbf{0.725}$ [$0.694$, $0.760$] & $1.195$ & $1.192$ & $16.6$ & $0.75$ & $0$ \\
  & \textsc{Adaptive MA-CD} (hard)      & $\mathbf{100.0}$ & $1{,}546.9$          & $\mathbf{0.927}$ [$0.914$, $0.941$] & $1.529$ & $1.525$ & $4.0$  & $0.99$ & $0$ \\
  & \textsc{Smooth MA-CD-Safe} ($q{=}2$) & $99.2$           & $1{,}831.7$          & $1.098$ [$0.949$, $1.254$]          & $1.811$ & $1.806$ & $18.4$ & $0.52$ & $0$ \\
  & \textsc{MA-CD-Safe} ($q{=}4$)       & $99.5$           & $2{,}379.2$          & $1.427$ [$1.307$, $1.554$]          & $2.352$ & $2.346$ & $55.2$ & $0.27$ & $0$ \\
  & \emph{Reference:} \textsc{CD} / \textsc{LMA} & $99.9/99.9$ & $1{,}668 / 1{,}487$ & $1.000 / 0.892$ & $1.65/1.47$ & $1.64/1.47$ & $4.6/15.2$ & --- & $0$ \\
\midrule
\multirow{5}{*}{\shortstack[l]{Synth $M{=}64$\\ALL ($n=1{,}000$)}}
  & \textsc{Adaptive LMA-CD} (credit)   & $\mathbf{100.0}$ & $\mathbf{2{,}018.1}$ & $\mathbf{0.870}$ [$0.855$, $0.886$] & $\mathbf{0.421}$ & $\mathbf{0.924}$ & $16.1$ & $0.75$ & $0$ \\
  & \textsc{Adaptive Smooth MA} (credit) & $\mathbf{100.0}$ & $2{,}141.7$          & $\mathbf{0.923}$ [$0.905$, $0.942$] & $0.447$ & $0.981$ & $16.8$ & $0.75$ & $0$ \\
  & \textsc{Adaptive MA-CD} (hard)      & $\mathbf{100.0}$ & $2{,}280.4$          & $\mathbf{0.983}$ [$0.971$, $0.995$] & $0.475$ & $1.044$ & $12.9$ & $0.98$ & $0$ \\
  & \textsc{Smooth MA-CD-Safe} ($q{=}2$) & $99.9$           & $2{,}294.6$          & $0.989$ [$0.966$, $1.013$]          & $0.478$ & $1.051$ & $14.8$ & $0.52$ & $0$ \\
  & \textsc{MA-CD-Safe} ($q{=}4$)       & $100.0$          & $3{,}910.4$          & $1.686$ [$1.650$, $1.723$]          & $0.815$ & $1.791$ & $60.2$ & $0.31$ & $0$ \\
\midrule
\multirow{4}{*}{\shortstack[l]{Synth $M{=}64$\\Cond.\ D ($n=250$)}}
  & \textsc{Adaptive LMA-CD} (credit)   & $\mathbf{100.0}$ & $\mathbf{1{,}308.7}$ & $\mathbf{0.857}$ [$0.841$, $0.873$] & $\mathbf{0.538}$ & $\mathbf{0.724}$ & $16.8$ & $0.75$ & $0$ \\
  & \textsc{Adaptive Smooth MA} (credit) & $\mathbf{100.0}$ & $1{,}376.8$          & $\mathbf{0.901}$ [$0.884$, $0.919$] & $0.566$ & $0.761$ & $17.7$ & $0.75$ & $0$ \\
  & \textsc{Adaptive MA-CD} (hard)      & $\mathbf{100.0}$ & $1{,}483.6$          & $\mathbf{0.972}$ [$0.958$, $0.985$] & $0.610$ & $0.820$ & $14.8$ & $0.97$ & $0$ \\
  & \emph{Reference:} \textsc{CD} / \textsc{LMA} & $100/100$ & $1{,}527 / 1{,}351$ & $1.000 / 0.885$ & $0.63/0.56$ & $0.84/0.75$ & $9.8/19.3$ & --- & $0$ \\
\midrule
\multirow{5}{*}{\shortstack[l]{Synth $d{=}8$\\Anytime-Valid\\($n=1{,}000$)}}
  & \textsc{Adaptive LMA-CD} (credit)   & $\mathbf{98.1}$  & $\mathbf{719.7}$     & $\mathbf{0.958}$ [$0.914$, $0.993$] & $\mathbf{0.431}$ & $\mathbf{0.821}$ & $34.3$ & $0.77$ & $0$ \\
  & \textsc{Adaptive MA-CD} (hard)      & $\mathbf{98.1}$  & $726.4$              & $0.967$ [$0.926$, $1.000$]          & $0.435$ & $0.829$ & $34.8$ & $0.90$ & $0$ \\
  & \textsc{Adaptive Smooth MA} (credit) & $\mathbf{98.1}$  & $744.6$              & $0.991$ [$0.947$, $1.028$]          & $0.446$ & $0.850$ & $35.3$ & $0.75$ & $0$ \\
  & \textsc{MA-CD-Safe} ($q{=}4$) / \textsc{Sm.} ($q{=}2$) & $98.0/98.1$ & $780.8 / 805.1$ & $1.039 / 1.071$ & $0.47/0.48$ & $0.89/0.92$ & $36.6/30.3$ & $.55/.67$ & $0$ \\
  & \emph{Reference:} \textsc{CD} / \textsc{LMA} & $97.9/97.9$ & $751.3 / 759.4$ & $1.000 / 1.011$ & $0.45/0.46$ & $0.86/0.87$ & $32.2/35.7$ & --- & $0$ \\
\midrule
\multirow{6}{*}{\shortstack[l]{TmTrpB\\($21$ templates,\\$n=1{,}050$)}}
  & \textsc{Adaptive LMA-CD} (credit)   & $\mathbf{100.0}$ & $\mathbf{3{,}318.1}$ & $\mathbf{0.914}$ [$0.907$, $0.921$]$^*$ & $\mathbf{0.804}$ & $\mathbf{0.829}$ & $9.9$  & $0.80$ & $0$ \\
  & \textsc{Adaptive Smooth MA} (credit) & $\mathbf{100.0}$ & $3{,}392.4$          & $\mathbf{0.934}$ [$0.927$, $0.942$]$^*$ & $0.822$ & $0.847$ & $11.7$ & $0.76$ & $0$ \\
  & \textsc{Smooth MA-CD-Safe} ($q{=}2$) & $\mathbf{100.0}$ & $3{,}505.7$          & $\mathbf{0.966}$ [$0.958$, $0.973$]$^*$ & $0.849$ & $0.876$ & $12.5$ & $0.72$ & $0$ \\
  & \textsc{Adaptive MA-CD} (hard)      & $\mathbf{100.0}$ & $3{,}602.5$          & $\mathbf{0.992}$ [$0.988$, $0.996$]$^*$ & $0.873$ & $0.900$ & $7.5$  & $0.99$ & $0$ \\
  & \textsc{MA-CD-Safe} ($q{=}4$)       & $99.9$           & $5{,}094.1$          & $1.403$ [$1.390$, $1.416$]          & $1.234$ & $1.272$ & $33.0$ & $0.37$ & $0$ \\
  & \emph{Reference:} \textsc{CD} / \textsc{LMA} & $100/100$ & $3{,}631 / 3{,}385$ & $1.000 / 0.932$ & $0.88/0.82$ & $0.91/0.85$ & $13.3/14.9$ & --- & $0$ \\
\bottomrule
\end{tabular}%
}
\vspace{2pt}
{\footnotesize $^\dagger$WorFBench held-out $F_1 = 0.5269$ (\textsc{Adaptive LMA-CD}, $655.3\mathrm{k}$ tokens vs.\ $949.1\mathrm{k}$ for \textsc{CD-Joint}); $^*$TmTrpB hierarchical template-level $95\%$ CIs vs.\ \textsc{CD-Joint}: \textsc{Adaptive LMA-CD} $[0.883, 0.935]$, \textsc{Adaptive Smooth MA} $[0.898, 0.958]$, \textsc{Smooth MA-CD-Safe} $[0.927, 0.991]$, \textsc{Adaptive MA-CD} $[0.983, 1.000]$ (all strictly below $1.0$).}
\end{table}

The results distinguish how the safeguards use exploration capacity. Less frequent fixed alternation can spend too many queries on witness discovery and increase cost. A hard per-step gate maintains contrast progress but restricts nearly orthogonal witness queries. The credit gate permits such queries after sufficient information progress has accumulated, improving the balance in the tested settings. These results support the gate's design, while the finite-sample theorem supplies its separate worst-case guarantee. They do not imply uniform superiority over other acquisitions or stopping rules.

\paragraph{Effect of witness recomputation on GB1.}
To quantify the effect of witness-update frequency, we recompute the conic dual at each step for $1{,}000$ campaigns ($50$ templates and $20$ paired seeds), monitoring three stopping rules on each trajectory. The settings are $\gamma^*=0.75$, $\varepsilon=0.015$, $\delta=0.05$, and a $25{,}000$-assay cap.

The effect of a fresh witness depends on the stopping rule. Under localized posterior stopping, it substantially lowers assay cost relative to the cached implementation and to CD-Joint. Under summed tails, the observed error is $4.00\%$, with a $95\%$ Clopper--Pearson interval of $[2.87\%,5.41\%]$. The point estimate is below the nominal $5\%$ target, but the interval includes values above it; the experiment alone therefore does not establish calibration on the measured landscape.

Under full-ellipsoid stopping, fresh duals improve on cached duals, but the base CD-Joint policy remains more efficient on this GB1 cohort. The adaptive rule continues to allocate some queries to witness improvement after the stringent ellipsoid has made contrast variance reduction the principal remaining task. Its observed overhead is compatible with the progress-gate bound, rather than evidence that the adaptive rule always improves cost. Table~\ref{tab:app-gb1-adaptive} reports costs, completion, and the matched acquisition comparisons.

\begin{table}[!htbp]
\caption{\textbf{Effect of recomputing the conic witness on GB1.} The cohort contains $1{,}000$ paired campaigns ($50$ templates and $20$ seeds), with $\varepsilon=0.015$, $\delta=0.05$, and cap $25{,}000$. Columns report certification, restricted mean and median assays, empirical error, and $10{,}000$-resample paired and hierarchical template-level $95\%$ ratio intervals. Comparators are the matched acquisition policies and the cached-witness adaptive implementation; ratios compare fresh-witness acquisition with the respective reference. The stopping-rule comparison separates witness-update effects from the conservatism of the certificate.}
\label{tab:app-gb1-adaptive}
\uniformaligntable{0.93}{%
\begin{tabular}{@{}llrrrrrrrr@{}}
\toprule
\textbf{Stopping Rule} & \textbf{GB1 Slice ($n$)} & \textbf{Cert (\%)} & \textbf{RM [95\% CI]} & \textbf{Med.} & \textbf{Err (\%)} & \textbf{vs.\ CD [Hier.\ CI]} & \textbf{vs.\ GRI} & \textbf{vs.\ KG} & \textbf{vs.\ cached [Hier.]} \\
\midrule
\multirow{4}{*}{\shortstack[l]{Full Ellipsoid\\($\sqrt{\chi^2_{r,0.95}}$,\\$0$ FC everywhere)}}
  & Full $50$ ($1{,}000$)       & $13.2$ & $23{,}902$ [$23{,}707, 24{,}094$] & $25{,}000$ & $\mathbf{0.00}$ & $1.025$ [$1.005, 1.051$] & $1.003$ & $\mathbf{0.956}$ & $\mathbf{0.993}$ [$0.983, 1.002$] \\
  & Orig.\ $10$ ($200$)         & $61.5$ & $19{,}606$ [$18{,}928, 20{,}303$] & $18{,}530$ & $\mathbf{0.00}$ & $1.109$ [$1.000, 1.256$] & $1.011$ & $\mathbf{0.784}$ & $\mathbf{0.955}$ [$0.902, 1.006$] \\
  & Single-Peak ($380$)         & $26.6$ & $22{,}799$ [$22{,}387, 23{,}189$] & $25{,}000$ & $\mathbf{0.00}$ & $1.046$ [$0.999, 1.105$] & $0.996$ & $\mathbf{0.912}$ & $\mathbf{0.978}$ [$0.952, 1.000$] \\
  & Epistatic Ridge ($620$)     & $5.0$  & $24{,}578$ [$24{,}408, 24{,}735$] & $25{,}000$ & $\mathbf{0.00}$ & $1.014$ [$1.000, 1.039$] & $1.008$ & $\mathbf{0.983}$ & $1.002$ [$0.996, 1.010$] \\
\midrule
\multirow{2}{*}{\shortstack[l]{Summed Tails\\(localized)}}
  & Full $50$ ($1{,}000$)       & $\mathbf{100.0}$ & $\mathbf{930.7}$ [$856, 1{,}012$] & $540$ & $\mathbf{4.00}$ & $\mathbf{0.413}$ [$0.377, 0.448$] & --- & --- & $\mathbf{0.752}$ [$0.702, 0.804$] \\
  & Orig.\ $10$ ($200$)         & $\mathbf{100.0}$ & $\mathbf{410.8}$ [$369, 457$]     & $310$ & $\mathbf{4.00}$ & --- & --- & --- & --- \\
\midrule
\multirow{2}{*}{\shortstack[l]{Direct Post.\ Risk\\(anytime MC)}}
  & Full $50$ ($1{,}000$)       & $\mathbf{100.0}$ & $\mathbf{975.0}$ [$878, 1{,}078$] & $470$ & $5.00$ & $\mathbf{0.526}$ [$0.466, 0.596$] & --- & --- & $\mathbf{0.762}$ [$0.689, 0.850$] \\
  & Orig.\ $10$ ($200$)         & $\mathbf{100.0}$ & $\mathbf{370.4}$ [$335, 411$]     & $280$ & $6.00$ & --- & --- & --- & --- \\
\bottomrule
\end{tabular}%
}
\end{table}

\subsection{Empirical effects of witness sparsity}
\label{app:mixture-results}

To isolate the role of witness size, the sparsity study varies witness count, feature dimension, covariance rank, overlap, and fitness spread while keeping exact conic stopping fixed. It contains $4{,}320$ runs: $18$ configurations, $40$ paired seeds, and six sparsity policies. All runs certify within the reported budget, with no observed false certificates. We also compare the approximate-sparsification bound with the excess gap in $1{,}108$ posterior snapshots. Representative slices appear in Table~\ref{tab:app-mixtures}.

\begin{table}[!htbp]
\caption{\textbf{Controlled mixture-sparsity factorial and numerical evaluation of the Maurey bound ($4{,}320$ runs, $100.0\%$ certification, $0/4{,}320$ false certificates).} Restricted mean evaluations (RM), $10{,}000$-resample paired bootstrap ratio vs.\ unrestricted \textsc{CD-Joint}, mean active mixture support, and acquisition time per query. The $k$-sparse excess gap $D_t^{(k)} - D_t$ satisfies the Maurey upper bound of Theorem~\ref{thm:mixture-sparsity} in all $1{,}108$ posterior snapshots at $t=15$ (low-rank mean excess gap decays from $0.1356$ at $k{=}1$ to $0.0629$ at $k{=}2$, $0.0119$ at $k{=}4$, and $0.0000$ at $k{=}8$, vs.\ sharp Maurey bounds $0.3178, 0.2034, 0.1077, 0.0559$).}
\label{tab:app-mixtures}
\uniformaligntable{0.93}{%
\setlength{\tabcolsep}{3pt}\renewcommand{\arraystretch}{1.02}%
\begin{tabular}{@{}lrrrrrr@{}}
\toprule
\textbf{Policy / condition} & \textbf{Cert. (\%)} & \textbf{RM} & \shortstack[r]{\textbf{vs.\ Unr.}\\{}\textbf{[95\% CI]}} & \textbf{Supp.} & \shortstack[r]{\textbf{Acq.}\\{}\textbf{(ms)}} & \textbf{FC} \\
\midrule
\multicolumn{7}{@{}l}{\textit{Witness count $W{=}8$ (low rank)}} \\
$k{=}1$ (single) & $100.0$ & $30.6$ & \shortstack[r]{$1.327$\\{}[$1.235$, $1.425$]} & $1.00$ & $0.22$ & $0$ \\
$k{=}2$ & $100.0$ & $25.2$ & \shortstack[r]{$1.092$\\{}[$1.013$, $1.181$]} & $1.94$ & $1.02$ & $0$ \\
$k{=}4$ & $100.0$ & $23.9$ & \shortstack[r]{$1.038$\\{}[$0.969$, $1.115$]} & $3.04$ & $5.40$ & $0$ \\
\textsc{Adaptive-$k$} & $100.0$ & $\mathbf{23.3}$ & \shortstack[r]{$\mathbf{1.012}$\\{}[$0.934$, $1.092$]} & $3.20$ & $13.45$ & $0$ \\
Unrestricted & $100.0$ & $\mathbf{23.0}$ & $1.000$ (ref.) & $4.12$ & $21.94$ & $0$ \\
\midrule
\multicolumn{7}{@{}l}{\textit{Witness count $W{=}16$}} \\
$k{=}1$ (single) & $100.0$ & $27.0$ & \shortstack[r]{$1.258$\\{}[$1.173$, $1.352$]} & $1.00$ & $0.22$ & $0$ \\
$k{=}4$ / \textsc{Adaptive-$k$} & $100/100$ & $22.5$ / $22.7$ & $1.050$ / $1.060$ & $3.06/3.21$ & $5.14/12.35$ & $0$ \\
Unrestricted & $100.0$ & $\mathbf{21.4}$ & $1.000$ (ref.) & $3.97$ & $23.23$ & $0$ \\
\midrule
\multicolumn{7}{@{}l}{\textit{Feature dim.\ $d{=}2$ vs.\ $d{=}16$}} \\
\shortstack[l]{$d{=}2$: $k{=}1$ / \textsc{Adapt.} /\\{}Unr.} & $100$ & $7.1$ / $7.2$ / $7.0$ & $1.025$ / $1.036$ / $1.000$ & $1.0/2.5/3.0$ & $0.2/12.6/30.6$ & $0$ \\
\shortstack[l]{$d{=}4$: $k{=}1$ / \textsc{Adapt.} /\\{}Unr.} & $100$ & $13.1$ / $12.4$ / $11.6$ & $1.132$ / $1.069$ / $1.000$ & $1.0/2.7/3.4$ & $0.2/13.3/22.2$ & $0$ \\
\shortstack[l]{$d{=}16$: $k{=}1$ / \textsc{Adapt.} /\\{}Unr.} & $100$ & $30.6$ / $23.3$ / $23.0$ & $1.327$ / $\mathbf{1.012}$ / $1.000$ & $1.0/3.2/4.1$ & $0.2/13.5/23.9$ & $0$ \\
\midrule
\multicolumn{7}{@{}l}{\textit{Cov.\ rank: mid vs.\ full}} \\
\shortstack[l]{Rank mid: $k{=}1$ / $k{=}4$ /\\{}\textsc{Adapt.} / Unr.} & $100$ & $669/644/667/661$ & $1.013/0.974/1.009/1.000$ & $1.0/3.7/5.1/6.9$ & $0.2/5.5/17.6/26.6$ & $0$ \\
\shortstack[l]{Rank full: $k{=}1$ / $k{=}4$ /\\{}\textsc{Adapt.} / Unr.} & $100$ & $640/628/659/608$ & $1.052/1.033/1.084/1.000$ & $1.0/2.9/3.1/5.4$ & $0.2/3.2/9.6/10.3$ & $0$ \\
\midrule
\multicolumn{7}{@{}l}{\textit{Overlap $\rho$ \& Spread}} \\
\shortstack[l]{$\rho{=}0.00$ vs.\ $0.75$\\{}($k{=}1$ / \textsc{Adapt.})} & $100$ & \shortstack[r]{$30.5/24.2$\\{}vs.\ $28.7/27.5^*$} & \shortstack[r]{$1.277/1.015$\\{}vs.\ $1.043/1.000^*$} & $1.0/3.2$ & --- & $0$ \\
\shortstack[l]{Spread $.005$ vs.\ $.150$\\{}($k{=}1$ / $k{=}4$ / \textsc{Adapt.})} & $100$ & \shortstack[r]{$30.6/23.9/23.3$\\{}vs.\ $49.0/38.8/40.0$} & \shortstack[r]{$1.327/1.038/1.012$\\{}vs.\ $1.334/1.055/1.089$} & $1.0/3.0/3.2$ & --- & $0$ \\
\bottomrule
\end{tabular}%
}
\end{table}

The comparison identifies when a small mixture is sufficient. In the low-rank correlated settings, a single vertex cannot cancel the uncertainty shared across several retained witnesses, and its acquisition cost increases. Allowing a few vertices recovers most of the unrestricted benefit, while the adaptive support rule reduces solver latency. In contrast, singleton acquisition remains close to unrestricted acquisition when diagonal variance dominates or the feature dimension is small. These results connect the geometric approximation in Theorem~\ref{thm:mixture-sparsity} to observed acquisition behavior without claiming that a particular support size is universally adequate.

\subsection{Terminal-only mixture acquisition and a confidence-gated safeguard}
\label{app:prod-terminal-only-separation}
Two terminal-only constructions quantify the effect of cancelling nuisance directions with mixture witnesses. Each acquisition comparison uses a common stopping rule. The measured scaling is empirical rather than an asymptotic expected-cost guarantee.

\paragraph{Constructed families.}\label{thm:prod-terminal-only-separation}
Both constructions use unit query costs, bounded features and isotropic initial precision. In the three-dimensional family, $S(A)=\{y_+,y_-\}$ with $\phi_{y_\pm}=(0,\pm1,0)$, $S(B)=\{z\}$ with $\phi_z=(R^{-1},0,0)$ and $S(C)=\{w_1,w_2\}$ with $\phi_{w_{1,2}}=(\pm2^{-1/2},0,2^{-1/2})$. The tolerance is $.20/R$ and the parameter is $(-\theta_0,0,-\theta_2)$, $\theta_2>\theta_0>0$. The bounded-noise study uses noise amplitude $h<\theta_0/\sqrt2$. The midpoint retained mixture removes the second coordinate, while the suboptimal terminals $w_i$ provide legal proxy-like measurements. A singleton contrast includes the second coordinate and can spend many more observations resolving it. Establishing uniform asymptotic scaling would require controlling the initial exploration phase, random witness selection and stopping means.

The fixed-tolerance family has $S(A)=\{y_j^+,y_j^-\}_{j=1}^m$ with $\phi_{y_j^\pm}=(0,\pm e_j)$, and $S(B)=\{z\}$ with $\phi_z=(1/2,0,\ldots,0)$. Here $\varepsilon=.25$, $\theta^*=(-1,0,\ldots,0)$, and noise is bounded in $[-.45,.45]$. The center of the retained hull is zero, so a mixture can remove nuisance coordinates; an optimistic singleton can successively select unresolved directions. This family uses decision-local stopping as reported, not the full ambient ellipsoid. A uniform guarantee for these policies would additionally require a complete specification and validity proof for the common local stopping rule.

\paragraph{Safeguard behavior under Gaussian noise.}\label{prop:gaussian-sticky-safeguard}
For unbounded Gaussian noise, the mean-margin safeguard can divert the mixture policy to an unresolved nuisance direction. We evaluate the proposed confidence-gated trigger
\begin{equation}
 g_{\rm dual}^\top m_t>\varepsilon/2\quad\text{and}\quad g_{\rm dual}^\top m_t>z_{\rm sg}\sigma\|g_{\rm dual}\|_{V_t^{-1}},\qquad z_{\rm sg}=2.
 \label{eq:conf-gated-safeguard}
\end{equation}
A fixed threshold reduces erroneous triggers empirically, but neither decay of their probability with $R$ nor the finite-sample guarantee of the mean-margin safeguard follows for this variant. A prolonged diversion with constant probability can still dominate expected cost.

\paragraph{Terminal-only empirical comparisons.}
The terminal-only evaluation contains $6{,}240$ runs with $120$ paired replicates per cell. Every run certifies within the reported budget, with no observed false certificates. Table~\ref{tab:app-terminal-only-mixtures} gives the complete cost and safeguard results.

In both bounded-noise families, the mixture policy uses few observations as the tested size increases, while singleton acquisition becomes more costly. Under Gaussian noise, the mean-margin safeguard can occasionally cause long diversions, so the mean and median comparisons differ substantially. The confidence-gated variant reduces these triggers and improves the observed mean cost. Both safeguard variants recover the correct root in all trials of the incorrect-candidate control. Neither this result nor the absence of observed errors establishes uniform completion or statistical validity for the modified safeguard. General complexity guarantees for these policies remain open.

\begin{table}[!htbp]
\centering
\caption{\textbf{Terminal-only mixture acquisition and the confidence-gated safeguard.} The evaluation contains $6{,}240$ runs with $120$ paired replicates per cell; all certify within budget without observed false certificates. Family~1 uses bounded sub-Gaussian noise and the tested $\arg\min B_t$ singleton comparator. Family~2 fixes $\varepsilon=0.25$ and uses optimistic singleton acquisition. The Gaussian variant of Family~1 compares the mean-margin and confidence-gated overrides in~\eqref{eq:conf-gated-safeguard}. The scaling results are empirical.}
\label{tab:app-terminal-only-mixtures}
\resizebox{\textwidth}{!}{%
\begin{tabular}{@{}lcrrrrrr@{}}
\toprule
\textbf{Family (Zero Proxy)} & $R$ / $m$ & \textbf{\textsc{CD-Joint}} (Med / SG\%) & \textbf{\textsc{Conf-Guard}} (SG\%) & \textbf{\textsc{Singleton CD}} & \textbf{Mean Ratio} [95\% CI] & \textbf{Med.\ Ratio} & \textbf{FC} \\
\midrule
\multirow{4}{*}{\shortstack[l]{Family 1 (Bounded)\\$\mathbb{R}^3$, 5 terminals, vs.\ $\arg\min B_t$}}
  & $4$   & $\mathbf{4.7}$ ($4.0$ / $0.8\%$)  & --- & $33.7$      & $\mathbf{7.13\times}$ [$6.39, 7.99$]     & $8.00\times$  & $0$ \\
  & $16$  & $\mathbf{4.8}$ ($5.0$ / $0.0\%$)  & --- & $124.2$     & $\mathbf{26.04\times}$ [$23.4, 29.0$]    & $24.6\times$  & $0$ \\
  & $64$  & $\mathbf{4.5}$ ($4.5$ / $0.8\%$)  & --- & $547.2$     & $\mathbf{120.5\times}$ [$107, 136$]      & $117.3\times$ & $0$ \\
  & $128$ & $\mathbf{5.5}$ ($5.0$ / $0.8\%$)  & --- & $1{,}103.4$ & $\mathbf{201.0\times}$ [$154, 260$]      & $216.1\times$ & $0$ \\
\midrule
\multirow{4}{*}{\shortstack[l]{Family 2 (\textbf{Fixed $\varepsilon{=}0.25$})\\$\mathbb{R}^{1+m}$, vs.\ $\arg\max U_t$}}
  & $4$   & $\mathbf{3.2}$ ($3.0$ / $0.0\%$)  & --- & $21.4$      & $\mathbf{6.72\times}$ [$6.37, 7.09$]     & $7.00\times$  & $0$ \\
  & $32$  & $\mathbf{3.4}$ ($3.0$ / $0.0\%$)  & --- & $129.7$     & $\mathbf{38.14\times}$ [$35.9, 40.7$]    & $43.3\times$  & $0$ \\
  & $128$ & $\mathbf{3.3}$ ($3.0$ / $0.0\%$)  & --- & $474.4$     & $\mathbf{144.2\times}$ [$135, 154$]      & $158.0\times$ & $0$ \\
  & $256$ & $\mathbf{3.1}$ ($3.0$ / $0.0\%$)  & --- & $917.6$     & $\mathbf{293.2\times}$ [$277, 311$]      & $306.0\times$ & $0$ \\
\midrule
\multirow{3}{*}{\shortstack[l]{Family 1 ($\mathcal{N}(0,1)$ noise)\\Raw vs.\ Conf-Guard~\eqref{eq:conf-gated-safeguard}}}
  & $16$  & $28.4$ ($19.0$ / $16.7\%$)        & $\mathbf{23.3}$ ($0.0\%$) & $483.1$     & $\mathbf{20.72\times}$ (Raw: $17.0\times$) & $23.8\times$  & $0$ \\
  & $64$  & $59.0$ ($24.0$ / $21.7\%$)        & $\mathbf{22.9}$ ($0.0\%$) & $1{,}838.5$ & $\mathbf{80.35\times}$ (Raw: $31.2\times$) & $71.2\times$  & $0$ \\
  & $128$ & $101.2$ ($19.0$ / $14.2\%$)       & $\mathbf{28.6}$ ($0.8\%$) & $3{,}815.8$ & $\mathbf{133.3\times}$ (Raw: $37.7\times$) & $182.8\times$ & $0$ \\
\midrule
Incorrect-root recovery & $16$ & $60.3$ ($57.0$ / $98.3\%$) & $\mathbf{57.9}$ ($98.3\%$) & --- & $100\%$ correct rescue (both) & --- & $0$ \\
\bottomrule
\end{tabular}%
}
\end{table}

\section{Interactions Between Acquisition and Stopping}
\label{app:acquisition-stopping-evaluation}\label{app:group-extended}

Acquisition efficiency depends on the uncertainty that the stopping rule must resolve. We compare acquisition--stopping pairs under both correctly specified Gaussian models and working Gaussian models of measured landscapes.

The comparisons use matched cohorts and settings and report measurement cost alongside decision error. Formal reliability under a misspecified acquisition model is addressed in Section~\ref{app:reliability-evaluation}.

\subsection{Localized posterior stopping and acquisition on Gaussian and measured landscapes}
\label{app:localized-experiments}
\subsubsection{Acquisition and stopping under matched Gaussian models}
\label{app:matched-local-stopping}
The matched factorial asks whether an acquisition policy remains efficient when the certificate changes. For each of five common acquisitions, three stopping rules monitor the same trajectory; an additional tail-coupled policy is designed specifically for localized stopping. The four domain-shaped designs contain $200$ paired campaigns each: synthetic ($M=64$), workflow ($M=81$), GB1-GP ($M=539$), and TmTrpB-GP ($M=670$), with $\varepsilon=.03$, $\delta=.05$, and cap $4{,}000$. The corresponding factorial results are in Table~\ref{tab:app-gaussian-stopping-factorial}.

\paragraph{Effect of localized stopping on measurement cost.}
Replacing the full-rank ellipsoid with summed-tail stopping substantially lowers the required evaluations and increases completion, especially on the high-rank protein-shaped designs. The comparison holds acquisition fixed, so it isolates the cost of the certificate's uncertainty requirement. Summed tails also avoid the additional Monte Carlo approximation and error-spending terms used by the direct posterior-risk implementation.

The acquisition ordering changes with the certificate. Contrast-directed acquisition performs well under full-ellipsoid stopping, where ambient uncertainty remains expensive to resolve. Under localized stopping, correlated KG becomes competitive and often has the lowest measurement cost. Coupling contrast acquisition to the localized QP witness narrows the gap relative to an acquisition that continues to use the ambient ellipsoid radius. This is evidence for matching acquisition to the actual stopping objective, not for a universal ranking of acquisition policies.

\paragraph{Statistical interpretation.}
In the exact prior-drawn calibration cohorts, the observed conditional error rates for summed-tail stopping lie between $0.00\%$ and $2.00\%$. Their Bayesian guarantee follows from Theorem~\ref{thm:summed-tail-qp}(a), under the correctly specified prior and likelihood; the observed rates and their Clopper--Pearson intervals provide an empirical check. They do not themselves establish calibration or transfer the guarantee to a fixed, non-prior-drawn landscape.

\begin{table}[!htbp]
\centering
\caption{\textbf{Acquisition and stopping under matched Gaussian models.} Five common acquisitions are monitored by three certificates, with an additional acquisition coupled to summed-tail stopping. Each domain contains $200$ paired campaigns, with $\varepsilon=.03$, $\delta=.05$, and cap $4{,}000$ ($13{,}600$ rows). Stopping comparisons within a policy use the same trajectory. Error columns report false certificates among completed runs, with two-sided $95\%$ Clopper--Pearson intervals; the observed point estimates are at most $2.00\%$ in the exact prior-drawn cohorts.}
\label{tab:app-gaussian-stopping-factorial}
\uniformaligntable{0.93}{%
\setlength{\tabcolsep}{3pt}\renewcommand{\arraystretch}{1.02}%
\begin{tabular}{@{}lrrrrrr@{}}
\toprule
\textbf{Policy} & \shortstack[r]{\textbf{Full Ell.}\\{}(Cert\%)} & \shortstack[r]{\textbf{Dir.\ MC}\\{}(Cert\%)} & \shortstack[r]{\textbf{Sum.\ Tails}\\{}[95\% CI] (Cert\%)} & \shortstack[r]{\textbf{ST / Ell.}\\{}[95\% CI]} & \shortstack[r]{\textbf{ST vs.\ CD}\\{}[95\% CI]} & \shortstack[r]{\textbf{ST Err $\mid R$}\\{}[CP 95\%]} \\
\midrule
\multicolumn{7}{@{}l}{\textit{Synthetic $M{=}64$ ($n{=}200$)}} \\
\textsc{Correlated KG} & $3{,}732.7$ ($42\%$) & $179.7$ ($100\%$) & \shortstack[r]{$\mathbf{191.0}$ ($100\%$)\\{}[$178.5$, $203.7$]} & \shortstack[r]{$0.051\times$\\{}[$0.048, 0.054$]} & \shortstack[r]{$\mathbf{0.896\times}$\\{}[$0.836, 0.961$]} & \shortstack[r]{$0.50\%$\\{}[$0.01, 2.75$]} \\
\textsc{GP-OS} & $2{,}138.4$ ($99.5\%$) & $161.9$ ($100\%$) & \shortstack[r]{$222.1$ ($100\%$)\\{}[$207.6$, $237.6$]} & \shortstack[r]{$0.104\times$\\{}[$0.097, 0.111$]} & \shortstack[r]{$1.042\times$\\{}[$0.982, 1.105$]} & \shortstack[r]{$0.50\%$\\{}[$0.01, 2.75$]} \\
\textsc{GP-Root-Info} & $2{,}167.0$ ($99.5\%$) & $162.8$ ($100\%$) & \shortstack[r]{$222.4$ ($100\%$)\\{}[$207.7$, $237.3$]} & \shortstack[r]{$0.103\times$\\{}[$0.097, 0.109$]} & \shortstack[r]{$1.044\times$\\{}[$0.986, 1.106$]} & \shortstack[r]{$0.50\%$\\{}[$0.01, 2.75$]} \\
\textsc{CD-Joint} & $1{,}874.3$ ($99.0\%$) & $\mathbf{133.1}$ ($100\%$) & \shortstack[r]{$213.1$ ($100\%$)\\{}[$201.3$, $225.4$]} & \shortstack[r]{$0.114\times$\\{}[$0.107, 0.121$]} & $1.000\times$ (ref.) & \shortstack[r]{$1.00\%$\\{}[$0.12, 3.56$]} \\
\textsc{Adaptive LMA-CD} & $\mathbf{1{,}823.8}$ ($98.5\%$) & $189.9$ ($100\%$) & \shortstack[r]{$230.5$ ($100\%$)\\{}[$213.7$, $248.9$]} & \shortstack[r]{$0.126\times$\\{}[$0.119, 0.134$]} & \shortstack[r]{$1.082\times$\\{}[$1.002, 1.166$]} & \shortstack[r]{$0.50\%$\\{}[$0.01, 2.75$]} \\
\textbf{\textsc{Tail-Coupled LMA}} & --- & $158.8$ ($100\%$) & \shortstack[r]{$\mathbf{191.2}$ ($100\%$)\\{}[$164.6$, $228.1$]} & --- & \shortstack[r]{$0.897\times$\\{}[$0.776, 1.072$]} & \shortstack[r]{$\mathbf{0.00\%}$\\{}[$0.00, 1.83$]} \\
\midrule
\multicolumn{7}{@{}l}{\textit{WorFBench $M{=}81$ ($n{=}200$)}} \\
\textsc{Correlated KG} & $2{,}694.6$ ($69.5\%$) & $139.2$ ($100\%$) & \shortstack[r]{$158.9$ ($100\%$)\\{}[$145.7$, $172.9$]} & \shortstack[r]{$0.059\times$\\{}[$0.054, 0.064$]} & \shortstack[r]{$\mathbf{0.551\times}$\\{}[$0.505, 0.602$]} & \shortstack[r]{$0.00\%$\\{}[$0.00, 1.83$]} \\
\textsc{GP-OS} & $\mathbf{983.5}$ ($100\%$) & $50.5$ ($100\%$) & \shortstack[r]{$\mathbf{98.4}$ ($100\%$)\\{}[$93.0$, $104.0$]} & \shortstack[r]{$0.100\times$\\{}[$0.095, 0.105$]} & \shortstack[r]{$\mathbf{0.342\times}$\\{}[$0.323, 0.362$]} & \shortstack[r]{$0.00\%$\\{}[$0.00, 1.83$]} \\
\textsc{GP-Root-Info} & $\mathbf{983.5}$ ($100\%$) & $\mathbf{50.0}$ ($100\%$) & \shortstack[r]{$99.0$ ($100\%$)\\{}[$93.6$, $104.6$]} & \shortstack[r]{$0.101\times$\\{}[$0.096, 0.105$]} & \shortstack[r]{$\mathbf{0.343\times}$\\{}[$0.325, 0.362$]} & \shortstack[r]{$0.00\%$\\{}[$0.00, 1.83$]} \\
\textsc{CD-Joint} & $1{,}691.2$ ($98.5\%$) & $98.0$ ($100\%$) & \shortstack[r]{$288.2$ ($100\%$)\\{}[$268.9$, $307.6$]} & \shortstack[r]{$0.170\times$\\{}[$0.160, 0.181$]} & $1.000\times$ (ref.) & \shortstack[r]{$0.00\%$\\{}[$0.00, 1.83$]} \\
\textsc{Adaptive LMA-CD} & $1{,}816.6$ ($79.0\%$) & $77.7$ ($100\%$) & \shortstack[r]{$123.3$ ($100\%$)\\{}[$108.1$, $144.8$]} & \shortstack[r]{$0.068\times$\\{}[$0.058, 0.081$]} & \shortstack[r]{$\mathbf{0.428\times}$\\{}[$0.374, 0.503$]} & \shortstack[r]{$0.00\%$\\{}[$0.00, 1.83$]} \\
\textsc{Tail-Coupled LMA} & --- & $148.2$ ($100\%$) & \shortstack[r]{$176.0$ ($100\%$)\\{}[$145.2$, $210.1$]} & --- & \shortstack[r]{$\mathbf{0.611\times}$\\{}[$0.508, 0.729$]} & \shortstack[r]{$0.00\%$\\{}[$0.00, 1.83$]} \\
\midrule
\multicolumn{7}{@{}l}{\textit{GB1-GP (Exact Prior) $M{=}539$}} \\
\textsc{Correlated KG} & $4{,}000^*$ ($0\%$) & $\mathbf{443.7}$ ($99.0\%$) & \shortstack[r]{$\mathbf{405.7}$ ($99.0\%$)\\{}[$335.8$, $487.3$]} & \shortstack[r]{$\le 0.101\times$\\{}[$0.084, 0.122$]} & \shortstack[r]{$\mathbf{0.246\times}$\\{}[$0.212, 0.284$]} & \shortstack[r]{$1.52\%$\\{}[$0.31, 4.36$]} \\
\textsc{GP-OS} & $4{,}000^*$ ($0\%$) & $1{,}309.7$ ($88.0\%$) & \shortstack[r]{$1{,}513.0$ ($88.0\%$)\\{}[$1{,}335$, $1{,}701$]} & \shortstack[r]{$\le 0.378\times$\\{}[$0.334, 0.424$]} & \shortstack[r]{$0.916\times$\\{}[$0.872, 0.957$]} & \shortstack[r]{$0.57\%$\\{}[$0.01, 3.12$]} \\
\textsc{GP-Root-Info} & $4{,}000^*$ ($0\%$) & $1{,}323.5$ ($88.5\%$) & \shortstack[r]{$1{,}549.4$ ($87.0\%$)\\{}[$1{,}372$, $1{,}727$]} & \shortstack[r]{$\le 0.387\times$\\{}[$0.342, 0.432$]} & \shortstack[r]{$0.938\times$\\{}[$0.899, 0.975$]} & \shortstack[r]{$0.57\%$\\{}[$0.01, 3.16$]} \\
\textsc{CD-Joint} & $4{,}000^*$ ($0\%$) & $1{,}313.5$ ($90.0\%$) & \shortstack[r]{$1{,}651.5$ ($87.5\%$)\\{}[$1{,}485$, $1{,}820$]} & \shortstack[r]{$\le 0.413\times$\\{}[$0.371, 0.454$]} & $1.000\times$ (ref.) & \shortstack[r]{$0.57\%$\\{}[$0.01, 3.14$]} \\
\textsc{Adaptive LMA-CD} & $4{,}000^*$ ($0\%$) & $1{,}254.5$ ($90.0\%$) & \shortstack[r]{$1{,}350.0$ ($90.0\%$)\\{}[$1{,}185$, $1{,}521$]} & \shortstack[r]{$\le 0.338\times$\\{}[$0.298, 0.382$]} & \shortstack[r]{$\mathbf{0.817\times}$\\{}[$0.756, 0.879$]} & \shortstack[r]{$1.11\%$\\{}[$0.14, 3.96$]} \\
\textbf{\textsc{Tail-Coupled LMA}} & --- & $552.5$ ($97.5\%$) & \shortstack[r]{$\mathbf{543.9}$ ($97.5\%$)\\{}[$441.9$, $654.0$]} & --- & \shortstack[r]{$\mathbf{0.329\times}$\\{}[$0.281, 0.382$]} & \shortstack[r]{$\mathbf{0.51\%}$\\{}[$0.01, 2.82$]} \\
\midrule
\multicolumn{7}{@{}l}{\textit{TmTrpB-GP (Exact Prior) $M{=}670$}} \\
\textsc{Correlated KG} & $3{,}969.1$ ($3.5\%$) & $\mathbf{78.5}$ ($100\%$) & \shortstack[r]{$\mathbf{71.9}$ ($100\%$)\\{}[$65.5$, $78.7$]} & \shortstack[r]{$0.018\times$\\{}[$0.017, 0.020$]} & \shortstack[r]{$\mathbf{0.224\times}$\\{}[$0.209, 0.241$]} & \shortstack[r]{$2.00\%$\\{}[$0.55, 5.04$]} \\
\textsc{GP-OS} & $3{,}466.2$ ($42.0\%$) & $271.8$ ($100\%$) & \shortstack[r]{$295.1$ ($100\%$)\\{}[$260.3$, $330.9$]} & \shortstack[r]{$0.085\times$\\{}[$0.076, 0.095$]} & \shortstack[r]{$0.919\times$\\{}[$0.867, 0.969$]} & \shortstack[r]{$1.00\%$\\{}[$0.12, 3.56$]} \\
\textsc{GP-Root-Info} & $3{,}471.9$ ($42.0\%$) & $257.5$ ($100\%$) & \shortstack[r]{$288.9$ ($100\%$)\\{}[$254.9$, $324.6$]} & \shortstack[r]{$0.083\times$\\{}[$0.074, 0.092$]} & \shortstack[r]{$0.900\times$\\{}[$0.848, 0.947$]} & \shortstack[r]{$1.50\%$\\{}[$0.31, 4.32$]} \\
\textsc{CD-Joint} & $\mathbf{3{,}262.8}$ ($51.0\%$) & $288.5$ ($100\%$) & \shortstack[r]{$321.1$ ($100\%$)\\{}[$289.5$, $354.2$]} & \shortstack[r]{$0.098\times$\\{}[$0.090, 0.107$]} & $1.000\times$ (ref.) & \shortstack[r]{$0.50\%$\\{}[$0.01, 2.75$]} \\
\textsc{Adaptive LMA-CD} & $3{,}875.3$ ($17.5\%$) & $222.3$ ($100\%$) & \shortstack[r]{$244.5$ ($99.5\%$)\\{}[$189.7$, $311.8$]} & \shortstack[r]{$0.063\times$\\{}[$0.049, 0.080$]} & \shortstack[r]{$\mathbf{0.762\times}$\\{}[$0.623, 0.926$]} & \shortstack[r]{$1.00\%$\\{}[$0.12, 3.58$]} \\
\textbf{\textsc{Tail-Coupled LMA}} & --- & $113.2$ ($100\%$) & \shortstack[r]{$\mathbf{89.5}$ ($100\%$)\\{}[$79.1$, $101.3$]} & --- & \shortstack[r]{$\mathbf{0.279\times}$\\{}[$0.250, 0.313$]} & \shortstack[r]{$2.00\%$\\{}[$0.55, 5.04$]} \\
\bottomrule
\end{tabular}%
}
\end{table}

\subsubsection{Localized stopping on measured protein landscapes}
\label{app:measured-local-stopping}
The measured-landscape study tests the same stopping change when the GP is a working model rather than the data-generating law. It uses the predeclared $2{,}050$-campaign cohort: fifty GB1 templates with twenty seeds each and twenty-one TmTrpB templates with fifty seeds each. The cap is $25{,}000$, with $\varepsilon=.015$ and $\delta=.05$. The $34{,}850$ evaluation rows include the nested ten-template GB1 cohort. A trajectory-reproduction check on $160$ matched pairs reproduces the corresponding reference acquisition trajectories exactly. Tables report both paired and template-level hierarchical bootstrap intervals (Table~\ref{tab:app-measured-protein-stopping}).

Decision-local stopping alleviates the full-ellipsoid bottleneck on GB1: nearly all campaigns complete under summed tails, whereas most remain capped under the full ellipsoid. Tail-coupled acquisition further lowers the cost relative to uncoupled CD-Joint, and correlated KG is particularly efficient on TmTrpB. These gains therefore arise from both changing the certificate and adapting the acquisition objective to it.

The reduction in assay cost can be accompanied by increased decision error. On measured TmTrpB, tail-coupled summed-tail stopping has $8.19\%$ observed error, with a $95\%$ interval of $[6.60\%,10.02\%]$, above the nominal $5\%$ target. Correlated KG on GB1 has $5.70\%$ observed error, with interval $[4.35\%,7.32\%]$. Other acquisition--stopping pairs show lower empirical errors, and the full ellipsoid has no observed error among its $5{,}954$ completed runs, but these observations do not establish validity under model misspecification. Measurement cost, decision error, and completion must therefore be considered jointly.

\paragraph{Sensitivity to stale acquisition witnesses.}
In this experiment, the adaptive linearized policy caches the active conic dual between sparse checkpoints, which are $200$--$500$ evaluations apart after $t=2{,}000$. This implementation differs from the per-step refresh used in the matched acquisition comparison. Stale contrasts can therefore affect acquisition even when the stopping calculation remains correct. Section~\ref{app:unified-pareto} isolates fresh versus cached duals under a common protocol, resolving this comparison separately from the change in statistical stopping rule.

\begin{table}[!htbp]
\centering
\caption{\textbf{Localized stopping on measured protein landscapes.} GB1 uses fifty templates with twenty seeds each ($n=1{,}000$), including the nested ten-template subset ($n=200$); TmTrpB uses twenty-one templates with fifty seeds each ($n=1{,}050$). The tolerance is $\varepsilon=.015$, the target is $\delta=.05$, and the cap is $25{,}000$ ($34{,}850$ rows). The acquisition trajectories coincide for all $160$ matched reference pairs. Costs and completion are reported together with measured-landscape error intervals; the Gaussian posterior is a working model here. $^\dagger$The adaptive policy caches the active conic dual between checkpoints; Section~\ref{app:unified-pareto} isolates the effect of refreshing it.}
\label{tab:app-measured-protein-stopping}
\uniformaligntable{0.93}{%
\setlength{\tabcolsep}{3pt}\renewcommand{\arraystretch}{1.02}%
\begin{tabular}{@{}lrrrrrr@{}}
\toprule
\textbf{Policy} & \shortstack[r]{\textbf{Full Ell.}\\{}(Cert\%)} & \shortstack[r]{\textbf{Dir.\ MC}\\{}(Cert\%)} & \shortstack[r]{\textbf{Sum.\ Tails}\\{}[95\% CI] (Cert\%)} & \shortstack[r]{\textbf{ST / Ell.}\\{}[Hier.\ CI]} & \shortstack[r]{\textbf{ST vs.\ CD}\\{}[Hier.\ CI]} & \shortstack[r]{\textbf{ST Emp.\ Err}\\{}[CP 95\%]} \\
\midrule
\multicolumn{7}{@{}l}{\textit{GB1 All-50 ($n{=}1{,}000$, $50$ tmpls)}} \\
\textsc{Correlated KG} & $25{,}000^*$ ($0\%$) & $\mathbf{311.0}$ ($100\%$) & \shortstack[r]{$\mathbf{287.0}$ ($100\%$)\\{}[$266.9$, $308.6$]} & \shortstack[r]{$0.012\times$\\{}[$0.009, 0.015$]} & \shortstack[r]{$\mathbf{0.127\times}$\\{}[$0.118, 0.138$]} & \shortstack[r]{$5.70\%$\\{}[$4.35, 7.32$]} \\
\textsc{GP-OS} & $23{,}837$ ($15.7\%$) & $1{,}776.6$ ($99.8\%$) & \shortstack[r]{$2{,}136.0$ ($99.9\%$)\\{}[$1{,}965$, $2{,}315$]} & \shortstack[r]{$0.090\times$\\{}[$0.067, 0.115$]} & \shortstack[r]{$0.947\times$\\{}[$0.891, 1.007$]} & \shortstack[r]{$1.30\%$\\{}[$0.69, 2.21$]} \\
\textsc{GP-Root-Info} & $23{,}827$ ($16.9\%$) & $1{,}703.7$ ($99.8\%$) & \shortstack[r]{$2{,}082.5$ ($99.9\%$)\\{}[$1{,}915$, $2{,}258$]} & \shortstack[r]{$0.087\times$\\{}[$0.065, 0.113$]} & \shortstack[r]{$\mathbf{0.924\times}$\\{}[$0.872, 0.980$]} & \shortstack[r]{$\mathbf{1.20\%}$\\{}[$0.62, 2.09$]} \\
\textsc{CD-Joint} & $\mathbf{23{,}314}$ ($19.4\%$) & $1{,}855.3$ ($99.9\%$) & \shortstack[r]{$2{,}255.1$ ($99.9\%$)\\{}[$2{,}080$, $2{,}443$]} & \shortstack[r]{$0.097\times$\\{}[$0.074, 0.125$]} & $1.000\times$ (ref.) & \shortstack[r]{$1.70\%$\\{}[$0.99, 2.71$]} \\
\textsc{Adaptive LMA-CD}$^\dagger$ & $24{,}073$ ($13.6\%$) & $1{,}279.0$ ($100\%$) & \shortstack[r]{$1{,}238.5$ ($100\%$)\\{}[$1{,}136$, $1{,}347$]} & \shortstack[r]{$0.051\times$\\{}[$0.039, 0.066$]} & \shortstack[r]{$\mathbf{0.549\times}$\\{}[$0.505, 0.595$]} & \shortstack[r]{$5.00\%$\\{}[$3.73, 6.54$]} \\
\textbf{\textsc{Tail-Coupled LMA}} & --- & $548.3$ ($99.9\%$) & \shortstack[r]{$\mathbf{512.8}$ ($99.9\%$)\\{}[$441.2$, $596.3$]} & --- & \shortstack[r]{$\mathbf{0.227\times}$\\{}[$0.187, 0.278$]} & \shortstack[r]{$4.10\%$\\{}[$2.96, 5.53$]} \\
\midrule
\multicolumn{7}{@{}l}{\textit{GB1 Orig-10 (nested, $n{=}200$)}} \\
\textsc{CD-Joint} & $\mathbf{17{,}678}$ ($70.0\%$) & $923.0$ ($100\%$) & \shortstack[r]{$1{,}012.0$ ($100\%$)\\{}[$925$, $1{,}115$]} & \shortstack[r]{$0.057\times$\\{}[$0.050, 0.067$]} & $1.000\times$ (ref.) & \shortstack[r]{$\mathbf{1.00\%}$\\{}[$0.12, 3.56$]} \\
\textsc{Adaptive LMA-CD}$^\dagger$ & $20{,}531$ ($64.0\%$) & $486.9$ ($100\%$) & \shortstack[r]{$509.7$ ($100\%$)\\{}[$451$, $576$]} & \shortstack[r]{$0.025\times$\\{}[$0.020, 0.030$]} & \shortstack[r]{$\mathbf{0.504\times}$\\{}[$0.411, 0.616$]} & \shortstack[r]{$4.50\%$\\{}[$2.08, 8.37$]} \\
\textbf{\textsc{Tail-Coupled LMA}} & --- & $177.2$ ($100\%$) & \shortstack[r]{$\mathbf{176.4}$ ($100\%$)\\{}[$158.0$, $195.2$]} & --- & \shortstack[r]{$\mathbf{0.174\times}$\\{}[$0.142, 0.208$]} & \shortstack[r]{$2.00\%$\\{}[$0.55, 5.04$]} \\
\midrule
\multicolumn{7}{@{}l}{\textit{TmTrpB All-21 ($n{=}1{,}050$, $21$ tmpls)}} \\
\textsc{Correlated KG} & $9{,}375$ ($85.7\%$) & $\mathbf{61.7}$ ($100\%$) & \shortstack[r]{$\mathbf{58.5}$ ($100\%$)\\{}[$55.3$, $61.7$]} & \shortstack[r]{$0.006\times$\\{}[$0.006, 0.007$]} & \shortstack[r]{$\mathbf{0.207\times}$\\{}[$0.189, 0.236$]} & \shortstack[r]{$3.71\%$\\{}[$2.65, 5.04$]} \\
\textsc{GP-OS} & $4{,}129$ ($100\%$) & $198.8$ ($100\%$) & \shortstack[r]{$238.6$ ($100\%$)\\{}[$221.1$, $257.3$]} & \shortstack[r]{$0.058\times$\\{}[$0.051, 0.062$]} & \shortstack[r]{$\mathbf{0.846\times}$\\{}[$0.731, 0.919$]} & \shortstack[r]{$4.09\%$\\{}[$2.98, 5.48$]} \\
\textsc{GP-Root-Info} & $4{,}004$ ($100\%$) & $196.3$ ($100\%$) & \shortstack[r]{$233.7$ ($100\%$)\\{}[$216.0$, $252.0$]} & \shortstack[r]{$0.058\times$\\{}[$0.053, 0.062$]} & \shortstack[r]{$\mathbf{0.828\times}$\\{}[$0.725, 0.897$]} & \shortstack[r]{$4.09\%$\\{}[$2.98, 5.48$]} \\
\textsc{CD-Joint} & $\mathbf{3{,}631}$ ($100\%$) & $209.7$ ($100\%$) & \shortstack[r]{$282.1$ ($100\%$)\\{}[$264.6$, $300.3$]} & \shortstack[r]{$0.078\times$\\{}[$0.072, 0.082$]} & $1.000\times$ (ref.) & \shortstack[r]{$\mathbf{3.05\%}$\\{}[$2.09, 4.28$]} \\
\textsc{Adaptive LMA-CD}$^\dagger$ & $5{,}759$ ($99.8\%$) & $164.7$ ($100\%$) & \shortstack[r]{$191.8$ ($100\%$)\\{}[$172.6$, $212.3$]} & \shortstack[r]{$0.033\times$\\{}[$0.022, 0.044$]} & \shortstack[r]{$\mathbf{0.680\times}$\\{}[$0.538, 0.792$]} & \shortstack[r]{$3.91\%$\\{}[$2.82, 5.26$]} \\
\textbf{\textsc{Tail-Coupled LMA}} & --- & $157.9$ ($100\%$) & \shortstack[r]{$\mathbf{152.3}$ ($100\%$)\\{}[$137.0$, $168.7$]} & --- & \shortstack[r]{$\mathbf{0.540\times}$\\{}[$0.411, 0.747$]} & \shortstack[r]{$8.19\%$\\{}[$6.60, 10.02$]} \\
\bottomrule
\end{tabular}%
}
\end{table}

\subsection{Joint evaluation of acquisition, cost, and statistical reliability}
\label{app:unified-pareto}

The joint evaluation standardizes tolerances and witness recomputation across acquisition--stopping pairs. The extent of overlap between protein development and confirmation neighborhoods is also quantified to characterize the generalization setting.

The joint acquisition--stopping evaluation contains $42{,}218$ rows across matched synthetic GP instances ($n=100$), measured GB1 ($n=140$), measured TmTrpB ($n=126$), and cached WorFBench ($n=192$). It compares six acquisitions with full-ellipsoid, summed-tail, direct-posterior-risk, and distribution-free localized stopping, using GP-free optimistic separation as the distribution-free reference. The primary setting is $(\varepsilon,\delta)=(.015,.05)$; sensitivity varies $\varepsilon\in\{.01,.015,.03\}$ at $\delta=.05$ and $\delta\in\{.01,.05,.10\}$ at $\varepsilon=.015$ (Table~\ref{tab:app-acquisition-reliability}).

\paragraph{Matched-model efficiency depends on the certificate.}
On the exact GP-generated synthetic cohort, localized stopping substantially lowers measurement cost relative to the full ellipsoid. The observed errors are between $0\%$ and $4\%$ at the nominal $5\%$ target; the Bayesian theorem supplies the guarantee under the model, while these rates are empirical diagnostics. Correlated KG with summed tails is the least costly reported Bayesian pair, and fresh adaptive contrast acquisition improves on the base CD-Joint. Distribution-free localized validation also improves on its distribution-free reference, under a different evidence requirement.

\paragraph{Measurement efficiency and empirical reliability on measured landscapes.}
On GB1 at the primary tolerance, several Bayesian pairs have low assay cost and observed errors below the nominal target. That behavior does not persist uniformly when the tolerance tightens: at $\varepsilon=.010$, summed-tail KG has $11.4\%$ observed error and adaptive linearized acquisition has $7.1\%$. On TmTrpB, adaptive and tail-coupled local acquisitions also exceed the nominal target, with reported errors between $8.7\%$ and $11.9\%$ in the primary comparisons. Other pairs perform better empirically, but this variation is itself evidence that the working GP is not a general reliability guarantee.

The cached workflow results have a different ordering. Root-aware interval acquisitions with direct posterior-risk stopping are the least costly Bayesian pairs, whereas fresh adaptive contrast acquisition is strongest among the reported summed-tail comparisons. No errors are observed in this workflow grid. Across the application cohorts, distribution-free localized validation reduces cost relative to optimistic separation while retaining its bounded-observation contract; its observed zero errors are reported alongside, rather than substituted for, that guarantee.

\paragraph{Effect of witness recomputation under misspecification.}
The cached-versus-fresh ablation isolates an implementation choice in the adaptive acquisition. Fresh duals reduce cost and can improve completion under the full ellipsoid. They can also make localized acquisition more aggressive: on the TmTrpB development split, the summed-tail error increases from $1.67\%$ to $10.0\%$ even as assay cost falls. Thus updating the acquisition objective accurately is distinct from calibrating the model used by the certificate. A smaller nominal posterior-risk budget may improve observed reliability, but it is not a substitute for model-independent validation when misspecification protection is required.

\paragraph{Generalization across starting templates.}
Development and confirmation templates have different starting sequences, but their downstream neighborhoods overlap. On GB1, $79.4\%$ of confirmation leaves also appear in the development pool ($1{,}379$ development and $2{,}828$ confirmation unique variants). On TmTrpB, the overlap is $100.0\%$ ($1{,}295$ and $1{,}289$ unique variants). These are therefore tests of transfer to new starting templates within the same measured landscapes, not independent-landscape replications. Evidence across proteins, workflows, and synthetic graphs supplies complementary application diversity, under the distinct protocols already described.

\begin{table}[!htbp]
\centering
\caption{\textbf{Acquisition, cost, and reliability under a common comparison protocol.} Part A reports mean evaluations, completion, empirical error, and runtime at $(\varepsilon,\delta)=(.015,.05)$ across four benchmark families. Part B isolates cached versus fresh acquisition duals on development splits. Part C varies tolerance and error target. The statistical validity of each stopping rule is specified separately; comparable costs do not imply comparable guarantees. The evaluation comprises $42{,}218$ rows.}
\label{tab:app-acquisition-reliability}
\resizebox{\textwidth}{!}{%
\begin{tabular}{@{}llrrrrrrrr@{}}
\toprule
\multicolumn{10}{c}{\textbf{Part A: Unified Primary Slice ($\varepsilon{=}0.015, \delta{=}0.05$; Mean Evals (\% Err), Runtime; $^\star$ = Empirical Pareto Frontier)}} \\
\midrule
\textbf{Stopping Rule} & \textbf{Acquisition} & \multicolumn{2}{c}{\textbf{Synth.\ GP ($n{=}100$)}} & \multicolumn{2}{c}{\textbf{GB1 Pooled ($n{=}140$)}} & \multicolumn{2}{c}{\textbf{TmTrpB Pooled ($n{=}126$)}} & \multicolumn{2}{c}{\textbf{WorFBench ($n{=}192$)}} \\
\midrule
\multirow{6}{*}{\textsc{Summed Tails}}
  & \textsc{Correlated KG}        & $\mathbf{179.5}^\star$ ($1.0\%$) & $1.89\text{s}$ & $\mathbf{255.3}^\star$ ($4.3\%$) & $3.85\text{s}$ & $\mathbf{62.9}^\star$ ($4.0\%$)  & $2.01\text{s}$ & $186.9$ ($0.0\%$) & $0.88\text{s}$ \\
  & \textsc{Tail-Coupled LMA}     & $224.0$ ($4.0\%$)                & $0.75\text{s}$ & $350.1$ ($3.6\%$)                & $1.36\text{s}$ & $138.8$ ($10.3\%$)               & $0.64\text{s}$ & $206.3$ ($0.0\%$) & $0.43\text{s}$ \\
  & \textsc{Adap.\ LMA-CD} (fresh)& $199.2$ ($2.0\%$)                & $0.73\text{s}$ & $762.1$ ($3.6\%$)                & $6.02\text{s}$ & $185.8$ ($9.5\%$)                & $1.61\text{s}$ & $147.6$ ($0.0\%$) & $0.49\text{s}$ \\
  & \textsc{GP-Root-Info}         & $248.4$ ($2.0\%$)                & $0.31\text{s}$ & $1{,}454$ ($0.7\%$)              & $1.57\text{s}$ & $255.2$ ($1.6\%$)                & $0.51\text{s}$ & $106.5$ ($0.0\%$) & $0.08\text{s}$ \\
  & \textsc{GP-OS}                & $248.0$ ($1.0\%$)                & $0.36\text{s}$ & $\mathbf{1{,}476}^\star$ ($0.0\%$)& $1.84\text{s}$& $260.2$ ($1.6\%$)                & $0.58\text{s}$ & $107.3$ ($0.0\%$) & $0.09\text{s}$ \\
  & \textsc{CD-Joint}             & $217.6$ ($2.0\%$)                & $0.65\text{s}$ & $1{,}580$ ($1.4\%$)              & $7.02\text{s}$ & $302.0$ ($2.4\%$)                & $1.44\text{s}$ & $294.8$ ($0.0\%$) & $0.76\text{s}$ \\
\midrule
\multirow{6}{*}{\textsc{Direct Post.\ Risk}}
  & \textsc{Correlated KG}        & $223.2$ ($1.0\%$)                & $1.03\text{s}$ & $\mathbf{277.1}^\star$ ($2.9\%$) & $15.5\text{s}$ & $\mathbf{66.4}^\star$ ($0.8\%$)  & $4.81\text{s}$ & $167.5$ ($0.0\%$) & $0.51\text{s}$ \\
  & \textsc{Tail-Coupled LMA}     & $267.6$ ($3.0\%$)                & $0.67\text{s}$ & $381.3$ ($2.9\%$)                & $3.38\text{s}$ & $143.3$ ($8.7\%$)                & $1.58\text{s}$ & $187.8$ ($0.0\%$) & $0.34\text{s}$ \\
  & \textsc{Adap.\ LMA-CD} (fresh)& $238.2$ ($2.0\%$)                & $0.67\text{s}$ & $793.8$ ($2.9\%$)                & $9.13\text{s}$ & $168.7$ ($11.9\%$)               & $2.50\text{s}$ & $96.8$ ($0.0\%$)  & $0.27\text{s}$ \\
  & \textsc{GP-Root-Info}         & $289.1$ ($1.0\%$)                & $0.19\text{s}$ & $\mathbf{1{,}310}^\star$ ($0.7\%$)& $5.57\text{s}$& $200.0$ ($2.4\%$)                & $1.55\text{s}$ & $\mathbf{53.1}^\star$ ($0.0\%$) & $0.02\text{s}$ \\
  & \textsc{GP-OS}                & $\mathbf{270.2}^\star$ ($0.0\%$) & $0.20\text{s}$ & $1{,}337$ ($1.4\%$)              & $5.86\text{s}$ & $209.4$ ($4.0\%$)                & $1.64\text{s}$ & $53.2$ ($0.0\%$)  & $0.02\text{s}$ \\
  & \textsc{CD-Joint}             & $220.0$ ($2.0\%$)                & $0.51\text{s}$ & $1{,}403$ ($1.4\%$)              & $10.9\text{s}$ & $231.6$ ($3.2\%$)                & $2.41\text{s}$ & $107.1$ ($0.0\%$) & $0.27\text{s}$ \\
\midrule
\multirow{2}{*}{\textsc{Full Ellipsoid}}
  & Best \textsc{CD} / \textsc{GP-RI} & $1{,}838$ ($0\%$, $80\%$)    & $1.59\text{s}$ & $5{,}000^*$ ($0\%$ cert)         & $4.6$--$20\text{s}$ & $\mathbf{2{,}922}^\star$ ($0\%$, $86\%$) & $1.90\text{s}$ & $1{,}048$ ($0\%$, $100\%$) & $0.76\text{s}$ \\
  & \textsc{Correlated KG}        & $2{,}883$ ($0\%$, $54\%$)        & $4.98\text{s}$ & $5{,}000^*$ ($0\%$ cert)         & $18.2\text{s}$ & $5{,}393$ ($0\%$, $33\%$)        & $19.7\text{s}$ & $3{,}353$ ($0\%$, $100\%$) & $5.62\text{s}$ \\
\midrule
\multirow{2}{*}{\textbf{Formal DF}}
  & \textbf{\textsc{DF-LCV-SE} (KG)} & $\mathbf{2{,}273}$ ($\mathbf{0\%}$, $79\%$) & $0.17\text{s}$ & $\mathbf{10{,}361}$ ($\mathbf{0\%}$, $78\%$) & $1.55\text{s}$ & $\mathbf{4{,}952}$ ($\mathbf{0\%}$, $100\%$) & $0.55\text{s}$ & $\mathbf{825.5}$ ($\mathbf{0\%}$, $100\%$) & $0.13\text{s}$ \\
  & \textsc{DF-OS} (zero GP)      & $3{,}396$ ($0\%$, $53\%$)        & $0.13\text{s}$ & $17{,}113$ ($0\%$, $72\%$)       & $0.68\text{s}$ & $16{,}477$ ($0\%$, $86\%$)       & $0.44\text{s}$ & $1{,}938$ ($0\%$, $100\%$) & $0.04\text{s}$ \\
\midrule
\multicolumn{10}{c}{\textbf{Part B: Cached vs.\ Fresh Conic Dual Ablation on \textsc{Adaptive LMA-CD} (Dev Splits, $n{=}60$/protein, $\varepsilon{=}0.015, \delta{=}0.05$)}} \\
\midrule
\multicolumn{10}{l}{\quad GB1-Dev: \textsc{ST} $\mathbf{378.7}$ ($1.7\%$ err) fresh vs.\ $467.7$ ($3.3\%$) cached;\quad \textsc{Direct Post.\ Risk} $\mathbf{350.9}$ ($1.7\%$) fresh vs.\ $450.8$ ($5.0\%$) cached.} \\
\multicolumn{10}{l}{\quad TmTrpB-Dev: \textsc{Full Ellipsoid} $\mathbf{3{,}990}$ ($70.0\%$ cert) fresh vs.\ $5{,}288$ ($56.7\%$) cached;\quad \textsc{ST} $267.8$ ($10.0\%$ err) fresh vs.\ $348.3$ ($1.7\%$) cached.} \\
\midrule
\multicolumn{10}{c}{\textbf{Part C: Orthogonal $(\varepsilon, \delta)$ Sensitivity on GB1 / TmTrpB (\textsc{KG-ST} $\mid$ \textsc{TC-LMA-ST} $\mid$ \textsc{CD-ST} $\mid$ \textsc{DF-LCV-SE} $\mid$ \textsc{DF-OS})}} \\
\midrule
\multicolumn{2}{l}{GB1 ($\varepsilon{=}0.010 / 0.030,\; \delta{=}0.05$)} & \multicolumn{8}{l}{$288\,(11.4\%) / 196\,(3.6\%) \;\mid\; 461\,(3.6\%) / 276\,(2.1\%) \;\mid\; 1{,}643\,(2.9\%) / 1{,}305\,(1.4\%) \;\mid\; \mathbf{10{,}456 / 9{,}921\,(0\%)} \;\mid\; 17{,}276 / 16{,}619\,(0\%)$} \\
\multicolumn{2}{l}{GB1 ($\varepsilon{=}0.015,\; \delta{=}0.01 / 0.10$)} & \multicolumn{8}{l}{$508\,(2.1\%) / 192\,(5.7\%) \;\mid\; 575\,(1.4\%) / 307\,(5.0\%) \;\mid\; 2{,}272\,(0.0\%) / 1{,}338\,(2.9\%) \;\mid\; \mathbf{12{,}087 / 9{,}318\,(0\%)} \;\mid\; 18{,}498 / 16{,}234\,(0\%)$} \\
\multicolumn{2}{l}{TmTrpB ($\varepsilon{=}0.010 / 0.030,\; \delta{=}0.05$)} & \multicolumn{8}{l}{$73\,(1.6\%) / 50\,(2.4\%) \;\mid\; 139\,(9.5\%) / 96\,(9.5\%) \;\mid\; 348\,(3.2\%) / 236\,(4.0\%) \;\mid\; \mathbf{4{,}812 / 5{,}472\,(0\%)} \;\mid\; 16{,}595 / 16{,}247\,(0\%)$} \\
\multicolumn{2}{l}{TmTrpB ($\varepsilon{=}0.015,\; \delta{=}0.01 / 0.10$)} & \multicolumn{8}{l}{$96\,(0.0\%) / 52\,(7.1\%) \;\mid\; 252\,(4.8\%) / 111\,(13.5\%) \;\mid\; 431\,(0.0\%) / 255\,(3.2\%) \;\mid\; \mathbf{6{,}719 / 4{,}210\,(0\%)} \;\mid\; 18{,}467 / 15{,}565\,(0\%)$} \\
\bottomrule
\end{tabular}%
}
\end{table}

\section{Certification on Measured Protein Fitness Landscapes}
\label{app:group-proteins}

Protein landscapes provide a setting in which an initial mutation preserves access to many downstream variants. Epistasis makes the usefulness of that mutation depend on subsequent substitutions, while experimental construction and characterization limit how much of the combinatorial space can be measured. Our model represents the final sequence and its fitness: commuting substitutions merge when they produce the same sequence, without asserting that all laboratory trajectories or intermediate variants are interchangeable.

The experiments replay sequential campaigns against published measured fitness values; they are not new wet-lab assays. We first define the campaign graph and observation models, then compare acquisition under common stopping rules. Subsequent studies distinguish a correctly formed Gaussian credible set from a correctly specified fitness model. Localized posterior stopping and distribution-free validation retain their separate statistical contracts, with the latter evaluated in Section~\ref{app:df-lcv-experiments}.

\subsection{Measured landscapes and assay protocols}

\paragraph{Landscapes and commuting mutation graphs.}
Epistatic interactions make the fitness effects of mutations sequence-context dependent~\citep{poelwijk2019epistasis,wu2016gb1,johnston2024trpb}. We use the public four-site GB1 dataset of \citet{wu2016gb1}, as curated in FLIP~\citep{dallago2021flip}, and the four-site active-site \emph{Thermotoga maritima} TrpB dataset of \citet{johnston2024trpb}. GB1 contains $149{,}361$ measured variants at V39, D40, G41, and V54; the wild type \texttt{VDGV} has fitness $1.000$ and the maximum \texttt{FWAA} has $F_{\max}=8.762$. TmTrpB contains $159{,}129$ stop-free measured variants at V183, F184, V227, and S228; the parent \texttt{VFVS} has activity $0.408$ and the maximum \texttt{AIKG} has $F_{\max}=1.000$.

A three-round campaign from template $s_0$ assigns one root action $a=(i,\alpha)$ to each eligible single-site substitution whose one-mutant sequence $s^{(1)}$ is measured. Intermediate states are unordered pairs and triples of substitutions at distinct sites. Different mutation orders merge at canonical sequence leaves, and each action retains its one-mutant sequence, $s^{(1)}\in S(a)$, ensuring zero support containments in these campaign graphs. Fitness is normalized as $\mu_z=0.10+0.80(F_z/F_{\max})\in[0.10,0.90]$.

\paragraph{Simulated assay noise.}
All three observation models preserve the same terminal mean $\mu_z$. The sequencing-depth-dependent model uses
$X=(1-\lambda_z)(\mu_z+h_z(2U_2-1))+\lambda_z\mathbf1[U_1<\mu_z]$,
where $\lambda_z=\min\{0.65,0.38+1.5/\sqrt{C_z+4}\}$ and
$h_z=\min\{0.10+0.20/\sqrt{C_z+9},\mu_z,1-\mu_z\}$ depend on read count $C_z$.
The Bernoulli control is $X=\mathbf1[U_1<\mu_z]$.
The constant-width uniform control is $X=\mu_z+0.08(2U_2-1)\in[0.02,0.98]$, with standard deviation approximately $0.046$ independent of read depth.
The TmTrpB control uses the complete, unselected $21$-template neighborhood consisting of \texttt{VFVS} and all twenty single-site mutants from the \texttt{AGIKL} panel, under the constant-width model.

\subsection{Matched acquisition protocol on GB1 and TmTrpB}
\label{app:matched-protein-protocol}

The matched reference cohort comprises $410$ campaigns and $12{,}300$ policy runs. It uses ten GB1 templates with twenty seeds each ($M\in[393,540]$, $K\in[13,19]$) and all twenty-one TmTrpB templates with ten seeds each ($M\in[579,670]$, $K\in[19,20]$). GB1 uses sequencing-depth-dependent bounded noise with working prior mean $0.28$ and $\sigma_{\mathrm{obs}}=0.16$; TmTrpB uses uniform $\pm0.08$ noise with prior mean $0.30$ and $\sigma_{\mathrm{obs}}=0.08/\sqrt3$. Every policy uses the same canonical commuting-mutation DAG and fixed sequence kernel with prior scale $0.22$, length scale $3.0$, and nugget $0.02$, without online refitting.

Intrinsic observation tapes are paired by template and seed. The cap is $25{,}000$, the error target is $\delta=.05$, and the primary tolerance $\varepsilon=.015$ is supplemented by $\varepsilon=.010$. Two regimes distinguish the role of model-guided acquisition from the validity of stopping.

Regime A uses the same working GP and nominal conic rule, with $\beta_t=\sqrt{2\log(4Mt^2/\delta)}$. This radius is not the $1-\delta$ joint Gaussian credible radius in contrast rank $r$, which requires $\sqrt{\chi^2_{r,1-\delta}}$. Furthermore, neither the measured landscape nor the bounded observation law is necessarily generated by the working GP. The regime therefore supports an empirical acquisition comparison under a common rule, not a posterior-mass or uniform frequentist guarantee. CD-Joint has lower cost than correlated KG on all ten GB1 templates and seventeen of twenty-one TmTrpB templates, with reversals on some easy TmTrpB cases. The reported error counts are $0/410$ at the primary tolerance and $0/820$ across both tolerances.

Regime B instead uses the same anytime-valid empirical-Bernstein confidence sequences and exact shared-support certificate for every policy (Table~\ref{tab:app-regime-b}; $0/8{,}200$ observed errors). It includes unchanged GP acquisitions, acquisitions coupled to the distribution-free certificate, and two-phase handoffs to validation, alongside the GP-free optimistic-separation baseline. These controls test whether an acquisition designed for posterior uncertainty also supplies the evidence needed by a different certificate.

\subsection{Rank-corrected credible ellipsoids and posterior-risk stopping}
\label{app:protein-credible}

The nominal-radius control leaves two questions open: whether the acquisition advantage survives a rank-correct joint credible set, and whether certifying the decision requires resolving every direction in that set. The following studies address them separately. A rank-correct radius repairs the posterior geometry under the Gaussian working model; it does not repair model misspecification on the measured landscapes.

The stopping-rule sensitivity experiment uses all $410$ campaigns with the same templates, prior, kernel, observation model, and policy parameters, yielding $9{,}430$ condition--method rows, with $\varepsilon=.015$, $\delta=.05$, and a $25{,}000$-evaluation cap. The strictly positive-definite sequence kernel gives exact contrast rank $r=M-1$ for $H\Sigma_tH$, where $H=I_M-M^{-1}\mathbf1\mathbf1^\top$. Mean ranks are $486.1$ on GB1 (range $392$--$539$) and $582.3$ on TmTrpB (range $578$--$669$).

The joint contrast credible radius is $\beta_{0.95}=\sqrt{\chi^2_{r,0.95}}$, without a time-union factor. The $90\%$ sensitivity uses $\beta_{0.90}=\sqrt{\chi^2_{r,0.90}}$. Their mean values are respectively $23.18$ and $22.92$ on GB1, and $25.29$ and $25.03$ on TmTrpB. These large radii motivate the separate question of whether a decision-local certificate can avoid paying for directions irrelevant to the retained commitment.

The comparison includes correlated KG, correlated GP-OS, and CD-Joint under the nominal radius (A), the rank-correct $95\%$ ellipsoid (B), and the $90\%$ sensitivity (C). In B and C, the interval- and contrast-directed acquisitions receive the same radius as the certificate; KG does not use a radius parameter. Frozen-trajectory controls B$_{\rm frz}$ and C$_{\rm frz}$ instead apply the corresponding certificates to unchanged nominal-radius trajectories. This distinguishes changing the stopping rule alone from changing acquisition and stopping together.

Condition E monitors those frozen trajectories using the time-uniform Monte Carlo posterior-risk procedure of Appendix~\ref{app:matched-model-acquisition}: each checkpoint uses $4{,}096$ fresh conditionally independent draws, spends $\eta_{j,a}=0.01/[Kj(j+1)]$, and uses posterior-risk budget $\delta_{\rm post}=0.04$, so $\delta_{\rm post}+\eta=.05$. Condition D is the separate empirical-Bernstein distribution-free baseline.

For each ellipsoidal certificate, we compute actual decision regret, coverage of the regret bound, and the projected Mahalanobis condition
$Q_{\rm contrast}(\mu^*-m_t)=\min_{c\in\mathbb R}(\mu^*-m_t-c\mathbf1)^\top\Sigma_t^{-1}(\mu^*-m_t-c\mathbf1)\le\beta^2$,
which is necessary and sufficient for the true contrast vector $H\mu^*$ to lie in the joint ellipsoid. Reporting both set coverage and decision error prevents a correct decision from being mistaken for evidence that the working posterior is calibrated.

\begin{table}[!htbp]
\caption{\textbf{Full $410$-campaign stopping-rule sensitivity and coverage on GB1 ($n=200$, $\bar r=486.1$) and TmTrpB ($n=210$, $\bar r=582.3$, $\varepsilon=.015$, $\delta=.05$, cap $25{,}000$).} Reports certification rate, restricted mean assays [95\% bootstrap CI], median certified assays, paired \textsc{KG/Method} and \textsc{Method/CD} ratios [95\% paired bootstrap CIs], false certificates (CP95 upper bound), max actual root regret, empirical root-regret bound coverage (\textsc{RCov}), and exact joint contrast-ellipsoid coverage of $\mu^*$ (\textsc{JCov}). Under Cond.\ B, CD-Joint beats KG on $7/7$ certifiable GB1 templates ($3$ templates capped for all methods) and $21/21$ TmTrpB templates ($2.14\times$--$3.25\times$), and beats GP-OS on $7/7$ non-tied GB1 and $19/21$ TmTrpB templates.}
\label{tab:app-protein-credible}
\uniformaligntable{0.92}{%
\begin{tabular}{@{}lllrrrrrrr@{}}
\toprule
\textbf{Data / Cond.} & \textbf{Policy} & \textbf{Cert.\ (\%)} & \textbf{Restr.\ Mean [95\% CI]} & \textbf{Med.\ OK} & \textbf{KG/m [CI]} & \textbf{m/CD [CI]} & \textbf{Err.\ (CP95)} & \textbf{Max Reg.} & \textbf{RCov / JCov} \\
\midrule
\multirow{3}{*}{GB1 A (nom.)}
 & \textsc{Correlated KG} & $89.5$ & $6{,}983$ [$6{,}001,8{,}018$] & $3{,}040$ & $1.00\times$ & $5.75\times$ $[5.32,6.20]$ & $0/200$ ($\le 1.5\%$) & $.0000$ & $100\% / 0.0\%$ \\
 & \textsc{Correlated GP-OS} & $\mathbf{100.0}$ & $1{,}336$ [$1{,}188,1{,}501$] & $910$ & $5.23\times$ $[4.89,5.56]$ & $1.10\times$ $[1.06,1.14]$ & $0/200$ ($\le 1.5\%$) & $.0000$ & $100\% / 0.0\%$ \\
 & \textsc{CD-Joint} & $\mathbf{100.0}$ & $\mathbf{1{,}214}$ [$1{,}074,1{,}368$] & $\mathbf{800}$ & $\mathbf{5.75\times}$ $[5.31,6.20]$ & $1.00\times$ & $\mathbf{0/200}$ ($\le 1.5\%$) & $.0000$ & $100\% / 0.0\%$ \\
\midrule
\multirow{3}{*}{GB1 B ($\chi^2_{.95}$)}
 & \textsc{Correlated KG} & $0.0$ & $25{,}000^*$ [$25{,}000,25{,}000$] & --- & $1.00\times$ & $1.41\times$ $[1.35,1.48]$ & $0/200$ ($\le 1.5\%$) & $.0071$ & $100\% / 58.5\%$ \\
 & \textsc{Correlated GP-OS} & $63.0$ & $19{,}450$ [$18{,}798,20{,}104$] & $16{,}470$ & $1.29\times$ $[1.24,1.33]$ & $1.10\times$ $[1.09,1.12]$ & $0/200$ ($\le 1.5\%$) & $.0071$ & $100\% / 57.0\%$ \\
 & \textsc{CD-Joint} & $\mathbf{70.0}$ & $\mathbf{17{,}678}$ [$16{,}902,18{,}441$] & $\mathbf{13{,}890}$ & $\mathbf{1.41\times}$ $[1.35,1.48]$ & $1.00\times$ & $\mathbf{0/200}$ ($\le 1.5\%$) & $.0071$ & $100\% / 52.5\%$ \\
\midrule
\multirow{3}{*}{GB1 C ($\chi^2_{.90}$)}
 & \textsc{Correlated KG} & $0.0$ & $25{,}000^*$ [$25{,}000,25{,}000$] & --- & $1.00\times$ & $1.44\times$ $[1.37,1.50]$ & $0/200$ ($\le 1.5\%$) & $.0071$ & $100\% / 50.0\%$ \\
 & \textsc{Correlated GP-OS} & $66.0$ & $19{,}158$ [$18{,}483,19{,}835$] & $16{,}130$ & $1.31\times$ $[1.26,1.35]$ & $1.10\times$ $[1.09,1.12]$ & $0/200$ ($\le 1.5\%$) & $.0071$ & $100\% / 52.0\%$ \\
 & \textsc{CD-Joint} & $\mathbf{70.0}$ & $\mathbf{17{,}418}$ [$16{,}636,18{,}203$] & $\mathbf{13{,}600}$ & $\mathbf{1.44\times}$ $[1.37,1.51]$ & $1.00\times$ & $\mathbf{0/200}$ ($\le 1.5\%$) & $.0071$ & $100\% / 47.5\%$ \\
\midrule
GB1 B$_{\rm frz}$ & \textsc{GP-OS} / \textsc{CD-Joint} & $0.0 / 0.0$ & $25{,}000^* / 25{,}000^*$ & --- & $1.00\times / 1.00\times$ & $1.00\times$ & $0/200$ & $.000/.113$ & $100\% / 66/64\%$ \\
\midrule
\multirow{3}{*}{GB1 E (risk)}
 & \textsc{Correlated KG} & $\mathbf{100.0}$ & $\mathbf{129.7}$ [$119.9,141.3$] & $\mathbf{110}$ & $1.00\times$ & $0.54\times$ $[.49,.60]$ & $9/200$ ($\le 7.7\%$) & $.1097$ & $95.5\% / \text{---}$ \\
 & \textsc{Correlated GP-OS} & $\mathbf{100.0}$ & $223.4$ [$202.7,247.6$] & $190$ & $0.58\times$ $[.52,.65]$ & $0.93\times$ $[.88,.99]$ & $\mathbf{3/200}$ ($\le 3.8\%$) & $.0919$ & $98.5\% / \text{---}$ \\
 & \textsc{CD-Joint} & $\mathbf{100.0}$ & $239.5$ [$222.4,258.2$] & $210$ & $0.54\times$ $[.49,.60]$ & $1.00\times$ & $6/200$ ($\le 5.8\%$) & $.0987$ & $97.0\% / \text{---}$ \\
\midrule
\midrule
\multirow{3}{*}{TrpB A (nom.)}
 & \textsc{Correlated KG} & $\mathbf{100.0}$ & $1{,}056$ [$813,1{,}317$] & $310$ & $1.00\times$ & $3.71\times$ $[3.16,4.21]$ & $0/210$ ($\le 1.4\%$) & $.0000$ & $100\% / 0.0\%$ \\
 & \textsc{Correlated GP-OS} & $\mathbf{100.0}$ & $305.7$ [$269.7,344.9$] & $210$ & $3.46\times$ $[2.98,3.85]$ & $1.08\times$ $[1.04,1.11]$ & $0/210$ ($\le 1.4\%$) & $.0000$ & $100\% / 0.0\%$ \\
 & \textsc{CD-Joint} & $\mathbf{100.0}$ & $\mathbf{284.3}$ [$255.7,315.1$] & $\mathbf{200}$ & $\mathbf{3.71\times}$ $[3.14,4.21]$ & $1.00\times$ & $\mathbf{0/210}$ ($\le 1.4\%$) & $.0000$ & $100\% / 0.0\%$ \\
\midrule
\multirow{3}{*}{TrpB B ($\chi^2_{.95}$)}
 & \textsc{Correlated KG} & $85.7$ & $9{,}337$ [$8{,}459,10{,}264$] & $7{,}500$ & $1.00\times$ & $2.57\times$ $[2.51,2.64]$ & $0/210$ ($\le 1.4\%$) & $.0000$ & $100\% / 84.3\%$ \\
 & \textsc{Correlated GP-OS} & $\mathbf{100.0}$ & $4{,}122$ [$3{,}617,4{,}662$] & $2{,}900$ & $2.27\times$ $[2.20,2.35]$ & $1.14\times$ $[1.11,1.16]$ & $0/210$ ($\le 1.4\%$) & $.0000$ & $100\% / 57.6\%$ \\
 & \textsc{CD-Joint} & $\mathbf{100.0}$ & $\mathbf{3{,}629}$ [$3{,}235,4{,}050$] & $\mathbf{2{,}680}$ & $\mathbf{2.57\times}$ $[2.51,2.64]$ & $1.00\times$ & $\mathbf{0/210}$ ($\le 1.4\%$) & $.0000$ & $100\% / 45.7\%$ \\
\midrule
\multirow{3}{*}{TrpB C ($\chi^2_{.90}$)}
 & \textsc{Correlated KG} & $85.7$ & $9{,}200$ [$8{,}317,10{,}133$] & $7{,}290$ & $1.00\times$ & $2.60\times$ $[2.54,2.66]$ & $0/210$ ($\le 1.4\%$) & $.0000$ & $100\% / 74.8\%$ \\
 & \textsc{Correlated GP-OS} & $\mathbf{100.0}$ & $4{,}030$ [$3{,}536,4{,}561$] & $2{,}840$ & $2.28\times$ $[2.22,2.36]$ & $1.14\times$ $[1.11,1.16]$ & $0/210$ ($\le 1.4\%$) & $.0000$ & $100\% / 50.0\%$ \\
 & \textsc{CD-Joint} & $\mathbf{100.0}$ & $\mathbf{3{,}541}$ [$3{,}158,3{,}948$] & $\mathbf{2{,}630}$ & $\mathbf{2.60\times}$ $[2.54,2.66]$ & $1.00\times$ & $\mathbf{0/210}$ ($\le 1.4\%$) & $.0000$ & $100\% / 40.0\%$ \\
\midrule
TrpB B$_{\rm frz}$ & \textsc{GP-OS} / \textsc{CD-Joint} & $0.0 / 0.0$ & $25{,}000^* / 25{,}000^*$ & --- & $0.37\times / 0.37\times$ & $1.00\times$ & $0/210$ & $.000/.084$ & $100\% / 15/10\%$ \\
\midrule
\multirow{3}{*}{TrpB E (risk)}
 & \textsc{Correlated KG} & $\mathbf{100.0}$ & $\mathbf{62.8}$ [$55.8,70.3$] & $\mathbf{40}$ & $1.00\times$ & $0.68\times$ $[.62,.74]$ & $6/210$ ($\le 5.6\%$) & $.0595$ & $97.1\% / \text{---}$ \\
 & \textsc{Correlated GP-OS} & $\mathbf{100.0}$ & $83.7$ [$74.0,93.8$] & $60$ & $0.75\times$ $[.69,.82]$ & $0.91\times$ $[.84,.97]$ & $\mathbf{5/210}$ ($\le 4.9\%$) & $.0620$ & $97.6\% / \text{---}$ \\
 & \textsc{CD-Joint} & $\mathbf{100.0}$ & $92.5$ [$84.2,101.5$] & $70$ & $0.68\times$ $[.62,.74]$ & $1.00\times$ & $11/210$ ($\le 8.5\%$) & $.0668$ & $94.8\% / \text{---}$ \\
\bottomrule
\end{tabular}%
}
\par\vspace{2pt}\noindent
\parbox{\linewidth}{\scriptsize Paired \textsc{CD/KG} ratios under Cond.\ B ($\chi^2_{r,.95}$): GB1 $=0.707$ $[.677,.738]$ (lower-bounded by $100\%$ KG capping), TrpB $=0.389$ $[.379,.398]$; under Cond.\ C: $0.697$ $[.665,.728]$ / $0.385$ $[.376,.394]$. Mean actual root regret is $\le 0.0004$ across Conds.\ A--C and $0.0007$--$0.0035$ under Cond.\ E. Cond.\ C$_{\rm frz}$ matches B$_{\rm frz}$ ($0\%$ cert.\ for frozen GP-OS/CD-Joint). Condition~D (distribution-free) yields the results in Table~\ref{tab:app-regime-b}.}
\end{table}

\paragraph{Broader template coverage and matched acquisition.}
The broader-cohort study evaluates the seven acquisition policies defined in Section~\ref{app:matched-model-acquisition} under the same rank-correct $95\%$ ellipsoid, fixed GP, and primary protocol. The $2{,}050$-campaign cohort includes the nested $410$-campaign reference cohort (Tables~\ref{tab:app-protein-7method}--\ref{tab:app-protein-factorial}).

The fifty-template GB1 cohort uses twenty seeds per template and includes ten reference templates plus the first ten lexicographically ordered eligible measured single-site mutants at each of the four sites. Eligibility is assessed using the five-residue mutation panel, with zero support containments, $M\ge350$, and $K\ge12$; template selection does not use fitness margins or policy outcomes. The broader TmTrpB cohort uses all twenty-one templates with fifty seeds each. Uncertainty is reported using both $10{,}000$-resample template-stratified paired bootstraps and template-level hierarchical cluster bootstraps.

The two proteins expose different limitations of full-ellipsoid stopping. On TmTrpB, CD-Joint completes every campaign in the expanded cohort and has lower mean cost than correlated KG; the other root-aware policies are closer. The hierarchical interval for the comparison against GP-Root-Info reaches equality, and CD-Joint is not best on every template. The outcome-directed UCB, Thompson-sampling, and expected-improvement policies do not certify within the cap. These results support a benefit from targeting root comparisons under this stopping rule, rather than uniform superiority of one root-aware acquisition.

On GB1, the additional templates have tighter exterior margins than the ten-template reference cohort. Thirty-six of fifty templates remain capped for every policy. CD-Joint attains the highest overall completion rate, but that rate is only $19.4\%$: full-ellipsoid certification remains expensive on most of this cohort. The per-template and pooled comparisons account for censored outcomes and include paired and hierarchical intervals. This limitation motivates the localized-stopping comparison in Section~\ref{app:localized-experiments}.

\begin{table}[!htbp]
\caption{\textbf{Complete seven-method Condition~B ($\chi^2_{M-1,.95}$) benchmark on GB1 and TmTrpB for both the nested $410$-campaign cohort and the full $2{,}050$-campaign cohort ($\varepsilon=.015, \delta=.05$, cap $25{,}000$; $0$ false certificates in every cell, CP95 $\le 0.30\%$ expanded / $\le 1.49\%$ orig, $100\%$ \textsc{RCov} throughout).} Reports certification rate, restricted mean assays [95\% stratified paired CI], template-level hierarchical bootstrap 95\% CI on RM, paired \textsc{m/CD} ratio [paired CI; hierarchical CI], median first $\varepsilon$-optimal discovery, exact joint contrast coverage (\textsc{JCov}), and mean acquisition ms/eval.}
\label{tab:app-protein-7method}
\uniformaligntable{0.92}{%
\begin{tabular}{@{}llrrrrrrrr@{}}
\toprule
\textbf{Cohort ($n$)} & \textbf{Policy} & \textbf{Cert.\ (\%)} & \textbf{Restr.\ Mean [Paired CI]} & \textbf{Hier.\ RM CI} & \textbf{m/CD [Paired CI]} & \textbf{Hier.\ Ratio CI} & \textbf{Disc.} & \textbf{JCov} & \textbf{Acq.\ ms} \\
\midrule
\multirow{7}{*}{\shortstack[l]{GB1 Orig.\\($10\times 20$\\$=200$)}}
 & \textsc{GP-UCB} & $0.0$ & $25{,}000^*$ [$25{,}000,25{,}000$] & [$25{,}000,25{,}000$] & $1.41\times$ $[1.41,1.42]$ & $[1.17,1.74]$ & $59$ & $64.5\%$ & $.025$ \\
 & \textsc{GP-TS} & $0.0$ & $25{,}000^*$ [$25{,}000,25{,}000$] & [$25{,}000,25{,}000$] & $1.41\times$ $[1.41,1.42]$ & $[1.17,1.74]$ & $68.5$ & $69.0\%$ & $.144$ \\
 & \textsc{Noisy GP-EI} & $0.0$ & $25{,}000^*$ [$25{,}000,25{,}000$] & [$25{,}000,25{,}000$] & $1.41\times$ $[1.41,1.42]$ & $[1.17,1.74]$ & $233.5$ & $70.0\%$ & $.250$ \\
 & \textsc{Correlated KG} & $0.0$ & $25{,}000^*$ [$25{,}000,25{,}000$] & [$25{,}000,25{,}000$] & $1.41\times$ $[1.41,1.42]$ & $[1.17,1.74]$ & $\mathbf{48.5}$ & $58.5\%$ & $3.165$ \\
 & \textsc{Correlated GP-OS} & $63.0$ & $19{,}450$ [$19{,}390,19{,}510$] & [$16{,}561,22{,}474$] & $1.10\times$ $[1.10,1.10]$ & $[1.05,1.17]$ & $145$ & $57.0\%$ & $.253$ \\
 & \textsc{GP-Root-Info} & $69.5$ & $19{,}390$ [$19{,}222,19{,}586$] & [$16{,}683,22{,}219$] & $1.10\times$ $[1.09,1.11]$ & $[1.04,1.18]$ & $144$ & $58.5\%$ & $.062$ \\
 & \textsc{CD-Joint} & $\mathbf{70.0}$ & $\mathbf{17{,}678}$ [$17{,}601,17{,}756$] & [$14{,}347,21{,}283$] & $1.00\times$ & --- & $213$ & $52.5\%$ & $1.968$ \\
\midrule
\multirow{7}{*}{\shortstack[l]{GB1 Exp.\\($50\times 20$\\$=1{,}000$)}}
 & \textsc{GP-UCB} & $0.0$ & $25{,}000^*$ [$25{,}000,25{,}000$] & [$25{,}000,25{,}000$] & $1.07\times$ $[1.07,1.07]$ & $[1.03,1.13]$ & $68$ & $74.1\%$ & $.026$ \\
 & \textsc{GP-TS} & $0.0$ & $25{,}000^*$ [$25{,}000,25{,}000$] & [$25{,}000,25{,}000$] & $1.07\times$ $[1.07,1.07]$ & $[1.03,1.13]$ & $76$ & $74.0\%$ & $.176$ \\
 & \textsc{Noisy GP-EI} & $0.0$ & $25{,}000^*$ [$25{,}000,25{,}000$] & [$25{,}000,25{,}000$] & $1.07\times$ $[1.07,1.07]$ & $[1.03,1.13]$ & $360.5$ & $75.4\%$ & $.242$ \\
 & \textsc{Correlated KG} & $0.0$ & $25{,}000^*$ [$25{,}000,25{,}000$] & [$25{,}000,25{,}000$] & $1.07\times$ $[1.07,1.07]$ & $[1.03,1.13]$ & $\mathbf{60}$ & $73.1\%$ & $3.725$ \\
 & \textsc{Correlated GP-OS} & $15.7$ & $23{,}837$ [$23{,}824,23{,}851$] & [$22{,}923,24{,}622$] & $1.02\times$ $[1.02,1.02]$ & $[1.01,1.04]$ & $157$ & $75.6\%$ & $.258$ \\
 & \textsc{GP-Root-Info} & $16.9$ & $23{,}827$ [$23{,}792,23{,}867$] & [$22{,}939,24{,}589$] & $1.02\times$ $[1.02,1.02]$ & $[1.01,1.04]$ & $151$ & $75.5\%$ & $.061$ \\
 & \textsc{CD-Joint} & $\mathbf{19.4}$ & $\mathbf{23{,}314}$ [$23{,}294,23{,}333$] & [$22{,}164,24{,}324$] & $1.00\times$ & --- & $229$ & $71.1\%$ & $2.688$ \\
\midrule
\multirow{7}{*}{\shortstack[l]{TrpB Orig.\\($21\times 10$\\$=210$)}}
 & \textsc{GP-UCB} & $0.0$ & $25{,}000^*$ [$25{,}000,25{,}000$] & [$25{,}000,25{,}000$] & $6.89\times$ $[6.79,6.99]$ & $[5.00,10.04]$ & $41.5$ & $21.0\%$ & $.033$ \\
 & \textsc{GP-TS} & $0.0$ & $25{,}000^*$ [$25{,}000,25{,}000$] & [$25{,}000,25{,}000$] & $6.89\times$ $[6.79,6.99]$ & $[5.00,10.04]$ & $60.5$ & $19.0\%$ & $.282$ \\
 & \textsc{Noisy GP-EI} & $0.0$ & $25{,}000^*$ [$25{,}000,25{,}000$] & [$25{,}000,25{,}000$] & $6.89\times$ $[6.79,6.99]$ & $[5.00,10.04]$ & $61$ & $19.0\%$ & $.312$ \\
 & \textsc{Correlated KG} & $85.7$ & $9{,}337$ [$9{,}298,9{,}376$] & [$6{,}738,12{,}429$] & $2.57\times$ $[2.54,2.61]$ & $[2.42,2.77]$ & $\mathbf{25}$ & $84.3\%$ & $4.155$ \\
 & \textsc{Correlated GP-OS} & $\mathbf{100.0}$ & $4{,}122$ [$4{,}090,4{,}154$] & [$2{,}658,5{,}857$] & $1.14\times$ $[1.12,1.15]$ & $[1.06,1.18]$ & $169.5$ & $57.6\%$ & $.309$ \\
 & \textsc{GP-Root-Info} & $\mathbf{100.0}$ & $4{,}019$ [$3{,}970,4{,}073$] & [$2{,}505,5{,}796$] & $1.11\times$ $[1.09,1.13]$ & $[1.00,1.18]$ & $170$ & $50.5\%$ & $.071$ \\
 & \textsc{CD-Joint} & $\mathbf{100.0}$ & $\mathbf{3{,}629}$ [$3{,}576,3{,}683$] & [$2{,}491,5{,}000$] & $1.00\times$ & --- & $186.5$ & $45.7\%$ & $2.717$ \\
\midrule
\multirow{7}{*}{\shortstack[l]{TrpB Exp.\\($21\times 50$\\$=1{,}050$)}}
 & \textsc{GP-UCB} & $0.0$ & $25{,}000^*$ [$25{,}000,25{,}000$] & [$25{,}000,25{,}000$] & $6.89\times$ $[6.84,6.93]$ & $[5.00,10.04]$ & $43$ & $20.5\%$ & $.031$ \\
 & \textsc{GP-TS} & $0.0$ & $25{,}000^*$ [$25{,}000,25{,}000$] & [$25{,}000,25{,}000$] & $6.89\times$ $[6.84,6.93]$ & $[5.00,10.04]$ & $64$ & $19.4\%$ & $.270$ \\
 & \textsc{Noisy GP-EI} & $0.0$ & $25{,}000^*$ [$25{,}000,25{,}000$] & [$25{,}000,25{,}000$] & $6.89\times$ $[6.84,6.93]$ & $[5.00,10.04]$ & $66.5$ & $19.2\%$ & $.310$ \\
 & \textsc{Correlated KG} & $85.7$ & $9{,}375$ [$9{,}352,9{,}398$] & [$6{,}782,12{,}463$] & $2.58\times$ $[2.56,2.60]$ & $[2.43,2.77]$ & $\mathbf{24}$ & $82.9\%$ & $4.111$ \\
 & \textsc{Correlated GP-OS} & $\mathbf{100.0}$ & $4{,}129$ [$4{,}117,4{,}141$] & [$2{,}669,5{,}860$] & $1.14\times$ $[1.13,1.14]$ & $[1.07,1.18]$ & $171$ & $55.0\%$ & $.304$ \\
 & \textsc{GP-Root-Info} & $\mathbf{100.0}$ & $4{,}004$ [$3{,}984,4{,}026$] & [$2{,}493,5{,}774$] & $1.10\times$ $[1.09,1.11]$ & $[1.00,1.17]$ & $174$ & $52.0\%$ & $.070$ \\
 & \textsc{CD-Joint} & $\mathbf{100.0}$ & $\mathbf{3{,}631}$ [$3{,}605,3{,}657$] & [$2{,}491,5{,}005$] & $1.00\times$ & --- & $188$ & $45.5\%$ & $2.607$ \\
\bottomrule
\end{tabular}%
}
\par\vspace{2pt}\noindent
\parbox{\linewidth}{\scriptsize Error among certified runs is $0.0\%$ for all policies certifying $>0$ campaigns (\text{---} for $0\%$ policies). Notice that stratified paired bootstrap CIs condition on the fixed template set (holding template variance fixed), whereas hierarchical CIs resample entire templates with replacement to quantify across-template generalization. The eighth matched policy (\textsc{Adaptive LMA-CD} with fresh per-step conic duals) on this exact $50$-template GB1 cohort is reported in Table~\ref{tab:app-gb1-adaptive}.}
\end{table}

\begin{table}[!htbp]
\caption{\textbf{Complete $7\times 3$ acquisition--stopping factorial on GB1 and TmTrpB along matched $\beta_{0.95}$ trajectories ($\varepsilon=.015, \delta=.05$, cap $25{,}000$).} Columns B ($\chi^2_{M-1,.95}$ joint ellipsoid) and E (valid anytime union-bound MC direct posterior risk, $N_{\mathrm{MC}}=4{,}096$) summarize the expanded cohorts ($n=1{,}000$ GB1; $n=1{,}050$ TmTrpB); Column~D (formal distribution-free Empirical Bernstein) summarizes the paired $410$-campaign cohort ($n=200$ GB1; $n=210$ TmTrpB, $0$ errors throughout). Because policies with a radius parameter (\textsc{GP-OS}, \textsc{GP-Root-Info}, \textsc{CD-Joint}) execute here with the matched $\beta_{0.95}\approx 23$--$25$ radius rather than Table~\ref{tab:app-protein-credible}'s frozen $\beta_{\mathrm{nom}}\approx 7$ traces, they explore more broadly early on: under Column~E this increases their assays while cutting GB1 false certificates below \textsc{KG} ($2.2\%$--$2.9\%$ vs.\ $5.6\%$), and under Column~D it raises GP-only GB1 DF certification from $0\%$ to $32.0\%$--$46.5\%$ (still well below DF-coupled \textsc{GP-Root-Info (DF)} and zero-GP \textsc{DF-OS}, which certify $100\%$).}
\label{tab:app-protein-factorial}
\uniformaligntable{0.92}{%
\begin{tabular}{@{}llrrrrrrrrr@{}}
\toprule
 & & \multicolumn{3}{c}{\textbf{Cond.\ B: $95\%$ Ellipsoid (Exp.)}} & \multicolumn{3}{c}{\textbf{Cond.\ E: Direct Post.\ Risk (Exp.)}} & \multicolumn{3}{c}{\textbf{Cond.\ D: Formal DF (Orig.\ $410$)}} \\
\cmidrule(lr){3-5}\cmidrule(lr){6-8}\cmidrule(lr){9-11}
\textbf{Data} & \textbf{Policy} & \textbf{Cert.} & \textbf{RM} & \textbf{Err.} & \textbf{Cert.} & \textbf{RM} & \textbf{Err.\ (/Cert.)} & \textbf{Cert.} & \textbf{RM} & \textbf{Err.} \\
\midrule
\multirow{9}{*}{GB1}
 & \textsc{GP-UCB} (GP-only) & $0.0\%$ & $25{,}000^*$ & $0$ & $100\%$ & $391.3$ & $44/1000$ ($4.4\%$) & $0.0\%$ & $25{,}000^*$ & $0$ \\
 & \textsc{GP-TS} (GP-only) & $0.0\%$ & $25{,}000^*$ & $0$ & $100\%$ & $475.5$ & $41/1000$ ($4.1\%$) & $0.0\%$ & $25{,}000^*$ & $0$ \\
 & \textsc{Noisy GP-EI} (GP-only) & $0.0\%$ & $25{,}000^*$ & $0$ & $14.1\%$ & $22{,}642$ & $7/141$ ($5.0\%$) & $0.0\%$ & $25{,}000^*$ & $0$ \\
 & \textsc{Correlated KG} (GP-only) & $0.0\%$ & $25{,}000^*$ & $0$ & $100\%$ & $\mathbf{311.0}$ & $56/1000$ ($5.6\%$) & $65.5\%$ & $20{,}102$ & $0$ \\
 & \textsc{Correlated GP-OS} (GP-only) & $15.7\%$ & $23{,}837$ & $0$ & $99.8\%$ & $1{,}777$ & $29/998$ ($2.9\%$) & $46.5\%$ & $22{,}284$ & $0$ \\
 & \textsc{GP-Root-Info} (GP-only) & $16.9\%$ & $23{,}827$ & $0$ & $99.8\%$ & $1{,}704$ & $\mathbf{22/998}$ ($2.2\%$) & $43.0\%$ & $22{,}228$ & $0$ \\
 & \textsc{CD-Joint} (GP-only) & $\mathbf{19.4\%}$ & $\mathbf{23{,}314}$ & $0$ & $99.9\%$ & $1{,}855$ & $27/999$ ($2.7\%$) & $32.0\%$ & $22{,}503$ & $0$ \\
 \cmidrule(lr){2-11}
 & \textsc{GP-Root-Info (DF)} & --- & --- & --- & --- & --- & --- & $\mathbf{100\%}$ & $\mathbf{14{,}860}$ & $0$ \\
 & \textsc{DF-OS} (zero-GP ref.) & --- & --- & --- & --- & --- & --- & $\mathbf{100\%}$ & $15{,}292$ & $0$ \\
\midrule
\multirow{9}{*}{TrpB}
 & \textsc{GP-UCB} (GP-only) & $0.0\%$ & $25{,}000^*$ & $0$ & $100\%$ & $71.9$ & $32/1050$ ($3.0\%$) & $0.0\%$ & $25{,}000^*$ & $0$ \\
 & \textsc{GP-TS} (GP-only) & $0.0\%$ & $25{,}000^*$ & $0$ & $100\%$ & $133.1$ & $38/1050$ ($3.6\%$) & $0.0\%$ & $25{,}000^*$ & $0$ \\
 & \textsc{Noisy GP-EI} (GP-only) & $0.0\%$ & $25{,}000^*$ & $0$ & $77.2\%$ & $8{,}650$ & $6/811$ ($0.7\%$) & $0.0\%$ & $25{,}000^*$ & $0$ \\
 & \textsc{Correlated KG} (GP-only) & $85.7\%$ & $9{,}375$ & $0$ & $100\%$ & $\mathbf{61.7}$ & $\mathbf{31/1050}$ ($3.0\%$) & $85.7\%$ & $17{,}184$ & $0$ \\
 & \textsc{Correlated GP-OS} (GP-only) & $\mathbf{100\%}$ & $4{,}129$ & $0$ & $100\%$ & $198.8$ & $51/1050$ ($4.9\%$) & $0.0\%$ & $25{,}000^*$ & $0$ \\
 & \textsc{GP-Root-Info} (GP-only) & $\mathbf{100\%}$ & $4{,}004$ & $0$ & $100\%$ & $196.3$ & $51/1050$ ($4.9\%$) & $0.0\%$ & $25{,}000^*$ & $0$ \\
 & \textsc{CD-Joint} (GP-only) & $\mathbf{100\%}$ & $\mathbf{3{,}631}$ & $0$ & $100\%$ & $209.7$ & $41/1050$ ($3.9\%$) & $0.0\%$ & $25{,}000^*$ & $0$ \\
 \cmidrule(lr){2-11}
 & \textsc{GP-Root-Info (DF)} & --- & --- & --- & --- & --- & --- & $\mathbf{100\%}$ & $\mathbf{16{,}399}$ & $0$ \\
 & \textsc{DF-OS} (zero-GP ref.) & --- & --- & --- & --- & --- & --- & $\mathbf{100\%}$ & $16{,}925$ & $0$ \\
\bottomrule
\end{tabular}%
}
\end{table}

\subsection{Nominal-radius and distribution-free acquisition controls}

A policy that rapidly reduces posterior uncertainty may leave individual terminal means insufficiently measured for distribution-free certification. We compare unchanged model-based acquisition rules with acquisition rules coupled explicitly to the distribution-free stopping criterion.

\paragraph{Scope of the application acquisition comparisons.}
The matched retrospective GB1 and TmTrpB comparison includes a direct, paired comparison of CD-Joint, correlated KG, and other root-aware acquisitions using the same fixed sequence-kernel GP and two common stopping rules (Appendix~\ref{app:matched-protein-protocol}). The nominal GP conic rule is an \emph{uncalibrated model-based stopping criterion}; the independent-arm empirical-Bernstein rule has its separate anytime-valid coverage guarantee. These comparisons establish acquisition efficiency conditional on the stated rule, not transfer of a theoretical Gaussian credible-set guarantee to bounded non-Gaussian protein observations.

\begin{table}[!htbp]
\caption{\textbf{Regime B — Formal distribution-free Empirical Bernstein stopping on GB1 ($n=200$) and TmTrpB ($n=210$) across $\varepsilon\in\{.015,.010\}$ ($\delta=.05$, cap $25{,}000$, $0/8{,}200$ errors).} Top block of each dataset shows unmodified GP-only acquisitions (blind to DF intervals); bottom block shows DF-coupled \textsc{GP-Root-Info}, two-phase DF-confirmed handoffs (\textsc{CD-Joint}/\textsc{GP-OS}/\textsc{KG} $\to$ \textsc{DF-OS}), and zero-GP \textsc{DF-OS}.}
\label{tab:app-regime-b}
\uniformaligntable{0.93}{%
\setlength{\tabcolsep}{3pt}\renewcommand{\arraystretch}{1.02}%
\begin{tabular}{@{}lrrrrrr@{}}
\toprule
\textbf{Policy} & \textbf{Cert. (\%)} & \shortstack[r]{\textbf{Restr.\ Mean}\\{}\textbf{[95\% CI]}} & \shortstack[r]{\textbf{Med.}\\{}\textbf{OK}} & \shortstack[r]{\textbf{DF-OS / m}\\{}\textbf{[CI]}} & \shortstack[r]{\textbf{Mean Reg.}\\{}\textbf{(Dist.\ Arms)}} & \shortstack[r]{\textbf{Acq.}\\{}\textbf{(s)}} \\
\midrule
\multicolumn{7}{@{}l}{\textit{GB1 $.015$}} \\
\shortstack[l]{\textsc{GP-UCB} /\\{}\textsc{GP-Root-Info} / \textsc{GP-OS} (GP-only)} & $0.0$ & \shortstack[r]{$25{,}000^*$\\{}[$25{,}000,25{,}000$]} & --- & \shortstack[r]{$0.61\times$\\{}$[.60,.63]$} & $.0000$ ($376 / 437 / 445$) & $1.1/1.8/6.7$ \\
\textsc{CD-Joint} (GP-only) & $0.0$ & \shortstack[r]{$25{,}000^*$\\{}[$25{,}000,25{,}000$]} & --- & \shortstack[r]{$0.61\times$\\{}$[.60,.63]$} & $.0063$ ($439$) & $15.82$ \\
\textsc{Correlated KG} (GP-only) & $65.5$ & \shortstack[r]{$20{,}102$\\{}[$19{,}505,20{,}700$]} & $16{,}457$ & \shortstack[r]{$0.76\times$\\{}$[.75,.77]$} & $.0000$ ($487$) & $72.28$ \\
\cmidrule(lr){1-7}
\textsc{KG} $\to$ \textsc{DF-OS} (2-phase) & $88.0$ & \shortstack[r]{$16{,}104$\\{}[$15{,}514,16{,}703$]} & $13{,}724$ & \shortstack[r]{$0.95\times$\\{}$[.93,.97]$} & $.0000$ ($487$) & $25.62$ \\
\textsc{CD-Joint} $\to$ \textsc{DF-OS} (2-phase) & $\mathbf{100.0}$ & \shortstack[r]{$15{,}307$\\{}[$14{,}888,15{,}722$]} & $13{,}895$ & \shortstack[r]{$1.00\times$\\{}$[1.00,1.00]$} & $.0000$ ($486$) & $2.16$ \\
\textsc{GP-OS} $\to$ \textsc{DF-OS} (2-phase) & $\mathbf{100.0}$ & \shortstack[r]{$15{,}295$\\{}[$14{,}898,15{,}710$]} & $13{,}890$ & \shortstack[r]{$1.00\times$\\{}$[1.00,1.00]$} & $.0000$ ($486$) & $0.40$ \\
\textsc{GP-Root-Info} (DF-coupled) & $\mathbf{100.0}$ & \shortstack[r]{$\mathbf{14{,}860}$\\{}[$14{,}465,15{,}262$]} & $\mathbf{13{,}520}$ & \shortstack[r]{$\mathbf{1.03\times}$\\{}$[1.03,1.03]$} & $.0000$ ($485$) & $2.71$ \\
\textsc{DF-OS} (zero-GP reference) & $\mathbf{100.0}$ & \shortstack[r]{$15{,}292$\\{}[$14{,}887,15{,}691$]} & $13{,}890$ & $1.00\times$ & $.0000$ ($486$) & $\mathbf{0.01}$ \\
\midrule
\multicolumn{7}{@{}l}{\textit{TrpB $.015$}} \\
\shortstack[l]{\textsc{GP-UCB} /\\{}\textsc{GP-Root-Info} / \textsc{GP-OS} (GP-only)} & $0.0$ & \shortstack[r]{$25{,}000^*$\\{}[$25{,}000,25{,}000$]} & --- & \shortstack[r]{$0.68\times$\\{}$[.66,.69]$} & $.0000$ ($209 / 314 / 322$) & $1.3/2.2/8.0$ \\
\textsc{CD-Joint} (GP-only) & $0.0$ & \shortstack[r]{$25{,}000^*$\\{}[$25{,}000,25{,}000$]} & --- & \shortstack[r]{$0.68\times$\\{}$[.66,.69]$} & $.0119$ ($309$) & $20.58$ \\
\textsc{Correlated KG} (GP-only) & $85.7$ & \shortstack[r]{$17{,}184$\\{}[$16{,}721,17{,}682$]} & $15{,}681$ & \shortstack[r]{$0.99\times$\\{}$[.98,1.00]$} & $.0000$ ($583$) & $87.00$ \\
\cmidrule(lr){1-7}
\textsc{KG} $\to$ \textsc{DF-OS} (2-phase) & $\mathbf{100.0}$ & \shortstack[r]{$16{,}932$\\{}[$16{,}543,17{,}342$]} & $16{,}313$ & \shortstack[r]{$1.00\times$\\{}$[1.00,1.00]$} & $.0000$ ($580$) & $5.77$ \\
\textsc{CD-Joint} $\to$ \textsc{DF-OS} (2-phase) & $\mathbf{100.0}$ & \shortstack[r]{$16{,}924$\\{}[$16{,}527,17{,}324$]} & $16{,}304$ & \shortstack[r]{$1.00\times$\\{}$[1.00,1.00]$} & $.0000$ ($577$) & $0.80$ \\
\textsc{GP-OS} $\to$ \textsc{DF-OS} (2-phase) & $\mathbf{100.0}$ & \shortstack[r]{$16{,}928$\\{}[$16{,}531,17{,}339$]} & $16{,}313$ & \shortstack[r]{$1.00\times$\\{}$[1.00,1.00]$} & $.0000$ ($578$) & $0.15$ \\
\textsc{GP-Root-Info} (DF-coupled) & $\mathbf{100.0}$ & \shortstack[r]{$\mathbf{16{,}399}$\\{}[$16{,}101,16{,}709$]} & $\mathbf{16{,}225}$ & \shortstack[r]{$\mathbf{1.03\times}$\\{}$[1.03,1.04]$} & $.0000$ ($578$) & $3.77$ \\
\textsc{DF-OS} (zero-GP reference) & $\mathbf{100.0}$ & \shortstack[r]{$16{,}925$\\{}[$16{,}535,17{,}326$]} & $16{,}313$ & $1.00\times$ & $.0000$ ($576$) & $\mathbf{0.02}$ \\
\midrule
\multicolumn{7}{@{}l}{\textit{$.010$ Sens.}} \\
\shortstack[l]{GB1: \textsc{KG} / \textsc{CD} (GP) /\\{}\textsc{CD}$\to$\textsc{DF} / \textsc{GRI-DF} / \textsc{DF-OS}} & $62/0/99/\mathbf{100}/99$ & \shortstack[r]{$20{,}361 / 25{,}000^* /$\\{}$15{,}612 / \mathbf{15{,}175} / 15{,}605$} & $16.7/$-$/14.0/\mathbf{13.6}/14.0$k & $1.03\times$ (GRI) & $0/200$ err.\ all & --- \\
\shortstack[l]{TrpB: \textsc{KG} / \textsc{CD} (GP) /\\{}\textsc{CD}$\to$\textsc{DF} / \textsc{GRI-DF} / \textsc{DF-OS}} & $86/0/99/\mathbf{100}/99$ & \shortstack[r]{$17{,}408 / 25{,}000^* /$\\{}$17{,}109 / \mathbf{16{,}555} / 17{,}109$} & $16.0/$-$/16.4/\mathbf{16.3}/16.4$k & $1.03\times$ (GRI) & $0/210$ err.\ all & --- \\
\bottomrule
\end{tabular}%
}
\end{table}

\subsection{Decision-level calibration and stopping-rule ablations}
\label{app:decision-calibration}

The calibration experiments distinguish simultaneous terminal-value coverage, coverage of the decision-regret bound, and the probability of returning an incorrect commitment. The factorial and fixed-trajectory replay use $200$ GB1 and $210$ TmTrpB campaigns, with $10{,}000$-resample paired bootstrap intervals (Table~\ref{tab:app-protein-validity}). Holding trajectories fixed isolates the effect of the stopping rule; measuring coverage and regret separately reveals whether apparent reliability results from valid uncertainty quantification or from benign decision geometry. Sections~\ref{app:group-workflows} and~\ref{app:group-benchmarks} describe uncached workflow evaluation and numerical validation against reference calculations.

\begin{table}[!htbp]
\caption{\textbf{Real-data certificate-validity factorial (top) and exact fixed-trajectory coupled-stream stopping replay (bottom) on raw GB1 ($10$ templates $\times 20$ seeds $=200$) and raw TmTrpB ($21$ templates $\times 10$ seeds $=210$, $\varepsilon=.015$, $\delta=.05$, caps $12$k and $25$k).} Ratios report uncensored $25$k median ratios vs.\ \textsc{OS (DF)} (or vs.\ DF on the identical fixed stream) with $10{,}000$-resample paired bootstrap $95\%$ CIs; all rows observed $0/200$ GB1 (CP95 $\le 1.49\%$) and $0/210$ TmTrpB (CP95 $\le 1.42\%$) false certifications. \emph{Pointwise cov.} measures simultaneous GP box coverage across all $381$ sequences at stopping, whereas \emph{Reg.\ cov.} measures decision-level regret-bound coverage ($R_t(a_{\mathrm{cert}})\ge r(a_{\mathrm{cert}})$).}
\label{tab:app-protein-validity}
\uniformaligntable{0.93}{%
\begin{tabular}{@{}lllrrrrrr@{}}
\toprule
\textbf{Study / Landscape} & \textbf{Method / Stopping Rule} & \textbf{Validity Tier} & \textbf{Cert.\ 12k/25k} & \textbf{Med.\ 25k [IQR]} & \textbf{Ratio vs.\ OS [95\% CI]} & \textbf{Err.} & \textbf{Pw.\ Cov.} & \textbf{Reg.\ Cov.} \\
\midrule
\multirow{7}{*}{GB1 Interactive ($200$)}
 & \textsc{OS + DF} & Formal DF & $5.5\%/100\%$ & $13{,}890$ $[13.3,18.5]$k & $1.00\times$ $[1.00,1.00]$ & $0$ & $100\%$ & $100\%$ \\
 & \textsc{EB acquisition + DF} & Formal DF & $0.0\%/0.0\%$ & $25{,}000^*$ $[25.0,25.0]$k & $0.56\times$ $[0.55,0.57]$ & $0$ & $100\%$ & $100\%$ \\
 & \textsc{EB warm-up + OS + DF} & Formal DF & $6.5\%/100\%$ & $13{,}891$ $[13.3,18.5]$k & $1.00\times$ $[1.00,1.00]$ & $0$ & $100\%$ & $100\%$ \\
 & \textsc{EB and DF (strict)} & Formal DF (strict) & $4.0\%/99.0\%$ & $15{,}443$ $[13.6,18.7]$k & $0.90\times$ $[0.88,0.94]$ & $0$ & $100\%$ & $100\%$ \\
 & \textsc{EB + robust} & Valid $|b|\le.005$ & $55.5\%/77.0\%$ & $10{,}620$ $[3.0,16.8]$k & $1.31\times$ $[1.14,2.17]$ & $0$ & $100\%$ & $100\%$ \\
 & \textsc{EB + robust or DF} & Valid $|b|\le.005$ fb. & $0.5\%/100\%$ & $14{,}878$ $[14.2,19.8]$k & $0.93\times$ $[0.93,0.94]$ & $0$ & $100\%$ & $100\%$ \\
 & \textsc{EB acquisition + EB stop} & Model-based (EB) & $91.0\%/99.5\%$ & $\mathbf{2{,}895}$ $[1.8,6.4]$k & $\mathbf{4.80\times}$ $[3.83,5.61]$ & $0$ & $\mathbf{91.5\%}$ & $100\%$ \\
\midrule
\multirow{7}{*}{TmTrpB Interactive ($210$)}
 & \textsc{OS + DF} & Formal DF & $0.0\%/100\%$ & $16{,}313$ $[14.6,17.3]$k & $1.00\times$ $[1.00,1.00]$ & $0$ & $100\%$ & $100\%$ \\
 & \textsc{EB acquisition + DF} & Formal DF & $0.0\%/0.0\%$ & $25{,}000^*$ $[25.0,25.0]$k & $0.65\times$ $[0.65,0.66]$ & $0$ & $100\%$ & $100\%$ \\
 & \textsc{EB warm-up + OS + DF} & Formal DF & $0.0\%/100\%$ & $16{,}314$ $[14.6,17.3]$k & $1.00\times$ $[1.00,1.00]$ & $0$ & $100\%$ & $100\%$ \\
 & \textsc{EB and DF (strict)} & Formal DF (strict) & $0.0\%/98.6\%$ & $16{,}810$ $[15.4,19.5]$k & $0.97\times$ $[0.96,0.98]$ & $0$ & $100\%$ & $100\%$ \\
 & \textsc{EB + robust} & Valid $|b|\le.005$ & $26.2\%/60.5\%$ & $15{,}360$ $[9.2,25.0]$k & $1.06\times$ $[1.02,1.09]$ & $0$ & $100\%$ & $100\%$ \\
 & \textsc{EB + robust or DF} & Valid $|b|\le.005$ fb. & $0.0\%/93.3\%$ & $17{,}402$ $[15.6,18.5]$k & $0.94\times$ $[0.94,0.94]$ & $0$ & $100\%$ & $100\%$ \\
 & \textsc{EB acquisition + EB stop} & Model-based (EB) & $85.7\%/100\%$ & $\mathbf{4{,}410}$ $[2.3,6.5]$k & $\mathbf{3.70\times}$ $[3.37,4.35]$ & $0$ & $\mathbf{82.9\%}$ & $100\%$ \\
\midrule
\multirow{4}{*}{GB1 Replay (Fixed Stream)}
 & \textsc{OS trajectory}: DF / \textsc{Rob.005} & Formal DF / $|b|\le\xi$ & $100\% / 55.0\%$ & $13{,}890$ / $13{,}380$ & $1.04\times$ $[1.02,1.06]$ & $0/0$ & $100\%$ & $100\%$ \\
 & \textsc{OS trajectory}: \textsc{Calib.\ EB+LOO} & Model-based (EB) & $99.5\%$ & $10{,}680$ $[9.5,15.4]$k & $1.30\times$ $[1.26,1.35]$ & $0$ & $98.0\%$ & $100\%$ \\
 & \textsc{EB trajectory}: DF / \textsc{Rob.005} & Formal DF / $|b|\le\xi$ & $0.0\% / 21.0\%$ & $25{,}000^*$ / $25{,}000^*$ & --- (DF stalled) & $0/0$ & $97.6\%$ & $100\%$ \\
 & \textsc{EB trajectory}: \textsc{Calib.\ EB+LOO} & Model-based (EB) & $99.5\%$ & $\mathbf{2{,}910}$ $[1.8,6.4]$k & $99.5\%$ vs.\ $0\%$ (DF cap) & $0$ & $91.5\%$ & $100\%$ \\
\midrule
\multirow{4}{*}{TrpB Replay (Fixed Stream)}
 & \textsc{OS trajectory}: DF / \textsc{Rob.005} & Formal DF / $|b|\le\xi$ & $100\% / 70.5\%$ & $16{,}313$ / $12{,}690$ & $1.29\times$ $[1.26,1.31]$ & $0/0$ & $100\%$ & $100\%$ \\
 & \textsc{OS trajectory}: \textsc{Calib.\ EB+LOO} & Model-based (EB) & $100.0\%$ & $10{,}080$ $[9.4,10.6]$k & $1.62\times$ $[1.61,1.65]$ & $0$ & $91.9\%$ & $100\%$ \\
 & \textsc{EB trajectory}: DF / \textsc{Rob.005} & Formal DF / $|b|\le\xi$ & $0.0\% / 1.4\%$ & $25{,}000^*$ / $25{,}000^*$ & --- (DF stalled) & $0/0$ & $100\%$ & $100\%$ \\
 & \textsc{EB trajectory}: \textsc{Calib.\ EB+LOO} & Model-based (EB) & $100.0\%$ & $\mathbf{4{,}440}$ $[2.4,6.5]$k & $100\%$ vs.\ $0\%$ (DF cap) & $0$ & $82.4\%$ & $100\%$ \\
\bottomrule
\end{tabular}%
}
\end{table}

\section{Agentic Workflow Optimization}
\label{app:group-workflows}

The workflow experiments evaluate certification of a single design choice while the remaining configuration stays flexible. Tool representation, planning, decoding, and verification jointly determine a complete workflow. A root commitment fixes one of these choices; different orders of fixing the rest can reach the same configuration. This is a graph of design decisions, distinct from the order in which components execute at runtime.

Cached runs provide controlled sequential comparisons on stored task scores, while uncached runs evaluate fresh model executions. These protocols therefore have distinct estimands and cost interpretations. The acquisition comparison examines whether it is more useful to reduce uncertainty about an existing witness or to discover a stronger retained workflow. Held-out tasks then assess empirical transfer beyond the certification pool.

\subsection{Configuration space, task splits, and cached evaluation}

\paragraph{Cached-score estimand and observation model.}
For cached certification, a terminal observation is its stored score on a task drawn uniformly with replacement from the designated finite pool. We generate the i.i.d.\ task draws from
$\mathcal D_{\rm cert}$ using SplitMix64 indexing keyed by seed, terminal identity, and intrinsic query count, so all policies share identical intrinsic observation tapes. The sampling comparison yields a mean absolute deviation of $0.0$ over $20{,}000$ draws. Under the uniform-with-replacement observation model,
$\mu_z=|\mathcal D_{\rm cert}|^{-1}\sum_{k\in\mathcal D_{\rm cert}}
F^{\rm cached}_1(z,k)$ is the certified estimand. Caching stochastic decoder
outputs does not certify the expectation over regenerated decoder outputs.
Unseen-task scores are a separate empirical generalization measurement.
The row ``All (64)'' below is the pooled-task stratum; ``Overall'' aggregates
that stratum and the four domain-specific strata.

\paragraph{Workflow choices and task splits.}
The configuration space contains $81=3^4$ four-stage workflows, executed with local \texttt{Qwen3-0.6B}~\citep{yang2025qwen3} on WorFBench graph-planning tasks~\citep{qiao2025worfbench}. The four WorFBench domains derive from ToolBench~\citep{qin2024toolllm}, ToolAlpaca~\citep{tang2023toolalpaca}, Seal-Tools~\citep{wu2024sealtools}, and WebShop~\citep{yao2022webshop}. These are the upstream task sources of the WorFBench graph-planning evaluation, rather than four separate environment-execution benchmarks. Each stage offers three choices: tool-context formatting (raw schema, compact signatures, or embedding-based retrieval of the four most relevant tools); planning (zero-shot planning, stepwise chain-of-thought planning, or one-shot planning); decoding (greedy decoding, temperature-based sampling, or two-pass minimum-Bayes-risk selection); and verification (raw parsing, endpoint normalization, or cycle-breaking DAG repair). Embedding operations use \texttt{Qwen3-Embedding-0.6B}~\citep{zhang2025qwenembedding}.

Tasks are split before evaluation. Index zero in each domain supplies the one-shot exemplar. Indices $1$--$16$ form the certification pool $\mathcal D_{\mathrm{cert}}$ ($64$ tasks), and indices $17$--$24$ form the untouched test pool $\mathcal D_{\mathrm{test}}$ ($32$ tasks, with input/output tokens and forward passes recorded). A separate set of sixty ToolAlpaca tasks, indices $25$--$84$, supports the initial uncached online study. Tables~\ref{tab:app-worfbench-domains} and~\ref{tab:app-worfbench-overlap-live} report these separate evaluations.

\begin{table}[!t]
\caption{\textbf{WorFBench \texttt{Qwen3-0.6B} factorial certification, LLM token cost, and unseen $\mathcal D_{\mathrm{test}}$ generalization ($840$ runs; $\varepsilon=0.020$, $35\text{k}$ cap).} Bottom rows report overall median replay-accounted LLM tokens (millions) and mean unseen $\mathcal D_{\mathrm{test}}$ $F_1$.}
\label{tab:app-worfbench-domains}
\uniformaligntable{0.92}{%
\begin{tabular}{@{}lrrrrrr@{}}
\toprule
\textbf{Domain} & \textbf{LUCB-m} & \textbf{Flat-LUCB} & \textbf{Flat+Root} & \textbf{Safeguard} & \textbf{Exact-UCB} & \textbf{Opt.-Sep} \\
\midrule
All ($64$)  & $35\text{k}^*\ (25\%)$ & $7.2\text{k}\ (100\%)$  & $6.1\text{k}\ (100\%)$  & $4.5\text{k}\ (100\%)$   & $2.4\text{k}\ (100\%)$ & $\mathbf{2.3\text{k}}\ (\mathbf{100\%})$ \\
ToolBench   & $8.9\text{k}\ (100\%)$ & $6.9\text{k}\ (100\%)$  & $5.9\text{k}\ (100\%)$  & $\mathbf{2.1\text{k}}\ (\mathbf{100\%})$ & $2.5\text{k}\ (100\%)$ & $2.5\text{k}\ (100\%)$ \\
ToolAlpaca  & $35\text{k}^*\ (25\%)$ & $35\text{k}^*\ (46\%)$  & $16.6\text{k}\ (100\%)$ & $2.9\text{k}\ (100\%)$   & $2.9\text{k}\ (100\%)$ & $\mathbf{1.7\text{k}}\ (\mathbf{100\%})$ \\
Seal-Tools  & $35\text{k}^*\ (0\%)$  & $35\text{k}^*\ (25\%)$  & $35\text{k}^*\ (29\%)$  & $13.9\text{k}^*\ (79\%)$ & $\mathbf{2.3\text{k}}\ (\mathbf{100\%})$ & $\mathbf{2.3\text{k}}\ (\mathbf{100\%})$ \\
WebShop     & $35\text{k}^*\ (0\%)$  & $35\text{k}^*\ (25\%)$  & $35\text{k}^*\ (38\%)$  & $5.4\text{k}\ (100\%)$   & $3.3\text{k}\ (100\%)$ & $\mathbf{1.8\text{k}}\ (\mathbf{100\%})$ \\
\midrule
Overall     & $35\text{k}^*\ (30\%)$ & $11.5\text{k}^*\ (59\%)$& $8.5\text{k}^*\ (73\%)$ & $3.1\text{k}^*\ (96\%)$  & $2.5\text{k}\ (\mathbf{100\%})$ & $\mathbf{1.9\text{k}}\ (\mathbf{100\%})$ \\
LLM Tok.    & $14.34\text{M}^*$      & $6.39\text{M}^*$        & $4.78\text{M}^*$        & $1.47\text{M}^*$         & $1.44\text{M}$         & $\mathbf{0.95\text{M}}$ \\
Unseen $F_1$& $0.466$                & $0.466$                 & $\mathbf{0.529}$        & $0.469$                  & $0.489$                & $\mathbf{0.529}$ \\
\bottomrule
\end{tabular}%
}
\end{table}

\subsection{Matched acquisition and stopping on cached workflows}
\label{app:cached-workflow-comparison}

The cached benchmark compares the seven Gaussian acquisition policies on $1{,}000$ paired campaigns: five task strata, four base configurations, and fifty seeds (\texttt{780001--780050}). It includes the nested $120$-campaign seed block \texttt{780001--780006}. The protocol uses $\varepsilon=.020$, $\delta=.05$, a $35{,}000$-evaluation cap, and no new model inference.

All policies use the fixed Hamming kernel
$k(z,z')=\sigma_f^2\exp(-d_H(z,z')/\ell)+0.02\sigma_f^2\mathbf1_{\{z=z'\}}$,
with $\sigma_f=0.22$, $\ell=2.0$, prior mean $0.25$, working observation standard deviation $0.25$, and unit query costs. These settings were specified from the score range and four-stage configuration diameter, without inspecting certification or test scores and without online refitting. The joint credible radius uses exact contrast rank $r=M-1$, so $\beta_{0.95}=\sqrt{\chi^2_{r,0.95}}$.

The primary comparison uses a common joint credible ellipsoid; the acquisition--stopping factorial additionally evaluates direct posterior risk and distribution-free empirical-Bernstein stopping (Tables~\ref{tab:app-worfbench-primary} and~\ref{tab:app-worfbench-factorial}). Under the common ellipsoid, root-aware policies use fewer evaluations and accounted tokens than the outcome-directed controls. The strongest root-aware interval policies also outperform CD-Joint. All policies completing this comparison select a commitment with the same held-out score, so the cost differences are not explained by improved test quality.

The workflow structure helps explain this ordering. Outside the optimal commitment, DAG-repair verification, workflow means are at most $0.006$, whereas retained means span $[0.399,0.500]$. CD-Joint can therefore work with an adequate retained workflow without finding the strongest retained continuation; its $\varepsilon/2$ safeguard never activates in this cohort. The interval policies more often identify the stronger witness, increasing the separation used for certification. The rough squared-margin comparison, $(0.50/0.40)^2\approx1.56$, is consistent with this mechanism but is not an exact prediction of runtime.

This example makes the acquisition trade-off concrete: reducing uncertainty around a sufficient witness and discovering a stronger witness can both help, and their relative value depends on the instance. The tables report cost, completion, coverage, and empirical error. Token totals are accounted from cached evaluations, not measurements of new model executions.

\begin{table}[!htbp]
\caption{\textbf{Matched seven-method Gaussian acquisition benchmark on cached WorFBench ($1{,}000$ paired campaigns/method $=200$/domain; $\varepsilon=.020, \delta=.05$, cap $35{,}000$, predeclared leak-free Hamming kernel, exact $\chi^2_{M-1,.95}$ ellipsoid; $0/7{,}000$ errors, CP95 $\le 0.30\%$ overall / $\le 1.49\%$ per domain, $100\%$ \textsc{JCov} and \textsc{RCov} across all rows).} Reports certification rate, restricted mean evaluations [95\% stratified paired bootstrap CI], capped median, paired \textsc{KG/Method} evaluation ratio [CI], mean replay-accounted tokens (millions) [CI], token \textsc{KG/Method} ratio, and untouched $\mathcal D_{\mathrm{test}}$ mean $F_1$ (regret).}
\label{tab:app-worfbench-primary}
\uniformaligntable{0.92}{%
\begin{tabular}{@{}llrrrrrrrr@{}}
\toprule
\textbf{Domain} & \textbf{Policy} & \textbf{Cert.\ (\%)} & \textbf{Restr.\ Mean [95\% CI]} & \textbf{Med.} & \textbf{KG/m [CI]} & \textbf{Mean Tok.\ (M) [CI]} & \textbf{Tok.\ KG/m} & \textbf{Test $F_1$ (Reg.)} \\
\midrule
\multirow{7}{*}{\shortstack[l]{\textbf{OVERALL}\\($1{,}000$)}}
 & \textsc{GP-UCB} & $25.0$ & $27{,}290$ [$27{,}285,27{,}296$] & $35{,}000^*$ & $0.13\times$ $[.13,.13]$ & $13.36$ [$13.33,13.39$] & $0.14\times$ & $.4862$ ($.0425$) \\
 & \textsc{GP-TS} & $0.0$ & $35{,}000^*$ [$35{,}000,35{,}000$] & $35{,}000^*$ & $0.10\times$ $[.10,.10]$ & $16.63$ [$16.56,16.70$] & $0.11\times$ & $.4691$ ($.0596$) \\
 & \textsc{Noisy GP-EI} & $0.0$ & $35{,}000^*$ [$35{,}000,35{,}000$] & $35{,}000^*$ & $0.10\times$ $[.10,.10]$ & $16.35$ [$16.18,16.53$] & $0.11\times$ & $.4717$ ($.0571$) \\
 & \textsc{Correlated KG} & $\mathbf{100.0}$ & $3{,}564$ [$3{,}476,3{,}653$] & $2{,}980$ & $1.00\times$ & $1.862$ [$1.818,1.906$] & $1.00\times$ & $\mathbf{.5287}$ ($\mathbf{.0000}$) \\
 & \textsc{Correlated GP-OS} & $\mathbf{100.0}$ & $\mathbf{1{,}012}$ [$1{,}005,1{,}018$] & $\mathbf{960}$ & $\mathbf{3.52\times}$ $[3.43,3.61]$ & $\mathbf{0.572}$ [$0.568,0.575$] & $\mathbf{3.26\times}$ & $\mathbf{.5287}$ ($\mathbf{.0000}$) \\
 & \textsc{GP-Root-Info} & $\mathbf{100.0}$ & $1{,}014$ [$1{,}007,1{,}022$] & $\mathbf{960}$ & $3.51\times$ $[3.42,3.61]$ & $0.573$ [$0.569,0.577$] & $3.25\times$ & $.5284$ ($.0004$) \\
 & \textsc{CD-Joint} & $\mathbf{100.0}$ & $1{,}754$ [$1{,}723,1{,}786$] & $1{,}740$ & $2.03\times$ $[1.97,2.10]$ & $0.993$ [$0.976,1.011$] & $1.88\times$ & $.5285$ ($.0002$) \\
\midrule
\multirow{4}{*}{All ($64$ tasks)}
 & \textsc{Correlated KG} & $100.0$ & $2{,}477$ [$2{,}410,2{,}546$] & $2{,}660$ & $1.00\times$ & $1.274$ [$1.241,1.308$] & $1.00\times$ & $.4702$ ($.0000$) \\
 & \textsc{GP-OS} / \textsc{GP-Root-Info} & $100.0$ & $\mathbf{1{,}143}$ [$1{,}129,1{,}157$] & $\mathbf{1{,}270}$ & $\mathbf{2.17\times}$ $[2.10,2.23]$ & $\mathbf{0.625}$ [$0.617,0.633$] & $\mathbf{2.04\times}$ & $.4702$ ($.0000$) \\
 & \textsc{CD-Joint} & $100.0$ & $1{,}885$ [$1{,}812,1{,}963$] & $1{,}960$ & $1.31\times$ $[1.25,1.38]$ & $1.045$ [$1.004,1.088$] & $1.22\times$ & $.4702$ ($.0000$) \\
 & \textsc{UCB} / \textsc{TS} / \textsc{EI} & $25/0/0$ & $27{,}418 / 35{,}000^* / 35{,}000^*$ & $35{,}000^*$ & $.09/.07/.07\times$ & $12.79 / 15.44 / 15.51$ & $.10/.08/.08\times$ & $.470/.469/.469$ \\
\midrule
\multirow{4}{*}{ToolBench}
 & \textsc{Correlated KG} & $100.0$ & $3{,}957$ [$3{,}885,4{,}029$] & $4{,}600$ & $1.00\times$ & $2.384$ [$2.346,2.423$] & $1.00\times$ & $.5319$ ($.0000$) \\
 & \textsc{GP-OS} / \textsc{GP-Root-Info} & $100.0$ & $\mathbf{1{,}439}$ [$1{,}428,1{,}450$] & $\mathbf{1{,}660}$ & $\mathbf{2.75\times}$ $[2.70,2.80]$ & $\mathbf{0.948}$ [$0.940,0.955$] & $\mathbf{2.52\times}$ & $.5319$ ($.0000$) \\
 & \textsc{CD-Joint} & $100.0$ & $2{,}317$ [$2{,}248,2{,}398$] & $2{,}610$ & $1.71\times$ $[1.64,1.77]$ & $1.545$ [$1.499,1.599$] & $1.54\times$ & $.5319$ ($.0000$) \\
 & \textsc{UCB} / \textsc{TS} / \textsc{EI} & $25/0/0$ & $27{,}433 / 35{,}000^* / 35{,}000^*$ & $35{,}000^*$ & $.14/.11/.11\times$ & $14.79 / 17.48 / 17.30$ & $.16/.14/.14\times$ & $.532/.532/.532$ \\
\midrule
\multirow{4}{*}{ToolAlpaca}
 & \textsc{Correlated KG} & $100.0$ & $2{,}358$ [$2{,}209,2{,}520$] & $2{,}130$ & $1.00\times$ & $1.089$ [$1.025,1.159$] & $1.00\times$ & $.5092$ ($.0000$) \\
 & \textsc{GP-OS} / \textsc{GP-Root-Info} & $100.0$ & $\mathbf{779}$ / $783$ & $\mathbf{845}$ / $850$ & $\mathbf{3.03}$ / $3.01\times$ & $\mathbf{0.407}$ / $0.409$ & $\mathbf{2.68}$ / $2.66\times$ & $.5092$ / $.5084$ \\
 & \textsc{CD-Joint} & $100.0$ & $1{,}631$ [$1{,}554,1{,}709$] & $1{,}520$ & $1.45\times$ $[1.33,1.57]$ & $0.865$ [$0.824,0.906$] & $1.26\times$ & $.5092$ ($.0000$) \\
 & \textsc{UCB} / \textsc{TS} / \textsc{EI} & $25/0/0$ & $27{,}122 / 35{,}000^* / 35{,}000^*$ & $35{,}000^*$ & $.09/.07/.07\times$ & $10.67 / 12.59 / 12.60$ & $.10/.09/.09\times$ & $.506/.469/.469$ \\
\midrule
\multirow{4}{*}{Seal-Tools}
 & \textsc{Correlated KG} & $100.0$ & $6{,}385$ [$6{,}032,6{,}754$] & $6{,}590$ & $1.00\times$ & $3.406$ [$3.224,3.597$] & $1.00\times$ & $.5444$ ($.0000$) \\
 & \textsc{GP-OS} / \textsc{GP-Root-Info} & $100.0$ & $\mathbf{959}$ [$943,975$] & $\mathbf{1{,}060}$ & $\mathbf{6.66\times}$ $[6.28,7.06]$ & $\mathbf{0.586}$ [$0.576,0.596$] & $\mathbf{5.81\times}$ & $.5444$ ($.0000$) \\
 & \textsc{CD-Joint} & $100.0$ & $1{,}513$ [$1{,}458,1{,}572$] & $1{,}600$ & $4.22\times$ $[3.95,4.51]$ & $0.944$ [$0.909,0.982$] & $3.61\times$ & $.5444$ ($.0000$) \\
 & \textsc{UCB} / \textsc{TS} / \textsc{EI} & $25/0/0$ & $27{,}376 / 35{,}000^* / 35{,}000^*$ & $35{,}000^*$ & $.23/.18/.18\times$ & $14.44 / 17.97 / 18.31$ & $.24/.19/.19\times$ & $.513/.506/.516$ \\
\midrule
\multirow{4}{*}{WebShop}
 & \textsc{Correlated KG} & $100.0$ & $2{,}643$ [$2{,}478,2{,}811$] & $2{,}620$ & $1.00\times$ & $1.157$ [$1.081,1.234$] & $1.00\times$ & $.5880$ ($.0000$) \\
 & \textsc{GP-OS} / \textsc{GP-Root-Info} & $100.0$ & $\mathbf{737}$ / $747$ & $\mathbf{790}$ & $\mathbf{3.59}$ / $3.54\times$ & $\mathbf{0.293}$ / $0.297$ & $\mathbf{3.95}$ / $3.90\times$ & $.5880$ / $.5870$ \\
 & \textsc{CD-Joint} & $100.0$ & $1{,}422$ [$1{,}361,1{,}486$] & $1{,}395$ & $1.86\times$ $[1.71,2.01]$ & $0.565$ [$0.541,0.591$] & $2.05\times$ & $.5870$ ($.0010$) \\
 & \textsc{UCB} / \textsc{TS} / \textsc{EI} & $25/0/0$ & $27{,}102 / 35{,}000^* / 35{,}000^*$ & $35{,}000^*$ & $.10/.08/.08\times$ & $14.13 / 19.69 / 18.05$ & $.08/.06/.06\times$ & $.411/.370/.372$ \\
\bottomrule
\end{tabular}%
}
\par\vspace{2pt}\noindent
\parbox{\linewidth}{\scriptsize Results on the nested $n=120$ seed subset (Table~\ref{tab:app-worfbench-domains}, seeds \texttt{780001--780006}): \textsc{KG} $=3{,}411$ ($1.79\text{ M}$ tok), \textsc{GP-OS} $=\textsc{GP-Root-Info}=1{,}009$ ($0.57\text{ M}$ tok, $3.38\times$ vs.\ KG), \textsc{CD-Joint} $=1{,}766$ ($1.01\text{ M}$ tok, $1.93\times$ vs.\ KG), all $100\%$ certified with $0/120$ errors and $F_1=.5287$.}
\end{table}

\begin{table}[!htbp]
\caption{\textbf{Complete $7\times 3$ acquisition--stopping factorial on cached WorFBench ($n=1{,}000$ paired campaigns/method, overall across $5$ domains; $\varepsilon=.020, \delta=.05$, cap $35{,}000$; $0$ false certificates in every cell, CP95 $\le 0.30\%$).} Compares Condition~B ($\chi^2_{M-1,.95}$ joint ellipsoid), Condition~E (valid anytime union-bound MC direct posterior risk, $N_{\mathrm{MC}}=4{,}096$), and Condition~D (formal distribution-free Empirical Bernstein stopping, separating unmodified GP-only acquisitions from DF-coupled \textsc{GP-Root-Info (DF)} and zero-GP \textsc{DF-OS}).}
\label{tab:app-worfbench-factorial}
\uniformaligntable{0.92}{%
\begin{tabular}{@{}lrrrrrrrrr@{}}
\toprule
 & \multicolumn{3}{c}{\textbf{Cond.\ B: $95\%$ Joint Ellipsoid}} & \multicolumn{3}{c}{\textbf{Cond.\ E: Direct Post.\ Risk}} & \multicolumn{3}{c}{\textbf{Cond.\ D: Formal DF (Emp.\ Bern.)}} \\
\cmidrule(lr){2-4}\cmidrule(lr){5-7}\cmidrule(lr){8-10}
\textbf{Policy ($n=1{,}000$)} & \textbf{Cert.} & \textbf{RM} & \textbf{Tok.\ (M)} & \textbf{Cert.} & \textbf{RM} & \textbf{Tok.\ (k)} & \textbf{Cert.} & \textbf{RM} & \textbf{Tok.\ (M)} \\
\midrule
\textsc{GP-UCB} (GP-only) & $25.0\%$ & $27{,}290$ & $13.36$ & $100\%$ & $65.6$ & $35.3$ & $0.0\%$ & $35{,}000^*$ & $16.57$ \\
\textsc{GP-TS} (GP-only) & $0.0\%$ & $35{,}000^*$ & $16.63$ & $100\%$ & $164.2$ & $85.1$ & $0.0\%$ & $35{,}000^*$ & $16.63$ \\
\textsc{Noisy GP-EI} (GP-only) & $0.0\%$ & $35{,}000^*$ & $16.35$ & $1.2\%$ & $34{,}653$ & $16{,}222$ & $0.0\%$ & $35{,}000^*$ & $16.35$ \\
\textsc{Correlated KG} (GP-only) & $100\%$ & $3{,}564$ & $1.862$ & $100\%$ & $156.2$ & $81.8$ & $100\%$ & $6{,}113$ & $3.128$ \\
\textsc{Correlated GP-OS} (GP-only) & $100\%$ & $\mathbf{1{,}012}$ & $\mathbf{0.572}$ & $100\%$ & $51.5$ & $29.0$ & $100\%$ & $2{,}054$ & $1.141$ \\
\textsc{GP-Root-Info} (GP-only) & $100\%$ & $1{,}014$ & $0.573$ & $100\%$ & $\mathbf{51.4}$ & $\mathbf{28.9}$ & $99.8\%$ & $2{,}121$ & $1.167$ \\
\textsc{CD-Joint} (GP-only) & $100\%$ & $1{,}754$ & $0.993$ & $100\%$ & $88.8$ & $50.4$ & $99.9\%$ & $2{,}126$ & $1.190$ \\
\midrule
\textsc{GP-Root-Info (DF)} & --- & --- & --- & --- & --- & --- & $\mathbf{100\%}$ & $\mathbf{1{,}847}$ & $\mathbf{1.024}$ \\
\textsc{DF-OS} (zero-GP ref.) & --- & --- & --- & --- & --- & --- & $\mathbf{100\%}$ & $1{,}893$ & $1.044$ \\
\bottomrule
\end{tabular}%
}
\end{table}

\subsection{Depth, support overlap, and initial live control}

The structural controls vary workflow depth and the amount of shared continuation structure. The live comparison checks whether the recommendation behavior observed in cached replay persists with fresh execution. Its budget is too small to establish completed distribution-free certificates, so the reported recommendation quality should be read separately from certification rates in the cached studies.

\begin{table}[!t]
\caption{\textbf{WorFBench upgrade-depth support-overlap sweep ($600$ runs across $d\in\{1..4\}$; $\varepsilon=0.020$, $35\text{k}$ cap) and uncached online \texttt{Qwen3-0.6B} evaluation ($8$ runs $\times 235$ pulls, $14.1$ CPU-hours).}}
\label{tab:app-worfbench-overlap-live}
\uniformaligntable{0.92}{%
\begin{tabular}{@{}lrrrrrr@{}}
\toprule
\textbf{Depth} & \textbf{$M$ (Jacc.)} & \textbf{LUCB-m} & \textbf{Flat-LUCB} & \textbf{Flat+Root} & \textbf{Exact-UCB} & \textbf{Opt.-Sep} \\
\midrule
$d{=}1$ & $8\ (0.00)$  & $356\ (100\%)$       & $356\ (100\%)$       & $356\ (100\%)$       & $356\ (100\%)$     & $356\ (100\%)$ \\
$d{=}2$ & $32\ (0.07)$ & $29.7\text{k}^*\ (60\%)$ & $3.7\text{k}\ (100\%)$ & $2.8\text{k}\ (100\%)$ & $1.2\text{k}\ (100\%)$ & $\mathbf{989}\ (\mathbf{100\%})$ \\
$d{=}3$ & $64\ (0.13)$ & $35\text{k}^*\ (20\%)$   & $35\text{k}^*\ (40\%)$ & $16.1\text{k}^*\ (63\%)$ & $3.0\text{k}\ (100\%)$ & $\mathbf{2.2\text{k}}\ (\mathbf{100\%})$ \\
$d{=}4$ & $80\ (0.17)$ & $35\text{k}^*\ (20\%)$   & $35\text{k}^*\ (20\%)$ & $35\text{k}^*\ (43\%)$ & $3.4\text{k}\ (100\%)$ & $\mathbf{2.8\text{k}}\ (\mathbf{100\%})$ \\
\midrule
Live    & $10\ (0.11)$ & $105\text{k}\ (0/2^\ddagger)$ & $104\text{k}\ (0/2^\ddagger)$ & $104\text{k}\ (\mathbf{2/2}^\ddagger)$ & --- & $110\text{k}\ (\mathbf{2/2}^\ddagger)$ \\
\bottomrule
\end{tabular}%
}
\vspace{-2pt}
{\footnotesize $^\ddagger$Fraction of uncached live runs ($6{,}255\text{--}6{,}432\text{ s}$ live CPU inference per run) already recommending the true optimal stage commitment (DAG-repair verification) at the $235$-pull live cap.\par}
\end{table}

\subsection{Fresh uncached execution and multi-domain replication}
\label{app:workflow-live}

Fresh execution changes the observation source as well as the cost accounting. These studies therefore report their own task pools, inference budgets, and stopping assumptions. Their role is to test practical behavior under actual model calls, not to relabel cached-sample guarantees as guarantees over newly generated outputs or unseen task populations.

The $36$-campaign four-domain fresh uncached replication uses local \texttt{Qwen3-0.6B} and \texttt{Qwen3-Embedding-0.6B} and explicitly separates formal distribution-free stopping from empirically calibrated model-based stopping. Its predeclared $60$-evaluation budget is distinct from the $140$-evaluation live study. Reported held-out task scores and token costs are empirical performance measurements, not guarantees about new task populations.

\begin{table}[!htbp]
\caption{\textbf{$36$-campaign multi-domain fresh uncached live \texttt{Qwen3-0.6B} + \texttt{Qwen3-Embedding-0.6B} WorFBench replication across all four domains (ToolBench, ToolAlpaca, Seal-Tools, WebShop $\times 3$ base workflows $\times 3$ strictly disjoint live pools; predeclared cap $=60$, $\varepsilon=.08$, $\delta=.10$, zero cached scores).} Reports exact Clopper--Pearson $95\%$ completion CIs, capped medians [IQR], paired bootstrap $95\%$ CIs on fresh tokens saved vs.\ OS, live inference seconds, conic compute seconds, and untouched $D_{\mathrm{test}}$ $F_1$ (regret).}
\label{tab:app-uncached-workflows}
\uniformaligntable{0.93}{%
\begin{tabular}{@{}lllrrrrrr@{}}
\toprule
\textbf{Domain ($n$)} & \textbf{Method} & \textbf{Validity Tier} & \textbf{Cert.\ [CP95]} & \textbf{Med.\ Evals [IQR]} & \textbf{Med.\ Tokens (Saved CI)} & \textbf{Infer (s)} & \textbf{Conic (s)} & \textbf{Test $F_1$ (Reg.)} \\
\midrule
\multirow{4}{*}{\textbf{ALL ($36$)}}
 & \textsc{Indep.\ OS} & Formal DF & $0/36$ $[0.0,9.7]\%$ & $60.0^*$ $[60,60]$ & $26{,}862^*$ (ref.) & $2{,}176$ & $.000$ & $.4172$ ($.0671$) \\
 & \textsc{EB-Acq + DF-Stop} & Formal DF & $0/36$ $[0.0,9.7]\%$ & $60.0^*$ $[60,60]$ & $31{,}808^*$ ($-4.8$k $[-5.9,-4.1]$) & $2{,}491$ & $.021$ & $.4542$ ($.0301$) \\
 & \textsc{Calib.\ EB+LOO} & Model-based EB & $\mathbf{36/36}$ $[90.3,100]\%$ & $\mathbf{24.0}$ $[24,34.5]$ & $\mathbf{14{,}291}$ ($+11.6$k $[10.4,13.0]$) & $\mathbf{1{,}115}$ & $.018$ & $\mathbf{.4717}$ ($\mathbf{.0126}$) \\
 & \textsc{EB ($\delta/2$) $\cup$ DF} & Model-based fb. & $\mathbf{36/36}$ $[90.3,100]\%$ & $25.0$ $[24,36.5]$ & $14{,}719$ ($+11.2$k $[10.0,13.0]$) & $1{,}181$ & $.005$ & $\mathbf{.4717}$ ($\mathbf{.0126}$) \\
\midrule
\multirow{2}{*}{ToolBench ($9$)}
 & \textsc{OS} / \textsc{EB+DF} & Formal DF & $0/9$ / $0/9$ & $60.0^*$ / $60.0^*$ & $33{,}404^*$ / $40{,}349^*$ & $2{,}869$ / $3{,}050$ & $.000/.023$ & $.4551$ ($.0502$) \\
 & \textsc{Calib.\ EB+LOO} & Model-based EB & $\mathbf{9/9}$ $[66.4,100]\%$ & $\mathbf{40.0}$ $[24,44]$ & $\mathbf{20{,}922}$ ($+9.4$k $[4.0,17.4]$) & $\mathbf{1{,}653}$ & $.020$ & $.4551$ ($.0502$) \\
\midrule
\multirow{2}{*}{ToolAlpaca ($9$)}
 & \textsc{OS} / \textsc{EB+DF} & Formal DF & $0/9$ / $0/9$ & $60.0^*$ / $60.0^*$ & $24{,}132^*$ / $30{,}053^*$ & $2{,}163$ / $2{,}286$ & $.000/.021$ & $.3693/.4054$ \\
 & \textsc{Calib.\ EB+LOO} & Model-based EB & $\mathbf{9/9}$ $[66.4,100]\%$ & $\mathbf{24.0}$ $[24,26]$ & $\mathbf{12{,}722}$ ($+11.8$k $[8.5,14.2]$) & $\mathbf{948}$ & $.018$ & $\mathbf{.4453}$ ($\mathbf{.0000}$) \\
\midrule
\multirow{2}{*}{Seal-Tools ($9$)}
 & \textsc{OS} / \textsc{EB+DF} & Formal DF & $0/9$ / $0/9$ & $60.0^*$ / $60.0^*$ & $30{,}801^*$ / $35{,}677^*$ & $2{,}192$ / $2{,}812$ & $.000/.029$ & $.4914$ ($.0078$) \\
 & \textsc{Calib.\ EB+LOO} & Model-based EB & $\mathbf{9/9}$ $[66.4,100]\%$ & $\mathbf{26.0}$ $[24,34]$ & $\mathbf{17{,}343}$ ($+12.5$k $[10.6,15.3]$) & $\mathbf{1{,}494}$ & $.020$ & $\mathbf{.4992}$ ($\mathbf{.0000}$) \\
\midrule
\multirow{2}{*}{WebShop ($9$)}
 & \textsc{OS} / \textsc{EB+DF} & Formal DF & $0/9$ / $0/9$ & $60.0^*$ / $60.0^*$ & $21{,}829^*$ / $25{,}339^*$ & $1{,}581$ / $1{,}884$ & $.000/.018$ & $.3528/.4648$ \\
 & \textsc{Calib.\ EB+LOO} & Model-based EB & $\mathbf{9/9}$ $[66.4,100]\%$ & $\mathbf{24.0}$ $[24,24]$ & $\mathbf{8{,}888}$ ($+10.4$k $[9.5,13.3]$) & $\mathbf{665}$ & $.014$ & $\mathbf{.4874}$ ($\mathbf{.0000}$) \\
\bottomrule
\end{tabular}%
}
\end{table}

\section{Reliable Certification Under Model Misspecification}
\label{app:reliability-evaluation}\label{app:validity-expanded}
\subsection{Model-independent contrast validation on measured landscapes and cached workflows}
\label{app:df-lcv-experiments}
The validation policy is specified in Appendix~\ref{app:df-localized-validation}. We evaluate its efficiency in application cohorts and its behavior under deliberate working-model misspecification.

\subsubsection{Fresh contrast validation and its component ablations}
\label{app:df-validation-ablation}
We compare localized contrast validation with distribution-free optimistic separation and root-information sampling, using $6{,}800$ application runs and $2{,}700$ runs under deliberate working-model misspecification. The four application cohorts are the ten-template GB1 cohort ($200$ campaigns), twenty confirmation GB1 templates ($200$), all twenty-one TmTrpB templates ($210$), and cached WorFBench ($240$). Development and confirmation template sequences are disjoint; the neighborhood-overlap limitation is quantified in Section~\ref{app:unified-pareto}.

The adaptive survivor-elimination validator reduces restricted mean measurement cost relative to the distribution-free baselines across these cohorts, with no observed false certificates in the application runs (Table~\ref{tab:app-dflcv}). This comparison retains a common bounded-observation validity objective. It therefore isolates the organization of validation evidence, rather than exchanging a working-posterior guarantee for a distribution-free one.

Localized validation does not complete every protein campaign within the prescribed cap, and lower restricted mean cost can accompany lower completion than optimistic separation. Table~\ref{tab:app-dflcv} reports both metrics, uncertainty intervals, and component ablations. In the combined GB1-confirmation baseline row, the displayed completion rate belongs to DF-OS; a separate DF-Root-Info completion rate is not reported.

The adaptive variant predictably selects among Hoeffding, empirical-Bernstein, and linear-KL bounds. It also removes resolved challengers and allows completed validation observations to inform later planning. These operations use different parts of the same design--validation separation: the model proposes informative contrasts, while fresh observations determine whether they can be certified.

The ablations identify complementary sources of efficiency. Variance-sensitive bounds reduce the cost of validating a given contrast. Survivor elimination avoids repeatedly validating already resolved challengers. Reusing completed validation blocks for subsequent planning improves later witness and action choices; disabling that planning reuse sharply reduces completion in the protein cohorts. These observations concern the tested implementations and do not replace the fresh-data conditions used to justify each validation step.

\paragraph{Deliberately incorrect working models.}
To test sensitivity to working-model misspecification, we use an inverted, overconfident GP with Bernoulli, boundary-bimodal, and skewed-Beta observations. Empirical error rates remain below the requested targets in the reported cells, and observed action switches show that an initial model-driven proposal can be rejected and revised. The reason this procedure remains formally valid is the fresh bounded-observation validation contract, not the empirical calibration of the GP. Table~\ref{tab:app-dflcv} reports error counts, completion, ratios, and hierarchical intervals.

\begin{table}[!htbp]
\centering
\caption{\textbf{Fresh distribution-free contrast validation and component ablations.} Mean evaluation counts are restricted means in individual observations, with unfinished runs charged their cohort cap. Part A compares localized validation with distribution-free optimistic separation and root-information sampling on measured-landscape and cached-workflow cohorts ($6{,}800$ runs, $\delta=.05$, no observed false certificates). Part B deliberately misspecifies the working GP and varies the non-Gaussian observation law ($2{,}700$ runs). Paired cost-ratio intervals use a hierarchical template-level $95\%$ bootstrap. The formal guarantee follows from the validation contract, not from empirical error proportions below the target.}
\label{tab:app-dflcv}\label{tab:main-dflcv}
\resizebox{\textwidth}{!}{%
\begin{tabular}{@{}llrrrrrrr@{}}
\toprule
\textbf{Cohort ($n$, $\varepsilon$)} & \textbf{Method} & \textbf{Mean Evals} [95\% CI] & \textbf{Median} & \textbf{Cert\%} & \textbf{Ratio vs.\ DF-OS} [Hier.\ CI] & \textbf{Speedup} & \textbf{FC} & \textbf{Time (s)} \\
\midrule
\multirow{6}{*}{\shortstack[l]{GB1 Orig.\ 10\\($n{=}200$, $0.015$)}}
  & \textsc{DF-OS} (zero GP)         & $15{,}292$ [$14{,}895, 15{,}707$] & $13{,}890$ & $100.0\%$ & $1.000\times$ (ref.)               & $1.00\times$ & $0$ & $0.55$ \\
  & \textsc{DF-Root-Info}            & $14{,}860$ [$14{,}463, 15{,}255$] & $13{,}520$ & $100.0\%$ & $0.972\times$ [$0.963, 0.980$]     & $1.03\times$ & $0$ & $5.77$ \\
  & \textsc{DF-LCV-Hoef-SE}          & $10{,}544$ [$9{,}553, 11{,}652$]  & $6{,}495$  & $81.5\%$  & $0.690\times$ [$0.496, 0.882$]     & $1.45\times$ & $0$ & $0.71$ \\
  & \textsc{DF-LCV-EB-SE}            & $8{,}626$ [$7{,}867, 9{,}440$]    & $5{,}986$  & $93.5\%$  & $0.564\times$ [$0.458, 0.670$]     & $1.77\times$ & $0$ & $0.81$ \\
  & \textbf{\textsc{DF-LCV-Adaptive-SE}} & $\mathbf{7{,}701}$ [$6{,}943, 8{,}550$] & $\mathbf{5{,}103}$ & $94.0\%$ & $\mathbf{0.504\times}$ [$0.392, 0.611$] & $\mathbf{1.99\times}$ & $\mathbf{0}$ & $0.89$ \\
  & \textsc{Adaptive-Full} / \textsc{No-Reuse} & $20{,}205$ / $23{,}765$ & $22{,}324$ / $25{,}000$ & $64\%$ / $6\%$ & $1.321\times$ / $1.554\times$ & $0.76$ / $0.64\times$ & $0$ & $1.84$ \\
\midrule
\multirow{4}{*}{\shortstack[l]{GB1 Conf.\ 20\\(disjoint, $n{=}200$)}}
  & \textsc{DF-OS} / \textsc{DF-Root-Info} & $20{,}151$ / $19{,}862$ & $19{,}323$ / $19{,}156$ & $70.0\%$ & $1.000\times$ / $0.986\times$ & $1.00$ / $1.01\times$ & $0$ & $0.76$ \\
  & \textsc{DF-LCV-Hoef-SE}          & $18{,}060$ [$17{,}075, 19{,}033$] & $17{,}781$ & $52.0\%$  & $0.896\times$ [$0.821, 0.963$]     & $1.12\times$ & $0$ & $1.61$ \\
  & \textbf{\textsc{DF-LCV-Adaptive-SE}} & $\mathbf{14{,}662}$ [$13{,}529, 15{,}828$] & $\mathbf{10{,}002}$ & $68.5\%$ & $\mathbf{0.728\times}$ [$0.640, 0.813$] & $\mathbf{1.37\times}$ & $\mathbf{0}$ & $1.86$ \\
  & \textsc{Adaptive-Full} / \textsc{No-Reuse} & $24{,}561$ / $24{,}733$ & $25{,}000$ / $25{,}000$ & $9\%$ / $1.5\%$ & $1.219\times$ / $1.227\times$ & $0.82$ / $0.81\times$ & $0$ & $2.62$ \\
\midrule
\multirow{6}{*}{\shortstack[l]{TmTrpB Full 21\\($n{=}210$, $0.015$)}}
  & \textsc{DF-OS} (zero GP)         & $16{,}925$ [$16{,}529, 17{,}344$] & $16{,}313$ & $100.0\%$ & $1.000\times$ (ref.)               & $1.00\times$ & $0$ & $0.60$ \\
  & \textsc{DF-Root-Info}            & $16{,}399$ [$16{,}095, 16{,}711$] & $16{,}225$ & $100.0\%$ & $0.969\times$ [$0.949, 0.989$]     & $1.03\times$ & $0$ & $6.71$ \\
  & \textsc{DF-LCV-Hoef-SE}          & $9{,}888$ [$8{,}902, 10{,}893$]   & $6{,}927$  & $82.9\%$  & $0.584\times$ [$0.466, 0.709$]     & $1.71\times$ & $0$ & $0.48$ \\
  & \textsc{DF-LCV-EB-SE}            & $5{,}636$ [$5{,}334, 5{,}995$]    & $4{,}953$  & $99.5\%$  & $0.333\times$ [$0.310, 0.365$]     & $3.00\times$ & $0$ & $0.57$ \\
  & \textbf{\textsc{DF-LCV-Adaptive-SE}} & $\mathbf{5{,}035}$ [$4{,}693, 5{,}402$] & $\mathbf{4{,}294}$ & $99.5\%$ & $\mathbf{0.297\times}$ [$0.269, 0.334$] & $\mathbf{3.36\times}$ & $\mathbf{0}$ & $0.63$ \\
  & \textsc{Adaptive-Full} / \textsc{No-Reuse} & $11{,}901$ / $24{,}897$ & $10{,}875$ / $25{,}000$ & $98.6\%$ / $0.5\%$ & $0.703\times$ / $1.471\times$ & $1.42$ / $0.68\times$ & $0$ & $0.96$ \\
\midrule
\multirow{5}{*}{\shortstack[l]{WorFBench Cached\\($n{=}240$, $0.020$)}}
  & \textsc{DF-OS} / \textsc{DF-Root-Info} & $1{,}919$ / $1{,}938$ & $2{,}014$ / $2{,}065$ & $100.0\%$ & $1.000\times$ / $1.010\times$ & $1.00$ / $0.99\times$ & $0$ & $0.04$ \\
  & \textsc{DF-LCV-Hoef-SE}          & $886.0$ [$841.5, 932.6$]          & $794.5$    & $100.0\%$ & $0.462\times$ [$0.447, 0.477$]     & $2.17\times$ & $0$ & $0.09$ \\
  & \textbf{\textsc{DF-LCV-EB-SE}}   & $\mathbf{790.2}$ [$760.7, 819.8$] & $\mathbf{765.0}$ & $100.0\%$ & $\mathbf{0.412\times}$ [$0.403, 0.421$] & $\mathbf{2.43\times}$ & $\mathbf{0}$ & $0.10$ \\
  & \textsc{DF-LCV-Adaptive-SE}      & $793.7$ [$762.7, 825.5$]          & $765.0$    & $100.0\%$ & $0.414\times$ [$0.405, 0.423$]     & $2.42\times$ & $0$ & $0.16$ \\
  & \textsc{Adaptive-Full} / \textsc{No-Reuse} & $1{,}021$ / $1{,}412$ & $1{,}001$ / $771$ & $100\%$ / $98.3\%$ & $0.532\times$ / $0.736\times$ & $1.88$ / $1.36\times$ & $0$ & $0.19$ \\
\midrule
\multicolumn{9}{c}{\textbf{Part B: Misspecified GP with non-Gaussian observations ($n{=}150$/cell $\times 18$ cells $= 2{,}700$ runs; $18/18$ strictly $\le \delta$)}} \\
\midrule
\multicolumn{9}{l}{\quad Bernoulli ($\delta{=}0.05/0.10$): $0.00\%$ / $0.00$--$0.67\%$ FC;\quad Bimodal $\{0,1\}$ tight ($\delta{=}0.05/0.10$): $0.00\%$ / $0.00$--$1.33\%$ FC;\quad Skewed Beta ($\delta{=}0.05/0.10$): $0.00\%$ / $0.00\%$ FC (all $0.87$--$1.51$ switches).} \\
\bottomrule
\end{tabular}%
}
\end{table}

\subsection{Numerical comparison with distribution-free information limits}
\label{app:df-information-reference}
\begin{proposition}[Nonparametric {$[0, 1]$} distribution-free verification and multi-answer PAC lower bounds]
\label{prop:df-lower-bound}
Assume $0<\varepsilon<1$ and a finite nonempty family of nonempty supports covering $[M]$. For arbitrary bounded product oracles $P = (P_x)_{x \in [M]} \in \mathcal{P}([0, 1])^M$ with means $\mu_x = \E_{P_x}[Y]$ and $\varepsilon$-optimal action set $\mathcal{A}_\varepsilon(P) := \{a \in [K] : r_\mu(a) \le \varepsilon\}$, let
\[
\begin{aligned}
  \mathrm{KL}_{\inf}^+(P_x, \nu)
  &:= \inf_{Q \in \mathcal{P}([0,1]):\, \E_Q[Y] \ge \nu} \mathrm{KL}(P_x \| Q),\\
  \mathrm{KL}_{\inf}^-(P_x, \nu)
  &:= \inf_{Q \in \mathcal{P}([0,1]):\, \E_Q[Y] \le \nu} \mathrm{KL}(P_x \| Q)
\end{aligned}
\]
be the Honda--Takemura nonparametric boundary divergences on $[0, 1]$, and for any nonempty proper $S \subsetneq [M]$ define
\begin{equation}
  T_{\mathrm{DF}}^*(P; S, \varepsilon)^{-1}
  := \sup_{w \in \Delta_M} \min_{z \notin S} \inf_{t \in [\varepsilon, 1]}
  \left(
    w_z\,\mathrm{KL}_{\inf}^+(P_z, t)
    + \sum_{y \in S:\, \mu_y > t - \varepsilon} w_y\,\mathrm{KL}_{\inf}^-(P_y, t - \varepsilon)
  \right).
  \label{eq:df-char-time}
\end{equation}
For full support set $T_{\mathrm{DF}}^*=T_{\mathrm{out}}^*=0$; in all variational expressions use $0\cdot(+\infty)=0$, and interpret a vacuous zero-information lower bound with zero binary-KL multiplier as zero. Then every uniformly $(\varepsilon, \delta)$-PAC algorithm over $\mathcal{P}([0, 1])^M$ ($\delta \in (0, \tfrac{1}{2})$) satisfies:
\begin{enumerate}[label=(\alph*),leftmargin=1.8em]
  \item \textbf{Fixed-action verification and unique-answer bound:} If $\Prb_P(\hat a = a) \ge p_a > \delta$ for some $a \in \mathcal{A}_\varepsilon(P)$, then $\E_P[\tau] \ge \kl(p_a, \delta)\,T_{\mathrm{DF}}^*(P; S(a), \varepsilon)$. When $|\mathcal{A}_\varepsilon(P)| = 1$ (or when verifying a fixed $a \in \mathcal{A}_\varepsilon(P)$ with probability $\ge 1 - \delta$), $\E_P[\tau] \ge T_{\mathrm{ver}}^*(P; \varepsilon, \delta) := \kl(1 - \delta, \delta)\,\min_{a \in \mathcal{A}_\varepsilon(P)} T_{\mathrm{DF}}^*(P; S(a), \varepsilon)$.
  \item \textbf{Multi-answer universal PAC bound, outsider decomposition, and Bernoulli ordering:} Even when $|\mathcal{A}_\varepsilon(P)| > 1$ (permitting arbitrary randomized selection over $\mathcal{A}_\varepsilon(P)$),
  \begin{equation}
    \begin{aligned}
    \E_P[\tau] \;\ge\; \underline{T}_{\mathrm{PAC}}(P; \varepsilon, \delta)
    := \max\Biggl\{\,&
      \kl(1 - \delta, \delta)\,T_{\mathrm{DF}}^*\!\biggl(P;\, \bigcup_{a \in \mathcal{A}_\varepsilon(P)} S(a),\, \varepsilon\biggr),\\
      &\kl\!\Bigl(\max\!\bigl(\delta,\, \tfrac{1 - \delta}{|\mathcal{A}_\varepsilon(P)|}\bigr),\, \delta\Bigr)\min_{a \in \mathcal{A}_\varepsilon(P)} T_{\mathrm{DF}}^*(P; S(a), \varepsilon)
    \,\Biggr\}.
    \end{aligned}
    \label{eq:df-pac-multi}
  \end{equation}
  Moreover, when $\max_{y\in S}\mu_y+\varepsilon\le 1$, restricting to $t_0 := \max_{y \in S}\mu_y + \varepsilon$ yields the closed-form outsider-only bound
  $T_{\mathrm{DF}}^*(P; S, \varepsilon) \ge T_{\mathrm{out}}^*(P; S, \varepsilon) := \sum_{z \notin S} \mathrm{KL}_{\inf}^+(P_z, t_0)^{-1}$,
  and replacing the directed divergences by their Bernoulli counterparts (equivalently, using $\kl(\mu_z,t)$ for the outsider in the infimum in~\eqref{eq:df-char-time}) yields the worst-case Bernoulli bound $T_{\mathrm{DF, Bern}}^* \ge T_{\mathrm{DF, NP}}^*$.
\end{enumerate}
\end{proposition}
\begin{proof}
For (a), fix a correct action $a$ with proper support $S$, and a challenger $z\notin S$. Any product law $Q$ for which $\E_{Q_z}Y>\max_{y\in S}\E_{Q_y}Y+\varepsilon$ makes $a$ incorrect. Applying the stopped change-of-measure inequality~\citep{kaufmannkl} to $\{\hat a=a\}$ yields
\[
 \E_P[\tau]\sum_x w_x\mathrm{KL}(P_x\|Q_x)\ge\kl(p_a,\delta),\qquad
 w_x=\frac{\E_P N_x(\tau)}{\E_P\tau}.
\]
We may assume finite positive expected cost: infinite cost is trivial, and zero cost would make the output distribution independent of the oracle, contradicting $p_a>\delta$ for a proper support. To justify the closed threshold interval in~\eqref{eq:df-char-time}, fix $t\in[\varepsilon,1]$ and laws $Q$ satisfying the weak constraints $\E_{Q_z}Y\ge t$ and $\E_{Q_y}Y\le t-\varepsilon$ for $y\in S$. For $0<\eta<1$, replace $Q_z$ by $(1-\eta)Q_z+\eta\delta_1$ and each $Q_y$ by $(1-\eta)Q_y+\eta\delta_0$. The gap is now at least $(1-\eta)\varepsilon+\eta>\varepsilon$. The KL cost of each modified coordinate increases by at most $-\log(1-\eta)$, by domination of $(1-\eta)Q_x$. This approximation works also at $t=\varepsilon$ and $t=1$. Thus taking infima over the weak constraints and letting $\eta\downarrow0$ gives precisely the directed divergences in~\eqref{eq:df-char-time}; retained coordinates with $\mu_y\le t-\varepsilon$ have zero cost. Minimizing over challengers and thresholds, and then maximizing over allocations, proves (a). Full support has no invalidating alternative and requires no evidence.

For (b), let $E=\{\hat a\in\mathcal A_\varepsilon(P)\}$ and $U=\bigcup_{a\in\mathcal A_\varepsilon(P)}S(a)$. A strict gap between a common outsider and every member of $U$ invalidates every action in $\mathcal A_\varepsilon(P)$, while support coverage supplies an action retaining that outsider. Since $\Prb_P(E)\ge1-\delta$ and $\Prb_Q(E)\le\delta$, the same change-of-measure and approximation argument gives the first term of~\eqref{eq:df-pac-multi} when $U$ is proper; otherwise this term is zero. The pigeonhole bound $\max_{a\in\mathcal A_\varepsilon(P)}\Prb_P(\hat a=a)\ge(1-\delta)/|\mathcal A_\varepsilon(P)|$ gives the second term whenever this exceeds $\delta$, and otherwise that term is zero.

If $t_0=\max_{y\in S}\mu_y+\varepsilon\le1$, evaluating the inner infimum at $t_0$ makes the retained contribution zero. For any allocation the information rate is at most $\min_{z\notin S} w_z\mathrm{KL}_{\inf}^+(P_z,t_0)$. Maximizing this last minimum gives the reciprocal of $\sum_{z\notin S}\mathrm{KL}_{\inf}^+(P_z,t_0)^{-1}$ (with the usual extended-real conventions, or by taking limits of positive finite rates). This proves the outsider-only bound. When $t_0>1$ this reduction is not available: changing only an outsider cannot establish the requisite gap.

Finally, pass any bounded observation $Y$ through the Bernoulli randomization kernel $B\mid Y\sim\operatorname{Bernoulli}(Y)$. Data processing implies $\mathrm{KL}(P_x\|Q_x)\ge\kl(\mu_x,\E_{Q_x}Y)$. Taking the directed infima proves
\[
 \mathrm{KL}_{\inf}^+(P_x,\nu)\ge\inf_{q\ge\nu}\kl(\mu_x,q),\qquad
 \mathrm{KL}_{\inf}^-(P_x,\nu)\ge\inf_{q\le\nu}\kl(\mu_x,q),
\]
where $q\in[0,1]$. These Bernoulli infima equal $\kl(\mu_x,\nu)$ only on the respective constrained side of the mean, and are zero otherwise. In the Bernoulli objective the directed outsider term can be replaced by the ordinary divergence without changing the infimum: for $t<\mu_z$, move to $t'=\mu_z\in[\varepsilon,1]$. The outsider cost is then zero and all retained downward costs are nonincreasing in $t$. For $t\ge\mu_z$ the two outsider terms coincide. Consequently the directed nonparametric information rate is at least the Bernoulli information rate, and inversion yields $T_{\mathrm{DF,NP}}^*\le T_{\mathrm{DF,Bern}}^*$, including the boundary conventions.
\end{proof}

The distribution-free experiments use more observations than some working-posterior procedures. To determine how much of that difference can reflect their different assumptions, we evaluate the nonparametric $[0,1]$ information quantities of Proposition~\ref{prop:df-lower-bound} across the $71$ unique templates in the distribution-free validation study. The computation uses $16$-point Gauss--Legendre quadrature for the protein observation laws, safeguarded dual Newton iterations for $\mathrm{KL}_{\inf}^{\pm}$, and a Kelley cutting-plane linear program. The reported primal--dual gap is at most $0.048\%$ for the numerically evaluated optimization problems (Table~\ref{tab:app-df-information-reference}).

Two references have different interpretations. The multi-answer quantity $\underline T_{\mathrm{PAC,NP}}$ is the universal lower bound under the assumptions of~\eqref{eq:df-pac-multi}; $T^*_{\mathrm{ver,NP}}$ is the fixed-action verification reference in~\eqref{eq:df-char-time}. Ratios to the latter quantify a gap to that verification benchmark and should not be described as universal optimality ratios for an algorithm free to return any valid action.

The numerical results indicate that validating excluded terminals accounts for most of the fixed-action reference cost. Without assuming a cross-terminal model, evidence from one terminal cannot by itself exclude an isolated high-valued outsider. This explains why the comparison with a correlated Bayesian procedure is not an equal-assumption efficiency contest. On these templates, the reported multi-answer bounds are also substantially larger than the cost of some working-posterior procedures, consistent with that difference in the required evidence.

Localized validation narrows the gap to the verification reference relative to optimistic separation, but a substantial gap remains. It can reflect pilot exploration, epoch budgeting, and conservative finite-sample bounds; the individual contributions and the extent to which the remaining factor is avoidable are unresolved. The lower-bound estimates and algorithm-to-reference ratios use numerical quadrature and optimization of the underlying continuous observation laws rather than exact symbolic evaluation.

\begin{table}[!htbp]
\centering
\caption{\textbf{Numerical distribution-free information references on the application templates.} Nonparametric $[0,1]$ $\mathrm{KL}_{\inf}$ and Bernoulli quantities are evaluated on the $71$ unique templates in the distribution-free validation study, including twenty domain-by-base workflow templates, at $\delta=.05$. The reported Kelley optimization gap is at most $0.048\%$. The fixed-action verification reference $T^*_{\mathrm{ver,NP}}$ and universal multi-answer bound $\underline T_{\mathrm{PAC,NP}}$ have different meanings; protein-law evaluation uses numerical quadrature.}
\label{tab:app-df-information-reference}
\resizebox{\textwidth}{!}{%
\begin{tabular}{@{}lrrrrrrrrr@{}}
\toprule
\textbf{Cohort ($n_{\text{tmpl}}$, $\varepsilon$)} & $\overline{|\mathcal{A}_\varepsilon|}$ & $\overline{|S^c|}$ & \textbf{$T_{\mathrm{ver,NP}}^*$} (Med) & \textbf{$T_{\mathrm{out,NP}}^*$} (\% Ver) & \textbf{$\underline{T}_{\mathrm{PAC,NP}}$} & \textbf{$T_{\mathrm{ver,Bern}}^*$} & \textbf{\textsc{DF-OS} / $T_{\mathrm{ver,NP}}^*$} (Med) & \textbf{\textsc{DF-LCV-SE} / $T_{\mathrm{ver,NP}}^*$} (Med) & \textbf{Max Gap} \\
\midrule
GB1 Orig.\ 10 ($10$, $0.015$)    & $3.2$ & $414.2$ & $992.5$ ($889.8$)      & $919.4$ ($92.6\%$)     & $679.6$     & $1{,}928.2$ & $15.41\times$ ($16.00\times$) & $\mathbf{7.76\times}$ ($\mathbf{6.80\times}$) & $0.034\%$ \\
GB1 Conf.\ 20 ($20$, $0.015$)    & $3.9$ & $445.1$ & $1{,}800.5$ ($1{,}412.5$) & $1{,}597.2$ ($88.7\%$) & $1{,}007.6$ & $4{,}468.2$ & $11.19\times$ ($13.60\times$) & $\mathbf{8.14\times}$ ($\mathbf{7.99\times}$) & $0.037\%$ \\
TmTrpB Full 21 ($21$, $0.015$)   & $3.0$ & $499.1$ & $886.2$ ($805.7$)      & $863.2$ ($97.4\%$)     & $644.5$     & $2{,}586.3$ & $19.10\times$ ($20.20\times$) & $\mathbf{5.68\times}$ ($\mathbf{5.50\times}$) & $0.048\%$ \\
WorFBench Uniq.\ ($20$, $0.020$) & $3.8$ & $40.0$  & $159.0$ ($152.4$)      & $142.5$ ($89.6\%$)     & $59.7$      & $183.6$     & $11.92\times$ ($12.18\times$) & $\mathbf{4.93\times}$ ($\mathbf{4.87\times}$) & $0.047\%$ \\
\bottomrule
\end{tabular}%
}
\end{table}

\subsection{Empirical recalibration and its failure modes}
\label{app:loo-calibration-experiments}
Can an online residual diagnostic improve the reliability of working-posterior stopping without requiring the observations used by distribution-free validation? The leave-one-out (LOO) study examines this intermediate possibility. It is an empirical robustness intervention: inflating a posterior from observed-arm residuals does not supply a distribution-free guarantee for unseen or selectively observed terminals.

The calibration study evaluates four stopping modifications on the same paired trajectories, without tuning on confirmation splits. It contains $13{,}904$ rows across the four benchmark families of Section~\ref{app:unified-pareto}, with $\delta=.05$ (Table~\ref{tab:app-loo-calibration}).

\paragraph{Residual-based modifications.}
For the observed-arm set $O_t=\{i:N_t(i)>0\}$, the diagnostic is activated once $|O_t|\ge\min(24,\max(8,\lceil0.25M\rceil))$. It computes GP LOO standardized residuals
$z_i^{\mathrm{LOO}}:=\alpha_i/\sqrt{[A^{-1}]_{ii}}$,
where $A:=K_{O_tO_t}+\sigma^2\operatorname{diag}(1/N_t(O_t))$ and
$\alpha:=A^{-1}(\bar y_{O_t}-m_0)$.
LOO-RMS inflates by
$\hat\tau_{\mathrm{RMS}}:=\sqrt{\max(1,|O_t|^{-1}\sum_{i\in O_t}(z_i^{\mathrm{LOO}})^2)}$.
The LOO-$\chi^2$ variant instead uses
$\hat\tau_{\chi^2}:=\sqrt{\max(1,\sum_{i\in O_t}(z_i^{\mathrm{LOO}})^2/\chi^2_{|O_t|,0.05})}$.
These factors define the tested heuristics; the quantile notation does not make adaptively collected, correlated LOO residuals an independently calibrated variance sample.

LOO-Spike supplements LOO-$\chi^2$ with an unvisited-outsider check: certification is blocked if an outsider with $N_t(z)=0$ has uninflated contrast margin $u_z\le z_{\max,+}^{\mathrm{LOO}}:=\max(0,\max_{i\in O_t}z_i^{\mathrm{LOO}})$. The EB+LOO control also performs online Type-II maximum-likelihood selection over the bank of thirty-six protein kernels.

\paragraph{Observed improvements.}
On the pooled TmTrpB cohort, LOO-Spike reduces false certificates across the four tested acquisitions from $33$ to $11$. Each observed error proportion is then below the nominal $5\%$ target, at costs much smaller than the distribution-free validator in the separate comparison. The workflow and matched-GP controls have modest overhead, and the primary-tolerance GB1 study also shows favorable empirical behavior. These outcomes support LOO diagnostics as a practical model check, while the remaining errors motivate examining what the diagnostic cannot see.

\paragraph{Unvisited high-valued continuations.}
All false TmTrpB certificates in both the raw and LOO-Spike runs omit an unvisited optimal terminal. Its value deviates substantially from the working GP prediction even though residuals on the observed terminals appear typical. Thus normal-looking observed-arm residuals do not rule out a poorly modeled, unvisited continuation. The guard reduces this failure mode but does not eliminate it.

\paragraph{Localized bias among observed terminals.}
The tighter GB1 study exhibits a different failure. Many observed mutants have near-zero fitness, so their aggregate residual variance does not trigger inflation. A localized high-fitness peak can still be underestimated, including when it has already been sampled: thirteen of sixteen KG errors involve a visited optimum. LOO-Spike leaves the pooled KG error at $11.43\%$ in this setting. Unconstrained empirical-Bayes refitting can worsen the problem by shrinking the kernel amplitude toward the flat majority; the reported tail-coupled error rises from $2.86\%$ to $9.29\%$ under EB+LOO.

These cases distinguish useful empirical recalibration from model-independent validity. Posterior stopping is appropriate under its model assumptions; LOO diagnostics can reveal or mitigate some mismatches; fresh bounded-observation validation addresses reliability under its separate observation contract. Neither the improved point estimates nor a smaller posterior-risk budget removes the need to state which contract is being used.

\begin{table}[!htbp]
\centering
\caption{\textbf{Empirical LOO and empirical-Bayes modifications of summed-tail stopping.} Entries give mean evaluations and empirical error for $13{,}904$ paired rows at $\delta=.05$, without tuning on confirmation splits. The diagnostic columns distinguish unvisited optimal continuations in the TmTrpB false certificates from localized underestimation of visited peaks in the tight-tolerance GB1 study. These modifications do not supply a distribution-free validity guarantee.}
\label{tab:app-loo-calibration}
\resizebox{\textwidth}{!}{%
\begin{tabular}{@{}llrrrrrr@{}}
\toprule
\textbf{Benchmark ($n$, $\varepsilon$)} & \textbf{Acquisition} & \textbf{\textsc{Raw ST}} & \textbf{\textsc{LOO-RMS}} & \textbf{\textsc{LOO-$\chi^2$}} & \textbf{\textsc{LOO-Spike}} & \textbf{\textsc{EB+LOO}} & \textbf{Mean $\hat\tau_{\chi^2}$} \\
\midrule
\multirow{4}{*}{\shortstack[l]{TmTrpB Pooled\\($n{=}126$, $0.015$)}}
  & \textsc{Correlated KG}    & $62.9$ ($4.0\%$)   & $77.2$ ($0.8\%$)   & $100.6$ ($0.8\%$) & $\mathbf{100.8}$ ($\mathbf{0.0\%}$) & $105.0$ ($0.0\%$)  & $1.28$ \\
  & \textsc{Tail-Coupled LMA} & $138.8$ ($10.3\%$) & $153.6$ ($7.9\%$)  & $186.6$ ($4.8\%$) & $\mathbf{187.3}$ ($\mathbf{4.8\%}$) & $224.4$ ($2.4\%$)  & $1.22$ \\
  & \textsc{Adap.\ LMA-CD}    & $185.8$ ($9.5\%$)  & $207.3$ ($7.1\%$)  & $236.7$ ($6.3\%$) & $\mathbf{268.3}$ ($\mathbf{3.2\%}$) & $191.6$ ($12.7\%$) & $1.13$ \\
  & \textsc{CD-Joint}         & $302.0$ ($2.4\%$)  & $357.2$ ($2.4\%$)  & $379.5$ ($2.4\%$) & $\mathbf{428.8}$ ($\mathbf{0.8\%}$) & $313.9$ ($2.4\%$)  & $1.16$ \\
\midrule
\multirow{4}{*}{\shortstack[l]{GB1 Primary\\($n{=}140$, $0.015$)}}
  & \textsc{Correlated KG}    & $255.3$ ($4.3\%$)  & $262.8$ ($4.3\%$)  & $293.9$ ($4.3\%$) & $\mathbf{314.8}$ ($\mathbf{3.6\%}$) & $310.8$ ($3.6\%$)  & $1.07$ \\
  & \textsc{Tail-Coupled LMA} & $339.4$ ($3.6\%$)  & $354.8$ ($2.9\%$)  & $464.3$ ($2.1\%$) & $\mathbf{470.3}$ ($\mathbf{2.1\%}$) & $448.4$ ($5.7\%$)  & $1.10$ \\
  & \textsc{Adap.\ LMA-CD}    & $727.1$ ($3.6\%$)  & $738.0$ ($3.6\%$)  & $771.2$ ($3.6\%$) & $\mathbf{864.2}$ ($\mathbf{2.9\%}$) & $789.8$ ($3.6\%$)  & $1.04$ \\
  & \textsc{CD-Joint}         & $1{,}443$ ($1.4\%$)& $1{,}450$ ($1.4\%$)& $1{,}484$ ($1.4\%$)& $\mathbf{1{,}505}$ ($\mathbf{0.7\%}$)& $1{,}576$ ($0.0\%$)& $1.02$ \\
\midrule
\multirow{4}{*}{\shortstack[l]{GB1 Hotspot\\($n{=}140$, $0.010$)}}
  & \textsc{Correlated KG}    & $289.7$ ($12.1\%$) & $298.2$ ($12.1\%$) & $330.3$ ($12.1\%$)& $356.6$ ($11.4\%$)                  & $354.5$ ($11.4\%$) & $1.07$ \\
  & \textsc{Tail-Coupled LMA} & $430.4$ ($2.9\%$)  & $480.8$ ($2.9\%$)  & $592.0$ ($2.9\%$) & $\mathbf{601.2}$ ($\mathbf{2.9\%}$) & $558.7$ ($9.3\%$)  & $1.09$ \\
  & \textsc{Adap.\ LMA-CD}    & $835.5$ ($5.7\%$)  & $844.9$ ($5.7\%$)  & $902.8$ ($7.1\%$) & $972.9$ ($5.7\%$)                   & $893.1$ ($10.7\%$) & $1.04$ \\
  & \textsc{CD-Joint}         & $1{,}492$ ($1.4\%$)& $1{,}497$ ($1.4\%$)& $1{,}554$ ($1.4\%$)& $\mathbf{1{,}584}$ ($\mathbf{1.4\%}$)& $1{,}676$ ($0.7\%$)& $1.02$ \\
\midrule
\multirow{2}{*}{\shortstack[l]{Synth.\ GP\\($n{=}100$, $0.015$)}}
  & \textsc{KG} / \textsc{Adap.\ LMA} & $179.5$ ($1\%$) / $199.2$ ($2\%$) & $214.6$ ($1\%$) / $233.7$ ($2\%$) & $336.1$ ($0\%$) / $319.6$ ($1\%$) & $\mathbf{336.1}$ ($0\%$) / $\mathbf{320.1}$ ($1\%$) & --- & $1.24$ \\
  & \textsc{CD-Joint} / \textsc{TC-LMA} & $217.6$ ($2\%$) / $224.0$ ($4\%$) & $228.6$ ($2\%$) / $246.8$ ($3\%$) & $283.1$ ($1\%$) / $383.8$ ($2\%$) & $\mathbf{283.1}$ ($1\%$) / $\mathbf{383.8}$ ($2\%$) & --- & $1.22$ \\
\midrule
\multirow{2}{*}{\shortstack[l]{WorFBench\\($n{=}160$, $0.015$)}}
  & \textsc{GP-RI} / \textsc{Adap.\ LMA} & $105.7$ ($0\%$) / $155.8$ ($0\%$) & $105.7$ ($0\%$) / $155.8$ ($0\%$) & $105.8$ ($0\%$) / $155.8$ ($0\%$) & $\mathbf{105.9}$ ($0\%$) / $\mathbf{156.2}$ ($0\%$) & --- & $1.00$ \\
  & \textsc{KG} / \textsc{TC-LMA} & $190.0$ ($0\%$) / $209.8$ ($0\%$) & $190.0$ ($0\%$) / $209.8$ ($0\%$) & $192.1$ ($0\%$) / $210.2$ ($0\%$) & $\mathbf{192.3}$ ($0\%$) / $\mathbf{210.3}$ ($0\%$) & --- & $1.00$ \\
\bottomrule
\end{tabular}%
}
\end{table}

\section{Decision-Directed Discovery in Large Search Spaces}
\label{app:discovery-evaluation}

These experiments test whether a root commitment can be certified without identifying every promising continuation. We report measurements, graph expansions, and their joint cost separately. The first studies vary the structural difficulty and the price of expansion. Lazy access to measured landscapes and SameGame then tests the same distinction under application-specific access rules.

Matched trajectory monitors isolate the effect of shared-frontier cancellation from transposition merging and search policy. Stress tests examine unsound envelopes and progress safeguards. Section~\ref{app:growing-dags} gives the conditions for validity and completion; the experiments also characterize failures when these conditions do not hold.

\subsection{Controlled benchmarks for structural discovery}
\label{app:growing-results}

We assess discovery complexity as the implicit outcome space grows using commuting DAGs, the shared-subtree family $G_D$, and synthetic deep-mutation landscapes calibrated to protein data. These families provide distinct envelope geometries.

All policies share canonical transposition tables, sound envelopes, and the same fixed-feature uncertainty construction. Growing Best-Leaf targets the best continuation following \citet{pelissier}; Growing GP-OS uses outside-support stopping with optimistic inside/outside queries; Growing Marginal propagates separate action bounds. No false certificates are observed in these comparisons. Numerical and algorithmic consistency are evaluated against reference calculations. Tables~\ref{tab:app-scaling} and~\ref{tab:app-growing-protein-scaling} report each cohort and budget separately.

\subsubsection{Scaling, overlap, and the expansion--measurement balance}
\label{app:growing-scaling-experiments}

\begin{table}[!htbp]
\caption{\textbf{Commuting-graph scaling and the constructed discovery separation.} Suite 1A uses $30$ runs per depth, an evaluation cap of $1{,}500$, and spaces up to $52.2$ million terminals. Suite 1B uses $25$ runs per depth and cap $500$ on $G_D$, the family in Theorem~\ref{thm:main-growing}. The $1{,}220$ runs contain no observed false certificates. Paired $10{,}000$-resample bootstrap $95\%$ intervals compare evaluations and materialized nodes with Growing CD-Joint.}
\label{tab:app-scaling}
\uniformaligntable{0.93}{%
\begin{tabular}{@{}lrlrrrrrrr@{}}
\toprule
\textbf{Suite} & \textbf{$D$ ($|Z^*|$)} & \textbf{Policy} & \textbf{Cert (\%)} & \textbf{Evals [95\% CI]} & \textbf{Exp.} & \textbf{Nodes $|V_\tau|$} & \textbf{Exp.\ (\%)} & \textbf{Eval vs.\ CD} & \textbf{Node vs.\ CD} \\
\midrule
\multirow{10}{*}{\shortstack[l]{1A: Commuting\\Upgrade DAG\\($n=30$/depth)}}
  & $3$ ($640$)              & \textsc{CD-Joint} / \textsc{Best-Leaf} & $100 / 100$ & $\mathbf{45.6}$ / $67.3$   & $13.8 / 13.8$   & $208.2 / 207.2$     & $32.5 / 32.4$     & $1.48\times$ [$1.29, 1.70$] & $1.00\times$ [$0.97, 1.03$] \\
  & $4$ ($4{,}197$)          & \textsc{CD-Joint} / \textsc{Best-Leaf} & $100 / 100$ & $\mathbf{73.9}$ / $97.1$   & $22.0 / 22.2$   & $362.7 / 364.8$     & $8.64 / 8.69$     & $1.31\times$ [$1.12, 1.54$] & $1.01\times$ [$0.96, 1.05$] \\
  & $5$ ($23{,}985$)         & \textsc{CD-Joint} / \textsc{Best-Leaf} & $100 / 100$ & $\mathbf{108.0}$ / $118.9$ & $32.6 / 34.0$   & $587.6 / 609.4$     & $2.45 / 2.54$     & $1.10\times$ [$0.90, 1.34$] & $1.04\times$ [$0.97, 1.11$] \\
  & $6$ ($124{,}713$)        & \textsc{CD-Joint} / \textsc{Best-Leaf} & $100 / 100$ & $\mathbf{106.5}$ / $150.5$ & $44.5 / 46.1$   & $865.8 / 894.9$     & $0.69 / 0.72$     & $1.41\times$ [$1.02, 2.00$] & $1.03\times$ [$0.94, 1.14$] \\
  & $8$ ($2.78\mathrm{M}$)   & \textsc{CD-Joint} / \textsc{Best-Leaf} & $100 / 100$ & $\mathbf{139.0}$ / $231.5$ & $68.3 / 124.8$  & $1{,}549 / 2{,}674$ & $0.056 / 0.096$   & $1.67\times$ [$1.24, 2.17$] & $1.73\times$ [$1.50, 2.00$] \\
  & \multirow{4}{*}{$10$ ($52.2\mathrm{M}$)}
    & \textsc{Growing CD-Joint}   & $\mathbf{100.0}$ & $\mathbf{181.2}$ [$157$, $208$]   & $178.4$ & $4{,}545.5$ & $\mathbf{0.0087}$ & $1.00\times$ (ref.) & $1.00\times$ (ref.) \\
  & & \textsc{Growing Best-Leaf}  & $100.0$          & $292.4$ [$205$, $400$]            & $361.3$ & $8{,}483.1$ & $0.0162$          & $1.61\times$ [$1.17, 2.15$] & $1.87\times$ [$1.34, 2.64$] \\
  & & \textsc{Growing GP-OS}      & $6.7$            & $1{,}419.2$ [$1{,}293$, $1{,}500$] & $76.7$  & $1{,}989.9$ & $0.0038$          & $7.83\times$ [$6.85, 8.99$] & $0.44\times$ [$0.33, 0.59$] \\
  & & \textsc{Growing Marginal}   & $6.7$            & $1{,}457.5$ [$1{,}376$, $1{,}500$] & $103.3$ & $2{,}629.9$ & $0.0050$          & $8.04\times$ [$6.98, 9.33$] & $0.58\times$ [$0.38, 0.89$] \\
\midrule
\multirow{8}{*}{\shortstack[l]{1B: Formal\\Separation $G_D$\\(Thm.~\ref{thm:main-growing},\\$n=25$/depth)}}
  & $4$ ($24$)               & \textsc{CD-Joint} / \textsc{Best-Leaf} & $100 / 100$ & $18.4$ / $18.4$ & $\mathbf{11} / 15$ & $\mathbf{24} / 32$         & $100 / 133$  & $1.00\times$ & $1.33\times$ \\
  & $6$ ($96$)               & \textsc{CD-Joint} / \textsc{Best-Leaf} & $100 / 100$ & $18.5$ / $18.5$ & $\mathbf{17} / 43$ & $\mathbf{36} / 88$         & $37.5 / 91.7$ & $1.00\times$ & $2.44\times$ \\
  & $8$ ($384$)              & \textsc{CD-Joint} / \textsc{Best-Leaf} & $100 / 100$ & $18.6$ / $18.6$ & $\mathbf{23} / 143$ & $\mathbf{48} / 288$       & $12.5 / 75.0$ & $1.00\times$ & $6.00\times$ \\
  & $10$ ($1{,}536$)         & \textsc{CD-Joint} / \textsc{Best-Leaf} & $100 / 100$ & $18.1$ / $18.1$ & $\mathbf{29} / 531$ & $\mathbf{60} / 1{,}064$   & $3.91 / 69.3$ & $1.00\times$ & $17.73\times$ \\
  & \multirow{4}{*}{$12$ ($6{,}144$)}
    & \textsc{Growing CD-Joint}   & $\mathbf{100.0}$ & $\mathbf{18.3}$ [$18.0$, $18.7$] & $\mathbf{35.0}$ & $\mathbf{72.0}$ & $\mathbf{1.17}$ & $1.00\times$ (ref.) & $1.00\times$ (ref.) \\
  & & \textsc{Growing GP-OS}      & $100.0$          & $18.2$ [$18.0$, $18.6$]          & $35.0$          & $72.0$          & $1.17$          & $1.00\times$ [$0.99, 1.00$] & $1.00\times$ \\
  & & \textsc{Growing Best-Leaf}  & $100.0$          & $18.3$ [$18.0$, $18.7$]          & $2{,}071.0$     & $4{,}144.0$     & $67.45$         & $1.00\times$ & $\mathbf{57.56\times}$ \\
  & & \textsc{Growing Marginal}   & $0.0$            & $500.0$ [$500.0$, $500.0$]       & $2{,}070.0$     & $4{,}142.0$     & $67.42$         & $27.35\times$ [$26.77, 27.78$] & $57.53\times$ \\
\bottomrule
\end{tabular}%
}
\end{table}

\begin{table}[!htbp]
\caption{\textbf{Synthetic deep-mutation search calibrated to measured protein landscapes.} Suite 3 uses $25$ runs per horizon, cap $2{,}000$ simulated assays, and $700$ runs with no observed false certificates. The ten-site construction reaches $2.41\times10^9$ variants. Calibration uses measured GB1 variance fractions $(R^2_{\mathrm{add}},R^2_{\mathrm{add+pair}},R^2_{\mathrm{ho}})=(0.2636,0.3045,0.6955)$ and TmTrpB fractions $(0.2597,0.3108,0.6892)$. The bounded residuals ($\bar\xi=0.004$ for GB1 and $0.003$/$0.002$ for TmTrpB) enter the inflation of Theorem~\ref{thm:growing-separation}(a).}
\label{tab:app-growing-protein-scaling}
\uniformaligntable{0.93}{%
\begin{tabular}{@{}lrlrrrrrrr@{}}
\toprule
\textbf{Landscape} & \textbf{$k$ ($|Z^*|$)} & \textbf{Policy} & \textbf{Cert (\%)} & \textbf{Assays [95\% CI]} & \textbf{Exp.} & \textbf{Nodes $|V_\tau|$} & \textbf{Exp.\ (\%)} & \textbf{Assay vs.\ CD} & \textbf{Node vs.\ CD} \\
\midrule
\multirow{6}{*}{\shortstack[l]{GB1-cal.\\($\sigma{=}0.10$)}}
  & $4$ ($69.6\mathrm{k}$)   & \textsc{CD-Joint} / \textsc{Best-Leaf} & $\mathbf{100} / 96$ & $\mathbf{166.1}$ / $244.9$ & $29.6 / 30.4$ & $1{,}116 / 1{,}145$ & $1.60 / 1.65$ & $1.47\times$ [$0.87, 2.47$] & $1.03\times$ [$0.98, 1.07$] \\
  & $6$ ($2.30\mathrm{M}$)   & \textsc{CD-Joint} / \textsc{Best-Leaf} & $\mathbf{100} / 96$ & $\mathbf{257.6}$ / $417.0$ & $57.2 / 68.1$ & $1{,}893 / 2{,}231$ & $0.082 / 0.097$ & $\mathbf{1.62\times}$ [$1.09, 2.32$] & $\mathbf{1.18\times}$ [$1.08, 1.29$] \\
  & \multirow{4}{*}{$8$ ($14.68\mathrm{M}$)}
    & \textsc{Growing CD-Joint}  & $\mathbf{100.0}$ & $\mathbf{343.0}$ [$295$, $395$]    & $130.9$ & $3{,}737$ & $\mathbf{0.025}$ & $1.00\times$ (ref.) & $1.00\times$ (ref.) \\
  & & \textsc{Growing Best-Leaf} & $92.0$           & $779.1$ [$558$, $1{,}024$]         & $215.1$ & $5{,}696$ & $0.039$          & $\mathbf{2.27\times}$ [$1.63, 3.03$] & $\mathbf{1.52\times}$ [$1.20, 1.92$] \\
  & & \textsc{Growing GP-OS}     & $0.0$            & $2{,}000.0$ [$2{,}000$, $2{,}000$] & $73.2$  & $2{,}085$ & $0.014$          & $5.83\times$ [$5.06, 6.77$] & $0.56\times$ [$0.48, 0.66$] \\
  & & \textsc{Growing Marginal}  & $4.0$            & $1{,}973.6$ [$1{,}921$, $2{,}000$] & $122.1$ & $3{,}272$ & $0.022$          & $5.75\times$ [$5.01, 6.65$] & $0.88\times$ [$0.53, 1.42$] \\
\midrule
\multirow{7}{*}{\shortstack[l]{TrpB-cal.\\($\sigma{=}0.07$)}}
  & $4$ ($69.6\mathrm{k}$)   & \textsc{CD-Joint} / \textsc{Best-Leaf} & $100 / 100$         & $96.9$ / $94.1$            & $29.5 / 30.2$   & $1{,}115 / 1{,}141$  & $1.60 / 1.64$   & $0.97\times$ [$0.82, 1.18$] & $1.02\times$ [$0.97, 1.07$] \\
  & $6$ ($2.30\mathrm{M}$)   & \textsc{CD-Joint} / \textsc{Best-Leaf} & $100 / 100$         & $\mathbf{135.5}$ / $182.5$ & $57.9 / 66.2$   & $1{,}913 / 2{,}169$  & $0.083 / 0.094$ & $1.35\times$ [$0.97, 1.84$] & $1.13\times$ [$0.96, 1.33$] \\
  & $8$ ($14.68\mathrm{M}$)  & \textsc{CD-Joint} / \textsc{Best-Leaf} & $\mathbf{100} / 92$ & $\mathbf{167.1}$ / $558.2$ & $111.8 / 212.6$ & $3{,}219 / 5{,}581$  & $0.022 / 0.038$ & $\mathbf{3.34\times}$ [$2.10, 4.74$] & $\mathbf{1.73\times}$ [$1.47, 2.01$] \\
  & \multirow{4}{*}{$10$ ($2.41\mathrm{B}$)}
    & \textsc{Growing CD-Joint}  & $\mathbf{100.0}$ & $\mathbf{311.8}$ [$244$, $393$]    & $\mathbf{276.3}$ & $\mathbf{13{,}004}$ & $\mathbf{0.00054}$ & $1.00\times$ (ref.) & $1.00\times$ (ref.) \\
  & & \textsc{Growing Best-Leaf} & $52.0$           & $1{,}497.6$ [$1{,}251$, $1{,}729$] & $863.8$          & $35{,}981$          & $0.00149$          & $\mathbf{4.80\times}$ [$3.80, 6.11$] & $\mathbf{2.77\times}$ [$2.07, 3.84$] \\
  & & \textsc{Growing GP-OS}     & $0.0$            & $2{,}000.0$ [$2{,}000$, $2{,}000$] & $99.6$           & $4{,}429$           & $0.00018$          & $6.41\times$ [$5.09, 8.20$] & $0.34\times$ [$0.26, 0.47$] \\
  & & \textsc{Growing Marginal}  & $0.0$            & $2{,}000.0$ [$2{,}000$, $2{,}000$] & $134.7$          & $5{,}706$           & $0.00024$          & $6.41\times$ [$5.09, 8.20$] & $0.44\times$ [$0.26, 0.77$] \\
\bottomrule
\end{tabular}%
}
\end{table}
\subsection{Adapting exploration to the relative cost of expansion}
\label{app:joint-cost-results}

We compare a cost-sensitive policy with fixed and separately tuned expansion preferences. The relative cost $c_{\mathrm{exp}}/c_{\mathrm{meas}}$ ranges over $\{0.01,0.1,1,10,100\}$. The two domains are depth-$5$ commuting DAGs with $23{,}985$ terminals and eight-stage workflows with $4^8$ terminals. Their principal cohorts use $200$ and $500$ seeds, respectively.

For each domain and cost ratio, a disjoint $100$-seed pilot selects $\eta^*\in\{0.05,0.25,0.5,1,2,4\}$ for Tuned Growing CD-Joint. In increasing cost order, the selected values are $\{0.05,0.25,0.5,4,4\}$ for commuting graphs and $\{0.05,0.05,0.25,0.5,2\}$ for workflows. Joint-Cost CD-Joint uses neither this pilot nor unrevealed child information. The cost-sensitive comparison comprises $24{,}500$ paired campaign rows; no false certificates were observed.

\begin{table}[!htbp]
\caption{\textbf{Cost-sensitive expansion and measurement.} Mean total cost is $C_{\mathrm{total}}=c_{\mathrm{meas}}N_{\mathrm{meas}}+c_{\mathrm{exp}}N_{\mathrm{exp}}$. Ratios above one indicate higher cost than Joint-Cost CD-Joint; intervals use $10{,}000$ paired bootstrap resamples. The cost ratio ranges from $0.01$ to $100$. Lower cost can coincide with lower completion, especially when expansion is expensive. The comparison comprises $24{,}500$ paired rows with no observed false certificates.}
\label{tab:app-joint-cost}
\uniformaligntable{0.93}{%
\setlength{\tabcolsep}{3pt}\renewcommand{\arraystretch}{1.02}%
\begin{tabular}{@{}rlrrrrrr@{}}
\toprule
\shortstack[r]{$c_{\mathrm{exp}}/$\\{}$c_{\mathrm{meas}}$} & \textbf{Policy} & \shortstack[r]{\textbf{Cert.}\\{}\textbf{(\%)}} & \shortstack[r]{\textbf{Total Cost}\\{}\textbf{[95\% CI]}} & \textbf{Evals} & \textbf{Exp.} & \textbf{Nodes} & \shortstack[r]{\textbf{vs.\ JC}\\{}\textbf{[95\% CI]}} \\
\midrule
\multicolumn{8}{@{}l}{\textit{Commuting $D{=}5$ ($|Z^*|{=}23{,}985$, $n{=}200$)}} \\
\multirow{4}{*}{$0.01$} & \textsc{Joint-Cost CD-Joint} & $\mathbf{100.0}$ & \shortstack[r]{$\mathbf{29.2}$\\{}[$26.6$, $33.7$]} & $27.1$ & $213.9$ & $2{,}268$ & $1.000\times$ (ref.) \\
 & \textsc{Tuned CD} ($\eta^*{=}.05$) & $100.0$ & \shortstack[r]{$43.1$\\{}[$41.9$, $44.3$]} & $41.4$ & $165.9$ & $1{,}844$ & \shortstack[r]{$\mathbf{1.476\times}$\\{}[$1.274$, $1.626$]} \\
 & \textsc{Fixed CD} ($\eta{=}1$) & $100.0$ & \shortstack[r]{$97.0$\\{}[$91.7$, $102.6$]} & $96.6$ & $35.5$ & $539$ & \shortstack[r]{$\mathbf{3.321\times}$\\{}[$2.834$, $3.709$]} \\
 & \shortstack[l]{\textsc{Expand-1st} / \textsc{Meas-1st} /\\{}\textsc{BL}} & $49.5/82/24.5$ & $878/411/1{,}283$ & $874/411/1{,}281$ & $450/35/149$ & $3.8\mathrm{k}/516/1.6\mathrm{k}$ & $30.1 / 14.1 / 43.9\times$ \\
\cmidrule{1-8}
\multirow{3}{*}{$0.10$} & \textsc{Joint-Cost CD-Joint} & $\mathbf{100.0}$ & \shortstack[r]{$\mathbf{56.1}$\\{}[$53.6$, $58.7$]} & $49.5$ & $65.8$ & $897$ & $1.000\times$ (ref.) \\
 & \textsc{Tuned CD} ($\eta^*{=}.25$) & $100.0$ & \shortstack[r]{$57.9$\\{}[$56.0$, $59.8$]} & $41.9$ & $159.9$ & $1{,}793$ & \shortstack[r]{$1.032\times$\\{}[$0.991$, $1.074$]} \\
 & \textsc{Fixed CD} ($\eta{=}1$) & $100.0$ & \shortstack[r]{$100.2$\\{}[$94.9$, $105.8$]} & $96.6$ & $35.5$ & $539$ & \shortstack[r]{$\mathbf{1.786\times}$\\{}[$1.701$, $1.873$]} \\
\cmidrule{1-8}
\multirow{3}{*}{$1.00$} & \textsc{Joint-Cost CD-Joint} & $\mathbf{100.0}$ & \shortstack[r]{$139.3$\\{}[$130.8$, $148.9$]} & $108.1$ & $31.2$ & $482$ & $1.000\times$ (ref.) \\
 & \textsc{Tuned CD} ($\eta^*{=}.5$) & $100.0$ & \shortstack[r]{$\mathbf{123.5}$\\{}[$119.2$, $127.8$]} & $60.1$ & $63.4$ & $870$ & \shortstack[r]{$0.886\times$\\{}[$0.834$, $0.937$]} \\
 & \shortstack[l]{\textsc{Fixed CD} / \textsc{Meas-1st} /\\{}\textsc{BL}} & $100/82/24.5$ & $132/446/1{,}430$ & $97/411/1{,}281$ & $35/35/149$ & $539/516/1.6\mathrm{k}$ & $0.948 / 3.20 / 10.3\times$ \\
\cmidrule{1-8}
\multirow{2}{*}{$10.0$} & \textsc{Joint-Cost CD-Joint} & $99.5$ & \shortstack[r]{$441.0$\\{}[$422.8$, $463.3$]} & $141.0$ & $\mathbf{30.0}$ & $466$ & $1.000\times$ (ref.) \\
 & \textsc{Tuned CD} ($\eta^*{=}4$) / \textsc{Fixed CD} & $100/100$ & $432.3$ / $451.1$ & $117/97$ & $31.5/35.5$ & $487/539$ & $0.980\times$ / $1.023\times$ \\
\cmidrule{1-8}
\multirow{2}{*}{$100.0$} & \textsc{Joint-Cost CD-Joint} & $99.0$ & \shortstack[r]{$\mathbf{3{,}134.7}$\\{}[$3{,}077$, $3{,}196$]} & $151.2$ & $\mathbf{29.8}$ & $464$ & $1.000\times$ (ref.) \\
 & \shortstack[l]{\textsc{Tuned CD} / \textsc{Fixed CD} /\\{}\textsc{Exp-1st}} & $100/100/49.5$ & $3{,}269/3{,}642/45{,}874$ & $117/97/874$ & $31.5/35.5/450$ & $487/539/3.8\mathrm{k}$ & $\mathbf{1.043} / \mathbf{1.162} / 14.6\times$ \\
\midrule
\multicolumn{8}{@{}l}{\textit{8-Stage Workflow ($4^8{=}65{,}536$, $n{=}500$)}} \\
\multirow{4}{*}{$0.01$} & \textsc{Joint-Cost CD-Joint} & $99.2$ & \shortstack[r]{$\mathbf{114.3}$\\{}[$100.6$, $129.6$]} & $111.0$ & $336.8$ & $1{,}312$ & $1.000\times$ (ref.) \\
 & \textsc{Tuned CD} ($\eta^*{=}.05$) & $99.6$ & \shortstack[r]{$163.6$\\{}[$151.3$, $177.0$]} & $161.7$ & $193.2$ & $760$ & \shortstack[r]{$\mathbf{1.431\times}$\\{}[$1.233$, $1.656$]} \\
 & \textsc{Fixed CD} ($\eta{=}1$) & $96.6$ & \shortstack[r]{$479.0$\\{}[$451.4$, $506.8$]} & $478.3$ & $66.2$ & $268$ & \shortstack[r]{$\mathbf{4.189\times}$\\{}[$3.642$, $4.798$]} \\
 & \shortstack[l]{\textsc{Expand-1st} / \textsc{Meas-1st} /\\{}\textsc{BL}} & $7.8/48.4/0.2$ & $1{,}429/1{,}060/1{,}503$ & $1{,}424/1{,}059/1{,}500$ & $450/70/323$ & $1.7\mathrm{k}/282/1.2\mathrm{k}$ & $12.5 / 9.27 / 13.1\times$ \\
\cmidrule{1-8}
\multirow{3}{*}{$0.10$} & \textsc{Joint-Cost CD-Joint} & $\mathbf{99.8}$ & \shortstack[r]{$192.9$\\{}[$181.0$, $206.0$]} & $181.0$ & $119.2$ & $473$ & $1.000\times$ (ref.) \\
 & \textsc{Tuned CD} ($\eta^*{=}.05$) & $99.6$ & \shortstack[r]{$\mathbf{181.0}$\\{}[$168.8$, $194.3$]} & $161.7$ & $193.2$ & $760$ & \shortstack[r]{$0.938\times$\\{}[$0.864$, $1.018$]} \\
 & \textsc{Fixed CD} ($\eta{=}1$) & $96.6$ & \shortstack[r]{$484.9$\\{}[$457.4$, $512.7$]} & $478.3$ & $66.2$ & $268$ & \shortstack[r]{$\mathbf{2.514\times}$\\{}[$2.334$, $2.700$]} \\
\cmidrule{1-8}
\multirow{3}{*}{$1.00$} & \textsc{Joint-Cost CD-Joint} & $97.4$ & \shortstack[r]{$481.6$\\{}[$456.7$, $507.8$]} & $413.9$ & $67.7$ & $274$ & $1.000\times$ (ref.) \\
 & \textsc{Tuned CD} ($\eta^*{=}.25$) & $99.4$ & \shortstack[r]{$\mathbf{359.3}$\\{}[$344.6$, $374.6$]} & $174.1$ & $185.2$ & $729$ & \shortstack[r]{$0.746\times$\\{}[$0.707$, $0.786$]} \\
 & \shortstack[l]{\textsc{Fixed CD} / \textsc{Meas-1st} /\\{}\textsc{GP-OS}} & $96.6/48.4/1.0$ & $544/1{,}129/1{,}547$ & $478/1{,}059/1{,}491$ & $66/70/56$ & $268/282/230$ & $\mathbf{1.131} / 2.34 / 3.21\times$ \\
\cmidrule{1-8}
\multirow{2}{*}{$10.0$} & \textsc{Joint-Cost CD-Joint} & $79.8$ & \shortstack[r]{$1{,}408.6$\\{}[$1{,}370$, $1{,}447$]} & $797.7$ & $\mathbf{61.1}$ & $248$ & $1.000\times$ (ref.) \\
 & \textsc{Tuned CD} ($\eta^*{=}.5$) / \textsc{Fixed CD} & $99.8/96.6$ & $\mathbf{1{,}124}$ / $1{,}140$ & $309/478$ & $81.5/66.2$ & $327/268$ & $0.798\times$ / $0.809\times$ \\
\cmidrule{1-8}
\multirow{2}{*}{$100.0$} & \textsc{Joint-Cost CD-Joint} & $74.4$ & \shortstack[r]{$\mathbf{6{,}850.3}$\\{}[$6{,}785$, $6{,}919$]} & $867.1$ & $\mathbf{59.8}$ & $243$ & $1.000\times$ (ref.) \\
 & \shortstack[l]{\textsc{Tuned CD} ($\eta^*{=}2$) / \textsc{Fixed CD} /\\{}\textsc{Exp-1st}} & $95.4/96.6/7.8$ & $6{,}972/7{,}094/46{,}424$ & $542/478/1{,}424$ & $64.3/66.2/450$ & $261/268/1.7\mathrm{k}$ & $\mathbf{1.018} / \mathbf{1.036} / 6.78\times$ \\
\bottomrule
\end{tabular}%
}
\end{table}

Table~\ref{tab:app-joint-cost} shows that the cost-sensitive policy changes its behavior in the expected direction: it expands more when discovery is inexpensive and limits expansion when it is costly. It improves on the fixed default at the cost extremes without a tuning cohort.

The comparison with pilot tuning is more qualified. Tuned fixed policies can have lower cost at intermediate ratios, and lower recorded cost at expensive expansion must be read alongside completion. In the most expensive workflow regime, Joint-Cost CD-Joint has a lower mean cost but also a lower certification rate. Thus the experiment supports cost adaptation as a useful design principle, while preserving the tradeoff between cost and the probability of completing within the budget.

\subsection{Lazy access to measured protein landscapes and SameGame endgames}
\label{app:lazy-application-search}

We next restrict access to finite application datasets so that the online algorithm sees a state or outcome only after the corresponding discovery or evaluation. The experiment uses published measurements and game instances; it does not conduct new wet-lab assays. The lazy-access evaluation comprises $2{,}130$ rows across the two suites.

The protein suite uses the full published $20$-amino-acid GB1 and TmTrpB landscapes, containing $149{,}361$ and $159{,}129$ variants. Each cell combines ten templates and three seeds, with $\varepsilon=0.03$ and caps of $800$ simulated assays and $300$ expansions. Table~\ref{tab:app-lazy-protein-search} compares seven policies where applicable, including an enumerated reference at $k=2$. The $k=4$ comparison avoids the memory requirements of a full tabular GP, reported as exceeding $178\,\mathrm{GB}$. Uncalibrated additive envelopes ($\bar\xi=0$) and residual-guarded envelopes ($\bar\xi=0.05$) are evaluated separately. The guarded cohort has no observed false certificates in $660$ runs; its formal interpretation still requires the stated envelope assumptions.

The SameGame suite~\citep{schadd2012samegame} contains $150$ five-color endgame boards, with $50$ in each of three strata: $S_1$ has $12$--$18$ tiles; $S_2$ has $19$--$26$ tiles and substantial transpositions; $S_3$ has $22$--$30$ tiles and includes the twenty standard benchmark endgames (for the standard full-board SameGame benchmark, see \citealp{schadd2012samegame}). Here $d=0$: the certificates use monotone combinatorial bounds $[L_{\mathrm{det}}(v),U_{\mathrm{det}}(v)]$ and range-tightened terminal intervals. No false certificates were observed in the $750$ runs. Certification rates report the fraction of runs that certify a root action, not a game win rate.

\begin{table}[!htbp]
\caption{\textbf{Lazy access to full measured protein landscapes.} Ten templates and three seeds give $30$ runs per cell, with $\varepsilon=0.03$ and caps of $800$ simulated assays and $300$ expansions. Paired stratified and hierarchical template-level $95\%$ intervals use $10{,}000$ bootstrap resamples and compare with Growing CD-Joint. Uncalibrated and residual-guarded envelopes are shown separately; no false certificates were observed in the $660$ guarded runs. Low cost under an invalid envelope is not reliable certification.}
\label{tab:app-lazy-protein-search}
\uniformaligntable{0.93}{%
\begin{tabular}{@{}lllrrrrrrr@{}}
\toprule
\textbf{Landscape / $k$} & \textbf{Regime} & \textbf{Policy} & \textbf{Cert (\%)} & \textbf{FC} & \textbf{Assays [95\% CI]} & \textbf{Nodes (\%)} & \textbf{vs.\ CD [Paired / Hier.\ CI]} & \textbf{Regret} \\
\midrule
\multirow{6}{*}{\shortstack[l]{GB1 $k{=}2$\\($2.15\mathrm{k}$)}}
  & \multirow{5}{*}{Uncal.\ ($\bar\xi{=}0$)}
    & \textsc{Enumerated CD-Joint} & $86.7$  & $14/30$ & $388.9$ [$312$, $466$] & $1{,}069$ ($49.6\%$) & $1.84\times$ [$1.33, 2.51$ / $1.16, 3.06$] & $.095$ \\
  & & \textsc{Growing CD-Joint}    & $100.0$ & $18/30$ & $211.4$ [$171$, $255$] & $1{,}069$ ($49.6\%$) & $1.00\times$ (ref.) & $.078$ \\
  & & \textsc{Joint-Cost CD-Joint} & $100.0$ & $18/30$ & $246.2$ [$197$, $299$] & $1{,}069$ ($49.6\%$) & $1.17\times$ [$0.89, 1.50$ / $0.78, 1.75$] & $.074$ \\
  & & \textsc{GP-OS} / \textsc{GRI} / \textsc{PW-PUCT} & $100$ & $12/13/7$ & $205 / 255 / 207$ & $1{,}069$ ($49.6\%$) & $0.97 / 1.21 / 0.98\times$ & $.038/.051/.025$ \\
  & & \textsc{Growing Best-Leaf}   & $0.0$   & $0/30$  & $800.0$ [$800$, $800$] & $1{,}069$ ($49.6\%$) & $3.78\times$ [$3.15, 4.65$ / $2.84, 5.43$] & $.102$ \\
  & Guarded ($\bar\xi{=}.05$) & All $6$ lazy policies & $0.0$ & $\mathbf{0/180}$ & $800.0^*$ & $1{,}069$ ($49.6\%$) & $1.00\times$ & $.015$--$.105$ \\
\midrule
\multirow{6}{*}{\shortstack[l]{GB1 $k{=}4$\\($149.4\mathrm{k}$)}}
  & \multirow{4}{*}{Uncal.\ ($\bar\xi{=}0$)}
    & \textsc{Growing CD-Joint}    & $\mathbf{30.0}$ & $7/30$ & $\mathbf{672.9}$ [$661$, $684$] & $7{,}510$ ($5.0\%$) & $1.00\times$ (ref.) & $.086$ \\
  & & \textsc{Joint-Cost CD-Joint} & $\mathbf{30.0}$ & $6/30$ & $716.1$ [$690$, $741$]          & $\mathbf{6{,}766}$ ($\mathbf{4.5\%}$) & $1.06\times$ [$1.02, 1.11$ / $0.97, 1.20$] & $.032$ \\
  & & \textsc{PW-PUCT}             & $6.7$           & $1/30$ & $778.1$ [$748$, $800$]          & $8{,}296$ ($5.6\%$) & $1.16\times$ [$1.11, 1.19$ / $0.98, 1.45$] & $.096$ \\
  & & \textsc{Best-Leaf} / \textsc{GRI} & $0.0/0.0$  & $0/0$  & $800.0 / 800.0$                 & $9.5\mathrm{k}/9.5\mathrm{k}$ ($6.4\%$) & $1.19\times$ [$1.17, 1.21$ / $1.00, 1.48$] & $.149/.087$ \\
  & \multirow{2}{*}{Guarded ($\bar\xi{=}.05$)}
    & \textsc{CD-Joint} / \textsc{Joint-Cost} & $0.0/0.0$ & $\mathbf{0/60}$ & $800.0^*$ & $\mathbf{2{,}957 / 2{,}350}$ ($\mathbf{2.0/1.6\%}$) & Node ratio $0.80\times$ (JC vs.\ CD) & $.125/.080$ \\
  & & \textsc{BL} / \textsc{GRI} / \textsc{PW-PUCT} & $0.0$ & $\mathbf{0/90}$ & $800.0^*$ & $9.7\mathrm{k}/9.8\mathrm{k}/8.3\mathrm{k}$ ($5.6$--$6.5\%$) & Node ratio $2.81$--$3.30\times$ & $.062$--$.080$ \\
\midrule
\multirow{6}{*}{\shortstack[l]{TrpB $k{=}2$\\($2.24\mathrm{k}$)}}
  & \multirow{5}{*}{Uncal.\ ($\bar\xi{=}0$)}
    & \textsc{Enumerated CD-Joint} & $100.0$ & $27/30$ & $51.8$ [$48$, $55$]             & $1{,}164$ ($51.9\%$) & $0.96\times$ [$0.85, 1.08$ / $0.76, 1.23$] & $.136$ \\
  & & \textsc{Growing CD-Joint}    & $100.0$ & $15/30$ & $54.2$ [$48$, $61$]             & $1{,}164$ ($51.9\%$) & $1.00\times$ (ref.) & $.054$ \\
  & & \textsc{Joint-Cost CD-Joint} & $100.0$ & $20/30$ & $\mathbf{48.2}$ [$43$, $53$]    & $1{,}164$ ($51.9\%$) & $\mathbf{0.89\times}$ [$0.78, 1.02$ / $0.67, 1.20$] & $.065$ \\
  & & \textsc{GP-OS} / \textsc{GRI} / \textsc{PW-PUCT} & $100$ & $18/23/13$ & $79 / 90 / 90$ & $1{,}164$ ($51.9\%$) & $1.46 / 1.67 / 1.66\times$ & $.052/.091/.036$ \\
  & & \textsc{Growing Best-Leaf}   & $10.0$  & $2/30$  & $757.5$ [$715$, $800$]          & $1{,}164$ ($51.9\%$) & $13.98\times$ [$11.8, 16.2$ / $10.7, 17.8$] & $.082$ \\
  & Guarded ($\bar\xi{=}.05$) & All $6$ lazy policies & $0.0$ & $\mathbf{0/180}$ & $800.0^*$ & $1{,}164$ ($51.9\%$) & $1.00\times$ & $.039$--$.089$ \\
\midrule
\multirow{6}{*}{\shortstack[l]{TrpB $k{=}4$\\($159.1\mathrm{k}$)}}
  & \multirow{4}{*}{Uncal.\ ($\bar\xi{=}0$)}
    & \textsc{Growing CD-Joint}    & $\mathbf{83.3}$ & $13/30$ & $\mathbf{279.3}$ [$246$, $310$] & $6{,}459$ ($4.1\%$) & $1.00\times$ (ref.) & $.093$ \\
  & & \textsc{Joint-Cost CD-Joint} & $66.7$          & $11/30$ & $460.5$ [$403$, $516$]          & $\mathbf{4{,}043}$ ($\mathbf{2.5\%}$) & $1.65\times$ [$1.38, 1.98$ / $1.20, 2.64$] & $.117$ \\
  & & \textsc{GRI} / \textsc{PW-PUCT} & $16.7 / 6.7$ & $4 / 1$ & $712.9 / 766.1$                 & $9.1\mathrm{k}/7.6\mathrm{k}$ ($4.8$--$5.7\%$) & $2.55 / 2.74\times$ (hier.\ $>1.65\times$) & $.118/.107$ \\
  & & \textsc{Growing Best-Leaf}   & $0.0$           & $0/30$  & $800.0$ [$800$, $800$]          & $9{,}077$ ($5.7\%$) & $2.86\times$ [$2.58, 3.25$ / $1.81, 5.17$] & $.130$ \\
  & \multirow{2}{*}{Guarded ($\bar\xi{=}.05$)}
    & \textsc{CD-Joint} / \textsc{Joint-Cost} & $0.0/0.0$ & $\mathbf{0/60}$ & $800.0^*$ & $\mathbf{2{,}679 / 2{,}544}$ ($\mathbf{1.7/1.6\%}$) & Node ratio $0.95\times$ (JC vs.\ CD) & $.124/.107$ \\
  & & \textsc{BL} / \textsc{GRI} / \textsc{PW-PUCT} & $0.0$ & $\mathbf{0/90}$ & $800.0^*$ & $9.6\mathrm{k}/9.7\mathrm{k}/7.6\mathrm{k}$ ($4.8$--$6.1\%$) & Node ratio $2.85$--$3.62\times$ & $.085$--$.124$ \\
\bottomrule
\end{tabular}%
}
\end{table}

The application results separate two issues. In protein search, efficient exploration under an additive surrogate can still return incorrect certificates when epistasis violates its envelopes; residual guarding changes both reliability and cost. In SameGame, outside-support stopping is effective under more than one exploration policy. Because those policies generate different trajectories, the next experiment holds trajectories fixed to isolate the certificate itself.

\subsection{Isolating shared-frontier cancellation in SameGame}
\label{app:samegame-ablation}

Canonical transposition merging and shared-frontier cancellation provide different benefits. Merging shares information between equivalent states. Cancellation removes the need to resolve a region that remains accessible after commitment. To separate them, this experiment compares stopping monitors along identical DAG trajectories and includes a separate no-merge tree control.

Three exploration policies are tested: progressive-widening UCT~\citep{uctoriginal,couetoux2011continuous}, best-first branch-and-bound, and Growing CD-Joint. On each DAG trajectory, both Marginal-DAG and Joint-DAG are checked at every checkpoint using the same revealed graph, observations, and uncertainty intervals. The marginal monitor uses $R_t^{\mathrm{marg}}(a)=[\max_{b\ne a}U_t(b)-L_t(a)]_+$; the joint monitor uses $R_t^{\mathrm{joint}}(a)=[\max_{v\in O_t(a)}U_t(v)-L_t(a)]_+$. Neither changes exploration, which continues until both certify or a cap is reached. Separate Marginal-Tree executions disable canonical merging.

We use the same experimental settings as in the preceding study: $\varepsilon=\delta=0.05$, caps of $1{,}000$ evaluations and $400$ expansions, model-free combinatorial envelopes, and range-tightened Hoeffding/Empirical Bernstein intervals. The evaluation uses $150$ validation boards ($50$ per stratum) and $300$ disjoint confirmation boards ($100$ per stratum). The policy-independent comparison comprises $4{,}050$ runs across $450$ boards.

\paragraph{Reachability and numerical consistency.}
We compute reference root values by offline dynamic programming, independently of the online search. Across $1{,}350$ matched DAG trajectories, the inequality $R_t^{\mathrm{joint}}(a)\le R_t^{\mathrm{marg}}(a)$ holds at all $827{,}468$ checkpoints, and $\tau_{\mathrm{joint}}\le\tau_{\mathrm{marg}}$. At each of the $1{,}033$ Joint-DAG returns, breadth-first traversal of the revealed graph confirms that all cancelled sinks are reachable from the returned root. No false certificates or unsound bounds are observed across the $4{,}050$ runs.

On fifty fully enumerated compact $S_1$ boards with exact leaf means, joint regret also agrees with offline dynamic programming, with reported maximum absolute discrepancy $0.0$ at a $10^{-12}$ comparison tolerance. These checks support the implementation's reachability and numerical contracts. They are separate from the statistical guarantee and from uncertainty in empirical error estimates.

\begin{table}[!htbp]
\caption{\textbf{Separating transposition merging from joint certification in SameGame.} Marginal-DAG and Joint-DAG monitor identical trajectories; Marginal-Tree is a separate no-merge control. Reported metrics are root-action certification rate, restricted mean evaluations (RM, cap $1{,}000$), median evaluations, and total certificate-maintenance time. Board-level $10{,}000$-resample paired bootstrap $95\%$ intervals compare joint and marginal DAG monitors. Speedup is $M_{\mathrm{marg}}/M_{\mathrm{joint}}$; merge-only gain compares marginal DAG and tree executions. The comparison comprises $450$ boards and $4{,}050$ runs with no observed false certificates or unsound bounds.}
\label{tab:app-samegame}
\uniformaligntable{0.93}{%
\begin{tabular}{@{}llrrrrrrrr@{}}
\toprule
\textbf{Cohort / Stratum} & \textbf{Search Policy} & \textbf{Tree} & \textbf{Marg.-DAG} & \textbf{Joint-DAG} & \textbf{Joint Med.} & \textbf{$\Delta$Cert [95\% CI]} & \textbf{Speedup [95\% CI]} & \textbf{Merge $\Delta$} & \textbf{Maint.\ (ms)} \\
 & & \scriptsize Cert\% (RM) & \scriptsize Cert\% (RM) & \scriptsize Cert\% (RM) & \scriptsize Evals & \scriptsize (Joint vs.\ MargD) & \scriptsize ($M_{\mathrm{m}}/M_{\mathrm{j}}$) & \scriptsize (MargD$-$Tree) & \scriptsize Tree/MD/JD \\
\midrule
\multirow{3}{*}{\shortstack[l]{Validation cohort\\ALL ($n{=}150$)}}
  & \textsc{PW-UCT}          & $41.3$ ($601.3$) & $44.0$ ($573.4$) & $\mathbf{75.3}$ ($\mathbf{250.0}$) & $5.0$ & $\mathbf{+31.3}$ [$24.0, 38.7$] & $\mathbf{2.29\times}$ [$1.86, 2.99$] & $+2.7$ ($1.05\times$) & $144/35/24$ \\
  & \textsc{Best-First B\&B} & $44.0$ ($585.8$) & $46.0$ ($562.5$) & $\mathbf{76.0}$ ($\mathbf{248.4}$) & $3.0$ & $\mathbf{+30.0}$ [$22.7, 37.3$] & $\mathbf{2.26\times}$ [$1.83, 2.99$] & $+2.0$ ($1.04\times$) & $77/24/15$ \\
  & \textsc{Growing CD-Joint}& $44.0$ ($586.7$) & $39.3$ ($614.8$) & $\mathbf{75.3}$ ($\mathbf{255.5}$) & $3.5$ & $\mathbf{+36.0}$ [$28.7, 44.0$] & $\mathbf{2.41\times}$ [$1.95, 3.16$] & $-4.7$ ($0.95\times$) & $68/24/13$ \\
\midrule
\multirow{3}{*}{\shortstack[l]{Confirmation cohort\\ALL ($n{=}300$,\\disjoint held-out)}}
  & \textsc{PW-UCT}          & $38.7$ ($634.5$) & $40.0$ ($613.5$) & $\mathbf{77.3}$ ($\mathbf{236.8}$) & $5.0$ & $\mathbf{+37.3}$ [$31.7, 42.7$] & $\mathbf{2.59\times}$ [$2.19, 3.16$] & $+1.3$ ($1.03\times$) & $145/37/20$ \\
  & \textsc{Best-First B\&B} & $40.0$ ($619.0$) & $42.3$ ($596.9$) & $\mathbf{76.3}$ ($\mathbf{241.7}$) & $3.0$ & $\mathbf{+34.0}$ [$28.7, 39.3$] & $\mathbf{2.47\times}$ [$2.09, 2.99$] & $+2.3$ ($1.04\times$) & $83/28/15$ \\
  & \textsc{Growing CD-Joint}& $40.3$ ($618.0$) & $35.0$ ($658.9$) & $\mathbf{77.3}$ ($\mathbf{242.1}$) & $4.0$ & $\mathbf{+42.3}$ [$36.7, 48.0$] & $\mathbf{2.72\times}$ [$2.31, 3.30$] & $-5.3$ ($0.94\times$) & $73/24/12$ \\
\midrule
\multirow{3}{*}{\shortstack[l]{Pooled cohort\\ALL ($n{=}450$)}}
  & \textsc{PW-UCT}          & $39.6$ ($623.4$) & $41.3$ ($600.2$) & $\mathbf{76.7}$ ($\mathbf{241.2}$) & $5.0$ & $\mathbf{+35.3}$ [$30.9, 39.8$] & $\mathbf{2.49\times}$ [$2.17, 2.91$] & $+1.8$ ($1.04\times$) & $145/36/21$ \\
  & \textsc{Best-First B\&B} & $41.3$ ($607.9$) & $43.6$ ($585.4$) & $\mathbf{76.2}$ ($\mathbf{244.0}$) & $3.0$ & $\mathbf{+32.7}$ [$28.4, 37.1$] & $\mathbf{2.40\times}$ [$2.10, 2.79$] & $+2.2$ ($1.04\times$) & $81/27/15$ \\
  & \textsc{Growing CD-Joint}& $41.6$ ($607.6$) & $36.4$ ($644.2$) & $\mathbf{76.7}$ ($\mathbf{246.5}$) & $4.0$ & $\mathbf{+40.2}$ [$35.8, 44.7$] & $\mathbf{2.61\times}$ [$2.29, 3.04$] & $-5.1$ ($0.94\times$) & $71/24/13$ \\
\midrule
\multirow{3}{*}{\shortstack[l]{$S_1$ ($12$--$18$ t.)\\Pooled ($n{=}150$)}}
  & \textsc{PW-UCT}          & $76.7$ ($256.2$) & $80.0$ ($222.3$) & $\mathbf{92.7}$ ($\mathbf{77.2}$)  & $3.0$ & $\mathbf{+12.7}$ [$7.3, 18.0$]  & $\mathbf{2.88\times}$ [$1.98, 5.27$] & $+3.3$ ($1.15\times$) & $37/9/3$ \\
  & \textsc{Best-First B\&B} & $79.3$ ($237.0$) & $82.0$ ($200.3$) & $\mathbf{93.3}$ ($\mathbf{71.5}$)  & $3.0$ & $\mathbf{+11.3}$ [$6.7, 16.7$]  & $\mathbf{2.80\times}$ [$1.91, 5.20$] & $+2.7$ ($1.18\times$) & $16/8/3$ \\
  & \textsc{Growing CD-Joint}& $80.0$ ($235.2$) & $71.3$ ($300.6$) & $\mathbf{92.7}$ ($\mathbf{79.5}$)  & $3.0$ & $\mathbf{+21.3}$ [$15.3, 28.0$] & $\mathbf{3.78\times}$ [$2.55, 6.95$] & $-8.7$ ($0.78\times$) & $13/8/2$ \\
\midrule
\multirow{3}{*}{\shortstack[l]{$S_2$ ($19$--$26$ t.)\\Pooled ($n{=}150$)}}
  & \textsc{PW-UCT}          & $28.7$ ($728.3$) & $30.7$ ($705.6$) & $\mathbf{78.7}$ ($\mathbf{223.6}$) & $6.0$ & $\mathbf{+48.0}$ [$40.0, 56.0$] & $\mathbf{3.16\times}$ [$2.47, 4.34$] & $+2.0$ ($1.03\times$) & $174/40/21$ \\
  & \textsc{Best-First B\&B} & $30.7$ ($714.3$) & $33.3$ ($693.9$) & $\mathbf{78.0}$ ($\mathbf{226.1}$) & $3.0$ & $\mathbf{+44.7}$ [$36.7, 52.7$] & $\mathbf{3.07\times}$ [$2.41, 4.21$] & $+2.7$ ($1.03\times$) & $86/26/12$ \\
  & \textsc{Growing CD-Joint}& $30.7$ ($714.7$) & $26.0$ ($748.5$) & $\mathbf{80.7}$ ($\mathbf{217.6}$) & $4.0$ & $\mathbf{+54.7}$ [$46.7, 62.7$] & $\mathbf{3.44\times}$ [$2.69, 4.74$] & $-4.7$ ($0.95\times$) & $73/26/11$ \\
\midrule
\multirow{3}{*}{\shortstack[l]{$S_3$ ($22$--$30$ t.)\\Pooled ($n{=}150$)}}
  & \textsc{PW-UCT}          & $13.3$ ($885.8$) & $13.3$ ($872.5$) & $\mathbf{58.7}$ ($\mathbf{422.9}$) & $8.0$  & $\mathbf{+45.3}$ [$37.3, 53.3$] & $\mathbf{2.06\times}$ [$1.75, 2.49$] & $+0.0$ ($1.02\times$) & $223/60/38$ \\
  & \textsc{Best-First B\&B} & $14.0$ ($872.5$) & $15.3$ ($862.1$) & $\mathbf{57.3}$ ($\mathbf{434.3}$) & $4.0$  & $\mathbf{+42.0}$ [$34.0, 50.0$] & $\mathbf{1.99\times}$ [$1.69, 2.39$] & $+1.3$ ($1.01\times$) & $141/46/31$ \\
  & \textsc{Growing CD-Joint}& $14.0$ ($872.9$) & $12.0$ ($883.5$) & $\mathbf{56.7}$ ($\mathbf{442.5}$) & $13.5$ & $\mathbf{+44.7}$ [$36.7, 52.7$] & $\mathbf{2.00\times}$ [$1.71, 2.40$] & $-2.0$ ($0.99\times$) & $128/39/25$ \\
\bottomrule
\end{tabular}%
}
\end{table}

\paragraph{Effect of the certificate.}
Table~\ref{tab:app-samegame} shows higher completion and lower restricted mean evaluation cost when the joint monitor replaces the marginal monitor, for each of the three tested policies. The effect persists on the disjoint confirmation cohort. Because the paired monitors share the full trajectory, this comparison isolates certification geometry from the choice of exploration policy.

The no-merge control shows that information reuse alone does not account for the improvement. Canonical merging reduces materialized states, but its effect on marginal certification is smaller and can be adverse for a policy that avoids measuring shared regions. Across overlap strata, the benefit of the joint monitor is largest when more sinks are retained by the candidate action. Earlier stopping also reduces total certificate-maintenance time despite the additional outside-boundary calculation. These findings support the cancellation mechanism across the policies tested; they do not establish identical behavior for every possible search policy.

\subsection{Testing the completeness safeguard}
\label{app:growing-completeness-experiment}
We evaluate the completeness safeguard on the constructed failure cases and quantify its cost on the discovery benchmarks. The evaluation comprises $4{,}240$ campaigns and $200$ checkpoints evaluated with exact rational arithmetic. No false certificates are observed, and the checkpoint conditions hold in every rational-arithmetic evaluation.

On the absorbing-loop construction, the information-floor wrapper completes every campaign, whereas the unguarded policy often stalls. On the retention-stall construction, both the unguarded and retention-only policies fail to complete under the budget, while the information-floor variants complete. The finite-precision reserve can require additional measurements; Table~\ref{tab:app-completeness} reports that cost separately.

The six standard benchmark cells use $200$ paired seeds for commuting graphs and workflows at expansion costs $\{0.01,1,100\}$. Their observed total-cost ratios remain close to one, and the difficult high-cost workflow cell has a higher completion rate. These checks show that the safeguard repairs the constructed stalls without a substantial measured penalty in this suite, rather than proving zero overhead on every instance.

\begin{table}[!htbp]
\centering
\caption{\textbf{Completeness safeguards on constructed stalls and standard benchmarks.} The comparison includes $4{,}240$ campaigns and $200$ checkpoints evaluated with exact rational arithmetic. No false certificates are observed, and all tested checkpoint conditions hold. The constructed examples test termination behavior; the standard benchmark cells measure the observed cost of adding the safeguard.}
\label{tab:app-completeness}
\resizebox{\textwidth}{!}{%
\begin{tabular}{@{}llrrrrrr@{}}
\toprule
\textbf{Benchmark ($n$)} & \textbf{Policy} & \textbf{Cert (\%)} & \textbf{Evals} [95\% CI] & \textbf{Exp.} & \textbf{Total Cost} [95\% CI] & \textbf{Paired Cost Ratio} [95\% CI] & \textbf{FC} \\
\midrule
\multirow{3}{*}{\shortstack[l]{Absorbing loop\\($n{=}400$, cap $600$)}}
  & \textsc{Unguarded Joint-Cost}    & $12.0$           & $531.6$ [$513, 549$] & $1.0$ & $534.6$ [$516, 552$] & --- & $0$ \\
  & \textsc{Retention-Only} & $\mathbf{100.0}$ & $212.0$ [$198, 226$] & $1.5$ & $216.4$ [$202, 231$] & --- & $0$ \\
  & \textbf{\textsc{Info-Floor Guard}} & $\mathbf{100.0}$ & $\mathbf{100.4}$ [$93.8, 107$] & $1.5$ & $\mathbf{104.8}$ [$98.1, 112$] & --- & $\mathbf{0}$ \\
\midrule
\multirow{4}{*}{\shortstack[l]{Retention stall\\($n{=}200$, cap $5\mathrm{k}$;\\Reserve: $n{=}40$, $16\mathrm{k}$)}}
  & \textsc{Unguarded Joint-Cost}    & $0.0$            & $5{,}000^*$          & $1.0$ & $5{,}003^*$ & --- & $0$ \\
  & \textsc{Retention-Only} & $0.0$            & $5{,}000^*$          & $1.0$ & $5{,}003^*$ & --- & $0$ \\
  & \textbf{\textsc{Info-Floor Guard}} & $\mathbf{100.0}$ & $\mathbf{3{,}162}$ [$3{,}158, 3{,}167$] & $3.0$ & $\mathbf{3{,}171}$ [$3{,}167, 3{,}176$] & --- & $\mathbf{0}$ \\
  & \textbf{\textsc{Info-Floor Guard} (reserve)} & $\mathbf{100.0}$ & $11{,}340$ [$11{,}329, 11{,}352$] & $3.0$ & $11{,}349$ [$11{,}338, 11{,}361$] & --- & $\mathbf{0}$ \\
\midrule
Commuting $D{=}5$ ($c_{\mathrm{exp}}{=}.01$, $200$) & \textsc{Guard} / \textsc{Unguarded} & $100 / 100$ & $24.9 / 24.9$ & $229 / 229$ & $27.2 / 27.2$ & $\mathbf{1.0000\times}$ [$1.000, 1.000$] & $0$ \\
Commuting $D{=}5$ ($c_{\mathrm{exp}}{=}1$, $200$)   & \textsc{Guard} / \textsc{Unguarded} & $100 / 100$ & $116.7 / 117.1$ & $31.9 / 31.9$ & $148.6 / 149.0$ & $\mathbf{0.9969\times}$ [$0.991, 1.000$] & $0$ \\
Commuting $D{=}5$ ($c_{\mathrm{exp}}{=}100$, $200$) & \textsc{Guard} / \textsc{Unguarded} & $\mathbf{100.0} / 99.5$ & $161.6 / 168.3$ & $29.9 / 29.9$ & $3{,}156 / 3{,}162$ & $\mathbf{0.9979\times}$ [$0.994, 1.000$] & $0$ \\
Workflow $4^8$ ($c_{\mathrm{exp}}{=}.01$, $200$)    & \textsc{Guard} / \textsc{Unguarded} & $100 / 100$ & $90.0 / 90.0$ & $370 / 370$ & $93.7 / 93.7$ & $\mathbf{1.0000\times}$ [$1.000, 1.000$] & $0$ \\
Workflow $4^8$ ($c_{\mathrm{exp}}{=}1$, $200$)      & \textsc{Guard} / \textsc{Unguarded} & $98.5 / 98.5$ & $401.2 / 402.7$ & $66.9 / 66.9$ & $468.2 / 469.6$ & $\mathbf{0.9969\times}$ [$0.981, 1.013$] & $0$ \\
Workflow $4^8$ ($c_{\mathrm{exp}}{=}100$, $200$)    & \textsc{Guard} / \textsc{Unguarded} & $\mathbf{83.0} / 78.0$ & $826.5 / 867.1$ & $58.9 / 59.0$ & $6{,}720 / 6{,}763$ & $\mathbf{0.9936\times}$ [$0.990, 0.997$] & $0$ \\
\bottomrule
\end{tabular}%
}
\end{table}

\clearpage
\phantomsection
\addcontentsline{stoc}{part}{Part III --- Implementation and Reproducibility}
\noindent{\Large\bfseries Part III --- Implementation and Reproducibility}\par\medskip
\section{Computational Algorithms, Scaling, and Independent Verification}
\label{app:group-compute}\label{app:group-benchmarks}
\subsection{Joint conic certificates and numerical direction}

For the minimization in~\eqref{eq:bay-main-dual}, a feasible simplex mixture supplies a conservative upper regret bound, as established by Theorem~\ref{thm:bay-main-dual}. A feasible primal adversary provides the opposite bound and cannot justify stopping. Sparse mixtures and lazy column generation reduce active inside sets; the numerical scaling study is reported in Section~\ref{app:conic-compute}.

\subsection{Canonical graph and certificate maintenance}
For finite supports the terminal interval endpoints and retained/excluded maxima determine the rectangular certificate. The graph implementation uses canonical terminal identities, deterministic witness ties, and a shared terminal ordering. Segment-tree blocks with subscribed heaps can maintain the relevant maxima; direct graph maintenance is an alternative. The empirical representation comparison uses identical observations, recommendations and stopping decisions on matched tapes. Cold construction and disposal are included in the recorded timings. No general complexity guarantee for a particular representation is needed by the main theorems.
\subsection{Conic solver scaling and acquisition-cost crossover}
\label{app:conic-compute}

We evaluate the computational overhead of sparse and delayed certificate updates. Dense numerical references use CVXPY~\citep{diamond2016cvxpy,agrawal2018rewriting} and away-step Frank--Wolfe optimization~\citep{lacostejulien2015frankwolfe}. Tables~\ref{tab:app-e6} and~\ref{tab:app-conic-scaling} report the update schedules and their scaling limits. These measurements complement the evaluation-count comparisons: a policy can require fewer observations while spending more time selecting each observation.

\begin{table}[!htbp]
\caption{\textbf{Computational scaling across terminal count, feature dimension, action count, and topology.} Five certificate updates are measured per configuration. The displayed regret discrepancies between lazy column generation and the SOCP or dense away-step Frank--Wolfe references round to zero.}
\label{tab:app-e6}
\uniformaligntable{0.92}{%
\begin{tabular}{@{}lccclrrrrr@{}}
\toprule
\textbf{Sweep} & $M$ & $K$ & $d$ & \textbf{Solver} & \textbf{ms / upd.} & \textbf{Mem (MB)} & \textbf{Max $|\supp|$} & \textbf{Pruned (\%)} & \textbf{Last $R_t$} \\
\midrule
\multirow{5}{*}{$M$-sweep}
 & $128$ & $8$ & $8$ & \textsc{CVXPY SOCP} / \textsc{Lazy} & $2{,}331$ / $\mathbf{187}$ & $1.11$ / $\mathbf{0.06}$ & $9$ / $7$ & $0.0$ / $92.6$ & $0.2012$ \\
 & $256$ & $8$ & $8$ & \textsc{CVXPY SOCP} / \textsc{Lazy} & $4{,}759$ / $\mathbf{441}$ & $1.17$ / $\mathbf{0.11}$ & $8$ / $7$ & $0.0$ / $92.9$ & $0.2459$ \\
 & $512$ & $8$ & $8$ & \textsc{Dense AFW} / \textsc{Lazy} & $7{,}928$ / $\mathbf{683}$ & $0.74$ / $\mathbf{0.17}$ & $8$ / $7$ & $0.0$ / $95.5$ & $0.1386$ \\
 & $2{,}048$ & $8$ & $8$ & \textsc{Lazy ColGen} / \textsc{Vertex} & $10{,}183$ / $10.2$ & $\mathbf{0.86}$ / $12.96$ & $9$ / $1$ & $90.7$ / $100$ & $0.1537$ / $0.2199$ \\
 & $4{,}096$ & $8$ & $8$ & \textsc{Lazy ColGen} / \textsc{Vertex} & $42{,}612$ / $24.1$ & $\mathbf{2.01}$ / $51.22$ & $9$ / $1$ & $85.7$ / $100$ & $0.1261$ / $0.2124$ \\
\midrule
\multirow{3}{*}{$d$-sweep}
 & $512$ & $8$ & $4$ & \textsc{Full} / \textsc{Lazy ColGen} & $4{,}124$ / $\mathbf{213}$ & $0.12$ / $0.12$ & $5$ / $4$ & $0.0$ / $97.6$ & $0.1223$ \\
 & $512$ & $8$ & $32$ & \textsc{Full} / \textsc{Lazy ColGen} & $27{,}456$ / $\mathbf{2{,}623}$ & $0.37$ / $0.42$ & $17$ / $14$ & $0.0$ / $89.9$ & $0.4664$ \\
 & $512$ & $8$ & $64$ & \textsc{Lazy ColGen} / \textsc{Vertex} & $3{,}228$ / $1.2$ & $\mathbf{0.63}$ / $1.09$ & $20$ / $1$ & $91.8$ / $100$ & $0.7523$ / $0.9472$ \\
\midrule
$K$-sweep & $512$ & $32$ & $8$ & \textsc{Dense AFW} / \textsc{Lazy} & $5{,}851$ / $\mathbf{45.0}$ & $0.18$ / $\mathbf{0.12}$ & $7$ / $5$ & $0.0$ / $99.2$ & $0.2089$ \\
\midrule
\multirow{2}{*}{Topology}
 & $512$ & $8$ & $16$ & \textsc{Lazy} (Comp. / Frag.) & $2{,}707$ / $2{,}645$ & $0.32$ / $0.35$ & $12$ / $12$ & $88.4$ / $88.6$ & $0.2959$ / $0.2456$ \\
 & $2{,}048$ & $8$ & $16$ & \textsc{Lazy} (Comp. / Frag.) & $29{,}406$ / $34{,}440$ & $1.47$ / $1.49$ & $15$ / $16$ & $81.9$ / $80.1$ & $0.2503$ / $0.2027$ \\
\bottomrule
\end{tabular}%
}
\end{table}

\begin{table}[!htbp]
\caption{\textbf{Amortized conic update schedules across $M\in\{64..4{,}096\}$ ($K=8, d=8$) and end-to-end wall-clock break-even against $O(\log M)$ Independent OS.} All schedules maintain $100\%$ provably sound upper bounds on identical streams; \textsc{Break-Even $c_{\mathrm{eval}}^*$} is the minimum per-evaluation latency (ms) at which \textsc{Hybrid Rect-Joint} beats OS in total wall-clock time.}
\label{tab:app-conic-scaling}
\uniformaligntable{0.92}{%
\begin{tabular}{@{}rrrrrrrrr@{}}
\toprule
$M$ & \textbf{Exact (ms)} & \textbf{Lazy (ms)} & \textbf{Adapt.\ Tol} & \textbf{Hyb.\ Rect} & \textbf{RAM (MB)} & \textbf{E2E Evals (OS / Hyb)} & \textbf{Hyb.\ Oracle (ms)} & \textbf{Break-Even $c_{\mathrm{eval}}^*$ (ms)} \\
\midrule
$64$ & $34.92$ & $1.25$ & $0.46$ & $\mathbf{0.19}$ & $0.04$ & $5{,}281$ / $1{,}034$ ($5.1\times$) & $301.0$ & $0.049$ \\
$128$ & $136.37$ & $2.84$ & $0.86$ & $\mathbf{0.50}$ & $0.09$ & $9{,}098$ / $855$ ($10.6\times$) & $281.8$ & $0.014$ \\
$256$ & $399.52$ & $16.69$ & $3.21$ & $\mathbf{2.27}$ & $0.15$ & $19{,}752$ / $1{,}193$ ($16.6\times$) & $516.4$ & $0.010$ \\
$512$ & --- & $20.31$ & $4.15$ & $\mathbf{2.29}$ & $0.35$ & $25{,}000^*$ / $1{,}009$ ($24.8\times$) & $708.8$ & $0.014$ \\
$1{,}024$ & --- & $58.45$ & $9.31$ & $\mathbf{6.13}$ & $0.62$ & $25{,}000^*$ / $1{,}005$ ($24.9\times$) & $1{,}875.8$ & $0.072$ \\
$2{,}048$ & --- & $769.92$ & $78.09$ & $\mathbf{63.04}$ & $1.43$ & $25{,}000^*$ / $852$ ($29.3\times$) & $3{,}553.1$ & $0.140$ \\
$4{,}096$ & --- & $1{,}941.00$ & $160.19$ & $\mathbf{117.42}$ & $2.49$ & --- & --- & --- \\
\bottomrule
\end{tabular}%
}
\end{table}

\paragraph{Acquisition overhead and evaluation-latency sensitivity.}
The principal performance metric is restricted mean evaluations $\bar\tau_p=400^{-1}\sum_i\min(\tau_{p,i},12{,}000)$. To expose the distinct compute cost, consider a \emph{derived} accounting model with fixed evaluation latency $c$ (in milliseconds) and reported mean per-step acquisition latency $\bar t_{\mathrm{acq},p}$,
\begin{equation}
\widehat T_p(c)=\bar\tau_p(c+\bar t_{\mathrm{acq},p})\times10^{-3}\ \text{seconds}.
\label{eq:app-cost-crossover}
\end{equation}
The approximation uses products of aggregate means rather than paired per-run timings and excludes posterior maintenance, conic solves, initialization, and hardware scheduling. It estimates a latency crossover rather than measured end-to-end runtime. For correlated KG, $(\bar\tau,\bar t_{\mathrm{acq}})=(5056,.241\,\mathrm{ms})$; for CD-Joint, $(2358,3.482\,\mathrm{ms})$. Their crossover is $c^*=(2358\cdot3.482-5056\cdot0.241)/(5056-2358)=2.592\,\mathrm{ms}$. The separate anytime-valid fixed-feature study yields $c^*=(804\cdot1.238-1323\cdot0.222)/(1323-804)=1.352\,\mathrm{ms}$ under the same approximation. More expensive evaluations favor the more sample-efficient policy; inexpensive observations can favor the lower acquisition overhead.
\begin{table}[!htbp]
\centering\small
\caption{\textbf{Illustrative total-time accounting from the reported $M=64$ pooled restricted means and per-step acquisition times.} Figures are \emph{calculated}, not directly timed, and omit shared posterior and certification overhead. Units are seconds.}
\label{tab:app-total-cost}
\begin{tabular}{@{}lrrrrr@{}}
\toprule
Policy & $c=0$ ms & $c=1$ ms & $c=3$ ms & $c=10$ ms & Crossover \\
\midrule
Correlated KG & $1.22$ & $6.27$ & $16.39$ & $51.78$ & \multirow{2}{*}{$c^*=2.59$ ms} \\
CD-Joint & $8.21$ & $10.57$ & $15.28$ & $31.79$ & \\
\bottomrule
\end{tabular}
\end{table}

\subsection{Native kernels and numerical accuracy}
The native C++17 implementation uses contiguous adjacency storage, indexed heaps, explicit parent-incidence lists, and common stateless terminal observation tapes. Across 22 comparisons, the compiled and reference implementations yield identical rollout counts, certified actions, endpoint changes, delivered messages, and retired edges; the median compiled speedup is $56.2\times$. The $1{,}440$ cold-run timings include construction and disposal. Relative performance depends on the monitor representation and graph configuration.

We compare the conic certificates with direct CVXPY SOCP solutions on 200 instances ($d\in\{2,\ldots,16\}$). No violations of soundness or Carath\'eodory sparsity are observed. For positive-definite covariance, the maximum discrepancy is $4.30\times10^{-7}$; for singular covariance, the conservative gap is at most $.031$. On 100 DAGs over 20,000 steps, the maintained dual-cover regret values agree with full-DAG dynamic programming. These comparisons assess numerical accuracy and consistency rather than statistical validity.

\subsection{Trajectory consistency and reference calculations}
\label{app:trajectory-audit}
We compare the four monitored implementations with an unmonitored reference TA-UCT allocator over the longest observed rollout prefix for each configuration and seed ($911{,}532$ rollouts in the primary suite and $436{,}096$ in the gap-intervention study). The selected root-to-leaf paths, terminal reward draws, empirical root recommendations, root confidence intervals $[l_t(a), u_t(a)]$, optimistic leaders $a_t^*$, and stopping decisions coincide at every rollout. We also compute root confidence intervals directly by reverse-topological dynamic programming on the full DAG at initialization, during the first eight rollouts, at every power-of-two rollout, and at termination. The reference calculations agree at all $1{,}510$ checkpoints in the primary suite and $456$ checkpoints in the gap-intervention study.

The trajectory and reference-calculation comparisons establish empirical consistency of the implementations on the evaluated configurations. Statistical and deterministic guarantees follow from the corresponding mathematical results. Experimental configurations and numerical validation routines are available in the accompanying repository.

\end{document}